\documentclass[10pt,twocolumn,letterpaper]{article}
\usepackage[pagenumbers]{cvpr}
\usepackage[T1]{fontenc}
\usepackage{iftex}
\ifPDFTeX\usepackage[utf8]{inputenc}\fi
\usepackage{fvextra}
\usepackage{array,tabularx}
\usepackage[expansion=false]{microtype}
\usepackage{colortbl}
\definecolor{vcbHeader}{RGB}{239,240,243}
\definecolor{vcbCategory}{RGB}{247,248,250}
\definecolor{vcbAgent}{RGB}{241,246,252}
\definecolor{vcbAverage}{RGB}{235,239,244}
\newcommand{\vcbAvgCell}[1]{\cellcolor{vcbAverage}#1}
\newcommand{\vcbAvgLastCell}[1]{\cellcolor{vcbAverage}#1}
\newcommand{\vcbBench}[1]{\mbox{#1}}
\newcommand{\vcbGroup}[1]{\begingroup\setlength{\fboxsep}{1.5pt}\colorbox{vcbHeader}{\strut\bfseries #1}\endgroup}
\newcolumntype{L}{>{\columncolor{white}[0pt][\tabcolsep]}l}
\newcolumntype{R}{>{\columncolor{white}[\tabcolsep][0pt]}r}
\newsavebox{\vcbMeasureBox}
\newlength{\vcbColumnPad}
\NewDocumentEnvironment{vcbWideTable}{m m +b}{%
  \setlength{\tabcolsep}{0pt}%
  \sbox{\vcbMeasureBox}{\begin{tabular}{#2}#3\end{tabular}}%
  \setlength{\vcbColumnPad}{\dimexpr\textwidth-\wd\vcbMeasureBox\relax}%
  \divide\vcbColumnPad by #1\relax
  \ifdim\vcbColumnPad>6pt\setlength{\vcbColumnPad}{6pt}\fi
  \setlength{\tabcolsep}{\vcbColumnPad}%
  \begin{tabular}{#2}#3\end{tabular}%
}{}

\NewDocumentEnvironment{vcbResultTable}{m m +b}{%
  \setlength{\tabcolsep}{0pt}%
  \sbox{\vcbMeasureBox}{\begin{tabular}{#2}#3\end{tabular}}%
  \setlength{\vcbColumnPad}{\dimexpr\textwidth-\wd\vcbMeasureBox\relax}%
  \divide\vcbColumnPad by #1\relax
  \setlength{\tabcolsep}{\vcbColumnPad}%
  \begin{tabular}{#2}#3\end{tabular}%
}{}

\NewDocumentEnvironment{vcbPanelTable}{m m +b}{%
  \setlength{\tabcolsep}{0pt}%
  \sbox{\vcbMeasureBox}{\begin{tabular}{#2}#3\end{tabular}}%
  \setlength{\vcbColumnPad}{\dimexpr\linewidth-\wd\vcbMeasureBox\relax}%
  \divide\vcbColumnPad by #1\relax
  \setlength{\tabcolsep}{\vcbColumnPad}%
  \begin{tabular}{#2}#3\end{tabular}%
}{}

\usepackage{placeins}
\usepackage{float}
\usepackage{wrapfig}
\usepackage{balance}
\definecolor{cvprblue}{rgb}{0.21,0.49,0.74}
\newcommand{\imagetakeaway}[2]{%
  \par\smallskip\noindent
  \begingroup
  \setlength{\fboxsep}{5pt}%
  \setlength{\fboxrule}{0.4pt}%
  \fcolorbox{cvprblue!65}{cvprblue!4}{%
    \parbox{\dimexpr\linewidth-2\fboxsep-2\fboxrule\relax}{%
      \small\color{black}\bfseries\raggedright
      Takeaway #1. #2}}%
  \endgroup\par\smallskip\noindent\ignorespaces}
\usepackage[breaklinks,colorlinks,allcolors=cvprblue,bookmarksnumbered]{hyperref}
\renewcommand{\floatpagefraction}{.75}

\renewcommand{\dblfloatpagefraction}{.75}

\title{VS-Code Bench: Evaluating Coding Agents\texorpdfstring{\\}{ }as General-Purpose Visual Problem Solvers}
\author{%
  Lai Wei\textsuperscript{1,2}\thanks{Equal contribution.},
  Yatai Li\textsuperscript{1}\footnotemark[1],
  Junhao Zhou\textsuperscript{4}\footnotemark[1],
  Xing Wang\textsuperscript{5}, Jin Wang\textsuperscript{5},
  Xiaoyu Chen\textsuperscript{6}, Xuerui Qiu\textsuperscript{7},\\
  \hspace*{-\tabcolsep}Xiangyu Zou\textsuperscript{8}, Jun Lan\textsuperscript{9},
  Huijia Zhu\textsuperscript{9}, Weiqiang Wang\textsuperscript{9},
  Yue Wang\textsuperscript{2}, Linghe Kong\textsuperscript{1},
  Weiran Huang\textsuperscript{1,3}\thanks{Corresponding author. (weiran.huang@sjtu.edu.cn)}\hspace*{-\tabcolsep}\\[3pt]
  \small \textsuperscript{1}Shanghai Jiao Tong University \quad
  \textsuperscript{2}Zhongguancun Academy \quad
  \textsuperscript{3}Shanghai Innovation Institute\\
  \small \textsuperscript{4}Hunan University \quad
  \textsuperscript{5}Xi'an Jiaotong University \quad
  \textsuperscript{6}The Hong Kong University of Science and Technology (Guangzhou)\\
  \small \textsuperscript{7}Institute of Automation, Chinese Academy of Sciences \quad
  \textsuperscript{8}Shenzhen University \quad
  \textsuperscript{9}Ant Group%
}
\hypersetup{pdfauthor={Lai Wei, Yatai Li, Junhao Zhou, Xing Wang, Jin Wang,
  Xiaoyu Chen, Xuerui Qiu, Xiangyu Zou, Jun Lan, Huijia Zhu,
  Weiqiang Wang, Yue Wang, Linghe Kong, Weiran Huang}}

\hypersetup{pdftitle={\thetitle}}
\makeatletter
\patchcmd{\@maketitle}{\vskip .375in}{\vskip .08in}{}{}
\patchcmd{\@maketitle}{\vspace*{24pt}}{\vspace*{12pt}}{}{}
\g@addto@macro\@maketitle{%
  \vspace{-18pt}%
  \begin{minipage}{\textwidth}
  \centering
  {\normalfont\normalsize
  \href{https://github.com/Zed-deZ/VS-Code-Bench}{\raisebox{-1.5pt}{\includegraphics[height=10pt]{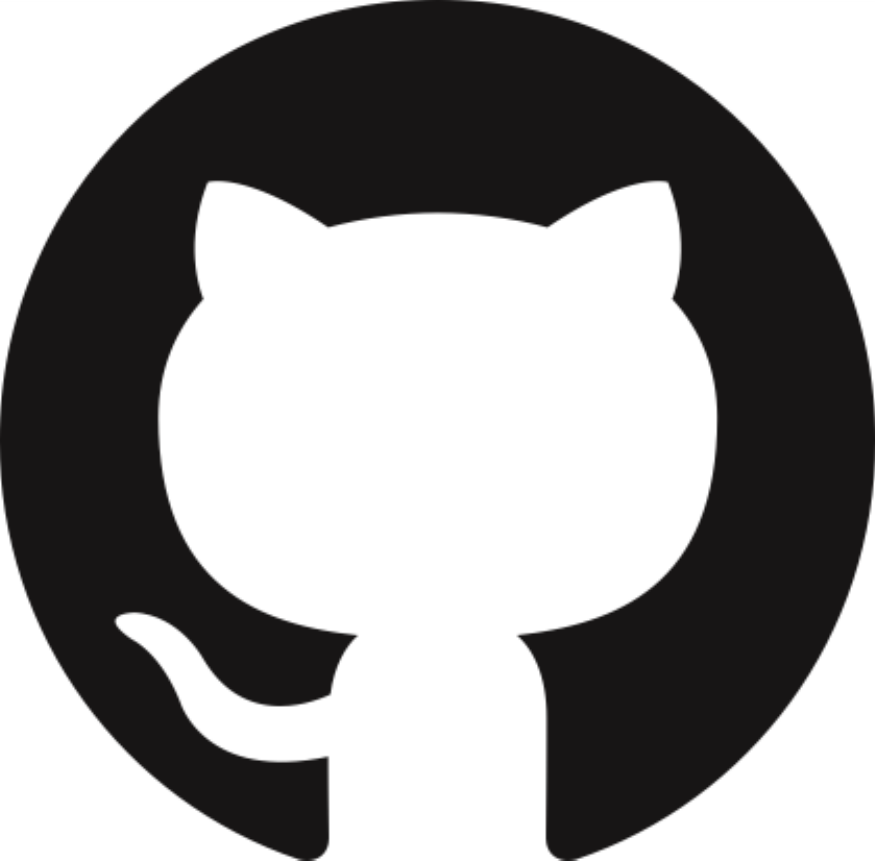}}\hspace{4pt}Code}%
  \quad\textperiodcentered\quad
  \href{https://huggingface.co/datasets/galaxyKr/VS-Code-Bench}{\raisebox{-1.7pt}{\includegraphics[height=10.5pt]{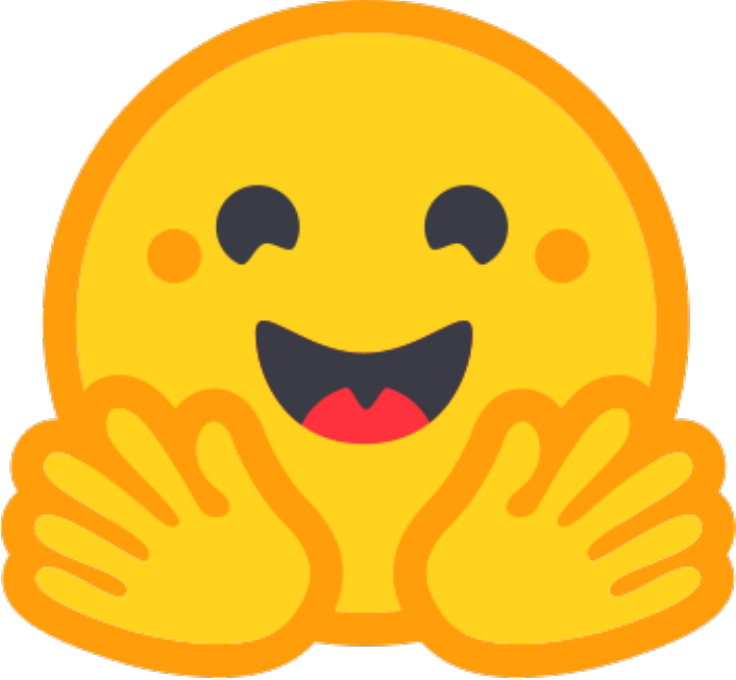}}\hspace{4pt}Dataset}\par}
  \vspace{6pt}
  \includegraphics[width=\textwidth]{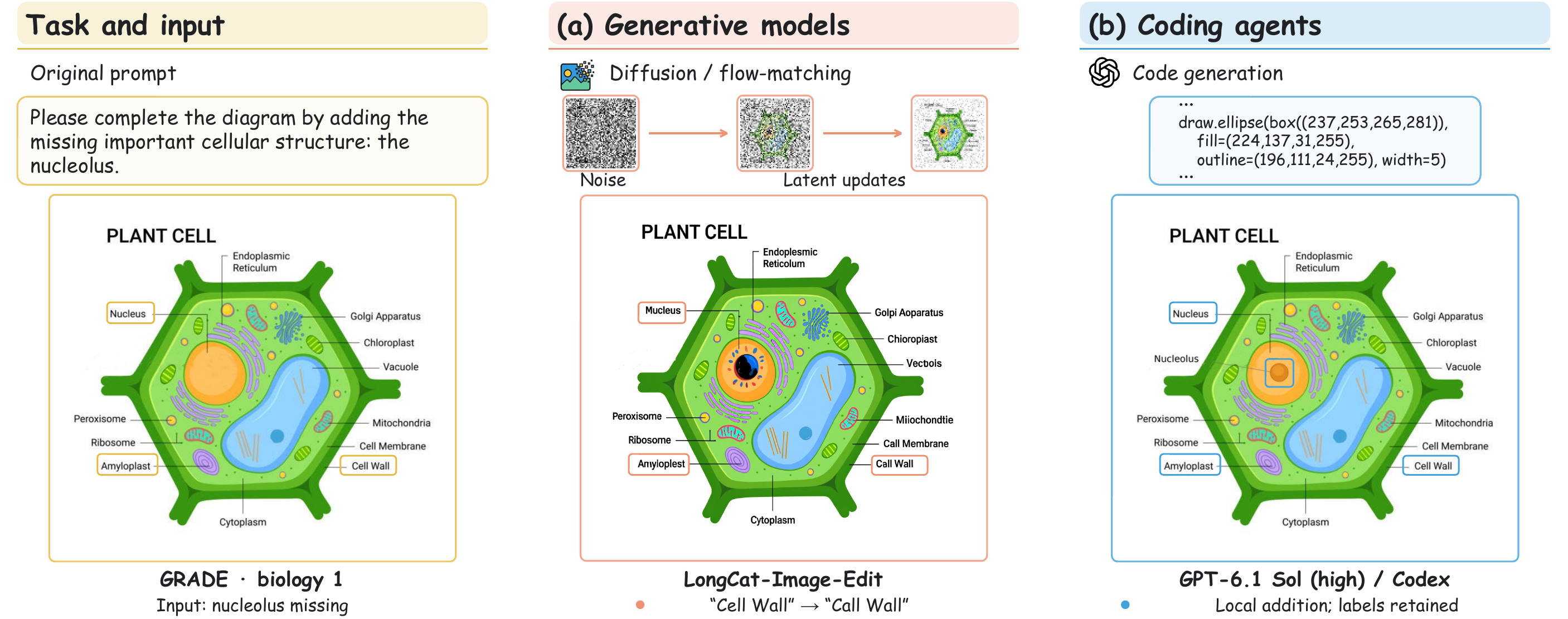}
  \captionof{figure}{\textbf{Rendered changes can be traced to code.}
  Asked to add the missing nucleolus to a cell diagram, a diffusion editor resamples the whole image and corrupts labels it was never asked to touch (``Cell Wall''~$\rightarrow$~``Call Wall''); matching boxes mark three of them.
  The code route uses a localized \texttt{draw.ellipse} operation, shown in panel (b), while retaining the surrounding labels.
  Section~\ref{sec:diagnosis} examines construction choices, rendered artifacts, and metric scope separately.
  Outputs are from the Codex cohort.}
  \label{fig:visual_routes}
  \end{minipage}\par
}
\makeatother
\begin{document}
\maketitle
\flushbottom
\begin{figure*}[t]
\centering
\includegraphics[width=.81\textwidth]{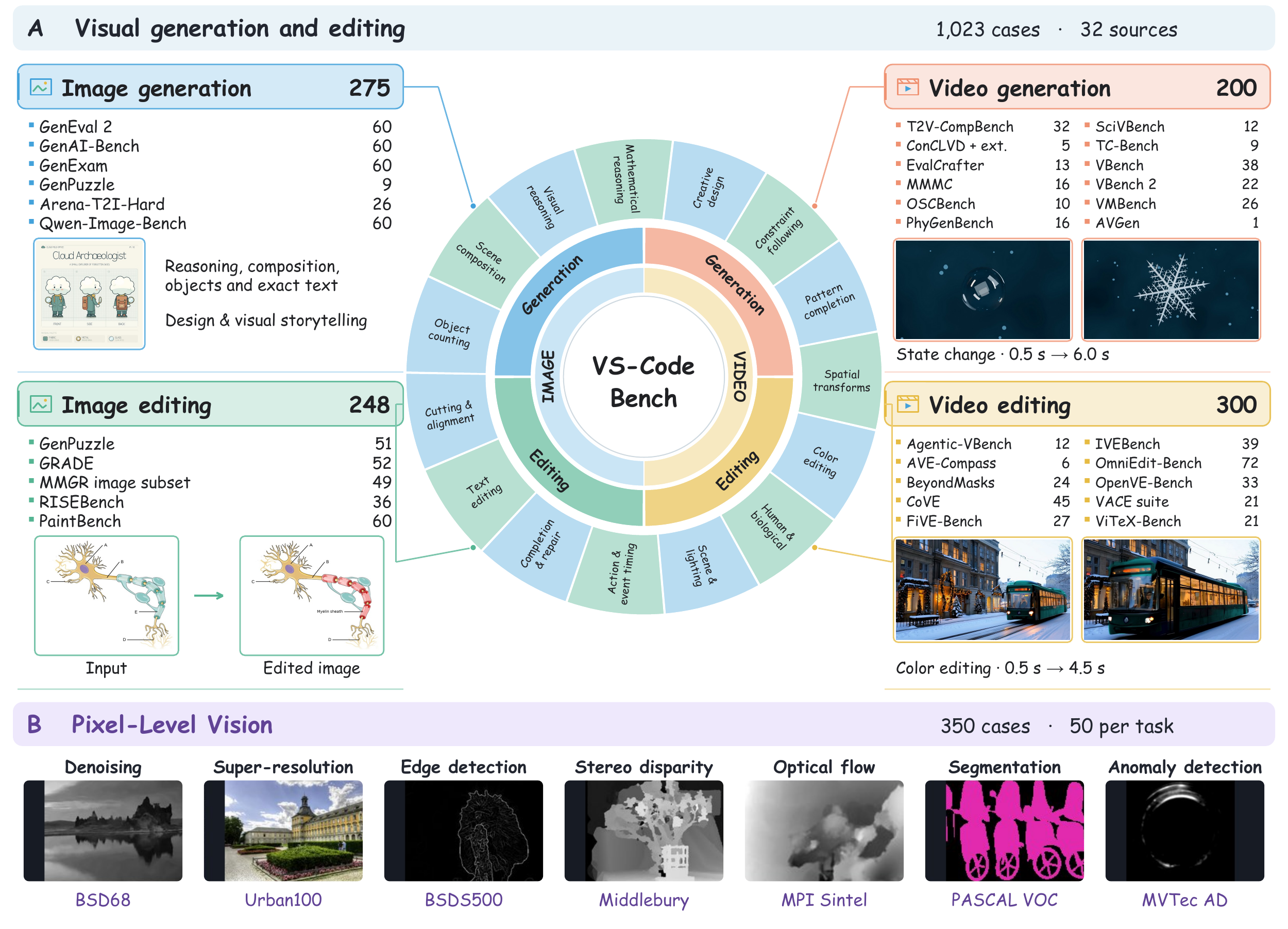}
\caption{\textbf{VS-Code Bench composition.} (A) The side panels list image and video sources and sample counts. The inner ring groups tasks by modality and direction. Equal-width outer sectors show selected task types, independent of sample counts (Appendix~\ref{app:display_task_types}). (B) Each pixel-level task contributes 50 cases. Thumbnails show GPT-6.1 Sol outputs from earlier runs, with video frames and flow magnitudes shown for visualization.}
\label{fig:benchmark_composition}
\end{figure*}

\begin{abstract}
Visual generative models based on diffusion or flow matching produce high-fidelity images and videos by aligning prompts with visual content in learned latent spaces.
These spaces are opaque: when generation or editing fails, the error is difficult to trace directly to its source or correct in isolation.
In contrast, programs offer an explicit, compositional alternative.
Building on this explicit representation, coding agents powered by multimodal large language models can reason about a scene and compose it from visual primitives (e.g., in SVG, Pillow, or Blender), enabling precise control over task requirements while making individual drawing operations traceable to editable code.
Moreover, executable code provides a shared interface for image and video generation, editing, and pixel-level prediction, allowing language models to tackle all task types through the same autoregressive next-token prediction mechanism.
To study how well coding agents turn reasoning into visual outputs through code, we introduce ViSual-Code Bench (VS-Code Bench), extending multimodal evaluation beyond visual understanding to visual production and pixel-level prediction.
VS-Code Bench comprises 1{,}373 instances, with 523 for image generation and editing, 500 for video generation and editing, and 350 for seven pixel-level vision tasks.
We compare language models against open-source visual generative models and task-specific vision models using source-derived evaluation criteria, with documented adaptations.
Coding agents excel at structured tasks and can even transfer styles across subjects.
Their strengths extend to pixel-level prediction, where GPT-6.3 Astra with Codex beats specialists on five of seven tasks, though its denoising lead hinges on one exact reconstruction.
Yet visual generators still lead on some appearance and motion metrics, pointing to a gap between precision and realism.
\end{abstract}

\section{Introduction}

Recent advances in visual generative models based on diffusion or flow matching have enabled increasingly realistic image and video synthesis~\cite{latentdiffusion,moviegen}.
These capabilities support diverse applications such as AI-generated short-form dramas~\cite{dramadirector} and expressive selfie photos and animations on platforms such as TikTok~\cite{tiktokaialive}.
Yet these generated products often violate requirements that the instruction stated clearly.
For example, an image may contain the wrong number of objects~\cite{genaibench}, an edit may alter regions that should be preserved~\cite{paintbench}, or a video may depict events in the wrong temporal order~\cite{tcbench}.
In Figure~\ref{fig:visual_routes}, a request to add a missing nucleolus leads LongCat-Image-Edit to alter existing labels, changing ``Cell Wall'' to ``Call Wall.''
Unfortunately, such failures cannot be easily addressed: the latent state that produced them exposes no object, relation, or operation that a user could inspect or revise in isolation~\cite{latentdiffusion,maskgit}.

In contrast, programs can expose that structure explicitly.
Coding agents can understand multimedia inputs and produce rendering code, for example using Blender, SVG, or Pillow~\cite{graphicsprograms}.
For the same task in Figure~\ref{fig:visual_routes}, the coding agent adds the missing nucleolus with a Pillow drawing command while preserving the original labels.
This interface also supports other image and video tasks, where coordinates specify placement, loops express repetition, masks define editing regions, and schedules organize events over time.
The same programming interface lets a coding agent infer visual properties from observations.
For example, given two views of a scene, the agent can match corresponding points and estimate their horizontal displacement at each pixel.
Whether the program specifies where to draw a structure or how to find a correspondence, the language model writes it through the same next-token prediction mechanism.

However, multimodal benchmarks such as MMMU and MMBench~\cite{mmmu2024,mmbench2024} primarily evaluate how well models understand visual inputs.
Producing a diagram, an animation, or a disparity map further requires the model to express its solution in the visual medium itself.
We therefore ask: \emph{How well can coding agents solve visual tasks through code, from generating and editing images and videos to estimating pixel-level properties?}

To answer this question, we introduce \textit{ViSual-Code Bench (VS-Code Bench)}, a benchmark of \textit{1{,}373 instances} covering image generation and editing (523), video generation and editing (500), and seven pixel-level vision tasks (350).
We review each source's task definitions, released assets, evaluation prompts, and scoring code together to establish what each task requires and how it is assessed.
We select sources and instances to cover diverse domains, reasoning skills, and editing operations, then align their inputs and evaluation metadata into validated task records.
We evaluate rendered images and videos against source-derived criteria and pixel-level predictions against held-out references.
In the API experiments, language models generate an initial program in one call without tool access.
In Codex, coding agents can execute their programs, inspect the results, and revise their solutions before submission.

The result yields a split rather than a winner.
Code-based construction performs strongly across visual generation and editing tasks.
For example, GPT-6 Astra (high) averages 81.25 on image generation and 76.19 on image editing, compared with 59.84 and 28.06 for the strongest evaluated visual generative model.
Visual generative models retain advantages on several appearance and motion measures, with Qwen-Image-2.1 scoring 56.90 on Qwen-Image-Bench and LTX-2.5 Distilled scoring 60.68 on VBench~2, compared with GPT-6 Astra's 46.41 and 43.86, respectively.

Comparing scores, visual outputs, and their programs reveals five findings.
\begin{itemize}
\item \emph{A single coding agent can excel across visual tasks.}
GPT-6.3 Astra with Codex leads visual generators on average in all four task categories (400 matched cases).
It leads on five of seven pixel-level tasks, but excluding one image reverses the denoising ranking.
\item \emph{Code excels at explicit, computable requirements.}
Counts, graph edges, and event schedules can be specified directly in a program.
In one counting task, the SVG output includes all seven requested bears.
Qwen-Image-2.1 leaves all seven out.
\item \emph{Code can reproduce recognizable styles on new subjects.}
In our reference-guided examples, programs reproduce watercolor palettes and translucent layers, as well as distinctive features of gongbi and pixel art.
\item \emph{Editing accuracy and realism can diverge.} On 22 of 72 OmniEdit-Bench tasks, GPT-6 Astra edits more accurately than MiniMax-H3 Ref2VA but \mbox{scores lower on realism.}
\item \emph{Recognizable interactions can conceal spatial and anatomical errors.} On five paired videos, GPT-6.1 Sol (Codex) and LTX-2.5 Distilled tie on interaction (0.80) but differ on anatomy (0.5536 vs. 0.9300).
\end{itemize}

Our goal with VS-Code Bench is to extend multimodal evaluation from understanding visual inputs to producing visual answers.
By evaluating coding agents across image and video generation, editing, and pixel-level vision, we aim to support the development of visual producers that combine precise task fulfillment with natural rendering \mbox{and reliable pixel-level predictions.}

\section{Related Work}

\paragraph{Evaluating Visual Generation and Editing.}
Visual generation and editing benchmarks evaluate task fulfillment and visual quality.
GenEval~\cite{genevaloriginal}, T2I-CompBench~\cite{t2icompbench2023}, GenEval~2~\cite{geneval2}, and GenAI-Bench~\cite{genaibench} test compositional properties such as object counts, attributes, and relations; VQAScore~\cite{vqascore} and Gecko~\cite{gecko} study automated judgments of text--image alignment.
GenExam~\cite{genexam}, GenPuzzle~\cite{genpuzzle}, and MMGR~\cite{mmgr} emphasize knowledge, logical reasoning, and spatial solutions, while Qwen-Image-Bench~\cite{qwenimagebench} also covers creative generation and visual fidelity.
Editing benchmarks such as GRADE~\cite{grade}, RISEBench~\cite{risebench}, and PaintBench~\cite{paintbench} evaluate requested changes alongside reasoning, preservation, or pixel-level precision. These criteria measure distinct aspects of editing quality.
For video, VBench~\cite{vbench}, T2V-CompBench~\cite{t2vcompbench}, and TC-Bench~\cite{tcbench} assess appearance, motion, composition, or temporal transitions, while IVEBench~\cite{ivebench} and OmniEdit-Bench~\cite{omnieditbench} evaluate instruction-driven editing.
Existing benchmarks primarily evaluate visual generative models, leaving open how well coding agents perform across these requirements.
In contrast, VS-Code Bench evaluates language models across image and video generation and editing under source-derived criteria, with native generative models as baselines.

\begin{figure*}[!t]
\centering
\includegraphics[width=.90\textwidth]{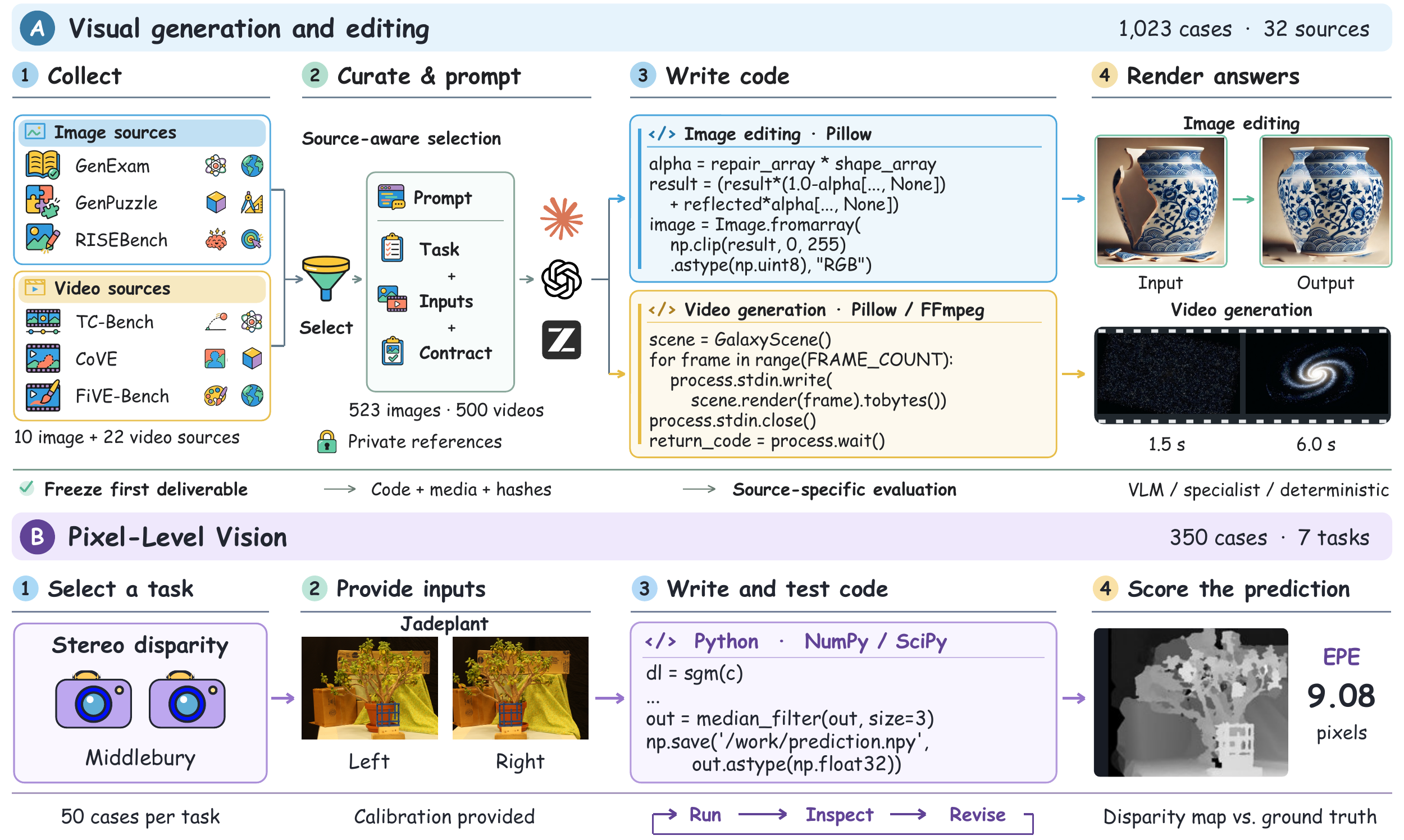}
\caption{\textbf{From instructions to scored outputs.} (A) An image edit and a video generation task yield rendered media. (B) A stereo program converts two views into a disparity map. These GPT-6.1 Sol examples illustrate the procedure. The 9.08-pixel error on Jadeplant comes from a 240-second session (Appendix~\ref{app:solsettings}).}
\label{fig:benchmark_overview}
\end{figure*}

\paragraph{Visual Construction through Programs.}
Code-as-World~\cite{codeasworld2026} expresses physical composition, dynamics, and appearance as executable code, and coding agents such as SWE-agent~\cite{sweagent2024} make execute-and-repair construction practical.
Graphics-program induction~\cite{graphicsprograms} recovers drawing programs from images and DreamCoder~\cite{dreamcoder2021} learns reusable program abstractions.
VisProg~\cite{visprog}, ViperGPT~\cite{vipergpt2023}, Visual Sketchpad~\cite{visualsketchpad}, and Whiteboard-of-Thought~\cite{whiteboard} compose visual operations or drawings as intermediate steps in reasoning. Our evaluation treats the visual output itself as the answer.
Benchmarks that do score the artifact remain narrow: AgentDrawBench~\cite{agentdraw} evaluates code-based image construction, SketchAgent~\cite{sketchagent} and VGBench~\cite{vgbench} study sketches and vector graphics, generated drawings have tested counterfactual reasoning~\cite{counterfactualdrawing2024}, and Code2Video~\cite{code2video} targets educational animation.
These studies use different output formats and evaluation criteria, leaving open how code-based construction compares with visual generative models on the same tasks.

\paragraph{Pixel-Level Vision.}
Specialized methods exploit different regularities in visual data.
DnCNN~\cite{cv_dncnn} estimates image residuals, CARN~\cite{cv_carn} reconstructs high-resolution detail, and PiDiNet~\cite{cv_pidinet} uses pixel differences for edge detection.
Stereo matching and optical flow both estimate correspondences, with different geometric constraints on displacement~\cite{cv_msnet,cv_raft}.
Segmentation assigns regions to concepts~\cite{cv_sam3}, while industrial anomaly detection can use normal examples to identify unusual patches~\cite{cv_patchcore}.
We ask how well an agent can write a solution for each input and return predictions in the format expected by these tasks.

\section{ViSual-Code Bench}

\subsection{Overview}
VS-Code Bench contains \textit{1{,}373 instances} that require a coding agent to express its solution as an executable program (Figure~\ref{fig:benchmark_composition}).
For \emph{Visual Generation and Editing}, the program renders or edits an image or video.
The 523 image instances from ten benchmarks and 500 video instances from 22 sources test visual reasoning, composition, precise transformations, text manipulation, appearance, and temporal behavior.
For \emph{Pixel-Level Vision}, the program predicts a restored image, a label or score map, or a displacement field.
The 350 instances span seven tasks, with 50 cases per task.

\subsection{Data Curation Process}
\label{sec:task_construction}

\paragraph{Source collection and selection.}
We jointly review each source's task definitions, assets, evaluation prompts, and scoring code to establish output requirements and evaluation criteria.
Sources are selected for complementary tasks and domains, and instance selection is independent of model scores.
For images, we retain smaller curated lists in full and cap larger lists at 60 instances, allocating quotas across disciplines, reasoning tracks, or editing operations.
From 1,137 candidates, the final set contains 275 generation and 248 editing instances, covering composition, visual reasoning, text manipulation, and precise editing.
For video, we select 200 generation instances from 1,260 candidates and 300 editing instances from 500 unique candidates.
These selections cover seven presentation domains, ten editing-operation families, and all 82 operation subclasses, including motion, scientific visualization, and object, camera, and text editing.
For pixel-level vision, we select 50 instances per task across seven datasets covering image restoration, boundary detection, segmentation, stereo matching, optical flow, and anomaly \mbox{detection (Appendix~\ref{app:pixel}).}

\paragraph{Task alignment and validation.}
We align identifiers, input ordering, asset paths, and scoring metadata into common task records, preserving the distinct roles of RGB clips, masks, condition frames, and multiple source clips.
Private references and answer keys remain separate from permitted inputs, and different instructions applied to the same clip remain distinct tasks.
We validate assignments against the saved lists and apply documented exclusions uniformly across systems.
Dedicated adapters implement source-specific preprocessing, evaluation prompts, parsing, and aggregation, with adaptations and project-defined composites documented in Appendix~\ref{app:metrics}.
Tables~\ref{tab:task_scope} and~\ref{tab:video_strata} summarize the selected sources, with detailed selection rules and exclusions in Appendix~\ref{app:construction}.

\subsection{Execution and Evaluation}
\label{sec:executable_answers}

\paragraph{Execution.}
For generation and editing, we retain the original instruction and permitted inputs and add modality-specific prompts for producing the required media through code, without invoking a learned image or video generator (Figure~\ref{fig:benchmark_overview}).
In the main API experiments, each language model submits its initial program in one call without tools.
The benchmark executes the code externally, and technical repairs receive execution or format diagnostics without rendered-output or score feedback.
Image tasks permit up to three additional technical repairs, while video tasks follow their recorded execution budgets.
The first technically deliverable output is frozen for scoring.
In Codex, agents can run their programs, inspect intermediate results, and revise their solutions before submission (Appendices~\ref{app:harness_completed} and~\ref{app:pixel}).

For images, the model chooses SVG for vector shapes and text, Pillow for raster drawing and compositing, or Blender for scene-based rendering.
For video, Blender, Remotion, and HyperFrames support scenes and animated layers, while OpenCV and FFmpeg support frame processing and encoding.
For pixel-level vision, the program computes a restored image, a label or score map, or a displacement field from the supplied inputs without calling pretrained models.
Implementation details and recovered prompts appear in Appendices~\ref{app:execution} and~\ref{app:prompts}.

\paragraph{Evaluation.}
We assess images and videos from coding agents and visual generative models using source-derived criteria.
Ordinary VLM stages use GLM-5.3-Flash (low) under the source's evaluation prompts, parsers, and aggregation rules.
GenAI-Bench~\cite{genaibench} retains CLIP-FlanT5-XXL VQAScore~\cite{vqascore}, GenEval~2~\cite{geneval2} retains official Qwen3-VL token probabilities, and Qwen-Image-Bench~\cite{qwenimagebench} retains the pinned Q-Judger revision.
Pixel and rule-based checks remain deterministic, while OCR and other specialist components follow their source implementations.
Appendices~\ref{app:discussion} and~\ref{app:updated_results} discuss the shared generator--judge family, evaluator revisions, and cohort differences.

For pixel-level vision, we compare predictions with held-out references using each task's native metric (Appendix~\ref{app:pixel}).
For example, stereo matching is scored on numerical disparities, while the grayscale map is used only for visualization.

\paragraph{Aggregation and credit.}
\label{sec:aggregation}
For generation and editing, we report source-level results and equal-benchmark averages per modality and direction, using bounded, higher-is-better scores normalized to 0--100.
Source and track aggregation follow Appendix~\ref{app:directional_averages}.
Fixed-assignment summaries assign zero credit to incomplete applicable evaluations without reducing the assigned denominator.
This includes unsupported inputs, so zero credit can reflect interface coverage or evaluation failure as well as generated content.
Raw judgments, delivery status, and missingness reasons remain separately recorded, with cohort-specific accounting in Appendix~\ref{app:conservative_credit}.
For pixel-level vision, we report each metric separately on cases with valid predictions \mbox{from all four systems.}

\paragraph{Availability.}
The appendix documents task selection, prompts, and scoring procedures (Appendices~\ref{app:construction}, \ref{app:prompts}, and~\ref{app:pixel}).
Access to source data is subject \mbox{to the original licenses.}

\begin{table*}[t]
\caption{\textbf{Image results, 523 instances.} 0--100; Avg.\ is the unweighted mean per direction. Under instance-count weighting language models span 59.61--78.42 (generation) and 54.50--78.80 (editing) against visual generative maxima of 61.54 and 27.38. Incomplete evaluations receive zero credit. Bold marks column maxima; --- an unsupported direction. MMGR uses the shared v4 reader; Paint canvas handling differs across cohorts (Appendix~\ref{app:measurement_caveats}); aggregation: Appendix~\ref{app:metrics}.}
\label{tab:image_results}
\centering
\fontsize{8}{9.5}\selectfont
\renewcommand{\arraystretch}{1.08}
\begin{vcbResultTable}{26}{@{}L*{12}{r}R@{}}
\toprule
& \multicolumn{7}{c}{\textbf{Image generation}} & \multicolumn{6}{c}{\textbf{Image editing}} \\
\cmidrule(lr){2-8}\cmidrule(lr){9-14}
\textbf{Model} & GExam & GPuz & Arena & GenAI & GEval2 & Qwen-IB & \vcbAvgCell{\textbf{Avg.}} & GPuz & GRADE & MMGR & RISE & Paint & \vcbAvgLastCell{\textbf{Avg.}} \\
Instances & 60 & 9 & 26 & 60 & 60 & 60 & \vcbAvgCell{275} & 51 & 52 & 49 & 36 & 60 & \vcbAvgLastCell{248} \\
\midrule
\rowcolor{vcbAgent}GPT-6 Astra (high) & 89.35 & \textbf{90.78} & \textbf{89.84} & 88.61 & 82.51 & 46.41 & \vcbAvgCell{\textbf{81.25}} & \textbf{86.10} & 84.40 & 77.04 & 42.47 & \textbf{90.97} & \vcbAvgLastCell{\textbf{76.19}} \\
\rowcolor{vcbAgent}GPT-6.1 Sol (high) & \textbf{92.61} & 88.67 & 83.91 & 87.36 & 80.03 & 42.78 & \vcbAvgCell{79.22} & 84.12 & 81.30 & 77.13 & 41.70 & 87.50 & \vcbAvgLastCell{74.35} \\
\rowcolor{vcbAgent}Claude Opus 5.5 (high) & 84.96 & 80.00 & 86.36 & 86.85 & \textbf{82.87} & 45.81 & \vcbAvgCell{77.81} & 78.74 & \textbf{84.90} & \textbf{78.28} & \textbf{46.11} & 90.63 & \vcbAvgLastCell{75.73} \\
\rowcolor{vcbAgent}GLM-5.3-Flash (high) & 85.82 & 89.78 & 60.72 & 82.87 & 76.52 & 36.45 & \vcbAvgCell{72.03} & 50.31 & 75.15 & 53.02 & 35.68 & 86.55 & \vcbAvgLastCell{60.14} \\
\rowcolor{vcbAgent}DeepSeek-V4.1-Flash (high) & 89.08 & 85.00 & 71.09 & 83.48 & 77.01 & 40.01 & \vcbAvgCell{74.28} & 69.01 & 83.75 & 33.92 & 40.76 & 87.90 & \vcbAvgLastCell{63.07} \\
\rowcolor{vcbAgent}MiMo-V2.6-Pro (high) & 68.89 & 64.00 & 73.28 & 76.50 & 74.24 & 34.93 & \vcbAvgCell{65.31} & 58.27 & 70.25 & 32.40 & 35.87 & 88.50 & \vcbAvgLastCell{57.06} \\
\rowcolor{vcbAgent}MiniMax-M3.1-Flash (high) & 66.72 & 79.11 & 64.45 & 67.98 & 64.36 & 34.34 & \vcbAvgCell{62.83} & 57.48 & 67.35 & 26.17 & 25.33 & 81.48 & \vcbAvgLastCell{51.56} \\
\midrule
ERNIE-Image & 14.23 & 23.22 & 81.75 & 83.11 & 60.03 & 51.39 & \vcbAvgCell{52.29} & --- & --- & --- & --- & --- & \vcbAvgLastCell{---} \\
FLUX.2 dev & 18.69 & 25.11 & 83.96 & 88.88 & 57.88 & 51.80 & \vcbAvgCell{54.39} & 21.42 & 23.70 & 7.11 & 25.99 & 28.39 & \vcbAvgLastCell{21.32} \\
FLUX.2 klein 4B & 9.11 & 16.67 & 75.37 & 84.24 & 52.99 & 51.02 & \vcbAvgCell{48.23} & 14.29 & 21.95 & 1.14 & 20.83 & 20.58 & \vcbAvgLastCell{15.76} \\
FLUX.2 klein 9B & 12.20 & 17.33 & 75.42 & 84.92 & 54.76 & 52.47 & \vcbAvgCell{49.52} & 17.12 & 23.20 & 4.90 & 24.25 & 30.39 & \vcbAvgLastCell{19.97} \\
GLM-Image & 13.77 & 7.56 & 57.33 & 82.41 & 45.84 & 42.46 & \vcbAvgCell{41.56} & 4.71 & 16.40 & 4.60 & 16.27 & 16.78 & \vcbAvgLastCell{11.75} \\
HiDream-O1 Dev & 11.12 & 4.89 & 46.71 & 82.45 & 56.53 & 41.43 & \vcbAvgCell{40.52} & 13.38 & 12.35 & 4.91 & 21.74 & 2.56 & \vcbAvgLastCell{10.99} \\
HiDream-O1-Image (Full) & 8.79 & 5.44 & 56.54 & 84.47 & 60.99 & 47.87 & \vcbAvgCell{44.02} & 10.56 & 15.60 & 1.29 & 28.16 & 6.40 & \vcbAvgLastCell{12.40} \\
HunyuanImage-3.0-Instruct & 30.17 & 33.78 & 85.14 & 88.58 & 67.58 & 53.77 & \vcbAvgCell{59.84} & 35.85 & 29.65 & 13.14 & 38.51 & 23.16 & \vcbAvgLastCell{28.06} \\
LongCat-Image-Edit & --- & --- & --- & --- & --- & --- & \vcbAvgCell{---} & 3.98 & 14.05 & 6.29 & 23.75 & 20.71 & \vcbAvgLastCell{13.76} \\
Qwen-Image-2.1 & 23.20 & 27.56 & 82.75 & 79.62 & 35.39 & \textbf{56.90} & \vcbAvgCell{50.90} & 15.79 & 31.85 & 10.60 & 28.56 & 33.99 & \vcbAvgLastCell{24.16} \\
Qwen-Image-2.1-Turbo & 22.97 & 28.56 & 80.71 & 80.65 & 29.92 & 54.93 & \vcbAvgCell{49.62} & 16.74 & 33.35 & 10.53 & 28.75 & 25.99 & \vcbAvgLastCell{23.07} \\
Qwen-Image-Edit-2511 & --- & --- & --- & --- & --- & --- & \vcbAvgCell{---} & 9.84 & 20.70 & 5.35 & 29.51 & 34.25 & \vcbAvgLastCell{19.93} \\
SenseNova-U1.5-8B-MoT & 22.50 & 26.11 & 87.26 & \textbf{89.50} & 67.88 & 54.20 & \vcbAvgCell{57.91} & 28.92 & 29.15 & 13.94 & 32.88 & 27.31 & \vcbAvgLastCell{26.44} \\
Z-Image-Turbo & 9.83 & 12.78 & 68.46 & 79.66 & 55.87 & 48.65 & \vcbAvgCell{45.88} & --- & --- & --- & --- & --- & \vcbAvgLastCell{---} \\
\bottomrule
\end{vcbResultTable}

\end{table*}

\begin{table*}[t]
\centering
\caption{\textbf{Video results, 500 assignments.} Each column is a 0--100 summary over its assigned tasks (Appendix~\ref{app:directional_averages}); Avg.\ weights the 12 generation or 10 editing sources equally, instance-count weighting in Appendix~\ref{app:full_video_weighting}. Incomplete evaluations and unsupported inputs receive zero credit without reducing fixed denominators.}
\label{tab:video_results}
\captionsetup[subtable]{font=small,labelfont=bf,justification=raggedright,singlelinecheck=false,skip=3pt,position=top}
\begin{subtable}[t]{\textwidth}
\centering\footnotesize
\caption{\textbf{Video generation}}
\label{tab:results5}
\renewcommand{\arraystretch}{1.08}
\begin{vcbPanelTable}{26}{@{}L*{12}{r}R@{}}
\toprule
\textbf{Model} & \shortstack{T2V-\\Comp.} & \shortstack{ConCLVD} & \shortstack{Eval-\\Crafter} & \shortstack{MMMC} & \shortstack{OSC-\\Bench} & \shortstack{PhyGen-\\Bench} & \shortstack{SciV-\\Bench} & \shortstack{TC-\\Bench} & \shortstack{VBench} & \shortstack{VBench\\2} & \shortstack{VM-\\Bench} & \shortstack{AVGen} & \vcbAvgLastCell{\textbf{Avg.}} \\
Instances & 32 & 5 & 13 & 16 & 10 & 16 & 12 & 9 & 38 & 22 & 26 & 1 & \vcbAvgLastCell{200} \\
\midrule
\rowcolor{vcbAgent}GPT-6 Astra (high) & \textbf{69.17} & \textbf{67.72} & 65.07 & \textbf{87.38} & 75.64 & 66.67 & \textbf{78.93} & 55.56 & 58.60 & 43.86 & 87.16 & 87.14 & \vcbAvgLastCell{\textbf{70.24}} \\
\rowcolor{vcbAgent}GPT-6.1 Sol (high) & 63.96 & 67.30 & 66.25 & 86.94 & 73.39 & \textbf{70.83} & 77.03 & 55.56 & \textbf{62.97} & 31.13 & 86.33 & 87.33 & \vcbAvgLastCell{69.08} \\
\rowcolor{vcbAgent}GLM-5.3-Flash (high) & 59.20 & 64.44 & 63.89 & 82.91 & 67.27 & 60.42 & 76.28 & \textbf{77.78} & 49.71 & 17.01 & 83.02 & 84.93 & \vcbAvgLastCell{65.57} \\
\rowcolor{vcbAgent}DeepSeek-V4.1-Flash (high) & 62.21 & 65.72 & 63.74 & 84.59 & 70.40 & 64.58 & 75.65 & 66.67 & 48.22 & 30.22 & 88.07 & 86.39 & \vcbAvgLastCell{67.21} \\
\rowcolor{vcbAgent}MiMo-V2.6-Pro (high) & 62.98 & 65.76 & 65.32 & 82.16 & 66.77 & 62.50 & 75.66 & 55.56 & 48.41 & 43.79 & \textbf{88.91} & \textbf{87.50} & \vcbAvgLastCell{67.11} \\
\rowcolor{vcbAgent}MiniMax-M3.1-Flash (high) & 53.84 & 52.38 & 58.41 & 81.78 & 61.75 & 62.50 & 70.38 & 22.22 & 49.86 & 36.10 & 86.15 & 60.29 & \vcbAvgLastCell{57.97} \\
\midrule
Wan2.2 & 42.18 & 67.30 & \textbf{67.28} & 27.00 & 68.33 & 60.42 & 48.70 & 0.00 & 62.49 & 36.46 & 85.73 & 72.12 & \vcbAvgLastCell{53.17} \\
HunyuanVideo-1.5 & 37.59 & 66.86 & 55.95 & 33.56 & 72.00 & 62.50 & 48.78 & 0.00 & 62.25 & 32.16 & 86.05 & 67.15 & \vcbAvgLastCell{52.07} \\
LTX-2.5 Distilled & 24.88 & 66.22 & 64.56 & 28.00 & 64.83 & 56.25 & 48.98 & 22.22 & 47.70 & \textbf{60.68} & 84.54 & 64.57 & \vcbAvgLastCell{52.79} \\
Helios-Distilled & 40.45 & 66.39 & 51.05 & 22.94 & 55.54 & 45.83 & 44.98 & 0.00 & 51.45 & 39.79 & 82.55 & 68.08 & \vcbAvgLastCell{47.42} \\
MiniMax-H3 & 52.80 & 66.23 & 58.28 & 24.75 & \textbf{76.00} & 50.00 & 54.38 & 22.22 & 57.46 & 29.84 & 83.44 & 83.78 & \vcbAvgLastCell{54.93} \\
\bottomrule
\end{vcbPanelTable}

\end{subtable}
\par\vspace{7pt}
\begin{subtable}[t]{\textwidth}
\centering\footnotesize
\caption{\textbf{Video editing}}
\label{tab:results6}
\renewcommand{\arraystretch}{1.08}
\begin{vcbPanelTable}{22}{@{}L*{10}{r}R@{}}
\toprule
\textbf{Model} & \shortstack{Agentic-\\VBench} & \shortstack{AVE-\\Compass} & \shortstack{Beyond-\\Masks} & \shortstack{CoVE} & \shortstack{FiVE-\\Bench} & \shortstack{IVEBench} & \shortstack{OmniEdit-\\Bench} & \shortstack{OpenVE-\\Bench} & \shortstack{VACE} & \shortstack{ViTeX-\\Bench} & \vcbAvgLastCell{\textbf{Avg.}} \\
Instances & 12 & 6 & 24 & 45 & 27 & 39 & 72 & 33 & 21 & 21 & \vcbAvgLastCell{300} \\
\midrule
\rowcolor{vcbAgent}GPT-6 Astra (high) & \textbf{62.16} & \textbf{80.41} & 67.08 & \textbf{36.52} & 79.22 & 75.38 & \textbf{53.92} & \textbf{75.56} & 72.24 & 49.52 & \vcbAvgLastCell{\textbf{65.20}} \\
\rowcolor{vcbAgent}GPT-6.1 Sol (high) & 59.04 & 78.65 & \textbf{68.33} & 26.09 & \textbf{80.32} & \textbf{76.41} & 48.25 & 74.95 & 71.58 & \textbf{50.78} & \vcbAvgLastCell{63.44} \\
\rowcolor{vcbAgent}GLM-5.3-Flash (high) & 15.59 & 74.97 & 47.92 & 14.78 & 48.51 & 68.46 & 34.29 & 62.22 & 71.67 & 49.42 & \vcbAvgLastCell{48.78} \\
\rowcolor{vcbAgent}DeepSeek-V4.1-Flash (high) & 28.81 & 76.29 & 50.83 & 12.17 & 58.98 & 69.49 & 37.75 & 61.82 & 71.42 & 31.40 & \vcbAvgLastCell{49.90} \\
\rowcolor{vcbAgent}MiMo-V2.6-Pro (high) & 33.54 & 71.79 & 47.08 & 6.96 & 59.13 & 68.46 & 26.85 & 60.61 & 71.66 & 39.69 & \vcbAvgLastCell{48.58} \\
\rowcolor{vcbAgent}MiniMax-M3.1-Flash (high) & 27.48 & 67.10 & 45.42 & 8.70 & 38.84 & 68.72 & 30.15 & 55.15 & 69.11 & 24.43 & \vcbAvgLastCell{43.51} \\
\midrule
VACE & 0.00 & 62.88 & 20.00 & 4.35 & 14.02 & 50.77 & 17.30 & 27.68 & \textbf{74.98} & 0.54 & \vcbAvgLastCell{27.25} \\
Lucy & 0.00 & 61.67 & 23.33 & 5.22 & 68.30 & 60.51 & 23.71 & 34.95 & 72.57 & 0.00 & \vcbAvgLastCell{35.03} \\
Kiwi-Edit & 0.00 & 63.47 & 62.08 & 6.96 & 60.25 & 63.59 & 25.17 & 48.48 & 71.95 & 0.27 & \vcbAvgLastCell{40.22} \\
MiniMax-H3 Ref2VA & 0.00 & 79.05 & 39.58 & 28.70 & 65.03 & 64.36 & 31.45 & 65.45 & 71.66 & 37.48 & \vcbAvgLastCell{48.28} \\
\bottomrule
\end{vcbPanelTable}

\end{subtable}
\par\vspace{2pt}
\begin{minipage}{\textwidth}
\footnotesize
T2V-Comp.: T2V-CompBench; ConCLVD includes the ink-wash extension. Summaries cover the selected task sets, not upstream leaderboards.
\end{minipage}
\end{table*}

\section{Experiments}
\label{sec:results}
We compare coding agents with visual generative models on image and video generation and editing, and with task-specific vision models on pixel-level prediction.

\subsection{Setup}
We evaluate seven language models~\cite{gpt6astra,gpt61sol,claudeopus55,glm53flash,deepseekv41flash,mimov26,minimaxm31flash} against 14 visual generative model versions from nine families on images.
Six language models also run on video against five generators~\cite{wan22,hunyuanvideo15,ltx25,helios,minimaxh3} and four editors~\cite{vace,lucy,kiwiedit,minimaxh3}.
Language models use high reasoning effort without tools, with technical repairs as in Section~\ref{sec:executable_answers}.
Tables~\ref{tab:image_results} and~\ref{tab:video_results} report equal-source averages, with instance-count weighting in Appendix~\ref{app:source_count_weighting}.
We also evaluate GPT-6.3 Astra with Codex on 200 image and 200 video instances.
On 350 pixel-level instances, we compare it with GPT-6.1 Sol, DeepSeek V4.1 Flash, and one specialist per \mbox{task (Appendix~\ref{app:pixel}).}

\subsection{Overall Performance}
GPT-6 Astra leads all four task directions, averaging 81.25/76.19 on image generation/editing and 70.24/65.20 on video generation/editing.
All language models exceed the best visual generative baseline on both image directions and video generation (Tables~\ref{tab:image_results} and~\ref{tab:video_results}).
Video editing shows a wider spread: GPT-6 Astra and GPT-6.1 Sol score 65.20 and 63.44, compared with 48.28 for the strongest visual generative baseline, while three other language models \mbox{lead by smaller margins.}

\subsection{Strengths in Structured Visual Tasks}
On image generation, even the lowest language-model score exceeds the strongest native score by 30.22 points on GenPuzzle and 36.55 on GenExam.
Editing shows a broad aggregate gap (51.56--76.19 versus 28.06); every language model leads on GenPuzzle, GRADE, MMGR and PaintBench.
The same pattern extends to video: the largest generation margins occur on TC-Bench, MMMC and SciVBench, covering temporal transitions, educational content and scientific visualization.
Together, these results establish explicit visual reasoning, structured editing, and scheduled events as strengths of the evaluated language models.

\subsection{Gaps in Broader Visual Quality}
The best language-model and visual-generative scores are much closer on Arena-T2I-Hard (89.84 versus 87.26) and GenAI-Bench (88.61 versus 89.50).
Qwen-Image-2.1 leads Qwen-Image-Bench by 10.49 points, while LTX-2.5 Distilled leads VBench~2 by 16.82 points on its composite of camera motion, anatomy, clothing, identity, interaction and motion order.
Visual generative models also lead EvalCrafter by 1.03 points.
Six of GPT-6 Astra's eleven image measures exceed 85, while Qwen-Image-Bench (46.41) and RISEBench (42.47) remain below 60.
These lower scores identify broader generation quality and reasoning-informed image editing as areas for improvement, complementing the structured-task strengths above.

\subsection{Coverage and Aggregation}
GPT-6 Astra ranks first in all four directions under both equal-source and source-count weighting; every language model remains ahead of the best visual generative baseline on image editing and video generation under either scheme.
Video-editing rankings are more sensitive to coverage: excluding Agentic-VBench, where all four visual editors score zero, leaves GPT-6 Astra and GPT-6.1 Sol ahead of the strongest baseline.
Their advantage also holds on matched, completely evaluated tasks: GPT-6 Astra leads MiniMax-H3 Ref2VA by 12.06 points on 267 shared tasks, and Sol by 9.81 on 270 (Appendix~\ref{app:main_video_coverage}).
This comparison confirms stronger editing scores beyond differences in output and evaluation coverage.
Complete coverage accounting, weighting sensitivity, and evaluator settings are provided in Appendices~\ref{app:source_count_weighting} and~\ref{app:updated_results}.

\subsection{Tool-Assisted Generation and Editing}
\label{sec:matched}
\begin{table*}[t]
\caption{\textbf{Generation and editing on 400 matched tasks.} Each column averages the listed system's source scores with equal weight. The last column identifies the highest-scoring visual generative baseline for that direction. The Sol image and video runs have different execution settings (Appendix~\ref{app:pixel}).}
\label{tab:matched}
\centering\small
\setlength{\tabcolsep}{5pt}
\resizebox{\linewidth}{!}{\begin{tabular}{lrrrrrl}
\toprule
Task & Cases & \textbf{GPT-6.3 Astra} & GPT-6.1 Sol & DeepSeek V4.1 Flash & Best visual score & Visual generative model\\
\midrule
Image generation &103&\textbf{83.81}&80.04&74.09&61.10&HunyuanImage-3.0-Instruct\\
Image editing &97&\textbf{78.40}&72.43&59.58&28.80&HunyuanImage-3.0-Instruct\\
Video generation &100&\textbf{76.51}&70.23&66.59&54.34&MiniMax-H3\\
Video editing &100&\textbf{78.30}&64.62&50.07&48.15&MiniMax-H3 Ref2VA\\
\bottomrule
\end{tabular}}
\end{table*}

\begin{table*}[t]
\caption{\textbf{Pixel-Level Vision on 349 common cases.} All three coding agents use high reasoning effort in untimed Codex sessions. DeepSeek denotes V4.1 Flash. Each row compares against the named specialist on identical inputs. PSNR is in dB and endpoint error (EPE) in pixels. The denoising lead depends on a single exact recovery (Section~\ref{sec:sensitivity}).}
\label{tab:pixel}
\centering\small\setlength{\tabcolsep}{4pt}\renewcommand{\arraystretch}{1.10}
\resizebox{\linewidth}{!}{\begin{tabular}{llrlrrrrl}\toprule
Task & Dataset & $n$ & Metric & \textbf{GPT-6.3 Astra} & GPT-6.1 Sol & DeepSeek & Specialist & Specialist model\\\midrule
\rowcolor{vcbAgent}Denoising & BSD68 & 50 & PSNR $\uparrow$ & \textbf{30.9410} & 28.5118 & 28.5248 & 29.2252 & DnCNN-B\\
Super-resolution & Urban100 & 50 & PSNR$_Y$ $\uparrow$ & 29.8802 & 26.7574 & 26.9971 & \textbf{30.0895} & CARN-M\\
\rowcolor{vcbAgent}Edge detection & BSDS500 & 50 & ODS $\uparrow$ & \textbf{0.8182} & 0.6189 & 0.6044 & 0.7803 & PiDiNet\\
Stereo matching & Middlebury & 49 & EPE $\downarrow$ & \textbf{0.4292} & 2.0392 & 2.5149 & 2.8487 & MobileStereoNet-2D\\
\rowcolor{vcbAgent}Optical flow & MPI Sintel & 50 & EPE $\downarrow$ & \textbf{0.4640} & 1.3357 & 2.8313 & 1.4900 & RAFT-Small\\
Segmentation & PASCAL VOC 2012 & 50 & mIoU $\uparrow$ & \textbf{0.8610} & 0.8223 & 0.7009 & 0.7305 & SAM 3 (fusion)\\
\rowcolor{vcbAgent}Anomaly detection & MVTec AD & 50 & AUROC $\uparrow$ & \textbf{1.0000} & 0.9705 & 0.7986 & \textbf{1.0000} & PatchCore ResNet-18\\
\bottomrule\end{tabular}}

\end{table*}

On 400 matched instances, GPT-6.3 Astra with Codex leads the evaluated visual generative models on average in all four directions (Table~\ref{tab:matched}).
Its largest advantage is in image editing, where it averages 78.40 against 28.80 for HunyuanImage-3.0-Instruct.
In video editing, it leads on nine of ten sources, including OmniEdit-Bench, the largest with 22 cases.
These comparisons hold the tasks fixed, but differences in models and inference budgets prevent us from isolating the effect of tool use (Appendix~\ref{app:pixel}).

\subsection{Pixel-Level Vision}
\label{sec:pixel}
Across the 349 cases with valid predictions from all four systems, GPT-6.3 Astra outperforms the specialist on five of seven tasks, ties PatchCore on anomaly detection, and trails CARN-M by 0.21 dB on super-resolution (Table~\ref{tab:pixel}).
In stereo matching and optical flow, mean endpoint error falls from 2.85 to 0.43 pixels and from 1.49 to 0.46 pixels, respectively.
Unlike these consistent gains, the denoising lead depends on a single exact reconstruction (Section~\ref{sec:sensitivity}).

\section{What the Programs Reveal}
\label{sec:diagnosis}

We relate component scores to rendered outputs and construction choices.
For pixel-level vision, we examine how individual cases affect the rankings in stereo matching and denoising.
\emph{API} denotes the main no-tool experiments; \emph{Codex} denotes the historical tool-using cohort (Table~\ref{tab:video_historical}).
Supplementary style, contact, and refinement studies retain separate cohorts and settings (Appendices~\ref{app:image_details},~\ref{app:video_ablation}, and~\ref{app:video_cases}).

\subsection{Scores and Perceptual Quality}
\label{sec:decouple}
\label{sec:t1}
\begin{figure}[!htb]
\centering
\includegraphics[width=\columnwidth]{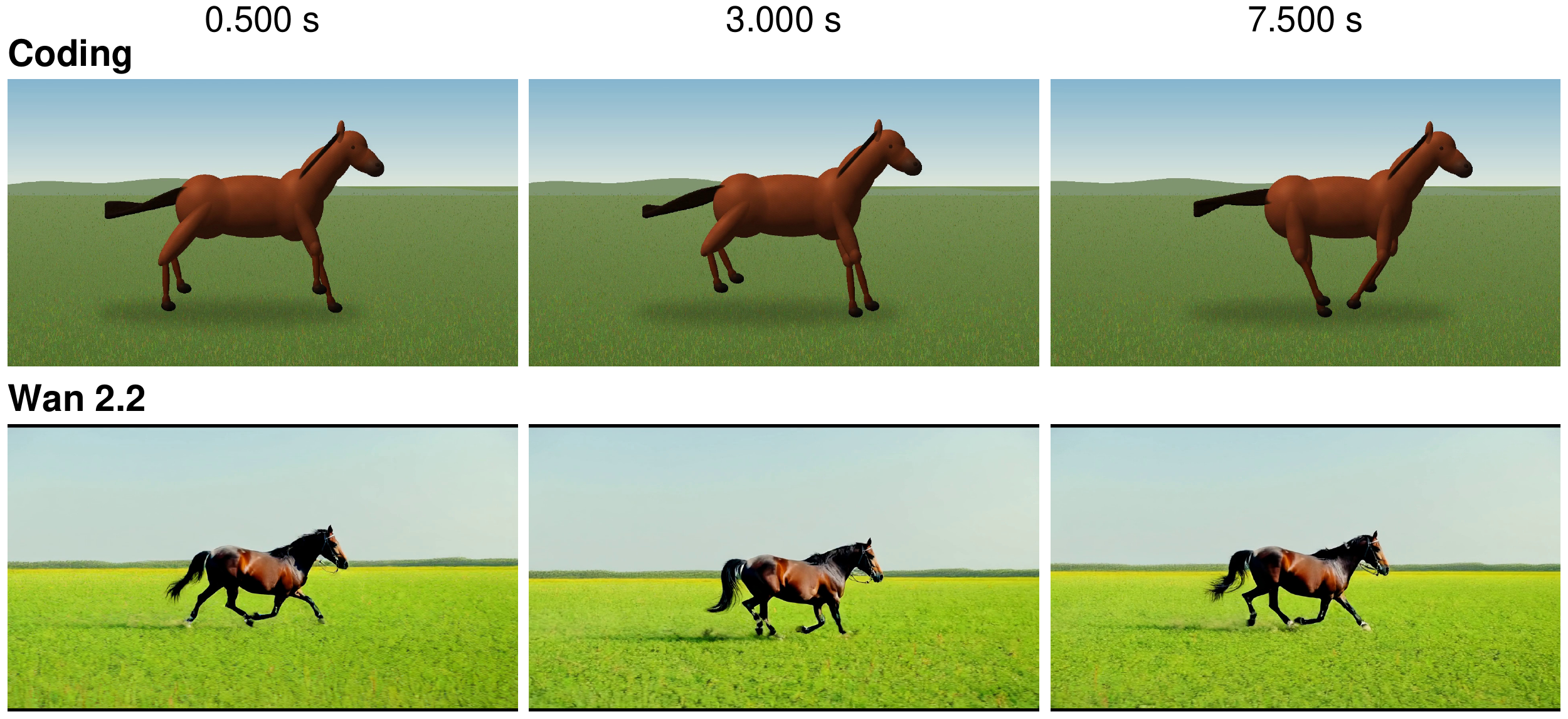}
\caption{Same photorealistic horse prompt.
Top: archived code output; bottom: Wan2.2.
Columns: 0.50, 3.00, 7.50 s.
The geometric output receives the higher aesthetic score.
\mbox{Attribution details: Appendix~\ref{app:t2v_horse}.}}
\label{fig:horse}
\end{figure}

\imagetakeaway{1}{High benchmark scores can coexist \mbox{with poor perceptual quality.}}
\noindent The main API results already separate editing success from realism: on 22 of 72 OmniEdit-Bench tasks, GPT-6 Astra scores higher on editing accuracy but lower on realism than MiniMax-H3 Ref2VA.
In the image refinement study, an Arena-T2I Hard advertisement receives 97.56/100 for checklist faithfulness despite malformed fingers, stiff poses, and overlapping text (Figure~\ref{fig:image_compliance}).
The horse example reveals a similar mismatch in video: an archived geometric rendering scores higher than Wan2.2 on VBench aesthetics (0.6347 versus 0.5661), although the prompt requests a photorealistic horse (Figure~\ref{fig:horse}).
That aesthetic predictor does not receive the prompt, so its score does not \mbox{assess the requested realism.}

The PaintBench case further shows why individual score components matter.
Asked to make the region inside a gray frame 45\% white, the API output lightens nearly the entire image and attains 100\% edit accuracy, while preservation and IoU fall to 0.35\% and 0.73\% (Figure~\ref{fig:local_edit}).
The diagnostic mean is only 33.70: the other components expose damage that edit accuracy alone does not capture.
Across these cases, satisfying the measured criterion leaves room for defects in anatomy, layout, realism, or preservation.
Appendix~\ref{sec:diagnostics} provides additional diagnostics, \mbox{including the Othello case.}

\subsection{Style Reproduction from References}
\label{sec:style_expression}
\begin{figure}[!htb]
\centering
\begin{minipage}[b]{.48\linewidth}\centering
\includegraphics[width=\linewidth,height=1.4in,keepaspectratio]{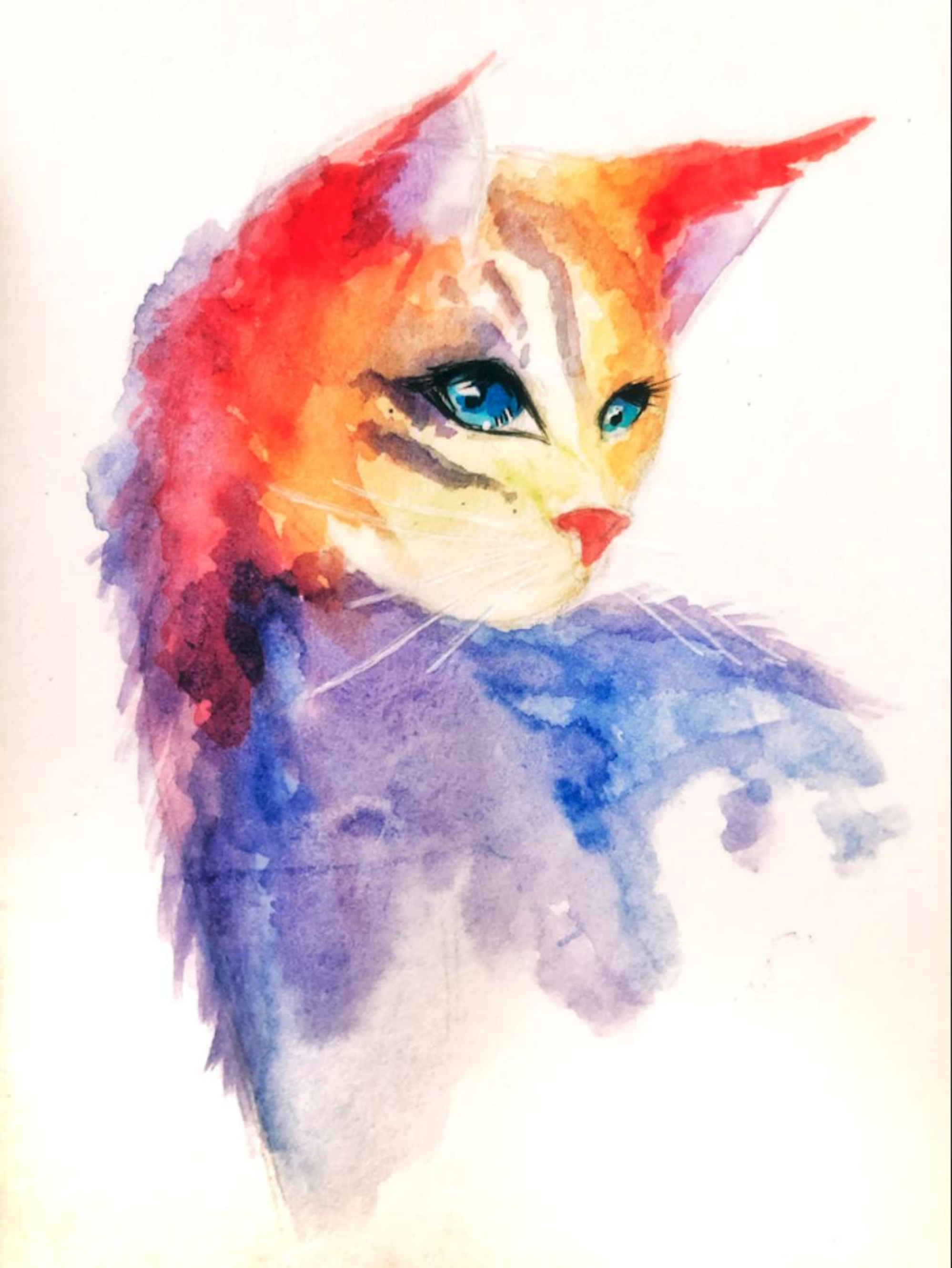}
\par\small Reference
\end{minipage}\hfill
\begin{minipage}[b]{.48\linewidth}\centering
\includegraphics[width=\linewidth,height=1.4in,keepaspectratio]{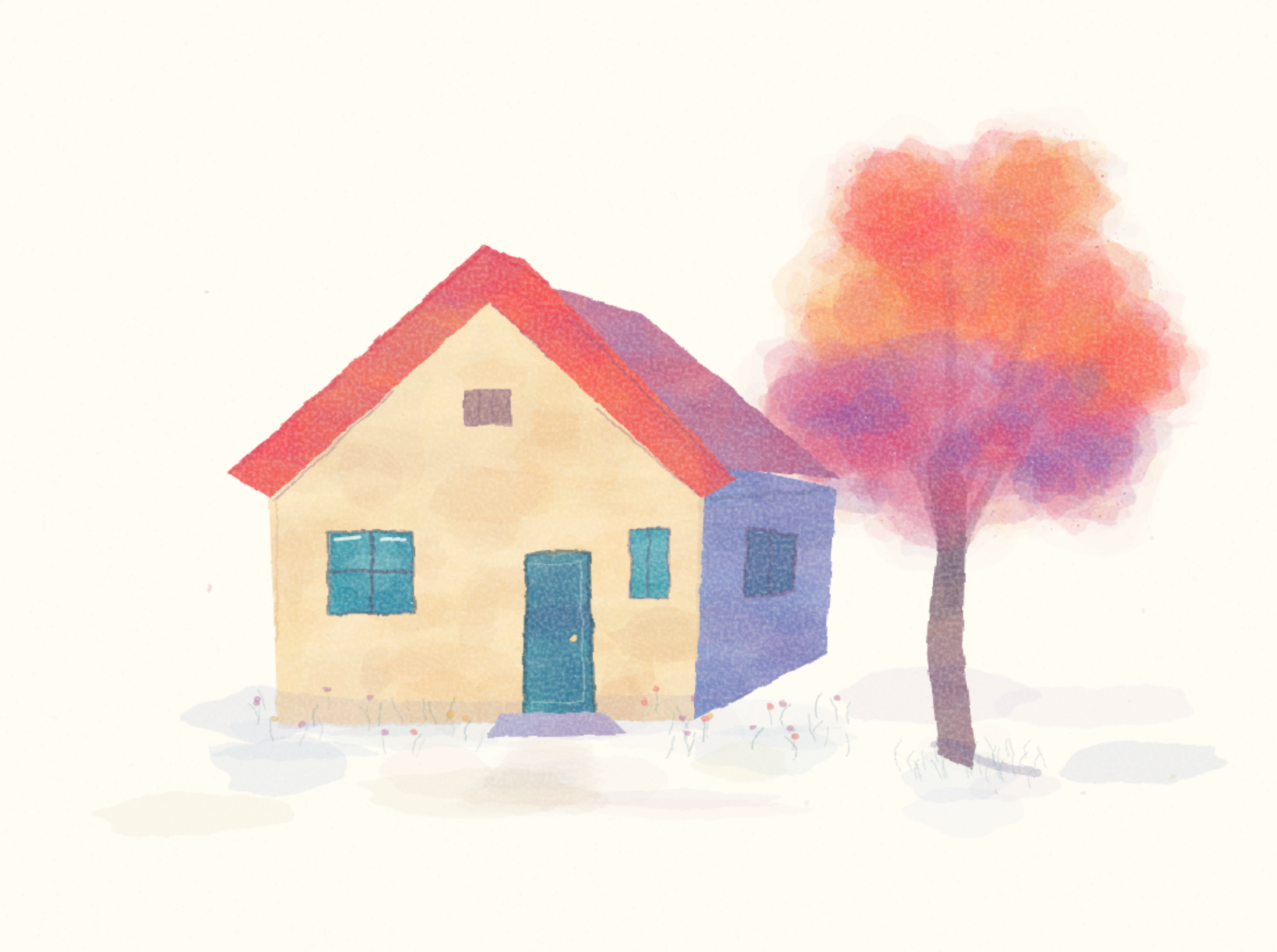}
\par\small Output
\end{minipage}
\caption{StyleBench W0018 reference and code-rendered output for the custom house-and-tree prompt.}
\label{fig:image_style}
\end{figure}

\imagetakeaway{2}{Coding agents can reproduce recognizable style across subjects from visual references.}
\noindent Beyond satisfying task requirements, reference-guided programs can retain stylistic features when depicting a new subject.
In a separate tool-using study requesting GPT-6.1 Sol (high), we pair one StyleBench~\cite{styleshot} reference from each of 73 archived categories with two custom subjects: a cat, and a house with a tree.
The watercolor example carries the reference palette, soft boundaries, and translucent layers into the house-and-tree scene (Figure~\ref{fig:image_style}).
Gongbi and pixel-art examples similarly preserve characteristic linework and color patterns across subjects (Figure~\ref{fig:image_style_extra}).
These examples show how code can express recognizable visual style through choices of color, shape, and texture.
Study coverage and construction settings are detailed in Appendix~\ref{app:image_style}.

\subsection{Spatial and Anatomical Accuracy}
\label{sec:t3}
\begin{figure}[!htb]
\centering
\begin{minipage}[b]{.48\linewidth}\centering
\includegraphics[width=\linewidth]{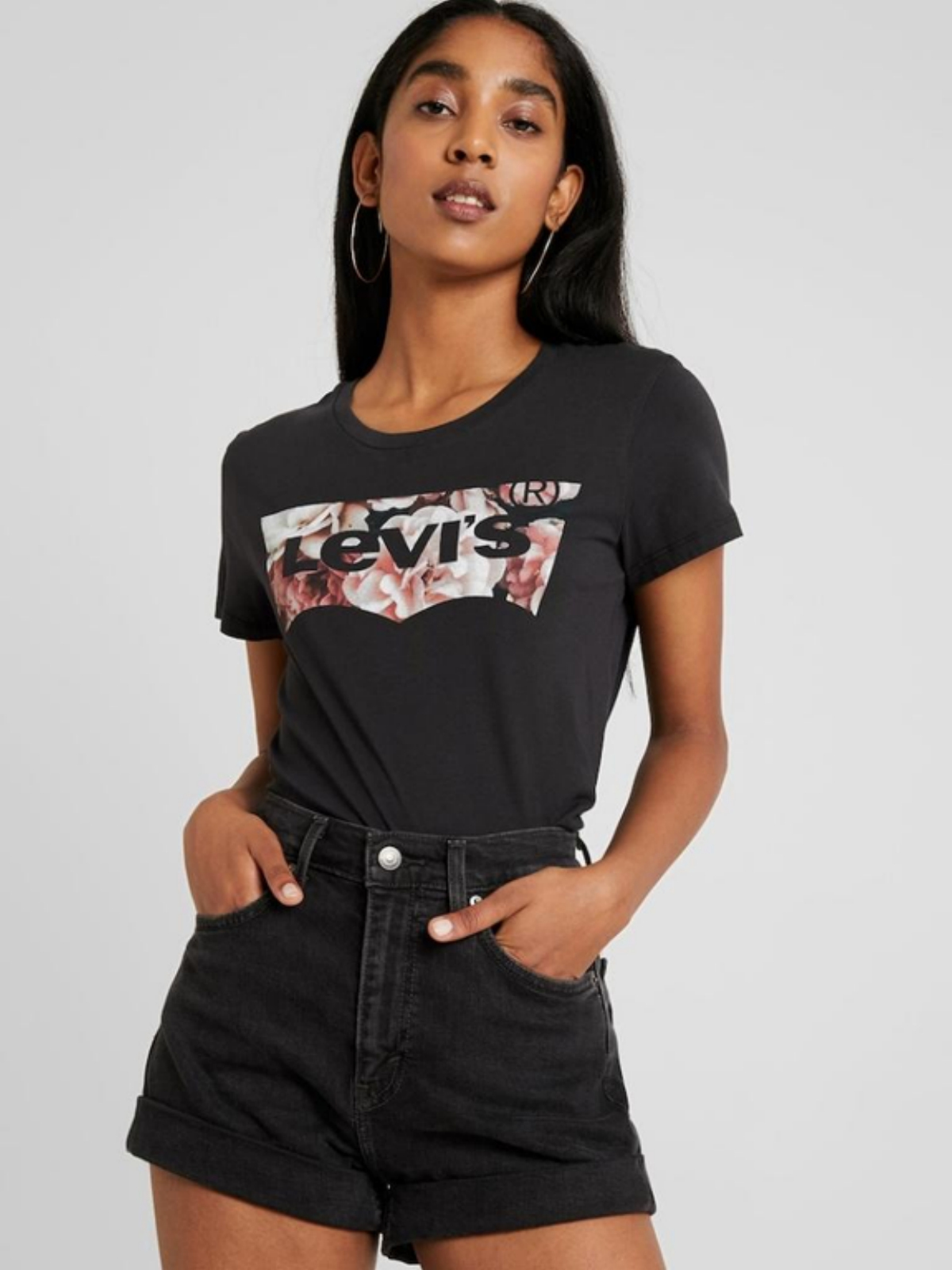}
\par\small Input
\end{minipage}\hfill
\begin{minipage}[b]{.48\linewidth}\centering
\includegraphics[width=\linewidth]{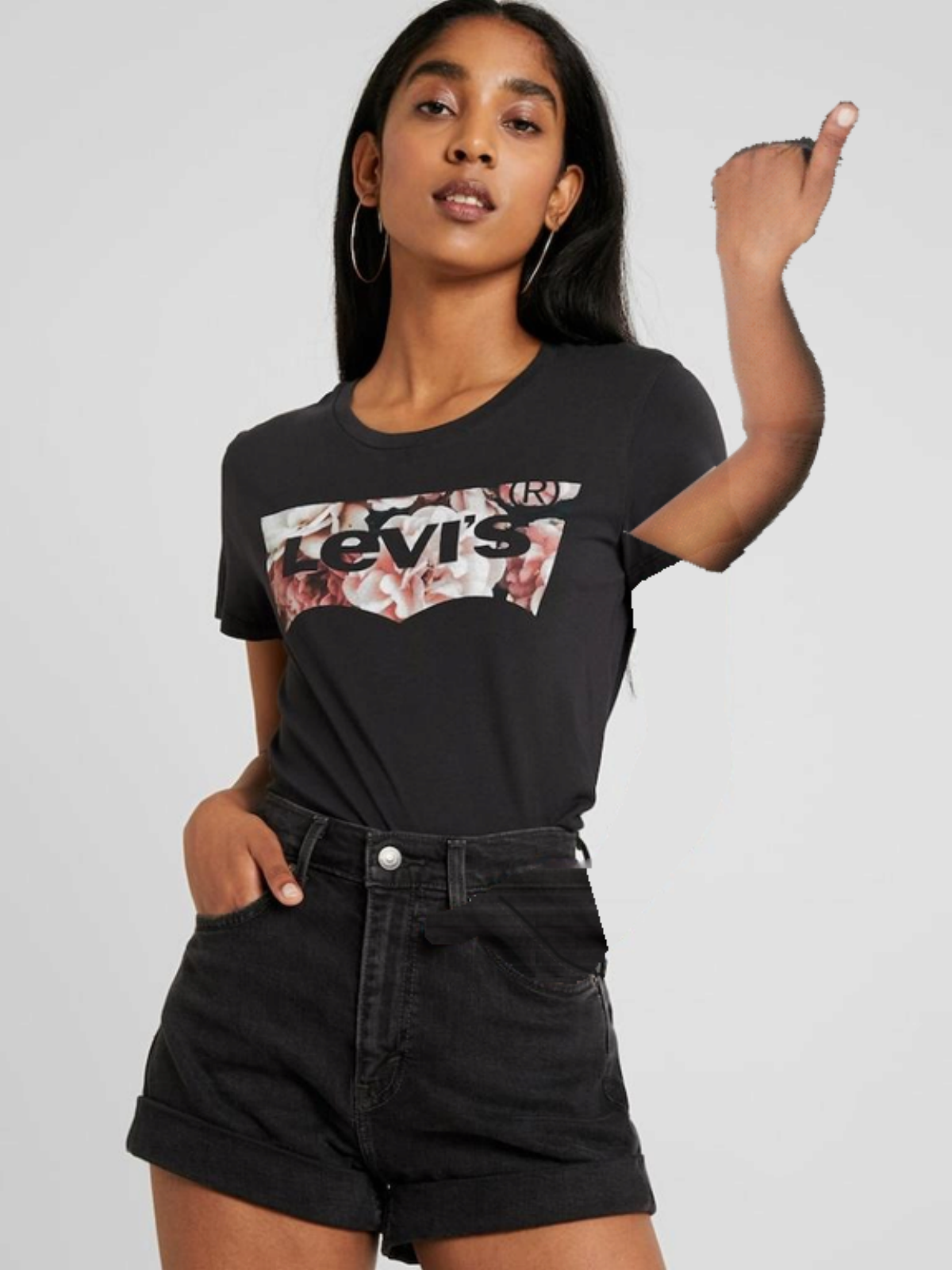}
\par\small Round 5
\end{minipage}
\par\smallskip{\small Adherence 4/5 \quad Quality 2/5 \quad Preservation 4/5}
\caption{ImgEdit-Bench 1042: raise the person's left arm.
The edit retains malformed fingers and \mbox{an unnatural shoulder connection.}}
\label{fig:image_geometry}
\end{figure}

\imagetakeaway{3}{Recognizable edits and interactions can still contain spatial and anatomical errors.}
\noindent On five paired VBench~2.0 instances, GPT-6.1 Sol (Codex) and LTX-2.5 Distilled average 0.80 on interaction but differ on anatomy (0.5536 versus 0.9300; Table~\ref{tab:t2v_geometry_paired}).
The image-editing case exhibits the same distinction: the fifth-round output for ImgEdit-Bench~\cite{imgedit} task 1042 raises the requested arm, yet retains malformed fingers and an unnatural shoulder connection (Figure~\ref{fig:image_geometry}).
Instruction adherence and preservation each receive 4/5, while visual quality receives 2/5.
Similarly, the barbell edit reaches the requested overhead pose but retains elongated arms and distorted shoulder connections (Figure~\ref{fig:barbell-lifting}).

Contact errors can also survive correct object association.
In a separate 54-video study, four of 18 tape-measure videos keep the tape attached to the hand while the feet slide (Figure~\ref{fig:interaction-contact}).
The tape follows the hand, but the shoes move horizontally at a fixed height; all four defects occur under the geometry/contact-augmented prompt.
Together, these cases distinguish representing who interacts with what from maintaining plausible body structure and sustained contact.

\begin{figure}[!htb]
\centering
\includegraphics[width=\columnwidth]{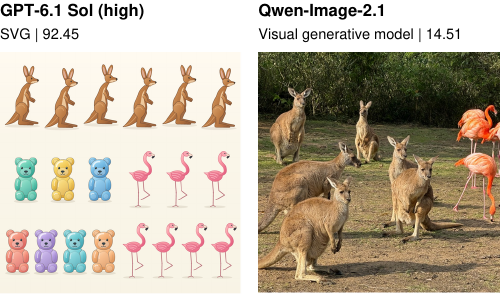}
\caption{Six kangaroos, seven plastic bears, seven flamingos to their right.
The SVG output includes the seven plastic bears omitted by Qwen-Image-2.1.
Scores average instance-level arithmetic- and geometric-mean components; full comparison in Figure~\ref{fig:counting_full}.}
\label{fig:counting}
\end{figure}
\label{sec:experiments_end}
\begin{figure*}[!t]
\centering
\includegraphics[width=\textwidth]{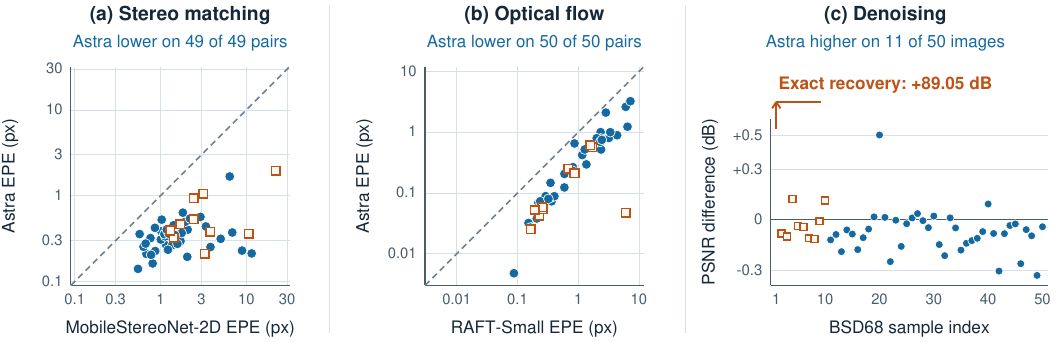}
\caption{\textbf{Paired comparisons with specialists.} Each point is one input. (a, b) Below the diagonal, Astra has lower endpoint error (log scales). (c) Positive values favor Astra over DnCNN-B. The arrow marks exact recovery. Orange squares mark ten pilot inputs per task and blue circles the rest.}
\label{fig:stereopairs}
\end{figure*}

\subsection{Temporal Coherence and Motion}
\label{sec:motion_quality}
\imagetakeaway{4}{High temporal coherence can coexist \mbox{with limited motion.}}
\noindent On the same 13 human/biological VMBench instances, all six main API language models attain temporal coherence between 0.9675 and 1.0000.
Their perceptible amplitudes are only 0.0467--0.2289, below all five visual generative baselines (0.3349--0.8734; Table~\ref{tab:api_motion_breakdown}).
In the pixel-shark example, the program scrolls the background and animates the fins, yet the shark's body and tail barely change pose (Figure~\ref{fig:t2v_shark}).
The code-rendered video has higher background consistency than Wan2.2 (0.9896 versus 0.9767), although Wan2.2 shows more varied tail orientations.
Preserving appearance and producing articulated movement are distinct requirements, so motion amplitude adds information that consistency scores leave out.

\subsection{Fidelity to Explicit Rules}
\label{sec:explicit_rules}
\imagetakeaway{5}{Coding agents perform strongly on visual tasks governed by explicit, computable rules.}
\noindent Programs can specify counts, graph relations, and event schedules directly.
In the counting example, the SVG output includes all seven requested plastic bears that Qwen-Image-2.1 omits (Figure~\ref{fig:counting}).
The backend study's GRADE ComputerScience~23 output likewise draws all six required wait-for-graph edges and receives 100/100 (Figure~\ref{fig:image_rules}).

The same pattern appears in temporal and scientific tasks.
On 12 Sci-VBench instances, the Codex cohort scores 4.03/5 for scientific and causal correctness, compared with MiniMax-H3's 1.86.
A scheduled advertisement attains OCR and narrative scores of 95 and 100, versus Wan2.2's 19 and 51 (each out of 100; Figure~\ref{fig:t2v_advert}), illustrating precise control over text and event order.
In the boat edit, Codex follows the requested path more faithfully, while MiniMax-H3 produces smoother motion but leaves required path segments unchanged (Figure~\ref{fig:agent-minimax-boat}).

\subsection{When Does One Program Change the Ranking?}
\label{sec:sensitivity}
\imagetakeaway{6}{A lead can hold across every scene or depend on one exact reconstruction.}
GPT-6.3 Astra beats MobileStereoNet-2D on all 49 stereo scenes and RAFT-Small on all 50 flow pairs (Figure~\ref{fig:stereopairs}).
In denoising, however, DnCNN-B wins on 39 of 50 images.
The program for \texttt{test058} explains why.
The benchmark resets the noise generator to seed zero for each image.
Although the prompt omits the seed, the program reproduces the noise exactly and subtracts it, earning the maximum PSNR of 120 dB.
Excluding this pair turns Astra's 1.72 dB lead into a 0.07 dB deficit (Appendix~\ref{app:pixel}).
Using fresh hidden noise for each image would test whether the program generalizes to \mbox{unseen noise patterns.}

\section{Additional Experiments}
\label{sec:additional_experiments}

We examine how rendering, feedback, and web access affect generation and editing (Appendices~\ref{app:image_details} and~\ref{app:video_ablation}).

\paragraph{Framework Comparison.}
SVG leads on PaintBench IoU (0.980), Pillow on Arena faithfulness (0.930), and Blender on AVE-Compass (83.01).
On RISE, all three image frameworks score 4.75 on reasoning, yet appearance consistency ranges from 2.25 to 4.75.

\paragraph{Multi-Round Self-Refinement.}
With image feedback, reasoning on four RISE tasks rises from 3.750 to 4.125/5, while PaintBench IoU stays at 0.3179.
Among eight paired video edits, two scores improve, one ties, and five decline from rounds one to three.

\paragraph{Web Access.}
Offline, optional-assets, and required-search workflows score 72.300, 74.375, and 71.975 on the 100-task RISE study; both paired 95\% intervals for changes from offline include zero.
Retrieved assets appear in only seven of 30 online outputs across five video tasks, indicating that access rarely led to asset use in this study.

\paragraph{Execution settings for pixel-level tasks.}
On the same 350 cases, GPT-6.1 Sol performs better on six of seven primary metrics in the untimed Codex setting than in the earlier time-limited study (Appendix~\ref{app:solsettings}).
Optical flow error falls from 2.84 to 1.34 pixels, while super-resolution PSNR drops by 0.67~dB.
The prompt, tools, and retry rules also changed, so we cannot isolate the effect of time.

\section{Conclusion and Limitations}
\label{sec:conclusion}

VS-Code Bench evaluates coding agents on 1{,}373 instances spanning visual generation, editing, and pixel-level prediction.
Executable programs turn counts, spatial relations, and event order into operations that a model can implement directly.
Programs can also reproduce recognizable styles on new subjects and estimate motion \mbox{and disparity from images.}

Accurate edits can still look unnatural, and stable frames can contain little articulated motion.
Reading the program alongside the output helps explain such failures and suggests where to intervene.
A next step is to improve rendering while preserving the constraints that \mbox{the program already satisfies.}

\paragraph{Limitations.}
Single runs, automated judging, generator--judge family overlap, and restricted diagnostic samples are discussed in Appendices~\ref{app:discussion} and~\ref{app:updated_results}.

\label{vcb:bodyend}
\section*{LLM Usage Statement}

\looseness=1 The authors designed the study, selected sources and models, defined the protocol and metrics, interpreted results, and take responsibility for all claims.
OpenAI Codex assisted with implementation, debugging, aggregation, verification, literature searches, writing, \LaTeX{} typesetting, and figure layout.
Wispaper True-Cite supplemented primary-source checks.
OpenAI's image tool supplied one decorative icon in Figure~\ref{fig:benchmark_overview}.
No output from this tool \mbox{entered the evaluation.}\par\medskip

We analyzed archived model outputs and conducted additional paired comparisons (Sections~\ref{sec:results} and~\ref{sec:sensitivity}, Appendix~\ref{app:pixel}).
The evaluated models and the separate diagnostic studies supplied the experimental artifacts.
GLM-5.3-Flash generated code at high effort and judged outputs at low effort, so we cannot rule out dependence between generator and judge.
Appendices~\ref{app:evaluator_bindings} and~\ref{app:prompts} detail evaluators, prompts, and evidence boundaries.

\label{vcb:llmusage}
\clearpage
\par
\nobalance
{\small\setlength{\baselineskip}{11.55pt}
\setlength{\bibsep}{6.65pt plus 0.5pt minus 0.4pt}

}
\clearpage
\nobalance
\flushbottom
\appendix
\newcommand{\appendixcontentsline}[1]{%
  \noindent\hyperref[#1]{\ref*{#1}.\ %
    {\renewcommand{\texorpdfstring}[2]{##2}\nameref*{#1}}}%
  \nobreak\dotfill\pageref{#1}\par
}
\twocolumn[{%
  \pdfbookmark[1]{Supplementary Material}{appendix-contents}%
  \begin{center}
    \Large\bfseries Supplementary Material
  \end{center}
  \small
  \noindent\begin{minipage}[t]{.485\textwidth}
    \appendixcontentsline{app:protocol}
    \appendixcontentsline{app:construction_failures}
    \appendixcontentsline{app:image_details}
    \appendixcontentsline{app:video_ablation}
  \end{minipage}\hfill
  \begin{minipage}[t]{.485\textwidth}
    \appendixcontentsline{app:video_cases}
    \appendixcontentsline{sec:construction_factors}
    \appendixcontentsline{app:updated_results}
    \appendixcontentsline{app:prompts}
    \appendixcontentsline{app:pixel}
  \end{minipage}
  \vspace{1.5em}
}]

\renewcommand{\floatpagefraction}{.82}
\renewcommand{\dblfloatpagefraction}{.85}
\section{Task Selection, Execution and Evaluation}
\label{app:protocol}
Interpreting the comparisons requires knowing which instances were selected,
what each system could observe and produce, and how its outputs were scored.
This appendix specifies these controls. Appendix~\ref{app:prompts} describes
the image and video prompts, how messages were constructed, and which parts
of each interaction could be recovered. The records discussed here document
the reported experiments.

\subsection{Fixed Cohorts and Selection}
\label{app:construction}
The final image cohort contains \textbf{523 instances: 275 generation and 248 editing}.
To retain coverage of each source while limiting its size, selection starts
from source-specific curated lists. Lists containing at most 60 instances are
retained in full; larger lists are capped at 60 using proportional stratum
quotas and fixed-seed SHA-256 ranking within each stratum. The seed is
\emph{vscode-bench-cap60-20261008}, and scores play no role in selection.
This procedure does not take a uniform ten-percent sample of each upstream
dataset. The final 523-instance assignment excludes
eleven MMGR navigation instances and Arena cases 082, 137, 139, 225 and 259
across all systems. These cohort-wide exclusions are distinct from system
failures on included instances. Exact replication uses the saved task assignment.

The retained strata preserve several forms of source coverage. GenAI
contains 26 Basic and 34 Advanced instances; GenExam covers ten disciplines,
and Paint covers all 21 task types. GenPuzzle contains nine
mathematical-visual generation instances and 51 editing instances across eleven
tracks. These directions partition its 60 instances, with no task counted
twice. MMGR retains 16 ARC, 11 mathematics, 12 maze and 10 Sudoku instances.
All 52 curated GRADE instances and 36 curated RISE instances are retained.
Qwen-Image-Bench is balanced by the first top-level label assigned to each
task, rather than by every overlapping label. This coverage establishes
which strata are represented; it does not imply equal difficulty or
representative task frequencies.

For video generation, we use the 200-instance small batch from a collection of
1,260 instances. The 200/300/760 batches are disjoint execution batches rather
than train/validation/test splits. Constrained stratification with seed
20261010 preserves the source and presentation margins. The five-instance
ink-wash binding includes one official ConCLVD demonstration and four
project-authored prompts, while the selected AVGen case retains only its
visual requirements. Video editing uses the 300-instance small tier from 500
unique instances; the 100/300/500 tiers are nested. The small tier covers all
82 operation subclasses, with unequal counts. Different instructions may
reuse a source video, and RGB clips, masks, condition frames and
multi-material references retain their declared input roles.
Table~\ref{tab:task_scope} reports the source counts. The historical common scoring sets of 187/259 instances defined below do
not change these selected cohorts. The updated main video table instead uses
fixed applicable-instance denominators (Appendix~\ref{app:updated_results}).

Table~\ref{tab:video_strata} reports the domain and operation-family counts
used in video selection, complementing the task-type composition in
Figure~\ref{fig:benchmark_composition}.
\newcommand{\vcbScopePanel}[3]{%
\begin{minipage}[t]{0.485\textwidth}
\begin{tabularx}{\linewidth}{Xr}
\toprule
\rowcolor{vcbHeader}
\textbf{#1} & \textbf{Instances} \\
\midrule
#3
\midrule
\textbf{Total} & \textbf{#2} \\
\bottomrule
\end{tabularx}
\end{minipage}%
}
\begin{table*}[t]
\centering
\small
\caption{\textbf{Instance counts across four task types.} The fixed suites contain 523 image instances and 500 video instances. Source adaptations are detailed in Appendix~\ref{app:construction}.}
\label{tab:task_scope}
\setlength{\tabcolsep}{5pt}
\renewcommand{\arraystretch}{1.00}
\vcbScopePanel{Image generation}{275}{%
\mbox{GenEval 2}~\cite{geneval2} & 60 \\
\mbox{GenAI-Bench}~\cite{genaibench} & 60 \\
\mbox{GenExam}~\cite{genexam} & 60 \\
\mbox{GenPuzzle}~\cite{genpuzzle} & 9 \\
\mbox{Arena-T2I-Hard}~\cite{arenat2i} & 26 \\
\mbox{Qwen-Image-Bench}~\cite{qwenimagebench} & 60 \\
}\hfill
\vcbScopePanel{Image editing}{248}{%
\mbox{GenPuzzle}~\cite{genpuzzle} & 51 \\
\mbox{GRADE}~\cite{grade} & 52 \\
\mbox{MMGR image subset}~\cite{mmgr} & 49 \\
\mbox{RISEBench}~\cite{risebench} & 36 \\
\mbox{PaintBench}~\cite{paintbench} & 60 \\
 & \\
}
\par\vspace{5pt}
\vcbScopePanel{Video generation}{200}{%
\mbox{T2V-CompBench}~\cite{t2vcompbench} & 32 \\
\mbox{ConCLVD / ink-wash extension}~\cite{conclvd} & 5 \\
\mbox{EvalCrafter}~\cite{evalcrafter} & 13 \\
\mbox{MMMC}~\cite{code2video} & 16 \\
\mbox{OSCBench}~\cite{oscbench} & 10 \\
\mbox{PhyGenBench}~\cite{phygenbench} & 16 \\
\mbox{SciVBench}~\cite{scivbench} & 12 \\
\mbox{TC-Bench}~\cite{tcbench} & 9 \\
\mbox{VBench}~\cite{vbench} & 38 \\
\mbox{VBench 2}~\cite{vbench2} & 22 \\
\mbox{VMBench}~\cite{vmbench} & 26 \\
\mbox{AVGen}~\cite{avgenbench} & 1 \\
}\hfill
\vcbScopePanel{Video editing}{300}{%
\mbox{Agentic-VBench}~\cite{agenticvbench} & 12 \\
\mbox{AVE-Compass}~\cite{avecompass} & 6 \\
\mbox{BeyondMasks}~\cite{beyondmasks} & 24 \\
\mbox{CoVE}~\cite{covebench} & 45 \\
\mbox{FiVE-Bench}~\cite{fivebench} & 27 \\
\mbox{IVEBench}~\cite{ivebench} & 39 \\
\mbox{OmniEdit-Bench}~\cite{omnieditbench} & 72 \\
\mbox{OpenVE-Bench}~\cite{openvebench} & 33 \\
\mbox{VACE suite}~\cite{vace} & 21 \\
\mbox{ViTeX-Bench}~\cite{vitexbench} & 21 \\
 & \\
 & \\
}%
\end{table*}

\begin{table*}[t]
\centering\small
\caption{\textbf{Video selection strata.} Generation domains and editing operation families are separate construction axes. Editing covers all 82 operation subclasses.}
\label{tab:video_strata}
\setlength{\tabcolsep}{7pt}
\begin{tabularx}{\textwidth}{@{}XrXr@{}}
\toprule
\textbf{Generation domain} & \textbf{Instances} & \textbf{Editing family} & \textbf{Instances} \\
\midrule
Visual / camera & 28 & Objects / attributes & 83 \\
Human / biological & 29 & Scene / lighting / color & 19 \\
Composition / relations & 28 & Camera & 37 \\
Temporal / state & 29 & Action / event timing & 47 \\
Physics / nature & 29 & Completion / extension / repair & 24 \\
Science / education & 28 & Physics / causal effects & 33 \\
Art / creative & 29 & Text & 33 \\
 & & Visual effects / layers & 14 \\
 & & Cutting / alignment & 9 \\
 & & Global time transforms & 1 \\
\midrule
\textbf{Total} & \textbf{200} & \textbf{Total} & \textbf{300} \\
\bottomrule
\end{tabularx}
\end{table*}

\paragraph{Task-type display groups.}
\label{app:display_task_types}
Figure~\ref{fig:benchmark_composition} presents benchmark sources in its side panels and shared task coverage in a continuous outer ring. The inner rings identify modalities and task directions. Outer sectors have equal width and summarize requirements across the suite, independently of their angular position relative to the inner rings. The labels are descriptive groupings drawn from task metadata.

The underlying metadata has eight image-generation groups, eight image-editing groups, seven video-generation domains, and ten video-editing families. The outer ring highlights fifteen selected types drawn from these groups, pooling related requirements across directions. These cover object counting, scene composition, visual reasoning, mathematical reasoning, creative design, constraint following, pattern completion, spatial transforms, color editing, human and biological content, scene and lighting changes, action and event timing, completion and repair, text editing, and cutting/alignment. Source counts and the full video strata are reported in Tables~\ref{tab:task_scope} and~\ref{tab:video_strata}.

Image display groups use one primary metadata assignment per instance. GenAI uses its first listed advanced stratum and Qwen its first listed top-level dimension when labels overlap. These display choices preserve task instructions, selection, and evaluation denominators.

\paragraph{Image source coverage.}
GenEval 2 tests primitive and compositional constraints; GenAI-Bench tests
compositional alignment; GenExam covers knowledge and exam-style visual
answers; GenPuzzle spans twelve reasoning tracks. Arena-T2I-Hard tests
dependency-aware instruction checks and Qwen-Image-Bench provides
multi-facet creative evaluation. GRADE focuses on discipline-informed
editing, MMGR on ARC, math, maze and Sudoku, RISEBench on reasoning-informed
editing, and PaintBench on precise edits and preservation.

\subsection{Implementation Details}
\label{app:execution}
\paragraph{Image APIs.}
To evaluate construction from the task inputs, the generator receives the
original instruction and authorized source image, without private
references, answer keys or judge feedback. It chooses SVG, Pillow or
Blender and returns executable code. Canvas/HTML and neural image/video
generation are excluded, while direct reuse of source pixels is allowed.
Explicit output dimensions or aspect ratios take priority; otherwise, the canvas matches the source image dimensions when available and defaults to $1024\times1024$ pixels.
We freeze the first technically valid render even when its content is semantically wrong.
A run may make up to three additional technical repairs (four submissions at most), without rendered-image feedback or selection among valid candidates.
Technical repairs address execution failures or incorrect output formats or dimensions while preserving the selected backend and task plan.
Generation failures receive zero; outputs that are generated but unscored retain a separate raw status.
The latest conservative accounting assigns these incomplete instances zero
credit separately, as specified in Appendix~\ref{app:conservative_credit}.
We retain the code, attempts, backend and input/output hashes to identify
the artifact produced by each run.

The bare-API protocol specifies an output allowance of 65,536 tokens
\emph{per request}. Each permitted technical repair receives a fresh output
allowance; 65,536 is not a cumulative per-task cap. All requests and
cumulative usage are recorded. Ordinary VLM judging allows 32,768 output
tokens per request. These limits do not match realized context or compute
across systems. Endpoint ceilings must be specified before a run, and
original instructions are not silently clipped. This policy clarification
does not rewrite historical request budgets or usage. Reasoning-effort profiles are detailed in Appendix~\ref{app:image_reasoning_effort}. The records
distinguish historical recovery, source/output-size correction and
scoring-only revision because each changes a different part of the
experimental history. Consequently, the selected results do not form a
uniformly collected first-attempt experiment. An unchanged source-file
hash alone also cannot establish that model-visible pixels were unchanged
or that the model received the full prompt.

\paragraph{Finalized image profiles.}
\label{app:finalized_image_protocol}
The 9 November image release fixes the shared 523-instance assignment and retains separate model-specific API and native-tool profiles.
The added DeepSeek-V4.1-Flash, MiMo-V2.6-Pro, and MiniMax-M3.1-Flash runs use the shared image API prompt, high reasoning effort, and a 65,536-token output limit per request.
Each request contains the original task and runtime constraints; authorized source images are encoded as RGB PNG at their original dimensions with high image detail.
Technical repair requests additionally contain the previous code and sanitized error diagnostics, with at most three repairs after the initial submission.
The first technically valid image is frozen, and neither rendered candidates nor judge feedback are returned for revision.
The three models share an offline Linux image with SVG, Pillow, and Blender backends, using four vCPUs and 8 GiB of memory per execution container.
The outer execution limits are 120 seconds for SVG or Pillow and 930 seconds for Blender, with the original backend limits of 90, 60, and 900 seconds, respectively.
Blender uses CPU rendering in this image protocol.
Requests terminate after 900 seconds without incoming data or 3,600 seconds of total waiting; authorized upstream retries retain the original failure records.
The earlier Astra, Opus, and Sol results retain their recorded native API settings, input preprocessing, and budgets rather than inheriting the settings of these added runs.

The same release preserves separate native-tool profiles for Codex 0.154.0 and Claude Code 2.1.100, which allow tool use, candidate previews, and iterative revision.
These profiles specify 1,800 active seconds, 64 requests, 131,072 cumulative output tokens, 65,536 output tokens per request, 256 tool calls, 32 render calls, and 64 preview calls.
They disable network access and additional models or agents.
These limits also describe the current native-tool campaign in Appendix~\ref{app:harness_completed}; earlier harness cohorts retain their recorded profiles and recovery histories.

\paragraph{Current native-tool image harness.}
Appendix~\ref{app:harness_completed} reports the separate three-model scored snapshot. Authors may execute code, inspect and revise their own candidates, and explicitly select a final PNG. A technically valid render alone does not end these tasks. Its 1,536 complete scored outputs (15 November final accounting) and 33 explicitly accounted whole-instance zeros replace the earlier four-arm first-valid-render harness table. The bare-API restrictions above remain specific to the API cohorts.

\begin{table*}[t]
\centering\small
\caption{Core image launcher profiles for visual generative models. T/E denote generation/editing.
These are recorded profiles, not equal-compute settings or a claim that
every selected repair has identical size handling.}
\label{tab:native_image_profiles}
\setlength{\tabcolsep}{4pt}
\begin{tabularx}{\textwidth}{@{}lcclX@{}}
\toprule
Model & Route & Steps & Guidance & Resolution / interface boundary \\
\midrule
Z-Image-Turbo & T & 9 & 0 & $1024^2$ \\
ERNIE-Image & T & 50 & 4 & $1024^2$; optional prompt rewriting disabled \\
GLM-Image & T,E & 50 & 1.5 & $1024^2$ launcher; editing grid/memory adaptations \\
HiDream-O1-Image & T,E & 50 & 5 & $2048^2$ nominal, shift 3; native reference/aspect handling \\
SenseNova-U1.5-8B-MoT & T,E & 50 & 4 & $2048^2$ generation; image guidance 1, think mode off \\
Qwen-Image-2.1 & T,E & 40 & native & $2048^2$ generation; original-image editing interface \\
LongCat-Image-Edit & E & 50 & 4.5 & Native image-conditioned size; official 512-token truncation disclosed \\
Qwen-Image-Edit-2511 & E & 40 & true CFG 4 & EditPlus pipeline; guidance 1; one source image \\
\bottomrule
\end{tabularx}
\end{table*}

Visual generative model launchers (Table~\ref{tab:native_image_profiles}) use seeds derived from task IDs and the original prompts,
with optional enhancement disabled. Unsupported directions are not
simulated using blank inputs. Because the HiDream-O1-Image/SenseNova-U1.5-8B-MoT defaults need
not preserve the source pixel grid, size handling is part of the version
boundary. In particular, SenseNova-U1.5-8B-MoT's explicit-source-size revision differs
from its default-target-pixels revision, even if an output is resized
afterward. The selected SenseNova Paint result uses its explicit-source-size
revision; the other adopted revisions and remaining native canvas limits
are specified in Appendix~\ref{app:measurement_caveats}.

\paragraph{Video API protocol (bench 0.4.3).}
\label{app:unified_video_protocol}
The bench 0.4.3 video protocol allows up to three technical repairs after the initial code submission under \texttt{uniform-video-technical-repair-v2}.
It retains the original task inputs and request settings of the paired \texttt{singleturn-unified-v4} and \texttt{workbuddy-unified-v4} profiles, with the same 200 generation and 300 editing assignments for all six models.
Both profiles provide identical task text, encoded visual inputs, authorized assets, and output contracts.
Each API request provides no tool access and asks for complete source files and a final run command in one response.
All six models request high reasoning effort.
The output-token limit is 131,072 for GPT-6 Astra, GPT-6.1 Sol, GLM-5.3-Flash, and DeepSeek-V4.1-Flash, and 128,000 for MiMo-V2.6-Pro and MiniMax-M3.1-Flash.
Requests terminate after 900 seconds without incoming data or 3,600 \mbox{seconds of total waiting.}

Each task shares a 128-frame sampling budget across its input videos.
Color inputs without transparency are resized without upscaling to a maximum edge of 640 pixels and encoded as JPEG with quality 90 and 4:4:4 chroma sampling.
Masks and transparent inputs retain their original resolution in lossless PNG form.
Byte-identical encoded images are sent once with all occurrences identified, while the original authorized media remain available to the executed program.
All models use the same fixed offline software image, with 16 vCPUs, 64 GiB of memory, access to one NVIDIA A10 GPU, and a 3,600-second execution limit per task.
The environment preinstalls the rendering and processing libraries listed in the prompt, including Blender, Remotion, HyperFrames, OpenCV, and FFmpeg; package installation and image or video generation models are prohibited.
Generation specifies eight seconds, $1280\times720$, 24 fps, H.264/yuv420p, and no audio, whereas editing follows the task-specific timing, dimensions, audio, and material requirements.

The runner executes the submitted files and literal run command without rewriting the answer.
If execution or technical validation fails, the model may produce up to three complete revised submissions after the initial answer.
Technical validation checks whether the output can be decoded and meets the specified format, dimensions, frame rate, and duration; semantic correctness is assessed separately by the evaluators.
Each repair uses a fresh API request that retains the original task, encoded visual inputs, and model settings and adds the previous complete solution, execution or validation diagnostics, and fixed environment constraints.
Rendered outputs, visual-quality assessments, and scoring feedback are not returned to the model.
Repairs preserve the intended solution and task requirements, and the first technically valid output is retained without further revision.
Execution timeouts, out-of-memory errors, and resource or environment failures also advance to the next permitted repair, with their failure categories retained.
Transient upstream failures, interrupted connections, incomplete responses, and unknown request outcomes do not consume a repair round; retries wait at least 600 seconds and respect any longer server-specified delay.
Explicit content-filter, input-limit, or protocol rejections are not retried in a loop.
For each task, evaluation uses the first technically valid output or, if no submission passes, the last complete submission with its failure status; intermediate submissions are not additional evaluation instances.
The original baseline answers and all request attempts remain recorded separately.
The frame-rate validator allows relative error of at most $10^{-3}$ and cumulative drift of less than one expected frame unless the original instruction explicitly mentions frame rate, timecodes, synchronization, or frame-accurate timing.

\paragraph{Historical video protocols.}
The earlier video authoring specification permitted technical repair before the first deliverable output and online asset preparation for generation.
An older inspected release instead exposed nine preview stills and three short motion clips, allowed multiple submissions, and designated the last formal submission as the answer.
These historical capabilities do not describe the unified single-turn runs or establish the actual call and selection histories of archived outputs.
The retained GPT-6.1 Sol DirectAPI scores and historical agent results remain associated with their original cohorts rather than being relabeled as results of the new protocol.

Video adapters for visual generative models retain their own resolutions, frame
grids and seed-42 settings. For example, MiniMax-H3 Ref2VA uses
$832\times480$, 24 fps, 50 steps, a $17n+5$ frame grid and chronological
chunks, and does not perform native hard-mask editing. Thus equal
durations or shared model labels do not \mbox{establish equal resource use.}

\subsection{Evaluators and Diagnostic Arithmetic}
\label{app:metrics}
\label{app:evaluator_bindings}
To ensure that each score refers to the evaluated artifact, we bind it to the task and the actual candidate-media hash. Successful rendering alone does not establish semantic correctness. Unless required by the source protocol, ordinary judges receive no model identity, candidate code or competing outputs, and private references are available only to the evaluator. Judge responses must pass the source parsers and schemas; malformed or unavailable judgments are kept distinct from valid semantic zeros. Table~\ref{tab:results2} identifies the evaluator families. We retain the project arithmetic below; separate directional averages supplement, rather \mbox{than replace, these metrics.}

\begin{table*}[t]
\centering
\small
\caption{Evaluator families. Specialized probability and deterministic pipelines remain distinct from adapted VLM rubrics.}
\label{tab:results2}
\begin{tabularx}{\textwidth}{@{}p{.23\textwidth}XX@{}}
\toprule
Evaluation family & Pipeline used & Interpretation \\
\midrule
GenAI-Bench & Official CLIP-FlanT5-XXL conditional VQAScore & Probability metric, not a GLM-5.3-Flash yes/no score \\
GenEval 2 & Official Qwen3-VL-8B-Instruct probability evaluator & Preserve Soft-TIFA AM and GM \\
Qwen-Image-Bench & Specialized Q-Judger and facet aggregation & Preserve specialized model and revision \\
PaintBench & Deterministic pixel evaluation and hierarchy & Report edit, preservation, and IoU separately \\
Other image VLM components & Task-specific adapters with GLM-5.3-Flash & Adapted judge, not upstream leaderboard \\
Video & Released GLM-5.3-Flash adaptation and native program metrics & Preserve native scales, support, and aggregators \\
\bottomrule
\end{tabularx}
\end{table*}

\begin{table*}[t]
\centering
\small
\caption{Definitions of existing project image diagnostics. Raw source metrics should be retained separately.}
\label{tab:results7}
\begin{tabularx}{\textwidth}{@{}p{.22\textwidth}X@{}}
\toprule
Column & Existing diagnostic definition \\
\midrule
GenExam D & 100 \ensuremath{\times} (strict + relaxed) / 2 \\
GenEval 2 D & Mean across instances of 100 \ensuremath{\times} (Soft-TIFA AM + GM) / 2 \\
GRADE D & (relaxed score + strict accuracy) / 2, on the percentage scale \\
RISE D & (soft percentage + 100 \ensuremath{\times} hard completion rate) / 2 \\
MMGR D & Equal-weight task summary of selected task-specific metric means; gated duplicate excluded \\
Paint D & 100 \ensuremath{\times} mean(edit accuracy, preservation accuracy, IoU) after the selected hierarchy \\
GenPuzzle editing & Equal-weight mean over the eleven selected editing tracks \\
\bottomrule
\end{tabularx}
\end{table*}

\paragraph{Main-table notation.}
GExam, GPuz, GEval2, Qwen-IB, RISE, and Paint abbreviate GenExam,
GenPuzzle, GenEval~2, Qwen-Image-Bench, RISEBench, and PaintBench,
respectively. Arena and GenAI denote Arena-T2I-Hard and GenAI-Bench.
GenExam, GenEval~2, GRADE, MMGR, RISE, and Paint use the project
diagnostic composites defined in Table~\ref{tab:results7}, denoted D in
the discussion. Model-release provenance is in Appendix~\ref{app:model_releases}.

\paragraph{Image computation.}
The image evaluators preserve the computations that define their source metrics. GenAI uses the official CLIP-FlanT5-XXL affirmative-answer probabilities, with the matching tokenizer and CLIP ViT-L/14-336 component. GenEval~2 retains the official Qwen3-VL-8B-Instruct atom probabilities and Soft-TIFA AM/GM. Q-Judger retains its checkpoint and nested checklist/facet aggregation, mapping 0/1/2 to 0/60/100 and excluding applicable N/A entries. Sampled GLM-5.3-Flash yes/no judgments do not replace any of these computations. Paint retains deterministic edit/preservation accuracy, IoU and the source hierarchy; its 57-instance primary aggregate excludes \mbox{three preservation-only instances.}

For ordinary VLM stages, GLM-5.3-Flash is substituted under the source-specific GenExam, Arena, GRADE and RISE prompts, parsers and aggregation rules. Arena retains dependency gating, and the strict/relaxed and logical/ordinal components remain distinct. GenPuzzle dispatches twelve source evaluators with their respective reader schemas, solution constraints and thresholds. Its editing summary averages eleven track means rather than pooling 51 cases. MMGR retains ARC/math judging, deterministic maze checks and versioned Sudoku OCR, while excluding gated duplicate summaries and navigation. Appendix~\ref{app:measurement_caveats} identifies the adopted repairs and remaining preprocessing differences. These adaptations and subset choices limit direct comparison with \mbox{upstream full-benchmark leaderboards.}

The current image main table uses v4 Sudoku extraction for both local and imported visual generative model configurations, with reference calibration and unchanged source comparison rules (Appendix~\ref{app:measurement_caveats}). The current 36-instance RISE comparisons use corrected consistency-flag handling (Appendix~\ref{app:rise_correction}). The separate 100-instance workflow study uses the same consistency-flag handling and \mbox{reports source-weighted percentages.}

\paragraph{Video computation.}
The main video table reports source summaries for all 200 generation and 300 editing assignments, using fixed-assignment credit from saved native scores (Appendix~\ref{app:conservative_credit}).
Each of the 12 generation and 10 editing sources contributes one normalized column.
The selected metrics and source-level reductions are specified in Table~\ref{tab:full_video_score_definitions}.
MMMC~\cite{code2video} uses AES, which evaluates layout, attractiveness, logic flow, visual consistency, and accuracy/depth; TeachQuiz remains a separate knowledge-transfer diagnostic.
TC-Bench TCR measures all-critical-check completion, and ViTeX SeqAcc measures sequence-level text accuracy.

Table~\ref{tab:video_historical} instead preserves the earlier source-level reductions and common supports: TC-Bench has eight instances, VMB human/biological amplitude has thirteen, FiVE uses a category macro, and IVE reports short/long totals. Larger motion amplitude does not inherently mean higher quality. These historical values and the newer fixed-assignment credits must not be interchanged.

Each adapter retains its frame schedule, collages, crops, question order and native scales. The author's preview schedule therefore does not replace the visual evidence used by the evaluator. VBench/VBench~2, T2V-CompBench, EvalCrafter, VMBench and the open PhyGenBench chain retain their specialist components. GLM-5.3-Flash handles migrated API stages in TC-Bench, OSCBench, MMMC, SciVBench and visual AVGen. The ink-wash binding reimplements the published CLIP ViT-B/32 formulas: 100 times the mean frame--text cosine and the mean adjacent-frame cosine. It does not reproduce the author's complete evaluator. Since TC-Bench TCR requires every critical check to pass, a zero TCR does not imply that \mbox{every individual assertion fails.}

Editing evaluation combines source-specific GLM-5.3-Flash stages with native OCR, tracking, perceptual and deterministic components. ViTeX OCR correctness comes from OCR rather than a VLM estimate, and Agentic-VBench retains its verifier. OmniEdit's 0--5 scores use $0.5A+(A/5)(0.2P+0.15R+0.15C)$, so accuracy gates the contribution of the other terms. FiVE retains its six-category macro-average, while CoVE's VQR-GLM is explicitly a proxy rather than VisualQuality-R1. AVE-Compass, BeyondMasks and Agentic-VBench provide per-task results without a bound source-level aggregator.
Their main-table columns use the explicit project reductions below.
Missing references and unobservable events retain their original status and receive conservative credit only in the accounting layer.

\paragraph{Directional averages.}
\label{app:directional_averages}
Each main-table Avg. is a descriptive project summary with equal weight per source.
For images, the six generation or five editing source scores are already on 0--100 scales, and their existing reductions remain unchanged.
An unsupported direction has no average; its absent scores are not zeros.

For videos, a valid bounded component $s$ with declared maximum $u$ receives normalized credit $\phi_u(s)=100\min\{1,\max\{0,s/u\}\}$.
All normalization constants are fixed independently of the compared models.
Nonpositive cosine similarities receive zero alignment credit; positive cosine values use their theoretical upper anchor of one.
For 1--5 rubric scores, division by five preserves the native lower anchor at 20.
An incomplete case receives zero credit after normalization, so failure never receives the lower anchor of an otherwise valid rubric.
Within a source, fixed applicable-task means precede the source or category combination specified below; a native composite and its components are never counted twice.
Let $S_{m,b}$ be model $m$'s resulting 0--100 score for source $b$.
The two main averages are
\begin{align}
\mathrm{Avg}_{m,\mathrm{gen}} &= \frac{1}{12}\sum_{b\in\mathcal{B}_{\mathrm{gen}}}S_{m,b}, \\
\mathrm{Avg}_{m,\mathrm{edit}} &= \frac{1}{10}\sum_{b\in\mathcal{B}_{\mathrm{edit}}}S_{m,b}.
\end{align}
They summarize all 200 and 300 assigned tasks through the fixed source reductions, rather than \mbox{representing per-task success rates.}

\begin{table*}[t]
\centering\footnotesize
\caption{\textbf{Source-score definitions for the complete video main table.}
Each listed component is normalized before combination, except that native category and checklist reductions retain their specified order.
Every mean retains its fixed assigned denominator with zero credit for incomplete applicable evaluations.
All source columns and the resulting Avg. are project summaries on a 0--100 scale.}
\label{tab:full_video_score_definitions}
\renewcommand{\arraystretch}{1.12}
\begin{tabularx}{\textwidth}{@{}l r X@{}}
\toprule
\textbf{Source} & \textbf{Tasks} & \textbf{Components and reduction} \\
\midrule
\multicolumn{3}{@{}l}{\textbf{Video generation}} \\
T2V-CompBench & 32 & Six native category scores, each computed with its fixed task denominator and bounded to 0--100, followed by an equal category mean. \\
ConCLVD / extension & 5 & Mean of positive CLIP-text cosine and adjacent-frame CLIP cosine; then a fixed-task mean. One official demo and four ink-wash extensions are included. \\
EvalCrafter & 13 & Equal mean of DOVER overall ($u=100$), CLIP text alignment ($u=1$), and CLIP temporal consistency ($u=1$). \\
MMMC & 16 & AES overall ($u=100$), averaged over the fixed tasks. \\
OSCBench & 10 & Mean of applicable native rubric items ($u=5$) within each task, then a fixed-task mean; native N/A items are omitted within the task. \\
PhyGenBench & 16 & Native open-chain overall score ($u=3$), averaged over the fixed tasks. \\
SciVBench & 12 & Equal mean of PG, SCC, SC ($u=5$ each), and native VT ($u=1$); three-round judge means precede task aggregation. \\
TC-Bench & 9 & Native all-critical-check TCR percentage on the fixed tasks. \\
VBench & 38 & Equal mean of the 12 represented bounded dimensions ($u=1$), using each dimension's fixed applicable-task set. \\
VBench 2 & 22 & Equal mean of the six represented dimensions ($u=1$), using fixed applicable-task sets and zero credit for unobservable cases. \\
VMBench & 26 & Equal mean of object integrity, temporal coherence, motion smoothness, and commonsense adherence ($u=1$ each); then a fixed-task mean. \\
AVGen & 1 & Equal mean of Q-Align ($u=1$), OCR ($u=100$), physical consistency ($u=5$), and the mean of the three visual plot subscores ($u=100$). \\
\midrule
\multicolumn{3}{@{}l}{\textbf{Video editing}} \\
Agentic-VBench & 12 & Native per-task reward ($u=1$); all 12 assignments remain in the denominator. \\
AVE-Compass & 6 & Equal mean of visual editing intent and realism ($u=100$), plus aesthetics, subject consistency, and motion smoothness ($u=1$). \\
BeyondMasks & 24 & Equal mean of object removal and aftereffect scores ($u=5$), then a fixed-task mean. \\
CoVE & 45 & Native union-group accuracy: credited correct groups divided by all 115 assigned groups; an incomplete case contributes zero correct groups. \\
FiVE-Bench & 27 & Six-category macro-average of per-task editing accuracy ($u=1$); fixed category sizes are 8, 1, 7, 9, 1, and 1. \\
IVEBench & 39 & Equal mean of instruction satisfaction and content fidelity ($u=5$), then a fixed-task mean. \\
OmniEdit-Bench & 72 & Native gated overall score ($u=5$); fixed means within reasoning, reference, spatial, and temporal tracks, followed by an equal track mean. \\
OpenVE-Bench & 33 & Native per-task mean of the three rubric scores ($u=5$), followed by a fixed-task mean. \\
VACE & 21 & Equal mean of eight bounded native metrics ($u=1$); consistency metrics retain native adjacent-frame-pair weighting. \\
ViTeX-Bench & 21 & Sequence-level text accuracy ($u=1$), averaged over all fixed tasks. \\
\bottomrule
\end{tabularx}
\end{table*}

VBench and VBench~2 use only the dimensions represented by the selected tasks; these columns are not the upstream full-suite totals.
VMBench's motion amplitude can exceed one and larger amplitude does not itself establish higher quality, so it and the original five-component Total Score remain diagnostics rather than inputs to Avg.
The AVGen column is an explicitly visual-only project composite; the native audio-dependent total remains undefined.
Unbounded or lower-is-better diagnostics such as IS, PSNR, flow magnitude, and warping errors do not enter these averages.
CoVE's 115 planned groups are verified against the same task bindings across cohorts; missing groups never reduce its denominator.
All 27 FiVE tasks remain in their six native categories, including zero-credit cases, rather than using the earlier main table's task-micro average.
The four OmniEdit tracks retain 10, 10, 12, and 40 assignments, respectively.
VACE's current cohorts all have complete support for its eight metrics, so their original support-weighted reductions are retained.

We retain full saved precision through aggregation and round only displayed scores to two decimals.
These definitions do not harmonize evaluator-version or preprocessing differences described in Appendix~\ref{app:measurement_caveats}.
Historical and ablation tables retain their own metrics and support; no overall score pools modalities or task directions.

\paragraph{Source-count weighting.}
\label{app:source_count_weighting}
For sensitivity analysis in each image and video direction, we additionally compute $\sum_b N_b S_{m,b}/\sum_b N_b$, where $N_b$ is the fixed number of assigned instances for source $b$ and $S_{m,b}$ is its score on the common 0--100 scale.
Section~\ref{sec:results} reports equal-source means; the sensitivity tables additionally report source-count-weighted means.
This reweights the source summaries without pooling heterogeneous raw metrics into a task-level accuracy.
The complete video sensitivity results appear in Appendix~\ref{app:full_video_weighting}.

\subsection{Historical Video Support, Delivery and Missingness}
\label{app:video_coverage}
To separate output delivery from measured quality, we audit the frozen snapshot \emph{video/20261015-201140-small}. Its generic coding agent column maps to \emph{codex-sol-high-20261012-t2v/edit}, labeled GPT-6.1 Sol (high) / Codex here. Within each direction, the common-complete set is selected jointly across all compared systems, rather than independently for a preferred model. These sets retain 187 of 200 generation instances and 259 of 300 editing instances, with smaller metric-specific support where reported.

\begin{table*}[t]
\begin{minipage}[t]{.43\textwidth}
\vspace{0pt}\centering\small
\caption{Released pipeline states. A status is not a semantic success.}
\begin{tabular*}{\linewidth}{@{\extracolsep{\fill}}lr@{}}
\toprule
State & Records \\
\midrule
Completed & 2,548 \\
Partial & 98 \\
Partial, not observable & 20 \\
Missing answer & 6 \\
Unsupported input & 28 \\
\midrule
Total & 2,700 \\
\bottomrule
\end{tabular*}
\end{minipage}\hfill
\begin{minipage}[t]{.54\textwidth}
\vspace{0pt}\centering\small
\caption{Per-system delivery and shared quality. The Codex rows use GPT-6.1 Sol (high). VGM denotes visual generative models. T/E groups have
five/four systems; each row reports counts for one system. A: assigned;
D: delivered; M: missing; U: unsupported; C: common quality.}
\label{tab:video_delivery_audit}
\setlength{\tabcolsep}{3pt}
\begin{tabular*}{\linewidth}{@{\extracolsep{\fill}}lrrrrr@{}}
\toprule
System & A & D & M & U & C \\
\midrule
VGM T (5) & 200 & 200 & 0 & 0 & 187 \\
Codex T & 200 & 199 & 1 & 0 & 187 \\
VGM E (4) & 300 & 293 & 0 & 7 & 259 \\
Codex E & 300 & 295 & 5 & 0 & 259 \\
\bottomrule
\end{tabular*}
\end{minipage}
\end{table*}

Across 2,700 assignments, the metadata records 2,666 delivered outputs, six missing answers and 28 unsupported combinations. The completed, partial and partial-not-observable states sum to the delivery count, but none of these states establishes semantic success. All four visual generative models share seven unsupported multi-material instances. The common quality sets contain $6\times187+5\times259=2,417$ outputs, leaving 249 delivered outputs outside the comparison because of another system's coverage, a metric filter or a case-status filter. The 187/259 counts therefore describe common quality support rather than selected inputs or delivered outputs.

The archived records reveal several mechanisms of missingness. All five systems deliver all 45 CoVE edits, yet strict common support retains only 15, and 153 archived question decisions are not observable. Such decisions can result from detector limitations, sampling or failure to make an action visible. IVE MotionFidelity stores $-1$ sentinels on the same 16 source instances for every system. Its aggregator filters these values, leaving actual support of 12/22 short and 11/16 long instances within the common set. One visual AVGen case is excluded by a coarse audio/composite status despite having valid visual measurements. Each of these states differs from both non-delivery and \mbox{a valid semantic zero.}

Accordingly, the historical tables report quality conditional on the frozen support, without post-hoc reaggregation. Confirmed non-delivery is a system failure, but undefined, unsupported and invalid metrics cannot all be replaced by zeros across heterogeneous scales. This audit checks archived records and introduces no new video decodes or visual judgments. The score release excludes generated videos and weights, so regeneration still requires authorized media, private scoring references where applicable, specialist checkpoints, service identity and the recorded environment. Appendix~\ref{app:prompts} describes the prompts and distinguishes saved requests from source templates.

\subsection{Interpretation and Scope}
\label{app:discussion}
\paragraph{Implications.}
Programs make counts, geometry, text, masks, and state updates explicit and editable. These decisions still require validation in the rendered output: counts can disappear through occlusion, masks can damage unrelated pixels, and scheduled events can violate causal order. Combining learned appearance with explicit control is promising but untested here.

\paragraph{Comparability.}
The curated suite emphasizes explicit requirements. Historical repairs, model-specific preprocessing, and unmatched compute limit claims about first-attempt reliability or efficiency. The expanded tables align instance assignments but do not equalize inference budgets or evaluator revisions. Conservative zero credit for incomplete scoring combines generator and evaluation failures; it is not a pure quality measure. Historical common-support analyses and versioned diagnostics retain \mbox{their specified cohort boundaries.}

\paragraph{Measurement.}
GLM-5.3-Flash substitution, a shared generator--judge family, OCR revisions, and image-size handling can affect comparisons. Selected qualitative cases and small subsets are descriptive; we report no human preference study or statistically established population ranking. Outcome-selected web pairs and changing refinement support cannot establish treatment effects.

\paragraph{Reproducibility.}
The released video snapshot retains scores and provenance, not generated videos or weights. Regeneration requires upstream dependencies, authorized media, and recorded environments. The appendices preserve detailed analyses, measurements, and version boundaries.

\section{Construction-Level Failure Cases}
\label{app:construction_failures}
\label{sec:diagnostics}

Section~\ref{sec:decouple} examines score components alongside perceptual quality, including the PaintBench case.
This appendix records the construction-level inspection behind that case, the Othello answer-interpretation discrepancy, and an additional temporal example.

\subsection{Inspection Procedure}

To determine what a low score reflects, we inspect four artifacts together: the task specification, the executable construction, its rendered output, and the evaluator's recorded decision and explanation.
Comparing these distinguishes an incorrect solution from an implementation defect, a technical failure, or an evaluator misreading.
These categories identify artifact-level failures rather than the model's internal reasoning.
Task specifications, outputs, and evaluator decisions are also available for native baselines; executable construction adds a directly inspectable account \mbox{of the rendering operations.}

\subsection{Solving, Rendering, and Scoring Can Disagree}

The Othello case is recorded as follows.
Three inspected images encode the same answer: a white stone at h3 with flips at f3 and g3.
Their archived scores are 14, 92, and 14 (Figure~\ref{fig:othello}).
The depicted board states agree, although the images differ in titles and move annotations. A score discrepancy alone does not isolate preprocessing, judge interpretation, or rubric application; it is not repeated judging of identical pixels.
The recovered Codex judgment credits h3 and the f3/g3 flips, with deductions for unmarked flipped discs. The two low-score rationales have not been recovered for this check, so the specific reason for either low score remains unknown.
Where the answer is a symbolic state that the program already computes, it can be checked against the allowed answer states alongside the rendered artifact; we recommend this binding for any source whose answers are symbolic.
The historical scores in Table~\ref{tab:video_historical} and elsewhere remain unchanged, since reaggregating them would mix two scoring regimes.

\subsection{Local Correctness Can Conceal Global Damage}

\begin{figure*}[tbp]
\centering
\includegraphics[width=\textwidth]{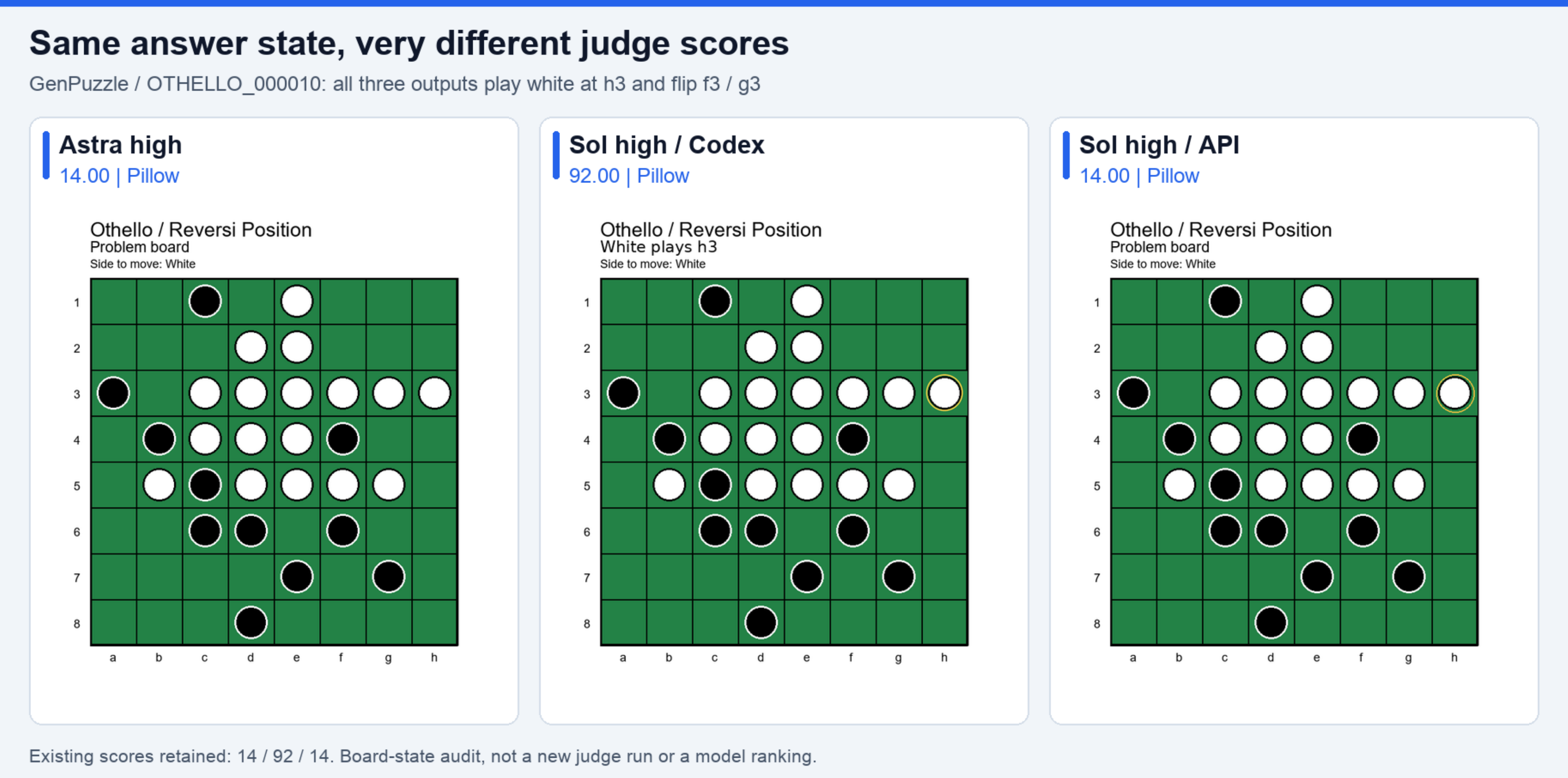}
\caption{Same Othello answer, archived scores 14/92/14. Left to right: GPT-6 Astra (high), GPT-6.1 Sol (high) / Codex, and GPT-6.1 Sol (high) / API. All play white at h3.}
\label{fig:othello}
\medskip
\includegraphics[width=\textwidth]{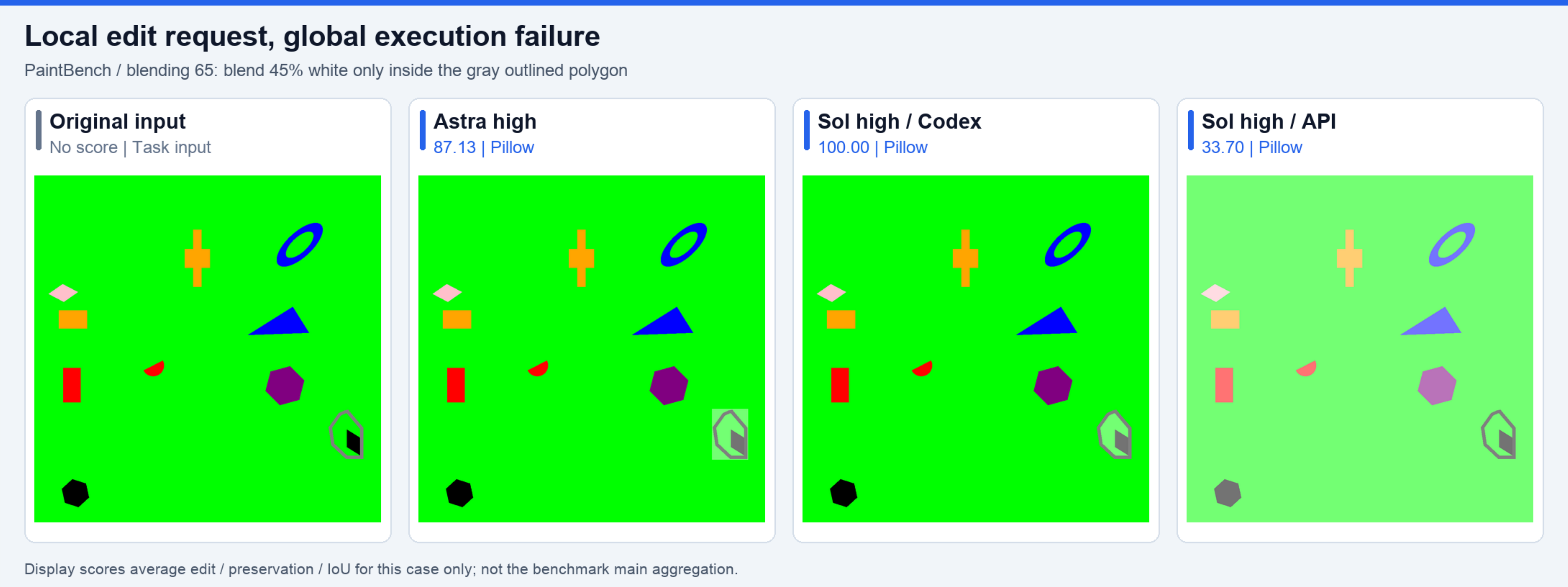}
\caption{Local blend, global damage. Left to right: input, GPT-6 Astra (high), GPT-6.1 Sol (high) / Codex, and GPT-6.1 Sol (high) / API. Only the gray polygon should change; scores average edit accuracy, preservation and IoU.}
\label{fig:local_edit}
\end{figure*}

The PaintBench case is recorded as follows.
The instruction requests blending 45\% white only inside a gray frame.
The GPT-6.1 Sol API output lightens nearly the whole image. Earlier diagnostic notes attribute this to a read-only flood-fill mask, but the original API mask implementation and execution trace have not been recovered for verification. We therefore do not treat that proposed mechanism or its internal-region counts as established evidence.
The output receives 100\% edit accuracy, because pixels in the intended region match the target under the metric tolerance; preservation accuracy is 0.35\% and IoU is 0.73\%.
Their diagnostic mean is 33.70; preservation and IoU expose the collateral damage missed by edit accuracy alone.
The output and pixel metrics establish collateral damage (Figure~\ref{fig:local_edit}), not its precise implementation cause or the efficacy of a one-line repair. The archived scores and original output are retained; no repaired output is substituted.

\subsection{Explicit Trajectories Do Not Guarantee Valid Interactions}

Contact and event-order examples give a temporal counterpart to local edit damage: individually plausible states can compose into a process that violates the task.
Inspecting consecutive frames distinguishes reaching an endpoint from making the required contact, and a scripted trigger from the requested causal order.
As in Section~\ref{sec:t3}, correctly implemented relations can coexist with missing geometric constraints, including when the prompt names those constraints.
The contact and lamp-event cases in Appendix~\ref{app:video_cases} reveal concrete interaction failures and their construction.
Estimating their frequency across the suite would require a representative labelled failure sample.

\section{Additional Image Experimental Details}
\label{app:image_details}

The studies in this appendix examine specific affordances of code-based image construction. The reasoning-effort study reuses the full 523-instance image assignment in a separate output cohort; the other studies use their own subsets, permissions, initial outputs, and budgets. A development task may share a source with the primary cohort without constituting an independent held-out test.

\subsection{Reasoning-Effort Comparison}
\label{app:image_reasoning_effort}
Section~\ref{sec:reasoning_effort} compares three bare-API configurations of GPT-6.1 Sol: newly completed low and medium runs and the historical high-effort API cohort from Table~\ref{tab:image_results}, not a Codex or OpenCode run. Their 523 task-ID sets are identical: 275 generation and 248 editing tasks. The low and medium conditions use the same aligned-release instructions and authorized images through the same Responses API endpoint, with no CLI harness or model-side tools. Evaluation-only references are withheld from the generator. Each task contributes one recorded generation trajectory, not repeated samples selected by quality.

\begin{table*}[t]
\caption{\textbf{GPT-6.1 Sol across three reasoning-effort settings.} All three bare-API configurations cover the same 523 image task IDs; high repeats the main-table API cohort. Metrics and averages follow Table~\ref{tab:image_results}; bold marks column maxima. Gateway and input differences: Appendix~\ref{app:image_reasoning_effort}.}
\label{tab:image_reasoning_effort}
\centering
\fontsize{8}{9.5}\selectfont
\renewcommand{\arraystretch}{1.08}
\begin{vcbResultTable}{26}{@{}L*{12}{r}R@{}}
\toprule
& \multicolumn{7}{c}{\textbf{Image generation}} & \multicolumn{6}{c}{\textbf{Image editing}} \\
\cmidrule(lr){2-8}\cmidrule(lr){9-14}
\textbf{Effort} & GExam & GPuz & Arena & GenAI & GEval2 & Qwen-IB & \vcbAvgCell{\textbf{Avg.}} & GPuz & GRADE & MMGR & RISE & Paint & \vcbAvgLastCell{\textbf{Avg.}} \\
Instances & 60 & 9 & 26 & 60 & 60 & 60 & \vcbAvgCell{275} & 51 & 52 & 49 & 36 & 60 & \vcbAvgLastCell{248} \\
\midrule
Low & 61.33 & 67.00 & 68.16 & 78.85 & 54.82 & 40.81 & \vcbAvgCell{61.83} & 47.76 & 67.40 & 55.78 & 42.53 & \textbf{90.51} & \vcbAvgLastCell{60.80} \\
Medium & 70.82 & 71.89 & 74.02 & 79.79 & 63.20 & 39.47 & \vcbAvgCell{66.53} & 54.41 & 77.60 & 67.83 & \textbf{43.58} & 88.30 & \vcbAvgLastCell{66.34} \\
High & \textbf{92.61} & \textbf{88.67} & \textbf{83.91} & \textbf{87.36} & \textbf{80.03} & \textbf{42.78} & \vcbAvgCell{\textbf{79.22}} & \textbf{84.12} & \textbf{81.30} & \textbf{77.13} & 41.70 & 87.50 & \vcbAvgLastCell{\textbf{74.35}} \\
\bottomrule
\end{vcbResultTable}

\end{table*}

\paragraph{Budgets and stopping rule.}
All three configurations allow up to 65,536 output tokens per request. The low/medium campaign allows 1,800 active seconds and four technical submissions per task. The first technically valid PNG is frozen, with no candidate-image or judge feedback. Supply-related continuations preserve consumed task budgets, and successful images are not regenerated for quality.

\paragraph{Evaluation and incomplete records.}
In the new low/medium campaign, ordinary VLM stages use GLM-5.3-Flash (low), with a 32,768-token output allowance and a 1,000,000-token context limit. GenAI-Bench uses the official CLIP-FlanT5-XXL probability evaluator, GenEval~2 uses the official Qwen3-VL atom probabilities, and Qwen-Image-Bench uses the pinned official Q-Judger revision; pixel and OCR stages retain their separate rules. Low produces 522 images and 517 complete raw evaluations; medium produces 521 images and 518 complete raw evaluations. One missing image and five incomplete evaluations in low, and two missing images and three incomplete evaluations in medium, receive whole-instance zero credit under Appendix~\ref{app:conservative_credit}. High retains its completed disposition of 521 scored images and two user-authorized no-output zeros. Raw missing values and error statuses remain unchanged. All 523 assignments remain in each configuration's accounting, with legal N/A handled by the source rules. Direction-wise means are calculated before rounding the component scores; high's generation mean is 79.22494, displayed as 79.22.

\paragraph{Execution corrections and comparability.}
The campaign corrects SVG physical-unit rendering to 96 dpi and repairs Pillow support for the standard-library \texttt{heapq} module, internal default-font byte streams, and \texttt{os.PathLike}. Two low-effort outputs are recovered by executing unchanged original submissions in their recorded order, without new model requests or selecting among outputs; medium has no such execution overlays. These technical recoveries remain identifiable in the provenance. Both new conditions use the release's original pixels for MMGR \texttt{T4\_Precalculus\_problem03}, whereas an earlier high-effort recovery used different restored input pixels. The release's three aspect-ratio conflicts and one hair-color ambiguity remain documented rather than silently rewritten. These differences do not preclude comparing the three completed configurations on their common task-ID assignment; they qualify attribution of every score difference to reasoning effort alone. Table~\ref{tab:image_reasoning_effort} reports the observed three-setting trend, without claiming equal realized compute or statistical significance.

\subsection{Comparison with Qwen-Image-2.1}

To compare coding workflows with a visual generative model under different access conditions, the larger archived collection uses 100 original RISEBench editing instances and 100 Qwen-Image-Bench generation instances. Each task is run in three independent coding contexts: offline construction, optional external assets, and required \mbox{search with image inspection.}

We evaluate three coding workflows and Qwen-Image-2.1 on 100 RISEBench editing tasks. Offline coding, optional assets, and required search score 72.300, 74.375, and 71.975, respectively, compared with 37.866 for Qwen-Image-2.1 (Table~\ref{tab:rise100_comparison}). Optional assets provide a small mean gain over offline coding, while required search does not improve the mean.

For the separate Qwen-Image-Bench generation comparison, Qwen-Image-2.1 uses 40 inference steps, CFG~1 and a fixed seed. All three paired confidence intervals include zero (Table~\ref{tab:image_qwen21}).

\begin{table}[t]
\centering\small
\caption{RISEBench editing results on the 100-task study (0--100).}
\label{tab:rise100_comparison}
\begin{tabular}{@{}lr@{}}
\toprule
Method & Score \\
\midrule
Code: offline & 72.300 \\
Code: optional assets & 74.375 \\
Code: required search & 71.975 \\
Qwen-Image-2.1 & 37.866 \\
\bottomrule
\end{tabular}
\end{table}

\begin{table*}[t]
\centering
\small
\caption{Comparison with Qwen-Image-2.1 (0--100). $\Delta$ is Qwen-Image-2.1 minus code; intervals are 95\% bootstrap confidence intervals.}
\label{tab:image_qwen21}
\setlength{\tabcolsep}{3pt}
\begin{tabularx}{\textwidth}{@{}lXrrrrl@{}}
\toprule
Task set & Coding workflow & $n$ & Code & \shortstack{Qwen-Image\\2.1} & $\Delta$ & 95\% interval \\
\midrule
Qwen generation & Offline & 98 & 50.621 & 52.508 & $+1.887$ & [$-2.205$, $+5.930$] \\
 & Optional assets & 98 & 49.756 & 52.508 & $+2.752$ & [$-1.385$, $+6.778$] \\
 & Required search and inspection & 98 & 50.355 & 52.740 & $+2.385$ & [$-2.114$, $+6.687$] \\
\bottomrule
\end{tabularx}
\par\medskip
\centering
\small
\caption{Retrieval comparison (0--100). $\Delta$ is the difference from offline coding; intervals are 95\% bootstrap confidence intervals.}
\label{tab:image_retrieval}
\setlength{\tabcolsep}{3pt}
\begin{tabularx}{\textwidth}{@{}lXrrl@{}}
\toprule
Task set & Workflow & Mean & $\Delta$ vs. offline & 95\% interval \\
\midrule
RISE editing & Offline & 72.300 & --- & --- \\
 & Optional assets & 74.375 & $+2.075$ & [$-3.875$, $+8.025$] \\
 & Required search and inspection & 71.975 & $-0.325$ & [$-6.550$, $+5.925$] \\
\midrule
Qwen generation & Offline & 50.972 & --- & --- \\
 & Optional assets & 50.059 & $-0.913$ & [$-2.648$, $+0.806$] \\
 & Required search and inspection & 50.845 & $-0.128$ & [$-1.971$, $+1.693$] \\
\bottomrule
\end{tabularx}
\end{table*}

\subsection{Rendering Frameworks}

To examine how the rendering framework affects construction, we compare Pillow, SVG and Blender on eight shared instances, with two repetitions per framework. Inputs and output sizes are identical, and candidate outputs are not inspected. Each benchmark contributes two instances. We average repetitions within each task before aggregating, so repeated runs do not count as additional instances.

\begin{table*}[t]
\begin{minipage}[t]{.49\textwidth}
\centering
\small
\caption{Rendering framework comparison. RISE scores range from 1 to 5; other metrics retain their reported scales.}
\label{tab:image_framework}
\setlength{\tabcolsep}{2.5pt}
\begin{tabular}{@{}lrrr@{}}
\toprule
Metric & Pillow & SVG & Blender \\
\midrule
PaintBench IoU & 0.749 & \textbf{0.980} & 0.263 \\
GRADE reasoning & 100.0 & 100.0 & 100.0 \\
GRADE accuracy & 100.0 & 100.0 & 75.0 \\
Arena faithfulness & \textbf{0.930} & 0.911 & 0.776 \\
RISE appearance consistency & 4.75 & 3.25 & 2.25 \\
RISE reasoning & 4.75 & 4.75 & 4.75 \\
RISE visual plausibility & 4.25 & 4.75 & 4.75 \\
\bottomrule
\end{tabular}
\end{minipage}\hfill
\begin{minipage}[t]{.49\textwidth}
\centering
\small
\setlength{\tabcolsep}{2.5pt}
\caption{Source-code operations on RISEBench. Entries are counts (percentages) of available submissions.}
\label{tab:image_reuse}
\begin{tabular}{@{}lrrr@{}}
\toprule
Operation & Offline & \shortstack{Optional\\web} & \shortstack{Required\\search} \\
\midrule
Available submissions & 98 & 100 & 100 \\
Input-pixel access & 77 (78.6\%) & 82 (82.0\%) & 84 (84.0\%) \\
Input-region crop & 22 (22.4\%) & 22 (22.0\%) & 21 (21.0\%) \\
Paste/compositing call & 52 (53.1\%) & 61 (61.0\%) & 56 (56.0\%) \\
\bottomrule
\end{tabular}
\end{minipage}
\end{table*}

\subsection{Multi-Round Self-Refinement}
\label{app:image_refinement}

To examine revision with and without visual feedback, the controlled study uses the 12 original benchmark instances listed in Table~\ref{tab:image_refinement_tasks}, two feedback conditions, two repetitions and four saved rounds per run, yielding 48 independent contexts and 192 images. The initial prompt does not disclose the later feedback assignment. During revision, one condition receives the preceding PNG and the other receives code-only revision opportunities; neither receives judge feedback. Both allow three revisions, although realized tokens, execution time and repairs are not exactly matched. Repetitions are averaged within instances before aggregation, and Table~\ref{tab:image_refinement_rounds} reports the resulting per-round scores. Because recovered outputs and judgments are included, these completed trajectories do not estimate first-attempt success. The broader framework/iteration/retrieval campaign contains 144 contexts and 288 images; those totals describe the full campaign rather \mbox{than this refinement subset.}

Comparing the saved R0 and R3 PNG hashes, seven of the 24 visual-feedback runs are unchanged. Three are GRADE runs with all saved components already at 100; the other four are the two repetitions of each PaintBench task, with IoU 0.13049 (rotation) and 0.50537 (gradient). The archived PNG bytes match their recorded hashes. Thus unchanged output alone is not failure evidence, whereas the PaintBench outputs retain measured defects. This analysis uses the archived outputs and scores without further generation or judging.

\begin{table*}[t]\centering\small
\caption{Original benchmark instances used in the controlled refinement study.}
\label{tab:image_refinement_tasks}
\begin{tabular}{@{}lp{.29\textwidth}p{.46\textwidth}@{}}\toprule
Benchmark & Task IDs & Instruction summary \\ \midrule
Arena-T2I Hard & 022, 055, 137, 147 & Advertisement, illustrated story, beach portrait, dealership portrait \\
GRADE & ComputerScience 14; physics 17 & Pixel differences; lens ray diagram \\
PaintBench & 8; 64 & Interior color gradient; local triangle rotation \\
RISEBench & causal 58; spatial 67, 81; temporal 71 & Electrostatics; upward viewpoint; carpet relocation; winter scene \\
\bottomrule\end{tabular}\end{table*}

\begin{table*}[t]\centering\small
\caption{Controlled image refinement by round. Repetitions are averaged within instances. R0 is the initial output.}
\label{tab:image_refinement_rounds}
\begin{tabular}{llrrrrr}\toprule
Benchmark / metric & Feedback & Instances & R0 & R1 & R2 & R3 \\ \midrule
Arena faithfulness (0--1) & Visual & 4 & 0.844 & 0.874 & 0.852 & 0.859 \\
Arena faithfulness (0--1) & Code only & 4 & 0.863 & 0.848 & 0.876 & 0.870 \\
GRADE accuracy (0--100) & Visual & 2 & 100.000 & 100.000 & 100.000 & 100.000 \\
GRADE accuracy (0--100) & Code only & 2 & 75.000 & 100.000 & 100.000 & 100.000 \\
PaintBench IoU (0--1) & Visual & 2 & 0.318 & 0.318 & 0.318 & 0.318 \\
PaintBench IoU (0--1) & Code only & 2 & 0.195 & 0.195 & 0.195 & 0.195 \\
RISE appearance (1--5) & Visual & 4 & 4.250 & 4.500 & 4.500 & 4.500 \\
RISE appearance (1--5) & Code only & 4 & 4.375 & 4.375 & 4.250 & 4.125 \\
RISE reasoning (1--5) & Visual & 4 & 3.750 & 4.125 & 4.125 & 4.125 \\
RISE reasoning (1--5) & Code only & 4 & 3.750 & 4.125 & 3.875 & 3.875 \\
RISE plausibility (1--5) & Visual & 4 & 3.000 & 3.625 & 3.625 & 3.500 \\
RISE plausibility (1--5) & Code only & 4 & 3.750 & 3.625 & 3.125 & 3.000 \\
\bottomrule\end{tabular}\end{table*}

A separate archived study first reconstructs each ImgEdit-Bench input as SVG and then edits it over five rounds. Its nine original instances (Table~\ref{tab:image_imgedit_tasks}) yield 45 rendered outputs. The mean automatic visual score rises from 3.00 to 3.59 on a 1--5 scale, and the number of jointly passing instances rises from three to four. This improvement describes the completed trajectories. Without a matched no-feedback control, it cannot be attributed to visual feedback alone. Figure~\ref{fig:image_geometry} shows the final output for task 1042.

\begin{table*}[t]\centering\small
\caption{Original ImgEdit-Bench instances in the separate five-round reconstruction-and-editing study.}
\label{tab:image_imgedit_tasks}
\begin{tabular}{lp{.8\textwidth}}\toprule
Task ID & Original instruction \\ \midrule
1042 & Raise the person's left arm. \\
1124 & Change the hat's floral pattern to polka dots. \\
1152 & Remove the tablet in the hands of the man on the right, and change the color of the shirt worn by the man on the left to blue. \\
212 & Change the baseball field background in the image to a beach setting. \\
368 & Extract the animal lying on the floor in the image. \\
517 & Remove the yurt in the background. \\
626 & Replace the wooden bunk bed in the image with a stack of plastic storage containers. \\
687 & Transfer the image into a sepia-toned vintage-photograph style. \\
75 & Add a small vintage bicycle leaning against the wooden panel wall near the lamp. \\
\bottomrule\end{tabular}\end{table*}

\subsection{Web Access and Input-Image Operations}
\label{app:image_web}
\paragraph{Asset Reuse and Compositing.}

To determine how often the editing workflows access existing image content, we audit the archived source code for all 100 original RISEBench instances in each of the three web-access conditions. The audit covers 298 available submissions: 98 offline, 100 optional-web and 100 required-search, including outputs without valid quality scores. We count submissions with explicit access to input-image pixels, crops of input-derived regions, and paste or compositing calls (Table~\ref{tab:image_reuse}). Input access includes raster editing, SVG embedding and image textures. Cropping excludes generated masks, generated layers and crops taken only from external images. The categories overlap. These source-level operations indicate what the code contains; they do not establish runtime execution or the fraction of input pixels retained in the final image.

Input-pixel access occurs in 78.6--84.0\% of available submissions across conditions, while explicit input-region cropping occurs in 21.0--22.4\%. Paste or compositing calls occur in 53.1--61.0\%, but these calls can combine newly drawn layers as well as existing image content. Thus access to the input image is common in the evaluated editing workflows, including workflows with web access. The counts do not establish that every composite reuses an original object or that reuse improves editing quality. Crop counts are conservative because the audit does not include array slicing \mbox{or texture-coordinate extraction.}

Cropping and compositing co-occur in 20, 21 and 20 submissions in the three conditions, respectively. Their presence in the same submission does not establish that the cropped region is the content being composited.

\paragraph{Web Retrieval.}

The small retrieval study makes retrieved images available for observation but excludes them from compositing. Across four RISE instances, retrieval increases reasoning from 3.50 to 3.75 and visual plausibility from 2.75 to 3.125, while appearance consistency decreases from 4.25 to 4.00. Across six Arena instances, faithfulness changes from 0.9054 to 0.8968, with a paired bootstrap interval of [$-0.0351$, $0.0151$]. These results describe changes in individual dimensions under the retrieval condition.

The larger retrieval study compares offline coding, optional web assets, and required search with image inspection on 100 RISEBench editing tasks and a separate Qwen-Image-Bench generation set.
Optional assets and required search change the RISE mean by $+2.075$ and $-0.325$ points; all four retrieval confidence intervals across the two task sets include zero (Table~\ref{tab:image_retrieval}).
Runtime access to optional external assets occurs in 19 Qwen generation instances and no RISE editing instances, while required inspection records 920 image views.
The input-image operations in Table~\ref{tab:image_reuse} concern the original source image rather than web pixels.
These are comparisons of complete workflows, including their planning and tool use, rather than isolated effects of retrieval.

\paragraph{Internet access and demonstrations.}

A separate GPT-6 Astra study crosses internet permission with zero or two demonstrations on ten original instances from each of PaintBench, GenEval~2, GenAI-Bench, GenExam, GRADE, RISEBench and GenPuzzle. It yields 274 final outputs from 280 runs. Permission rarely leads to retrieval: only six runs report network use, and one usage log is missing. The primary paired intervals include zero, so these comparisons do not establish equivalence between conditions. Interpretation is also limited by saturated adapted scores on several subsets, GRADE tool differences and two GenExam answer-leakage cases; the leaked cases are excluded from the corresponding paired analysis. The study therefore distinguishes permission to browse from actual use of references. The earlier ten-instance PaintBench study is an exploratory predecessor and is not pooled as \mbox{an independent additional sample.}

\subsection{Reference-Guided Style Transfer}
\label{app:image_style}

The StyleBench-derived collection pairs one reference from each of 73 archived categories with the custom prompts ``cat'' and ``a house with a tree beside.'' It retains 20 outputs from ten earlier categories and adds 126 assignments from 63 categories, of which 124 are submitted and two interrupted. Thus 144 completed outputs comprise 135 vector-only drawings and nine code-drawn raster images. Numbered archive variants remain separate categories; these are not 73 independent artistic traditions.

All assignments request GPT-6.1 Sol (high). The tool-using protocol permits rendered previews, author-selected backends, and iteration without a fixed iteration cap; exact backend identity and token usage remain unavailable. This is separate from the main no-tool API evaluation. The archive records completion, not systematic style scores or human acceptance. No matched no-reference or native-model condition is available. Different task compositions also prevent a controlled vector-versus-raster comparison.

\begin{figure*}[t]\centering
\begin{minipage}{.235\textwidth}\centering
\includegraphics[width=\linewidth,height=.16\textheight,keepaspectratio]{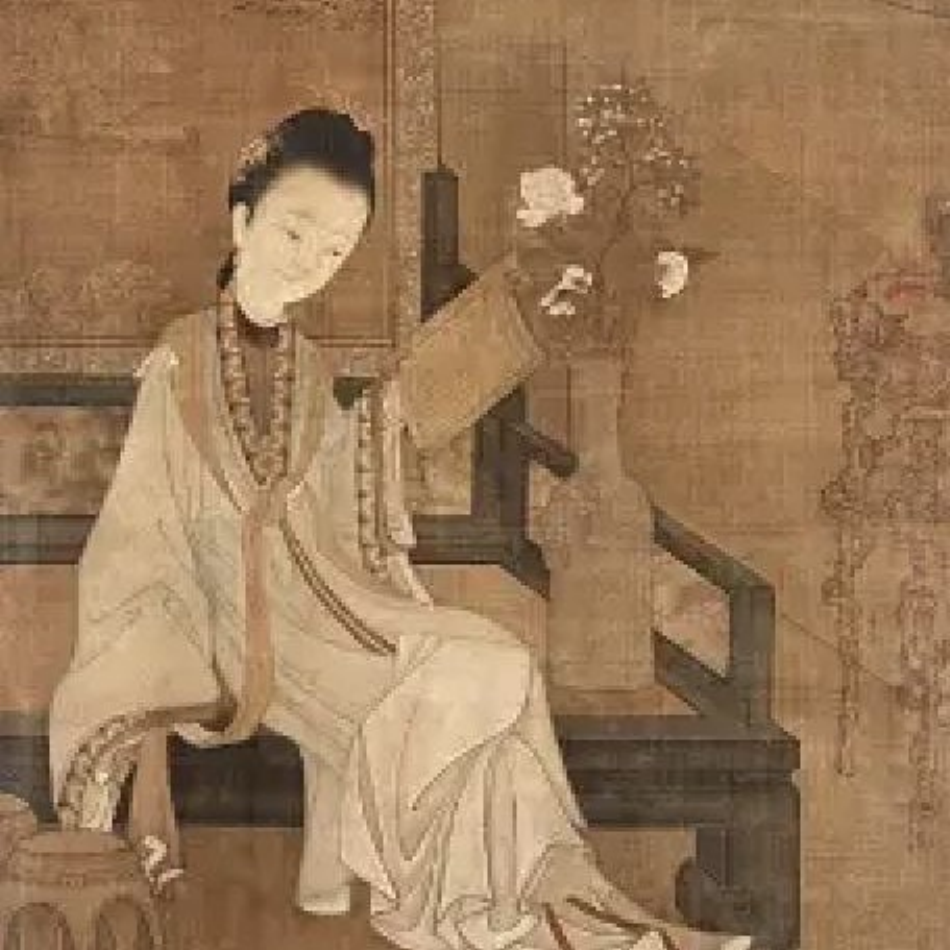}
\par\small Gongbi (W0010) reference
\end{minipage}\hfill
\begin{minipage}{.235\textwidth}\centering
\includegraphics[width=\linewidth,height=.16\textheight,keepaspectratio]{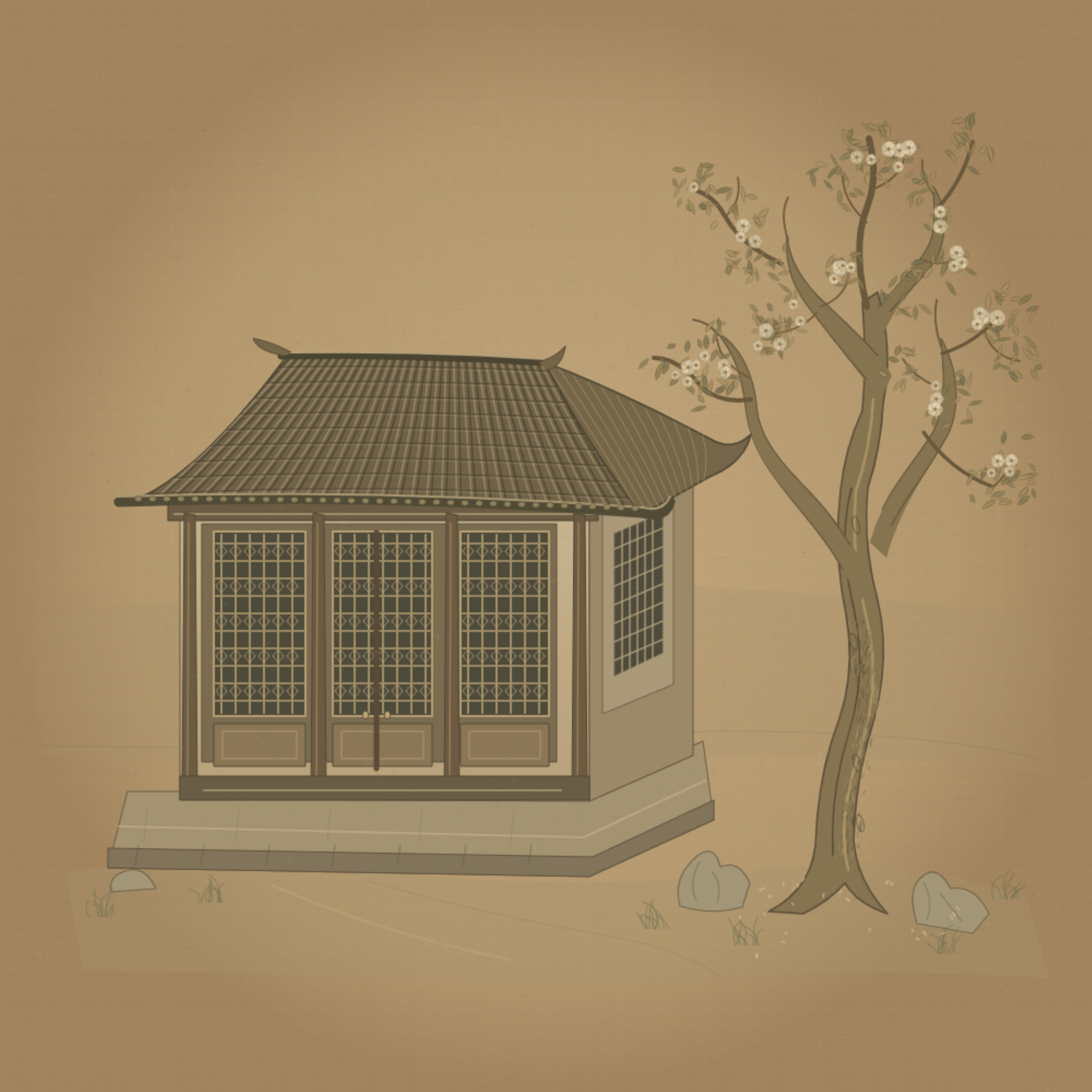}
\par\small House-and-tree output
\end{minipage}\hfill
\begin{minipage}{.235\textwidth}\centering
\includegraphics[width=\linewidth,height=.16\textheight,keepaspectratio]{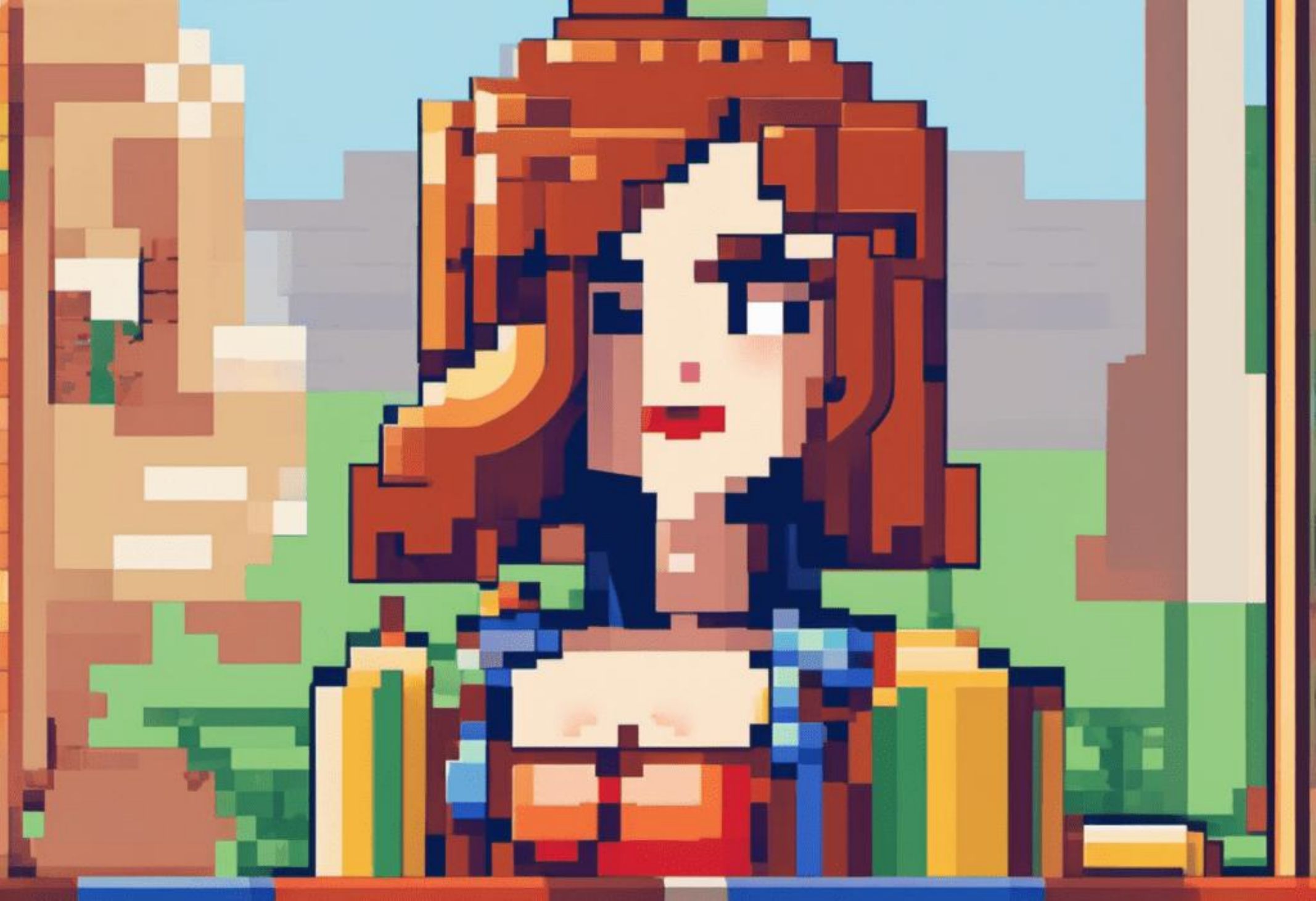}
\par\small Pixel art (K0094) reference
\end{minipage}\hfill
\begin{minipage}{.235\textwidth}\centering
\includegraphics[width=\linewidth,height=.16\textheight,keepaspectratio]{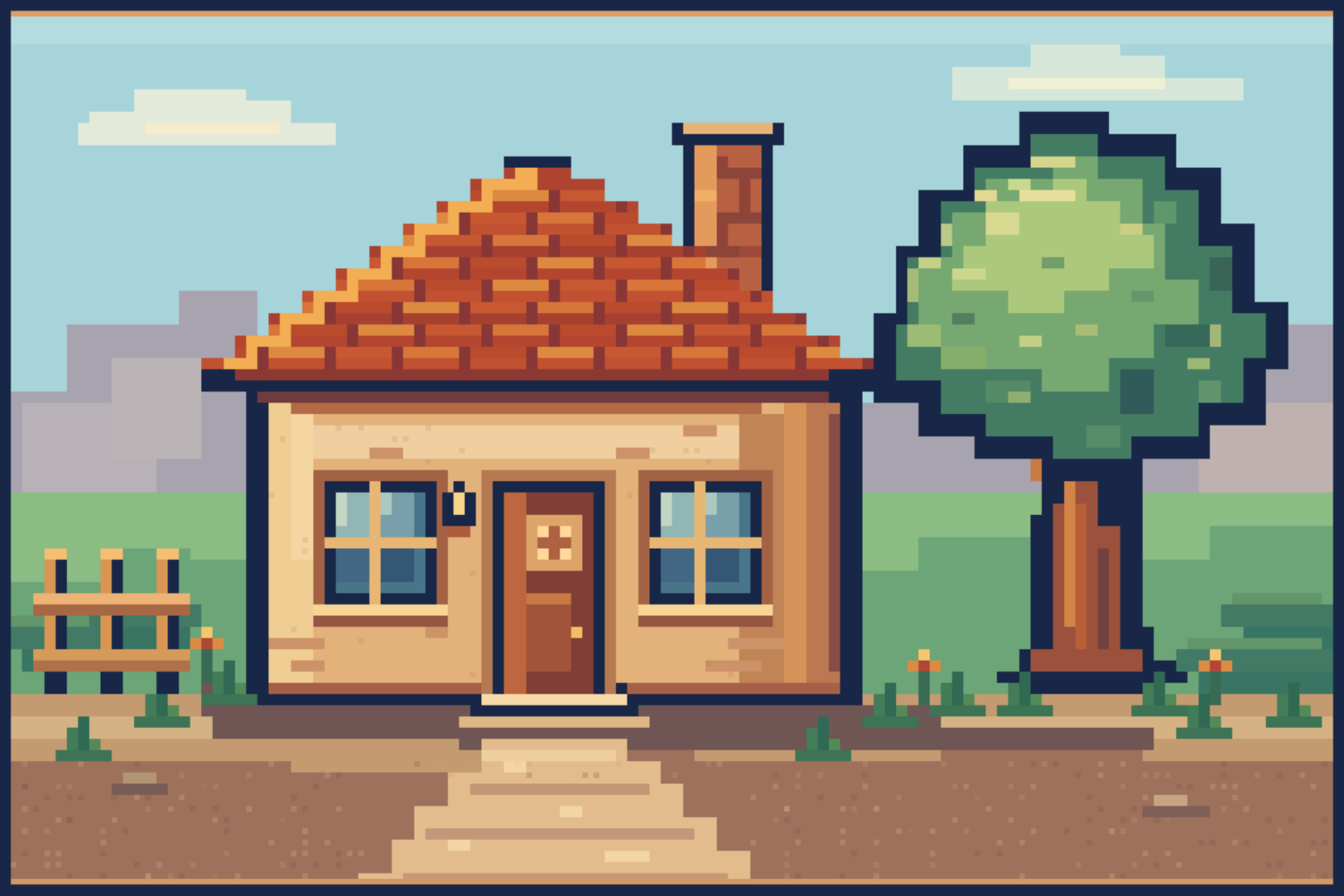}
\par\small House-and-tree output
\end{minipage}
\caption{Additional StyleBench references and outputs for the custom house-and-tree prompt.}
\label{fig:image_style_extra}
\end{figure*}

StyleBench's official collection includes 40 content images and 490 references across 73 styles~\cite{styleshot}; our two custom prompts do not reproduce that full protocol. Figures~\ref{fig:image_style} and~\ref{fig:image_style_extra} demonstrate code-based style expression beyond the reference subject. Collection-wide style quality, the causal benefit of reference access, and generalization across a broader subject set remain unmeasured.

\subsection{Qualitative Image Cases}
\label{app:image_cases}
These selected cases complement the aggregate results; they do not estimate failure prevalence.

\begin{figure}[!htb]
\centering
\begin{minipage}[b]{1.0\linewidth}\centering
\includegraphics[width=\linewidth]{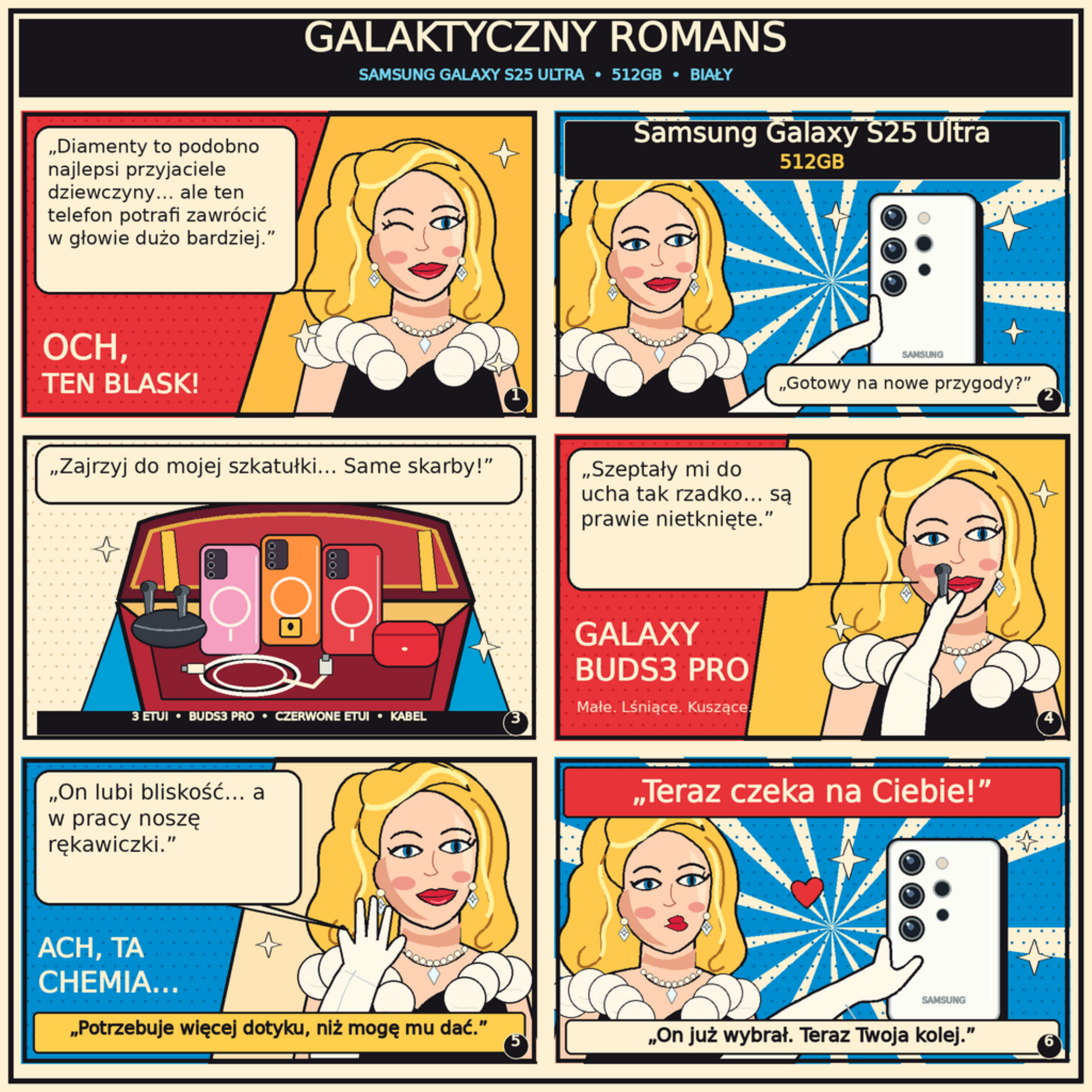}

\end{minipage}\hfill
\caption{Arena-T2I Hard advertisement; checklist faithfulness: 97.56/100.}
\label{fig:image_compliance}
\end{figure}

\paragraph{Checklist faithfulness and appearance.}
High checklist faithfulness can coexist with visible defects. The Arena-T2I Hard advertisement receives 97.56/100 despite poorly defined fingers, stiff poses, and text overlap (Figure~\ref{fig:image_compliance}). This separates checklist faithfulness from \mbox{anatomical and layout quality.}

\paragraph{Reference-guided watercolor.}
Code carries watercolor style to a different subject: the output preserves the reference palette, soft boundaries, and translucent layers while depicting a house and tree (Figure~\ref{fig:image_style}). This example comes from the separate tool-using StyleBench~\cite{styleshot} collection, which completes 144 of 146 instances across 73 categories with two custom content prompts per category. Collection-wide style assessment and matched reference-access controls remain absent (Appendix~\ref{app:image_style}).

\paragraph{Pose modification and anatomy.}
Recognizable pose edits can retain anatomical defects. In ImgEdit-Bench~\cite{imgedit} task 1042, the fifth-round output raises the requested arm but leaves malformed fingers and an unnatural shoulder connection (Figure~\ref{fig:image_geometry}). Instruction adherence and preservation each receive 4/5, while visual quality receives 2/5. The requested pose change succeeds while \mbox{anatomical accuracy remains poor.}

\begin{figure}[tbp]
\centering
\begin{minipage}[b]{.48\linewidth}\centering
\includegraphics[width=\linewidth]{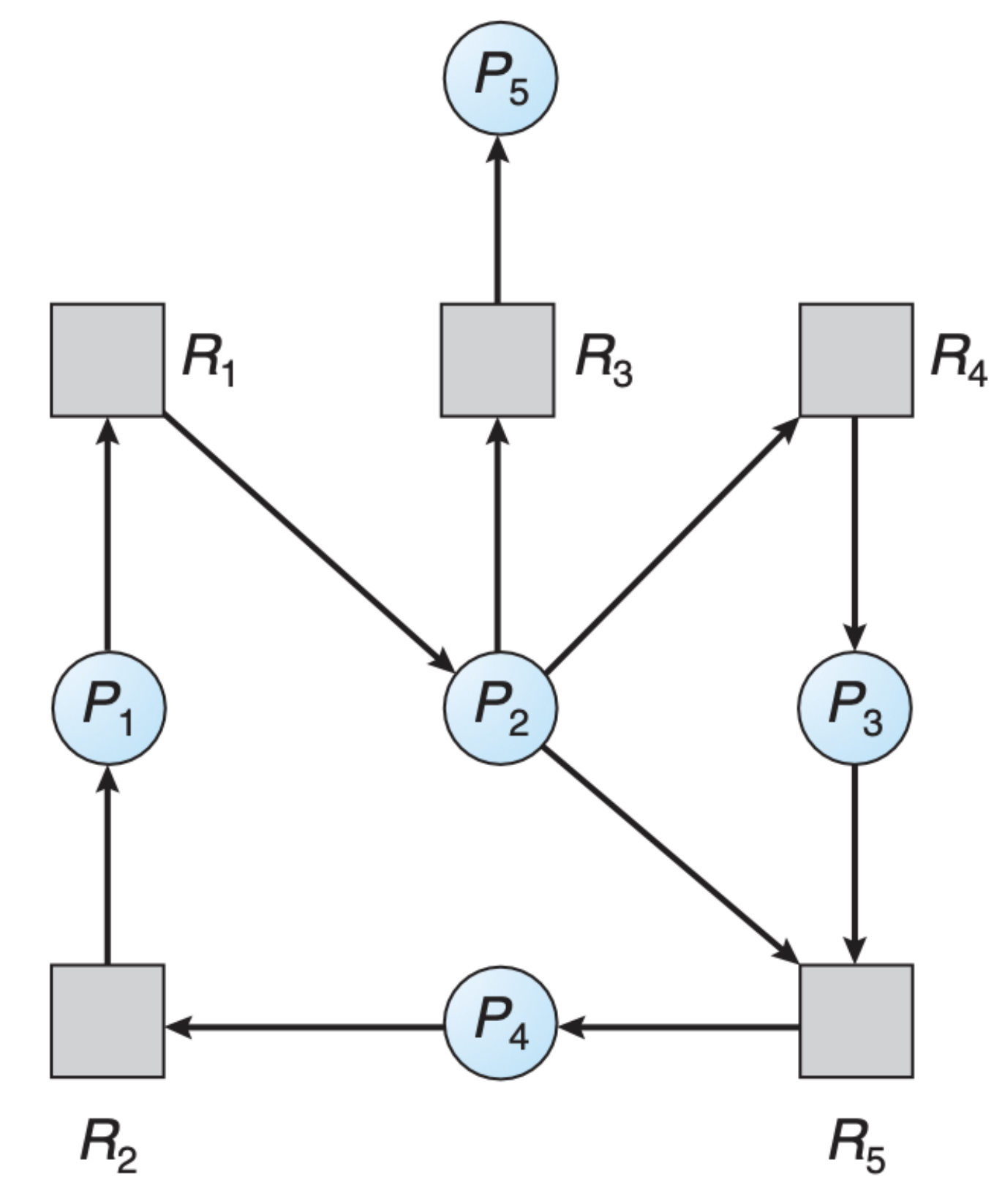}
\par\small Input
\end{minipage}\hfill
\begin{minipage}[b]{.48\linewidth}\centering
\includegraphics[width=\linewidth]{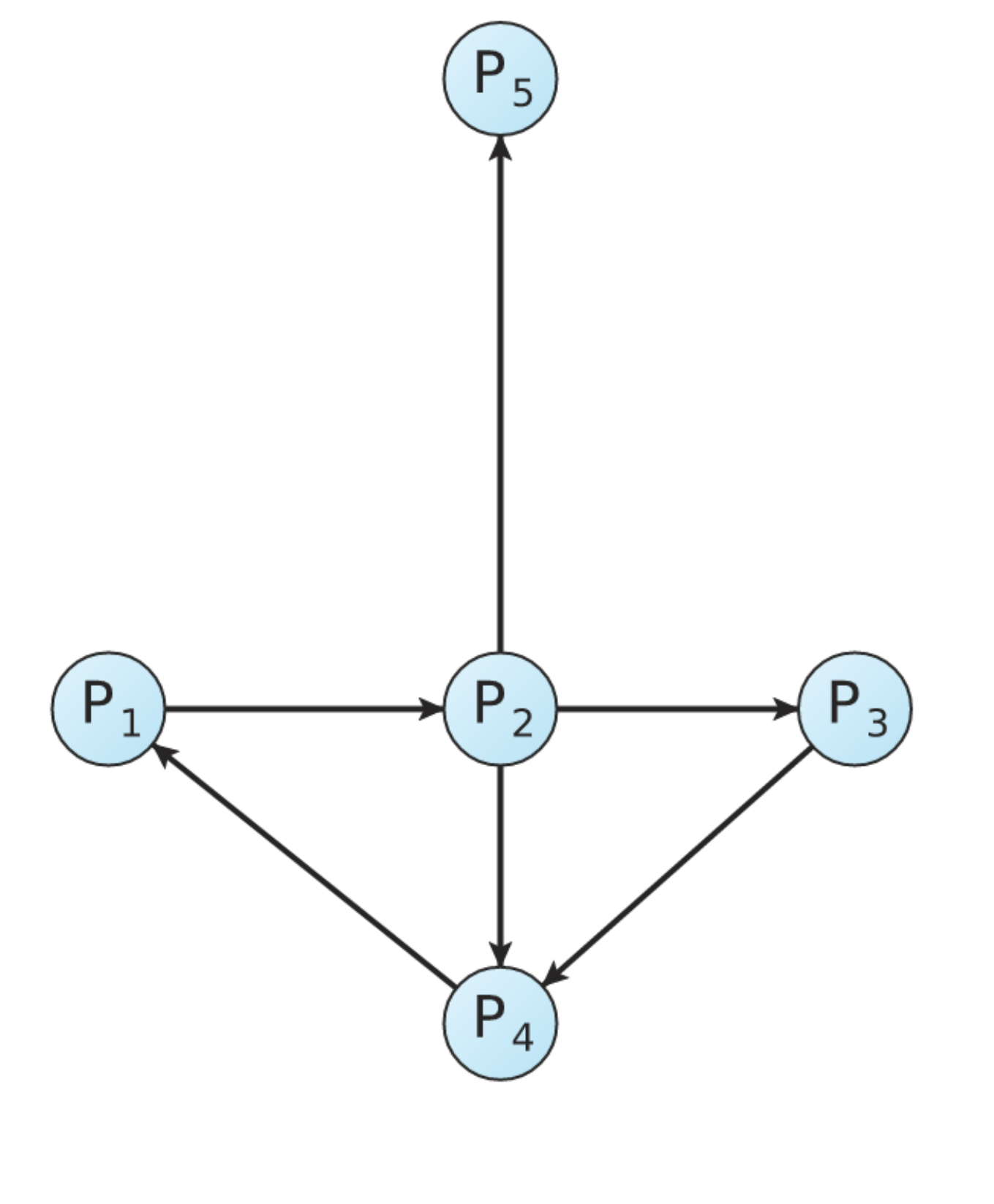}
\par\small Output
\end{minipage}\hfill
\caption{GRADE ComputerScience 23: resource-allocation to wait-for graph.}
\label{fig:image_rules}
\end{figure}

\paragraph{Graph transformation.}
The SVG program exactly implements the required graph transformation in GRADE ComputerScience 23. The task requires converting a resource-allocation graph into a wait-for graph: with one instance per resource, each request--assignment chain becomes a process-to-process edge. The SVG output constructs all six required edges and receives 100/100 for reasoning, readability, and strict accuracy (Figure~\ref{fig:image_rules}). This case complements the aggregate advantage on tasks governed by explicit rules.

\subsection{Complete Counting Comparison}
\begin{figure*}[t]
\centering
\includegraphics[width=\textwidth]{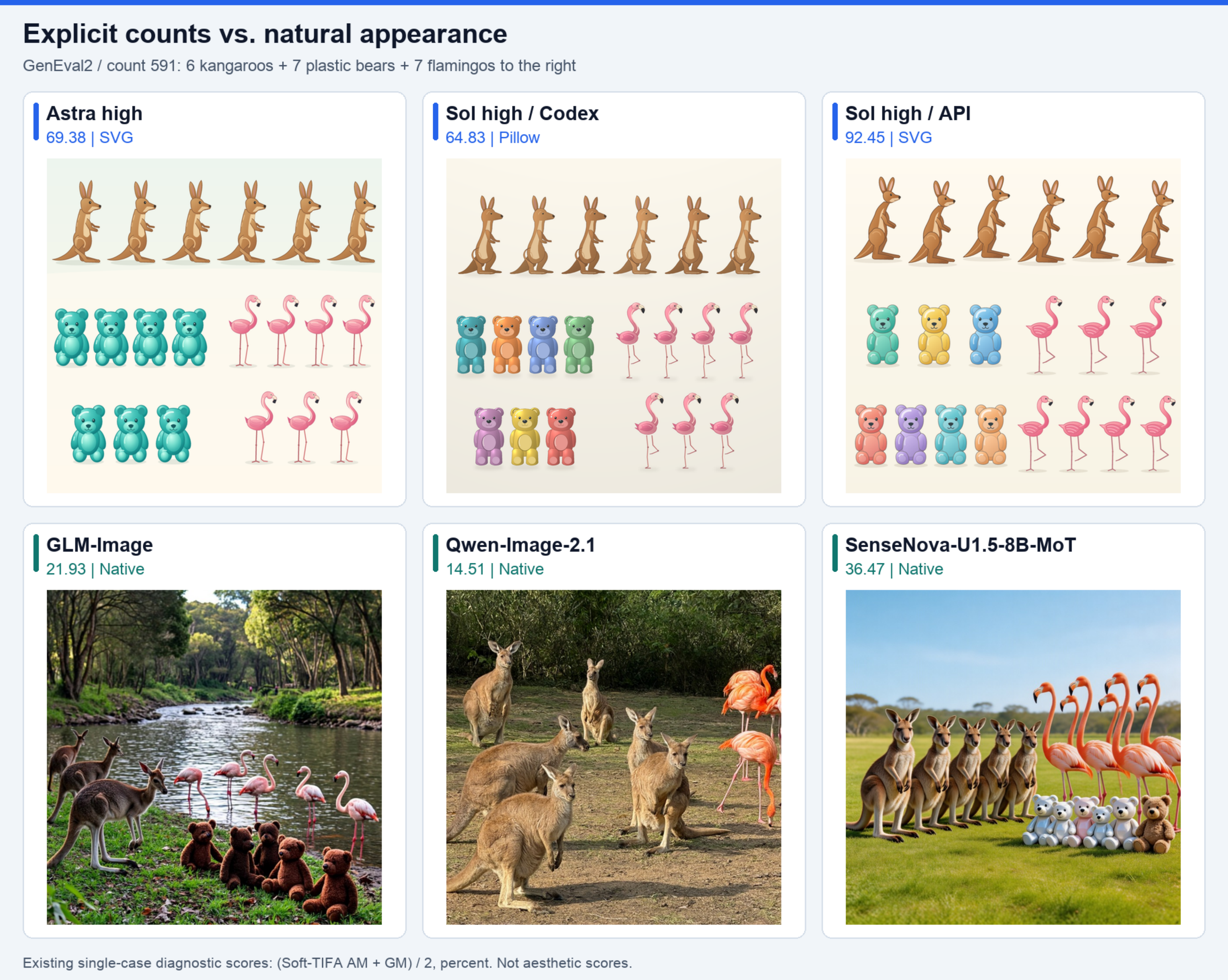}
\caption{Full counting comparison: six kangaroos, seven plastic bears, seven flamingos. Archived scores average single-instance AM/GM components (Figure~\ref{fig:counting}). Codex denotes the earlier first-valid-render cohort, not the current iterative harness; scores do not measure aesthetics.}
\label{fig:counting_full}
\end{figure*}

Figure~\ref{fig:counting_full} retains all six archived outputs from the counting case; the main text shows two of these panels at \mbox{a readable single-column size.}

\flushbottom
\renewcommand{\arraystretch}{1.10}
\section{Additional Video Ablation Studies}
\label{app:video_ablation}

This appendix develops the video ablations through detailed measurements and output sequences. It examines how the authoring framework, opportunities for revision, and access to external assets shape the resulting videos.

\subsection{Comparison of Frameworks}
\label{sec:rationale}

\paragraph{Video Editing.}
To examine performance across video editing frameworks, we compare Remotion, HyperFrames, and Blender across editing benchmarks (Table~\ref{tab:video-editing-frameworks}). Remotion and HyperFrames achieve broadly similar performance, while Blender achieves the highest AVE-Compass score (83.01). The relative strengths of these frameworks vary across the evaluated instances.

\begin{figure*}[!tbp]
\centering
\includegraphics[width=\textwidth]{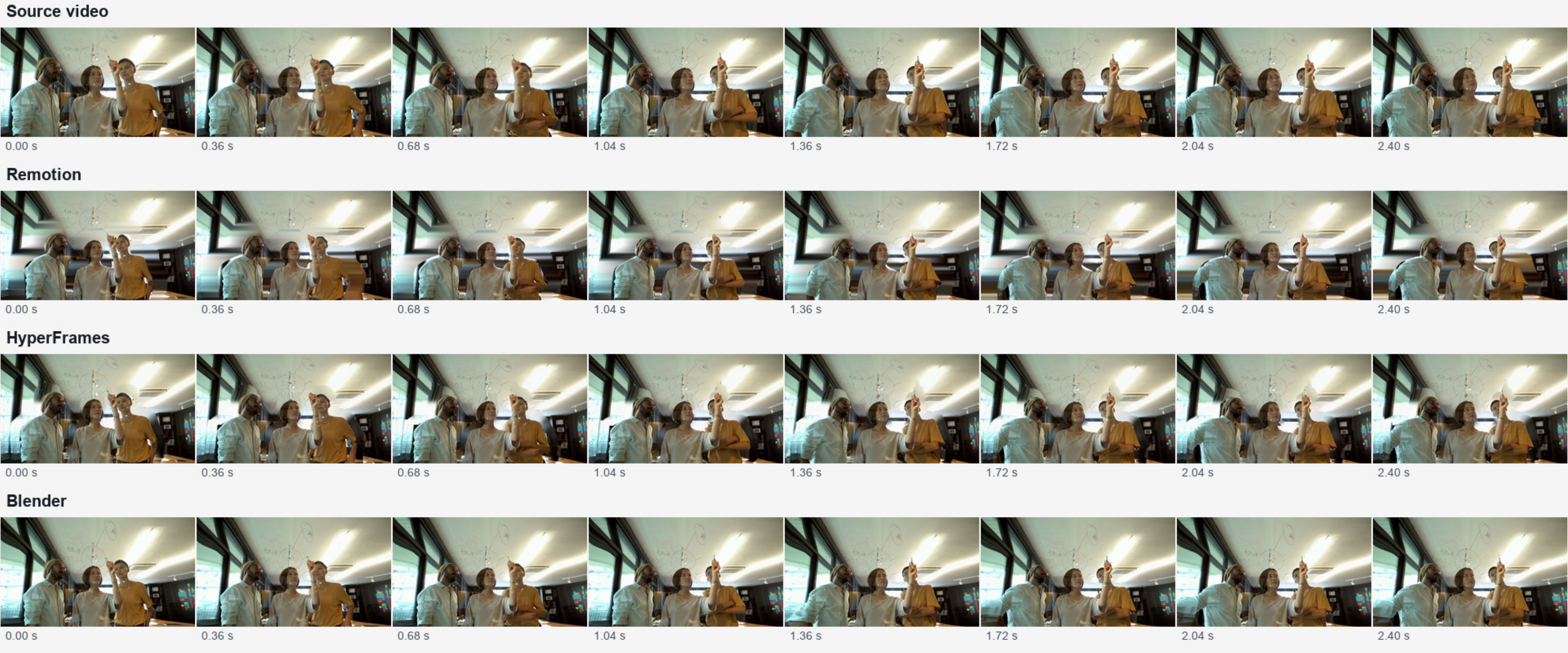}
\caption{Person scaling across video editing frameworks.}
\label{fig:framework-person-scaling}
\end{figure*}

\begin{figure*}[!tbp]
\centering
\includegraphics[width=\textwidth]{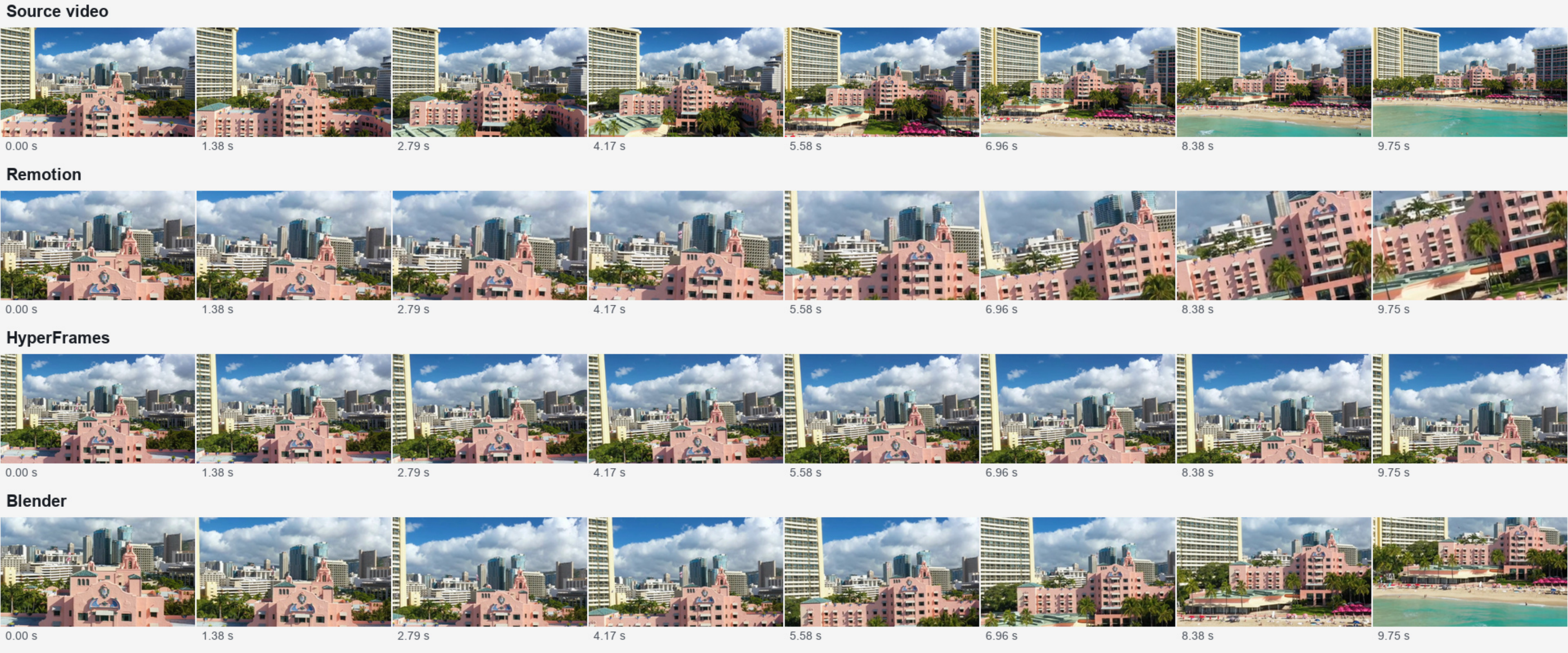}
\caption{Camera-path edits. HyperFrames retains the central building; Blender reveals more of the surrounding beach.}
\label{fig:framework-camera-path}
\end{figure*}

The rendered examples expose distinct construction strengths. In camera-path editing, HyperFrames preserves scene content across the sampled frames, keeping the central building visible throughout the sequence (Fig.~\ref{fig:framework-camera-path}), whereas Blender reveals more of the surrounding beach. In person scaling, Blender produces plausible subject proportions and preserves spatial relationships among the people (Fig.~\ref{fig:framework-person-scaling}). HyperFrames maintains scene framing in the camera-path example, while Blender provides spatial control in person scaling. These task-specific strengths do not establish a general framework ranking.\footnote{Host and authoring configurations also vary with the backend in this development study, so these examples do not isolate the effect \mbox{of the backend alone.}}

\begin{table*}[tbp]
\centering
\begin{minipage}[t]{.48\textwidth}
\vspace{0pt}
\centering
\caption{Performance comparison of video editing frameworks.
Bounded metrics are normalized to 0--100, while raw
metrics retain their original scales. Arrows indicate
the preferred direction.}
\label{tab:video-editing-frameworks}
\footnotesize
\setlength{\tabcolsep}{3pt}
\renewcommand{\arraystretch}{1.1}

\begin{tabular}{@{}p{.32\linewidth}ccc@{}}
\toprule
Metric & Remotion & HyperFrames & Blender \\
\midrule
\multicolumn{4}{@{}l}{\textit{ViTeX-Bench}} \\
Bounded mean $\uparrow$
& \textbf{87.48} & 85.12 & 83.07 \\
Bounded mean $\downarrow$
& \textbf{0.34} & 0.40 & \textbf{0.34} \\
MUSIQ$_{\mathrm{crop}}$ $\uparrow$
& 24.29 & \textbf{25.06} & 20.53 \\
MUSIQ$_{\mathrm{full}}$ $\uparrow$
& 63.48 & \textbf{63.56} & 63.50 \\
LPIPS$_{\mathrm{loc}}$ $\downarrow$
& 0.02 & \textbf{0.01} & \textbf{0.01} \\
\midrule
\multicolumn{4}{@{}l}{\textit{OmniEdit-Bench}} \\
Overall score $\uparrow$
& 46.64 & \textbf{50.52} & 43.00 \\
\midrule
\multicolumn{4}{@{}l}{\textit{AVE-Compass}} \\
Bounded mean $\uparrow$
& 67.74 & 68.40 & \textbf{83.01} \\
\bottomrule
\end{tabular}
\end{minipage}\hfill
\begin{minipage}[t]{.48\textwidth}
\vspace{0pt}
\centering
\caption{Video editing performance across iterations.
Numbers in parentheses indicate the number of evaluated
instances. Task-level comparisons include only instances scored
in both rounds.}
\label{tab:self-iteration-results}
\footnotesize
\setlength{\tabcolsep}{3pt}
\renewcommand{\arraystretch}{1.15}

\begin{tabular}{@{}p{.32\linewidth}ccc@{}}
\toprule
\multicolumn{4}{@{}l}{\textbf{Benchmark Performance}} \\
\midrule
Metric & Round 1 & Round 2 & Round 3 \\
\midrule
FiVE-Bench Accuracy
& 100.00 (1) & 100.00 (1) & 100.00 (1) \\
IVEBench Bounded Mean
& 81.38 (4) & 81.38 (4) & 83.90 (3) \\
IVEBench VTSS
& 0.04 (4) & 0.04 (4) & 0.03 (3) \\
OmniEdit-Bench Overall
& 47.55 (4) & 18.45 (4) & 20.60 (4) \\
\midrule
\multicolumn{4}{@{}l}{\textbf{Task-level Changes}} \\
\midrule
Comparison & Improved & Unchanged & Declined \\
\midrule
Round 2 vs. Round 1 & 2 & 2 & 4 \\
Round 3 vs. Round 1 & 2 & 1 & 5 \\
Round 3 vs. Round 2 & 4 & 1 & 3 \\
\bottomrule
\end{tabular}
\end{minipage}
\end{table*}

\begin{figure*}[!t]
\centering
\includegraphics[width=\textwidth]{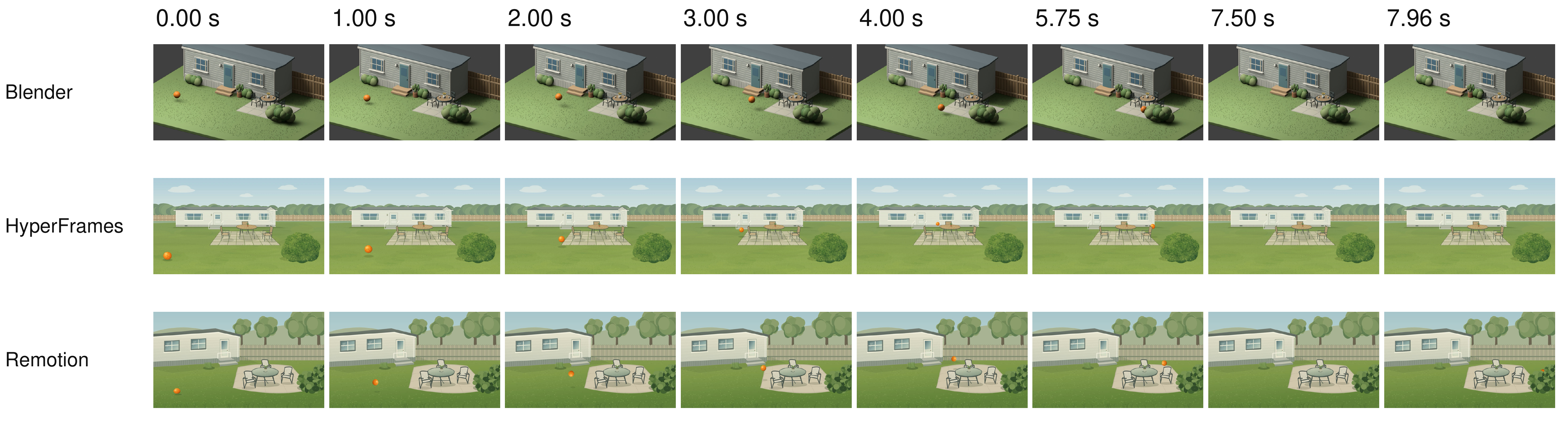}
\caption{Backyard navigation. Rows: Blender, HyperFrames, Remotion. Columns: eight matched times, left to right. All panels show complete frames.}
\label{fig:framework-yard}
\par\medskip
\centering
\includegraphics[width=\textwidth]{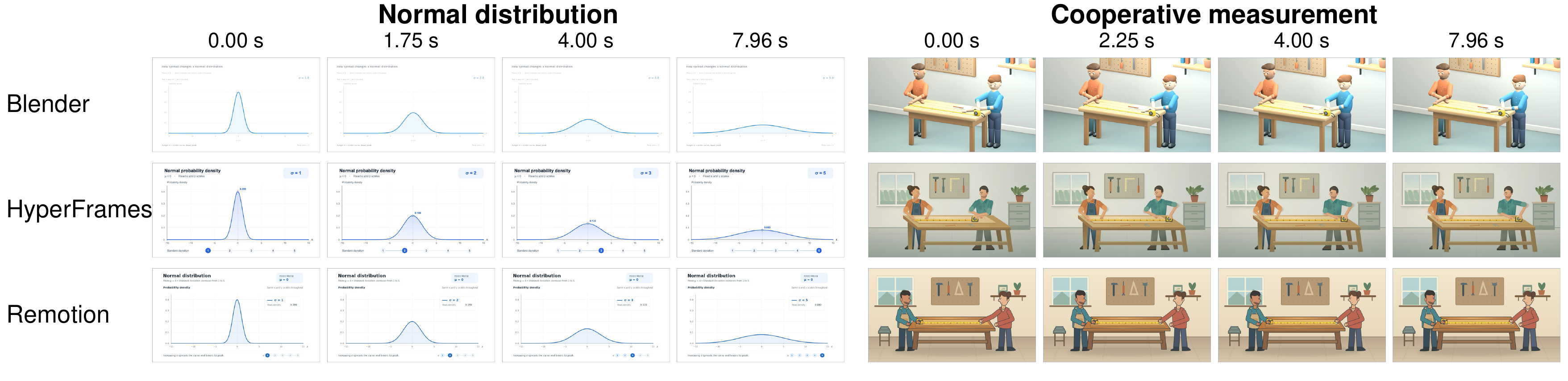}
\caption{Normal-distribution animation (left) and cooperative measurement (right). Rows: Blender, HyperFrames, Remotion. Four complete frames per task at matched times.}
\label{fig:t2v_framework_other}
\end{figure*}

\paragraph{Text-to-Video Generation.}
\label{app:t2v_framework}
We compare one implementation from each framework on three instances: backyard navigation, normal-distribution animation, and cooperative measurement. All videos are 8 s long at $1280\times720$ \mbox{and 24 fps.}

In the normal-distribution task, all three implementations preserve the mean and axis scales as the standard deviation increases from 1 to 5, with differences in formula, label, and indicator placement. In cooperative measurement, Remotion extends the tape during the first three seconds, while Blender and HyperFrames keep it largely extended (Figure~\ref{fig:t2v_framework_other}).

Blender depicts more pronounced depth in the backyard and measurement scenes. The house, furniture, and bushes have stronger depth cues and cast shadows, while the participants and workbench have clearer volume and shading (Figures~\ref{fig:framework-yard} and~\ref{fig:t2v_framework_other}).

HyperFrames makes the backyard route explicit: the ball detours around the furniture and disappears behind the bush. Remotion also depicts a clear detour, although a small orange fragment reappears in the final six frames (Figure~\ref{fig:framework-yard}).

\begin{figure*}[!tbp]
\centering
\includegraphics[width=\textwidth]{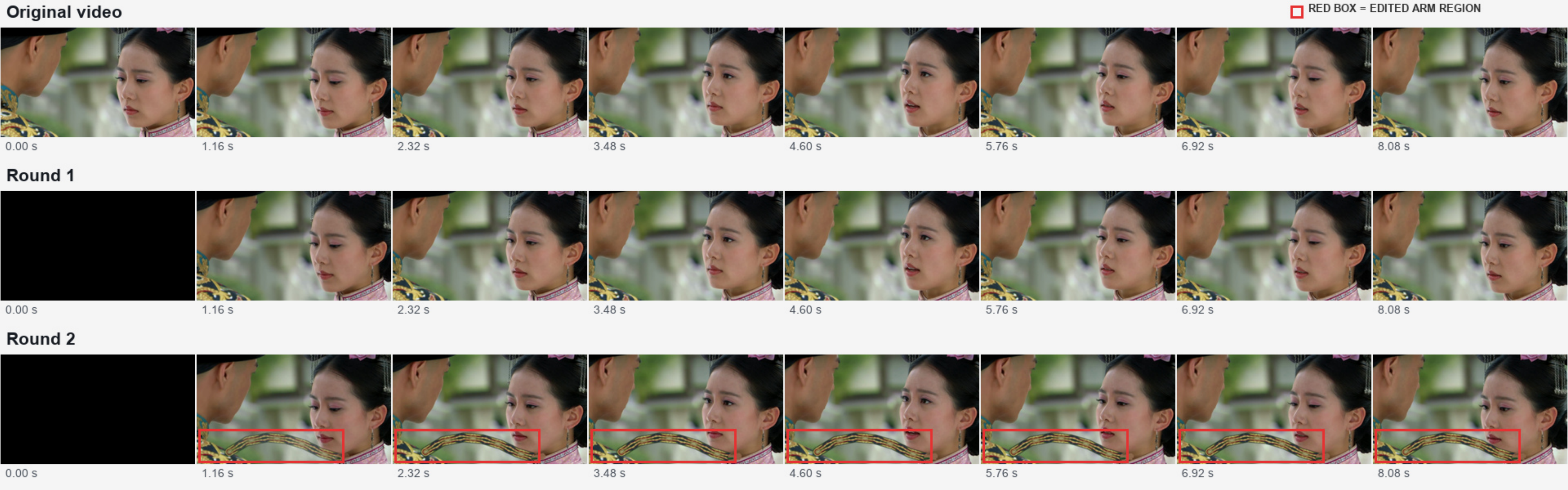}
\caption{Transition refinement. Round 1 supplies fade-in; Round 2 adds overlays instead of arm contact. Red boxes mark artifacts.}
\label{fig:self-iteration-transition}
\end{figure*}

\subsection{Iterative Refinement and Visual Feedback}
\paragraph{Video Editing: Multi-Round Self-Refinement.}
Table~\ref{tab:self-iteration-results} retains the round-wise scores. Of the eight instances scored in both the first and third rounds, two improve, one ties, and five degrade. Figure~\ref{fig:self-iteration-transition} documents a failed revision: added overlays leave the intended arm contact unresolved.

\paragraph{Text-to-Video Generation: External Visual Feedback.}
\label{app:t2v_feedback}

To examine whether external visual feedback can repair layout defects, we study a single revision of three implementations: two HyperFrames UI animations, one with a specified framework and one with automatic framework selection, and a Manim Fourier animation. A separate agent identifies visible defects in the rendered outputs, and the author revises the code once. Frame inspection and source checks assess ten task requirements for each UI implementation and eight for Fourier. The revisions resolve text occlusion and overlap while preserving the requested animation. Table~\ref{tab:t2v-refinement} reports fully satisfied requirements; all previously satisfied requirements remain satisfied. Table~\ref{tab:t2v_revision_checks} lists the per-requirement decisions before and after the revision.

\begin{table}[tbp]
\centering
\small
\setlength{\tabcolsep}{4pt}
\caption{Fully satisfied task requirements before and after one revision with external visual feedback. Both \mbox{UI implementations use HyperFrames.}}
\label{tab:t2v-refinement}
\begin{tabular}{@{}lcc@{}}
\toprule
Implementation & Initial & Revised \\
\midrule
UI: specified framework & 7/10 & 10/10 \\
UI: automatic selection & 7/10 & 10/10 \\
Fourier (Manim) & 7/8 & 8/8 \\
\bottomrule
\end{tabular}
\end{table}

\begin{figure}[tbp]
\centering
\includegraphics[width=\columnwidth]{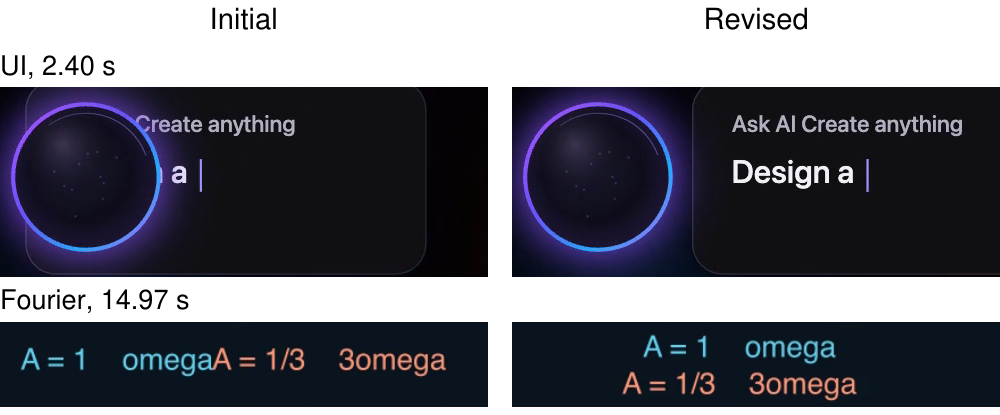}
\caption{Layout repair after one revision with visual feedback. Top: HyperFrames UI (2.40 s); bottom: Manim Fourier (14.97 s). Left/right: initial/revised, with identical crops.}
\label{fig:feedback-repairs}
\end{figure}

In the UI task, the orb obscures the label and typed text at 2.40 s. The revision positions the input bar relative to the orb and anchors the text and caret to the bar, keeping these elements separated during motion. Both UI implementations restore label visibility, typed-text visibility, and overall readability while preserving the typing schedule and final state (Figure~\ref{fig:feedback-repairs}).\footnote{The supplementary configuration record specifies a 22-pixel gap between the orb and input bar. The source analysis and repaired outputs belong to this same UI study.}

The Fourier task examines a similar layout correction in a mathematical animation. The initial amplitude and angular-speed legends overlap; placing them on separate rows restores readability. The vector-length ratio of $1:1/3$, angular-speed ratio of $1:3$, waveform, \mbox{and timing remain intact.}

\begin{table*}[tbp]
\centering
\small
\setlength{\tabcolsep}{3pt}
\caption{Revision checks. B/R: before/after. P: passed; Part: partial; F: failed. Both UI implementations share the listed decisions.}
\label{tab:t2v_revision_checks}
\begin{tabular}{@{}lp{.75\textwidth}cc@{}}
\toprule
Task & Requirement & B & R \\
\midrule
UI & Fixed camera; only authored elements move & P & P \\
UI & Four-point star becomes a glowing orb during 0--1 s & P & P \\
UI & Orb moves left during 1--4 s & P & P \\
UI & Rounded input bar expands during 1--4 s & P & P \\
UI & Visible, readable ``Ask AI Create anything'' label & Part & P \\
UI & Progressive typing of ``Design a website for SpaceX starship'' by 4 s & Part & P \\
UI & Caret follows the text within the input bar & P & P \\
UI & ``Generating...'' appears during 4--7.5 s & P & P \\
UI & Complete typed sentence and final state persist to the ending & P & P \\
UI & Required text is uncropped, separated and readable & F & P \\
Fourier & Two head-to-tail vectors and auxiliary circles on the left & P & P \\
Fourier & Vector-length ratio $1:1/3$ & P & P \\
Fourier & Angular-speed ratio $1:3$ & P & P \\
Fourier & Readable formula $y(\theta)=\sin\theta+\frac13\sin(3\theta)$ & P & P \\
Fourier & Waveform equals the sum; guide follows the endpoint height & P & P \\
Fourier & Three cycles during 3--12 s with a persistent trace & P & P \\
Fourier & Full waveform and explanation remain static during 12--15 s & P & P \\
Fourier & Separated, readable labels; no exact-square-wave claim & F & P \\
\bottomrule
\end{tabular}
\end{table*}

\subsection{Web Access}
\paragraph{Video Editing.}\mbox{}\par
\begingroup
\setlength{\intextsep}{4pt}
\begin{figure*}[!tbp]
\centering
\includegraphics[width=\textwidth]{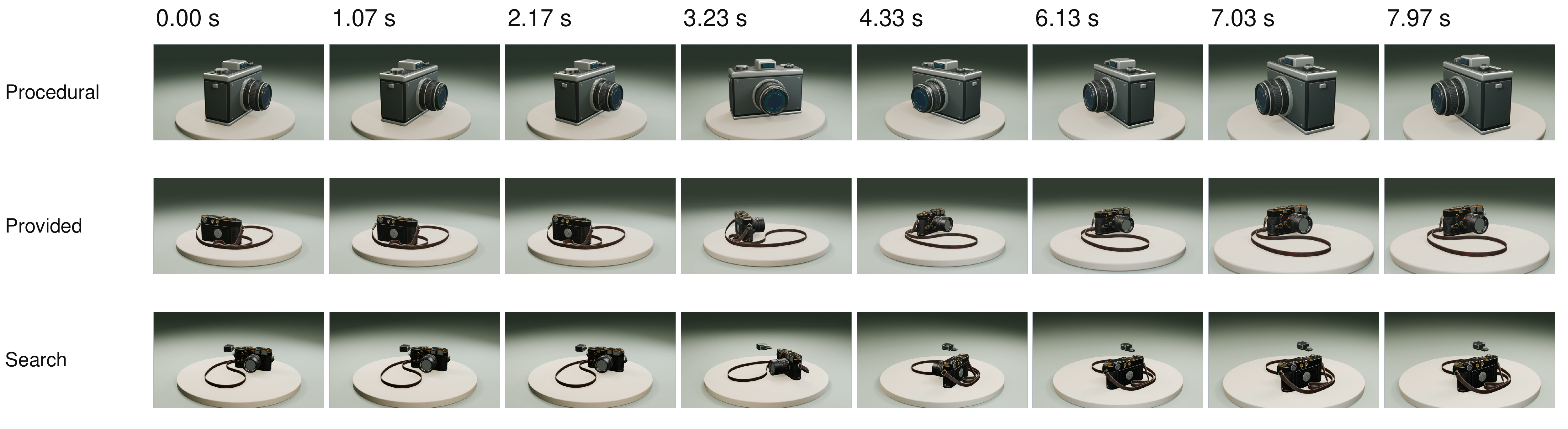}
\caption{Camera generation. Rows: procedural construction, provided assets, restricted search. Columns: eight matched times; all panels show complete frames.}
\label{fig:asset-integration}
\end{figure*}

\begin{table*}[tbp]
\centering
\begin{minipage}[t]{.48\textwidth}
\vspace{0pt}
\centering
\caption{Video editing performance with and without network
access on 10 selected task pairs. Bounded metrics are
scaled to 0--100, while other metrics retain their
original scales. Official overall scores are preserved.
$\Delta$ denotes online minus offline.}
\label{tab:network-access-results}
\small
\setlength{\tabcolsep}{3pt}
\renewcommand{\arraystretch}{0.9}

\begin{tabular}{@{}p{.31\linewidth}rrr@{}}
\toprule
\multicolumn{4}{@{}l}{\textbf{Benchmark Performance}} \\
\midrule
Metric & Offline & Online & $\Delta$ \\
\midrule
\multicolumn{4}{@{}l}{\textit{BeyondMasks}} \\
Bounded mean $\uparrow$
& 50.00 & 50.00 & 0.00 \\

\addlinespace[1pt]
\multicolumn{4}{@{}l}{\textit{FiVE-Bench}} \\
Bounded mean $\uparrow$
& 56.59 & 79.26 & +22.67 \\
Bounded mean $\downarrow$
& 0.12 & 0.27 & +0.15 \\
Unedited PSNR $\uparrow$
& 32.16 & 28.38 & -3.78 \\
Unedited LPIPS $\downarrow$
& 0.02 & 0.06 & +0.04 \\
Source NIQE $\downarrow$
& 4.83 & 4.83 & 0.00 \\
Target NIQE $\downarrow$
& 5.11 & 5.65 & +0.54 \\

\addlinespace[1pt]
\multicolumn{4}{@{}l}{\textit{IVEBench}} \\
Bounded mean $\uparrow$
& 83.58 & 84.19 & +0.61 \\
VTSS $\uparrow$
& -0.03 & -0.01 & +0.02 \\

\addlinespace[1pt]
\multicolumn{4}{@{}l}{\textit{OmniEdit-Bench}} \\
Overall score $\uparrow$
& 52.80 & 57.70 & +4.90 \\

\addlinespace[1pt]
\multicolumn{4}{@{}l}{\textit{OpenVE-Bench}} \\
Overall score $\uparrow$
& 62.50 & 79.13 & +16.63 \\

\midrule
\multicolumn{4}{@{}l}{\textbf{Primary-score Outcomes}} \\
\midrule
Comparison & Improved & Unchanged & Declined \\
\midrule
Retained task pairs & 4 & 6 & 0 \\
\bottomrule
\end{tabular}
\end{minipage}\hfill
\begin{minipage}[t]{.48\textwidth}
\vspace{0pt}
\centering
\small
\renewcommand{\arraystretch}{0.92}
\setlength{\tabcolsep}{3pt}
\caption{Task-level evaluation with and without web access. Metrics retain their native scales.}
\label{tab:t2v_web_full}
\begin{tabular}{@{}lrr@{}}
\toprule
Metric & Offline & Online \\
\midrule
\multicolumn{3}{@{}l}{\textit{Advertisement}} \\
OCR completeness & 97 & 95 \\
OCR legibility & 97 & 95 \\
OCR mean & 97 & 95 \\
Text match & 100 & 98 \\
Text spatial stability & 98 & 94 \\
Text temporal stability & 97 & 95 \\
Q\_Align & 0.860352 & 0.859863 \\
Narrative alignment & 100 & 100 \\
Shot alignment & 100 & 100 \\
Visual-attribute alignment & 100 & 100 \\
\addlinespace[3pt]
\multicolumn{3}{@{}l}{\textit{Brand card}} \\
OCR completeness & 97 & 100 \\
OCR legibility & 96 & 99 \\
OCR mean & 96 & 99 \\
Text match & 95 & 100 \\
Text spatial stability & 98 & 98 \\
Text temporal stability & 98 & 100 \\
Q\_Align & 0.785156 & 0.842773 \\
Narrative alignment & 100 & 100 \\
Shot alignment & 100 & 100 \\
Visual-attribute alignment & 95 & 100 \\
\addlinespace[3pt]
\multicolumn{3}{@{}l}{\textit{Ink landscape}} \\
CLIP temporal & 0.999501 & 0.996135 \\
CLIP text & 31.0159 & 29.5299 \\
\addlinespace[3pt]
\multicolumn{3}{@{}l}{\textit{Pixel animation}} \\
Appearance style & 0.300693 & 0.29581 \\
\addlinespace[3pt]
\multicolumn{3}{@{}l}{\textit{Linear transform}} \\
Accuracy/depth & 17 & 15.5 \\
Attractiveness & 18 & 18 \\
Element layout & 18.5 & 18.5 \\
Logic flow & 16 & 16 \\
Visual consistency & 19 & 19 \\
\bottomrule
\end{tabular}
\end{minipage}
\end{table*}
\endgroup

\paragraph{Text-to-Video Generation.}
\label{app:t2v_web}
\begin{table}[t]
\centering
\footnotesize
\setlength{\tabcolsep}{3pt}
\caption{Effect of web access on five generation instances. Metrics retain their native scales; higher is better.}
\label{tab:t2v_web_summary}
\begin{tabular}{@{}llrr@{}}
\toprule
Task & Metric & Offline & Online \\
\midrule
Brand card & OCR & 96 & 99 \\
 & Q\_Align & 0.7852 & 0.8428 \\
Advertisement & OCR & 97 & 95 \\
 & Q\_Align & 0.8604 & 0.8599 \\
Pixel animation & Appearance style & 0.3007 & 0.2958 \\
Ink landscape & CLIP-text & 31.0159 & 29.5299 \\
Linear transform & Accuracy/depth & 17.0 & 15.5 \\
\bottomrule
\end{tabular}
\end{table}
We compare online and offline procedural generation on brand cards, advertisements, pixel animation, ink landscapes, and linear transforms (Table~\ref{tab:t2v_web_full}). For brand cards, the mean OCR score increases from 96 to 99 and Q\_Align from 0.7852 to 0.8428. Advertisement Q\_Align is similar in the two conditions, at 0.8604 and 0.8599, and narrative and shot alignment remain at 100 for both text-based tasks. The linear-transform layout, logic-flow, and visual-consistency scores remain at 18.5, 16, and 19. These comparisons describe the retained task pairs.\footnote{The supplementary F/N record identifies matching author-source labels and procedural content in both conditions. It excludes the helmet task (no scored pair), physical task (no offline score), and sorting pair (different author sources).}

\begingroup
\setlength{\intextsep}{4pt}

\endgroup

\begin{figure*}[!tbp]
\centering
\includegraphics[width=\linewidth]{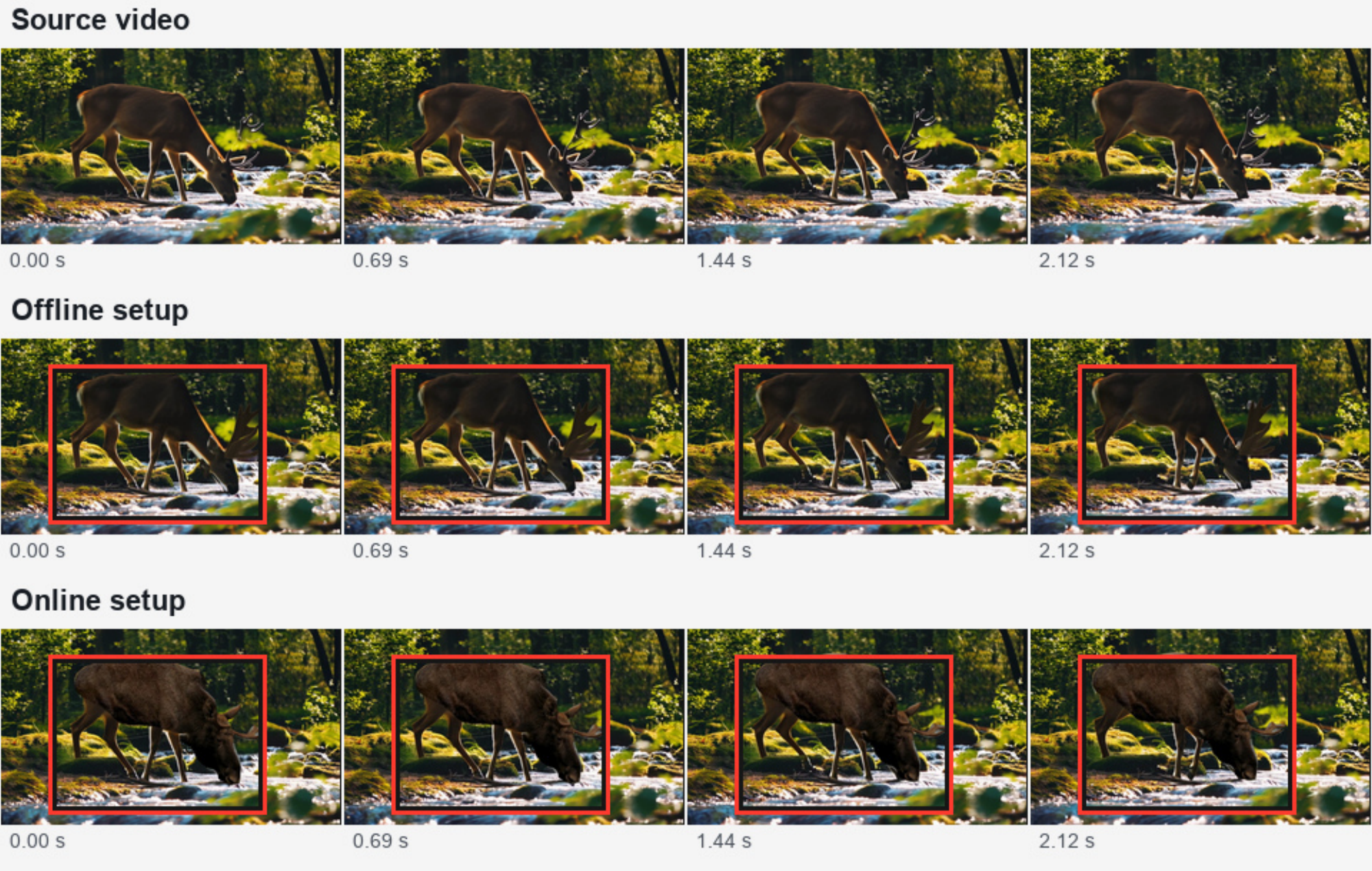}
\caption{Deer-to-moose editing with and without network access. Red boxes mark the animal; the online output more closely resembles a moose.}
\label{fig:network-access-moose}
\end{figure*}

\label{app:t2v_assets}
To distinguish network availability from actual asset use, we inspect five instances with six videos per task under each network condition. Retrieved images appear in 23.3\% of online outputs (7/30), concentrated in the Alhambra static-shot task (6/6) and watch zoom (1/6) (Table~\ref{tab:t2v_adoption_tasks}). The Galton-board, Poisson-distribution, and clockwise-orbit \mbox{tasks use procedural content.}\footnote{The supplementary configuration record identifies the authors as GPT-6 Astra and GPT-6.1 Sol, and the framework conditions as automatic (A), Blender (B), and Remotion (R). Recorded automatic runs use Blender or Python/Pillow/FFmpeg. These records cover the same 60 videos.}

\begin{table*}[tbp]
\centering
\begin{minipage}[t]{.48\textwidth}
\vspace{0pt}
\centering
\small
\setlength{\tabcolsep}{3pt}
\caption{Actual retrieved-asset use in the five-instance study. Each network condition has six completed runs per task: two authors times three framework conditions.}
\label{tab:t2v_adoption_tasks}
\begin{tabular}{lcc}
\toprule
Task & Offline & Online assets \\
\midrule
Galton board & 0/6 & 0/6 \\
Poisson distribution & 0/6 & 0/6 \\
Watch zoom & 0/6 & 1/6 \\
Alhambra static shot & 0/6 & 6/6 \\
Clockwise orbit & 0/6 & 0/6 \\
\bottomrule
\end{tabular}
\end{minipage}\hfill
\begin{minipage}[t]{.48\textwidth}
\vspace{0pt}
\centering
\small
\setlength{\tabcolsep}{2.3pt}
\caption{Product completion and geometry imports. Proc., Prov. and Search report completed videos with procedural construction, provided assets and restricted search, respectively. P-Imp. and S-Imp. report geometry imports with provided assets and restricted search. Each denominator is three planned runs.}
\label{tab:t2v_assets}
\begin{tabular}{@{}lccccc@{}}
\toprule
Task & Proc. & Prov. & Search & P-Imp. & S-Imp. \\
\midrule
Camera & 3/3 & 3/3 & 3/3 & 3/3 & 2/3 \\
Chair & 3/3 & 3/3 & 3/3 & 3/3 & 3/3 \\
Electric kettle & 3/3 & 3/3 & 1/3 & 3/3 & 1/3 \\
\bottomrule
\end{tabular}
\end{minipage}
\end{table*}

\begin{figure}[tbp]
\centering
\includegraphics[width=\columnwidth]{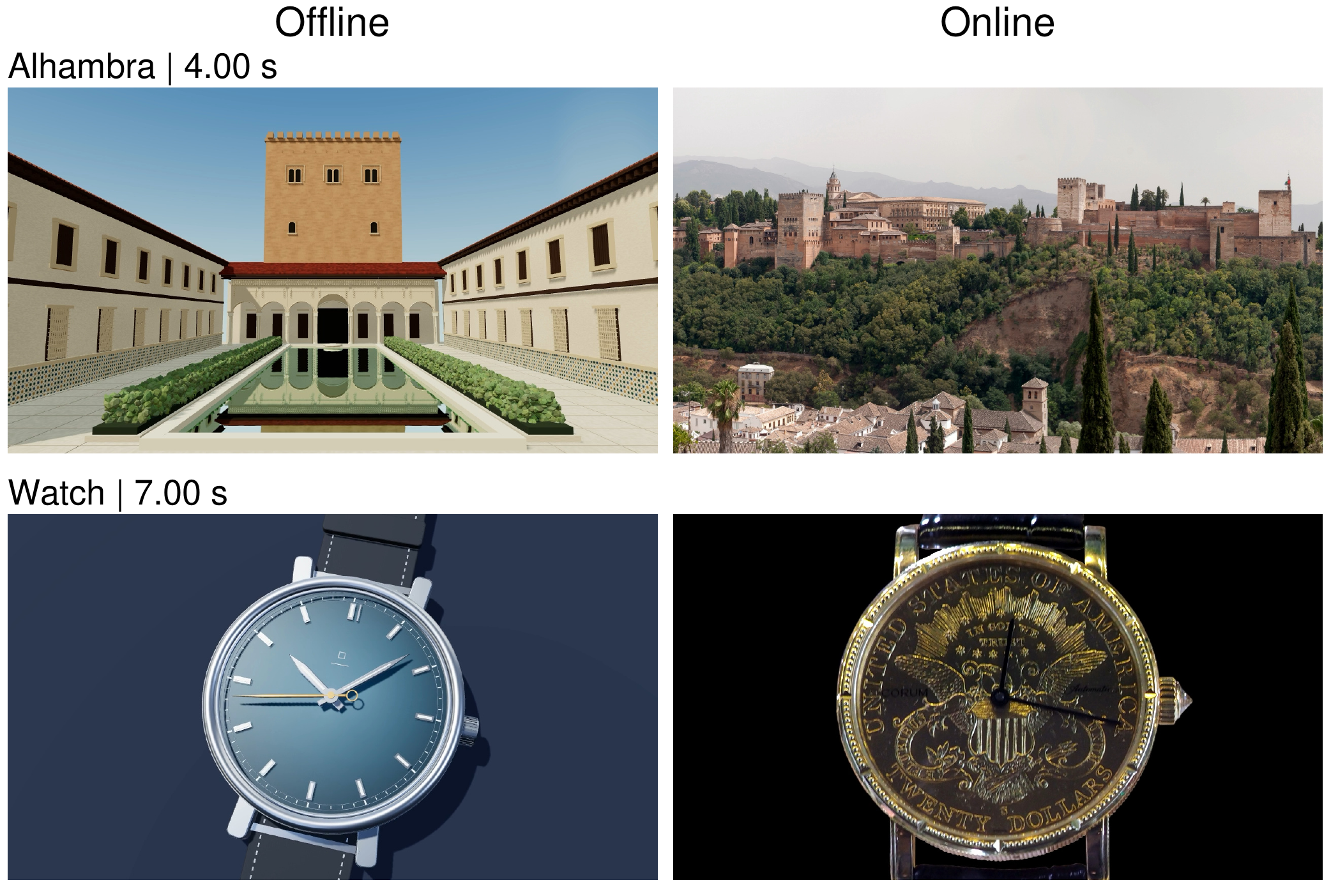}
\caption{Retrieved-image use. Left/right: offline/online. Top: Alhambra (4 s); bottom: watch (7 s). Online outputs use photographs; each panel shows a complete frame.}
\label{fig:t2v_web_assets}
\end{figure}

Figure~\ref{fig:t2v_web_assets} illustrates the appearance details supplied by retrieved images. In the Alhambra task, the offline output constructs a courtyard procedurally, while the online output displays an architectural photograph with detailed surfaces and surrounding vegetation. In the watch task, the online implementation enlarges a photograph of an ornate dial. The photograph supplies the surface detail, and the animation controls its scale over time.

We further compare procedural construction, provided 3D assets, and restricted search on camera, high-backed chair, and metal electric kettle tasks, with three runs per condition. All nine outputs using provided assets import geometry; restricted search imports geometry in six of its seven completed outputs (Table~\ref{tab:t2v_assets}). The camera example shows the supplied model's leather texture, worn edges, and strap. In the version using search, the imported body is detailed, but added controls remain above it (Figure~\ref{fig:asset-integration}). Imported geometry supplies surface detail, but correct component placement still requires scene-level construction.\footnote{The alternative source inspection records that camera search run 1 downloads an asset but renders a procedural camera; retrieval therefore does not imply geometry adoption. The active source names the third task metal electric kettle. An unreferenced alternative record calls it watering can and adds evaluation-status fields. This identity conflict remains unresolved, so the alternative table is not merged here.}

\flushbottom
\section{Additional Video Analysis}
\label{app:video_cases}

We examine the visual evidence behind the main video findings, pairing source-specific scores with frame sequences and, where available, construction records. The cases clarify what the metrics capture and which perceptual or temporal properties require closer inspection.

\subsection{Evaluation and Perceptual Quality}
\paragraph{Current-cohort component comparison.}
All 72 OmniEdit-Bench tasks have complete native component scores for both Astra and MiniMax-H3 Ref2VA.
On 22 of them (30.6\%), Astra has strictly higher editing accuracy and strictly lower realism.
This count uses the original 0--5 components on paired task IDs, with ties excluded from both inequalities.
It describes component disagreement in the current main cohort; the archived examples below illustrate visual outcomes in the separately identified cohorts.
Section~\ref{app:main_video_coverage} describes coverage and paired comparisons for the main video experiments.

\begin{figure}[tbp]
\centering
\includegraphics[width=\linewidth]{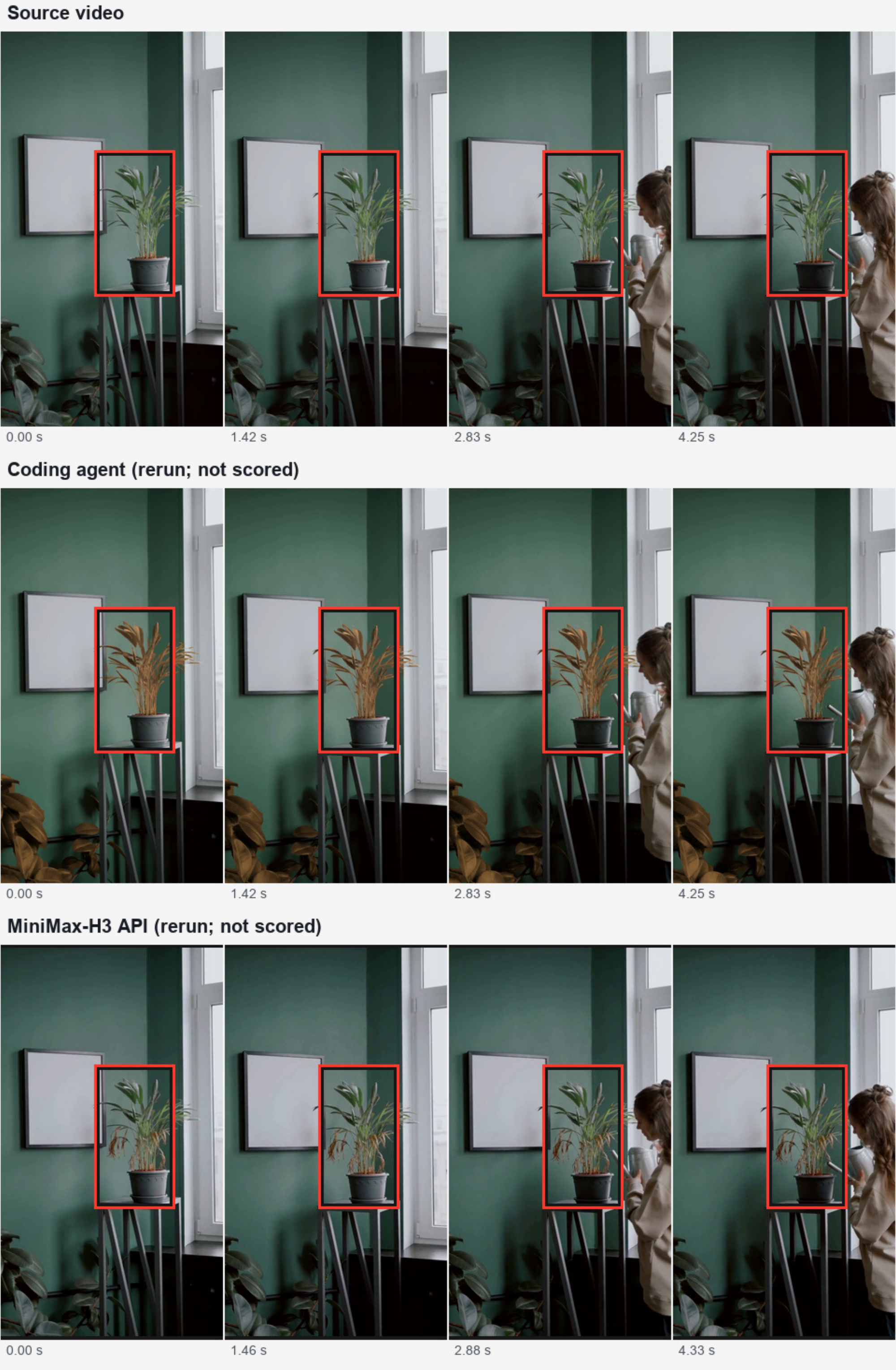}
\caption{Unscored plant-withering reruns. MiniMax-H3 changes leaf posture; the coding output primarily changes color. Red boxes mark the target plant.}
\label{fig:withering-comparison}
\end{figure}

\paragraph{Video Editing.} The instruction ``Make the plants in the video wither'' requires a change in the plants' physical state. In the qualitative panel, MiniMax-H3 produces a visually plausible withering effect through changes in leaf posture and appearance. The coding agent primarily adjusts plant color through Python-based image processing, without reproducing the structural changes associated with wilting (Fig.~\ref{fig:withering-comparison}). Separately, historical OmniEdit-Bench candidates receive editing accuracy scores of 0.00 for MiniMax-H3 and 80.00 for the coding agent, while their realism scores are 80.00 and 60.00, respectively (Table~\ref{tab:withering-scores}). These observations motivate examining whether editing accuracy adequately captures perceptual quality, \mbox{including aesthetics and realism.}

\paragraph{Independent evidence note.} The plant-withering panel in Figure~\ref{fig:withering-comparison} is an unscored qualitative rerun; Table~\ref{tab:withering-scores} records different historical candidates. They do not form a matched comparison and cannot establish that the visually more natural withering result received the \mbox{lower editing accuracy score.}

\paragraph{Video Editing.}\mbox{}\par
\begin{table}[tbp]
\centering
\caption{Historical OmniEdit-Bench scores for the plant withering task. Scores are mapped to 0--100; higher is better.}
\label{tab:withering-scores}
\small
\setlength{\tabcolsep}{6pt}
\begin{tabular}{@{}ccc@{}}
\hline
Metric $\uparrow$ & MiniMax-H3 & coding agent \\
\hline
Editing accuracy & 0.00 & \textbf{80.00} \\
Content preservation & 80.00 & \textbf{100.00} \\
Realism & \textbf{80.00} & 60.00 \\
Consistency & \textbf{80.00} & \textbf{80.00} \\
\hline
\end{tabular}
\end{table}

\noindent\emph{Evidence note.} The panel shows an unscored rerun. The adjacent historical table reports \mbox{scores for different candidates.}

\paragraph{Text-to-Video Generation.}
\label{app:t2v_horse}
VBench aesthetic quality averages frame-level predictions from a learned aesthetic predictor applied to CLIP image features. To examine the visual appearance underlying this metric, we compare the archived code output and Wan2.2 with the prompt ``a horse galloping across an open field'' and the specification ``photorealistic live-action appearance.'' Both videos are 8 s long at 24 fps.\footnote{The supplementary implementation record identifies VBench revision fd18b3d: a learned LAION linear predictor receives normalized CLIP image features, and frame scores are divided by ten and averaged per video. Task text is not an input. Its offline-Astra author tag conflicts with the active gpt-6.1-sol tag. Attribution remains unresolved; this case supports only an artifact-level metric comparison, not a model-specific claim.}

The archived code output depicts a horse with a rounded head and torso, smooth limb segments, and a procedural grass field. Wan2.2 depicts more varied body contours, coat shading, and grass texture. A higher aesthetic score therefore does not imply closer adherence \mbox{to the photorealistic prompt.}

\subsection{Interaction and Geometry}
\label{app:t2v_geometry}
\paragraph{Text-to-Video Generation.}
The tissue-transfer task shows the largest anatomy gap in the paired comparison. Coding and LTX-2.5 Distilled both score 1.0000 on interaction, while their anatomy scores are \mbox{0.0052 and 0.9253, respectively.}
\begin{table*}[tbp]
\centering
\begin{minipage}[t]{.48\textwidth}
\vspace{0pt}
\centering
\small
\caption{Same-task comparison. C: GPT-6.1 Sol / Codex; L: LTX-2.5 Distilled; I: Human Interaction; A: Human Anatomy.}
\label{tab:t2v_geometry_paired}
\begin{tabular}{@{}lrrrr@{}}
\toprule
Task & C-I & L-I & C-A & L-A \\
\midrule
Cart pushing & 1.0000 & 1.0000 & 0.7676 & 0.9922 \\
Ladder climbing & 0.0000 & 0.0000 & 0.9894 & 0.9896 \\
Helmet fitting & 1.0000 & 1.0000 & 0.6227 & 0.9031 \\
Tissue transfer & 1.0000 & 1.0000 & 0.0052 & 0.9253 \\
Blanket placement & 1.0000 & 1.0000 & 0.3833 & 0.8400 \\
\midrule
Mean & 0.8000 & 0.8000 & 0.5536 & 0.9300 \\
\bottomrule
\end{tabular}
\end{minipage}\hfill
\begin{minipage}[t]{.48\textwidth}
\vspace{0pt}
\centering
\small
\setlength{\tabcolsep}{3pt}
\caption{Six-system motion results on the same 13 instances; GPT-6.1 Sol uses Codex. TC: temporal coherence; PA: perceptible amplitude; MS: motion smoothness; CA: commonsense adherence; OI: object integrity. }
\label{tab:t2v_motion_breakdown}
\begin{tabular}{@{}lrrrrr@{}}
\toprule
System & TC & PA & MS & CA & OI \\
\midrule
GPT-6.1 Sol & 0.9936 & 0.0834 & 0.8437 & 0.6132 & 0.9583 \\
Wan2.2 & 0.9923 & 0.5975 & 0.8578 & 0.6528 & 0.9391 \\
HunyuanVideo-1.5 & 0.9368 & 0.8734 & 0.8826 & 0.7011 & 0.9327 \\
LTX-2.5 Distilled & 0.9574 & 0.3349 & 0.8858 & 0.6307 & 0.9359 \\
Helios-Distilled & 0.9615 & 0.3866 & 0.6843 & 0.6299 & 0.9808 \\
MiniMax-H3 & 0.9666 & 0.7455 & 0.9199 & 0.6678 & 0.9391 \\
\bottomrule
\end{tabular}
\end{minipage}
\end{table*}

To examine contact beyond the benchmark scores, we inspect 54 Coding videos of hair brushing, tape measurement, and gift wrapping. Each task has 18 videos spanning two author configurations, three prompt settings, and three repeats. An independent model observer reviews 17 chronological frames per video and additional adjacent frames, with author and prompt-condition labels hidden. Four measurement videos show foot sliding while the hands \mbox{continue the measuring action.}\footnote{B0 uses the original prompt, B1 adds a generic check, and B2 adds geometry/contact constraints. All four observed contact defects occur under B2 (three GPT-6 Astra, one GPT-6.1 Sol). The sampled action-completion observations record no visible defect in any of the 54 videos. These diagnostic counts are separate from the five-instance benchmark scores.}

\begin{figure}[t]
\centering
\includegraphics[width=\columnwidth]{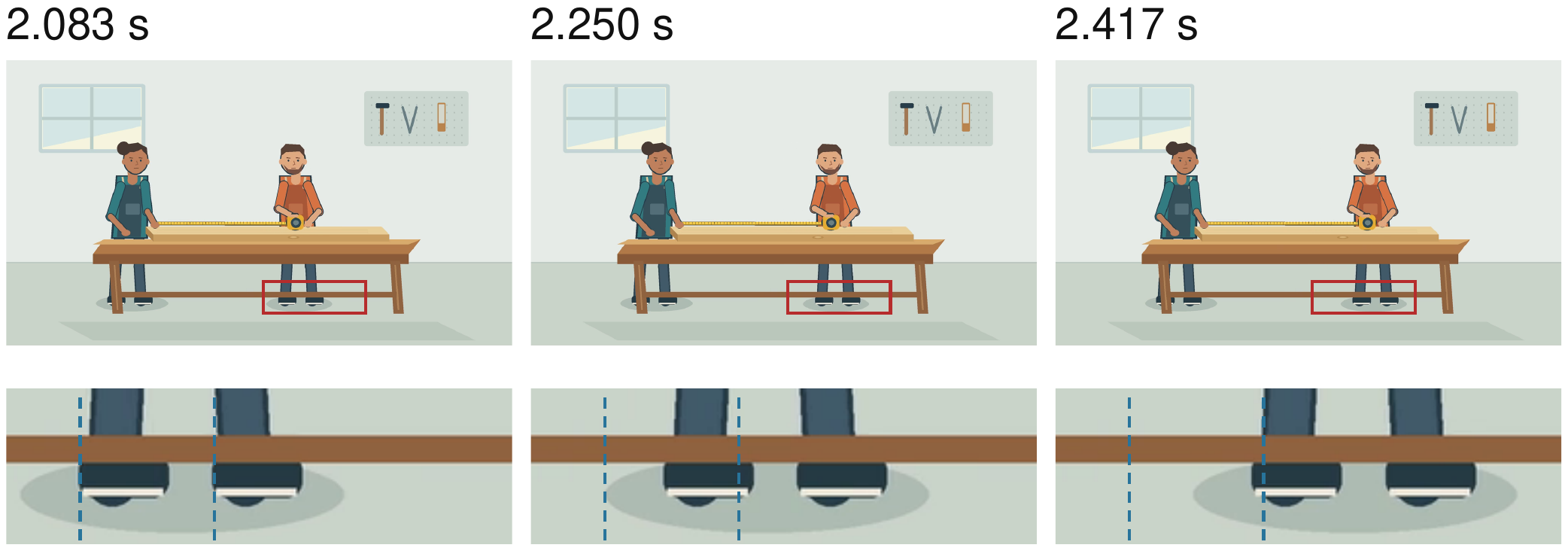}
\caption{Foot sliding during tape measurement. Dashed lines mark initial shoe positions; feet move without lifting.}
\label{fig:interaction-contact}
\end{figure}

\begin{figure*}[!tbp]
\centering
\begin{minipage}[t]{.48\textwidth}
\vspace{0pt}
\centering
\includegraphics[width=\linewidth]{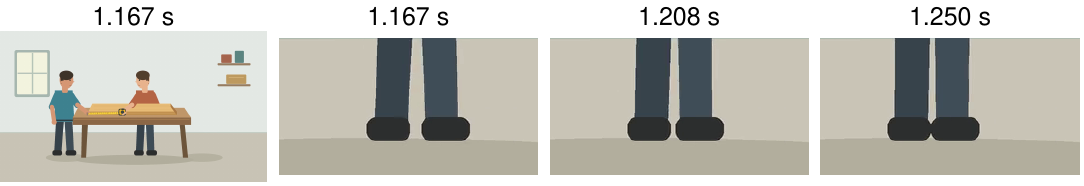}
\caption{Additional tape-measure example. Left: scene at 1.167 s. Right: fixed foot crops at 1.167, 1.208 and \mbox{1.250 s, showing sliding.}}
\label{fig:t2v_contact_support}

\par\medskip
\centering
\includegraphics[width=\linewidth]{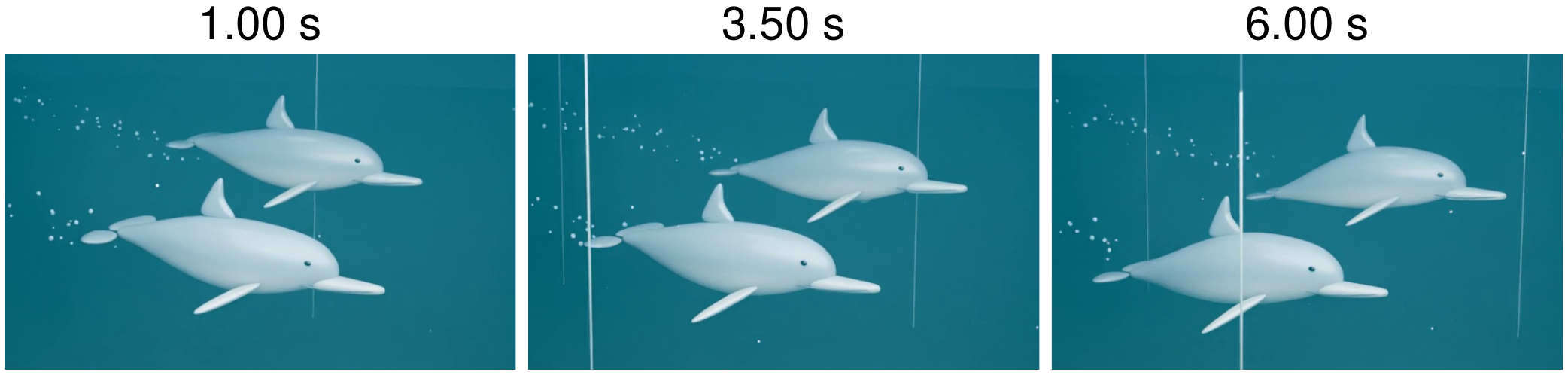}
\caption{Dolphin-racing coding output. Fixed crops at 1, 3.5 and 6 s show travel with similar body profiles.}
\label{fig:t2v_dolphin_main}
\end{minipage}\hfill
\begin{minipage}[t]{.48\textwidth}
\vspace{0pt}
\centering
\includegraphics[width=\linewidth]{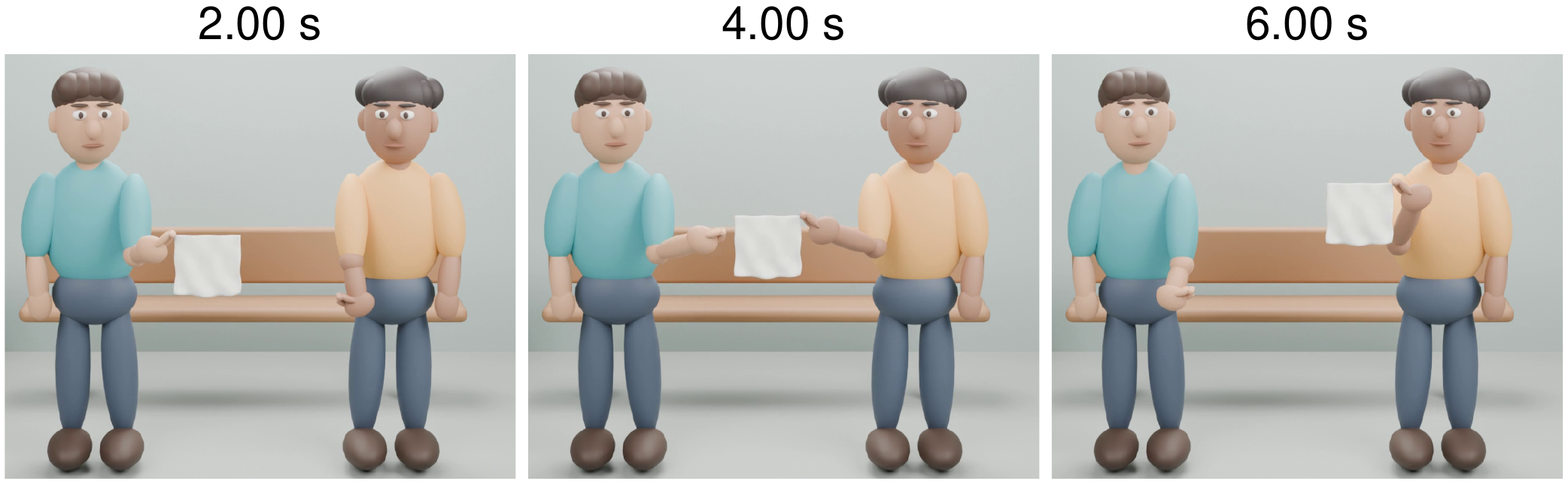}
\caption{Tissue transfer at 2, 4 and 6 s: offer, reach, receive. Fixed crops from the scored coding video (Table~\ref{tab:t2v_geometry_paired}).}
\end{minipage}
\end{figure*}

The additional measurement example in Figure~\ref{fig:t2v_contact_support} links this visible defect to the authored motion. In the code, the tape endpoint follows the hand position, while the shoes inherit the character's horizontal motion at a fixed height. Across frames 28--30 (1.167--1.250 s), the orange-shirted participant's shoes move left along the floor as the hands continue the measuring action. The example distinguishes hand--tool coordination from foot--ground support within the same interaction. Table~\ref{tab:t2v_contact_tasks} records the per-instance contact observations on the sampled frames.

\begin{table*}[tbp]
\centering
\begin{minipage}[t]{.48\textwidth}
\vspace{0pt}
\centering
\small
\setlength{\tabcolsep}{3pt}
\caption{Contact observations on sampled frames. Visible: recorded contact defect; uncertain: unresolved; none: no visible contact defect in sampled frames.}
\label{tab:t2v_contact_tasks}
\begin{tabular}{@{}lrrrr@{}}
\toprule
Task & $n$ & Defect & Unclear & None \\
\midrule
Hair brushing & 18 & 0 & 2 & 16 \\
Tape measurement & 18 & 4 & 0 & 14 \\
Gift wrapping & 18 & 0 & 0 & 18 \\
\bottomrule
\end{tabular}
\end{minipage}\hfill
\begin{minipage}[t]{.48\textwidth}
\vspace{0pt}
\centering
\small
\setlength{\tabcolsep}{4pt}
\caption{Tape-measure contact observations by author and prompt condition, with three runs in each row.}
\begin{tabular}{llrrr}
\toprule
Author & Condition & Videos & Visible & None \\
\midrule
GPT-6 Astra & B0 & 3 & 0 & 3 \\
GPT-6 Astra & B1 & 3 & 0 & 3 \\
GPT-6 Astra & B2 & 3 & 3 & 0 \\
GPT-6.1 Sol & B0 & 3 & 0 & 3 \\
GPT-6.1 Sol & B1 & 3 & 0 & 3 \\
GPT-6.1 Sol & B2 & 3 & 1 & 2 \\
\bottomrule
\end{tabular}
\end{minipage}
\end{table*}

The Coding source separately animates shoulder--elbow--wrist segments, finger poses, and the tissue's attachment. This sequence shows the explicit body and prop representation underlying the scored interaction.

\subsection{Appearance and Motion}
\label{app:t2v_motion}

\paragraph{Current API cohort.}
The six main API language models and five visual generators all have complete scores on the same 13 human/biological VMBench tasks.
Every language model has temporal coherence of at least 0.9675, but its perceptible amplitude is below every visual generative model (Table~\ref{tab:api_motion_breakdown}).
Perceptible amplitude measures visible movement; we use it alongside coherence and smoothness to distinguish stable videos from videos with substantial motion.
The table reports native diagnostic dimensions and does not change the main VMBench composite.

\begin{table}[t]
\centering\footnotesize
\caption{\textbf{Motion in the current main cohort.} All rows use the same 13 human/biological VMBench tasks. TC: temporal coherence; PA: perceptible amplitude; MS: motion smoothness. Values retain their native scales.}
\label{tab:api_motion_breakdown}
\setlength{\tabcolsep}{3pt}
\begin{tabular}{@{}lrrr@{}}
\toprule
Model & TC & PA & MS \\
\midrule
GPT-6 Astra & 0.9675 & 0.1262 & 0.9307 \\
GPT-6.1 Sol & 0.9808 & 0.2289 & 0.8630 \\
GLM-5.3-Flash & 0.9682 & 0.1036 & 0.8854 \\
DeepSeek-V4.1-Flash & 1.0000 & 0.2259 & 0.9740 \\
MiMo-V2.6-Pro & 0.9856 & 0.1307 & 0.9511 \\
MiniMax-M3.1-Flash & 0.9958 & 0.0467 & 0.9419 \\
\midrule
Wan2.2 & 0.9923 & 0.5975 & 0.8578 \\
HunyuanVideo-1.5 & 0.9368 & 0.8734 & 0.8826 \\
LTX-2.5 Distilled & 0.9574 & 0.3349 & 0.8858 \\
Helios-Distilled & 0.9615 & 0.3866 & 0.6843 \\
MiniMax-H3 & 0.9666 & 0.7455 & 0.9199 \\
\bottomrule
\end{tabular}
\end{table}

\begin{figure*}[t]
\centering
\includegraphics[width=\textwidth]{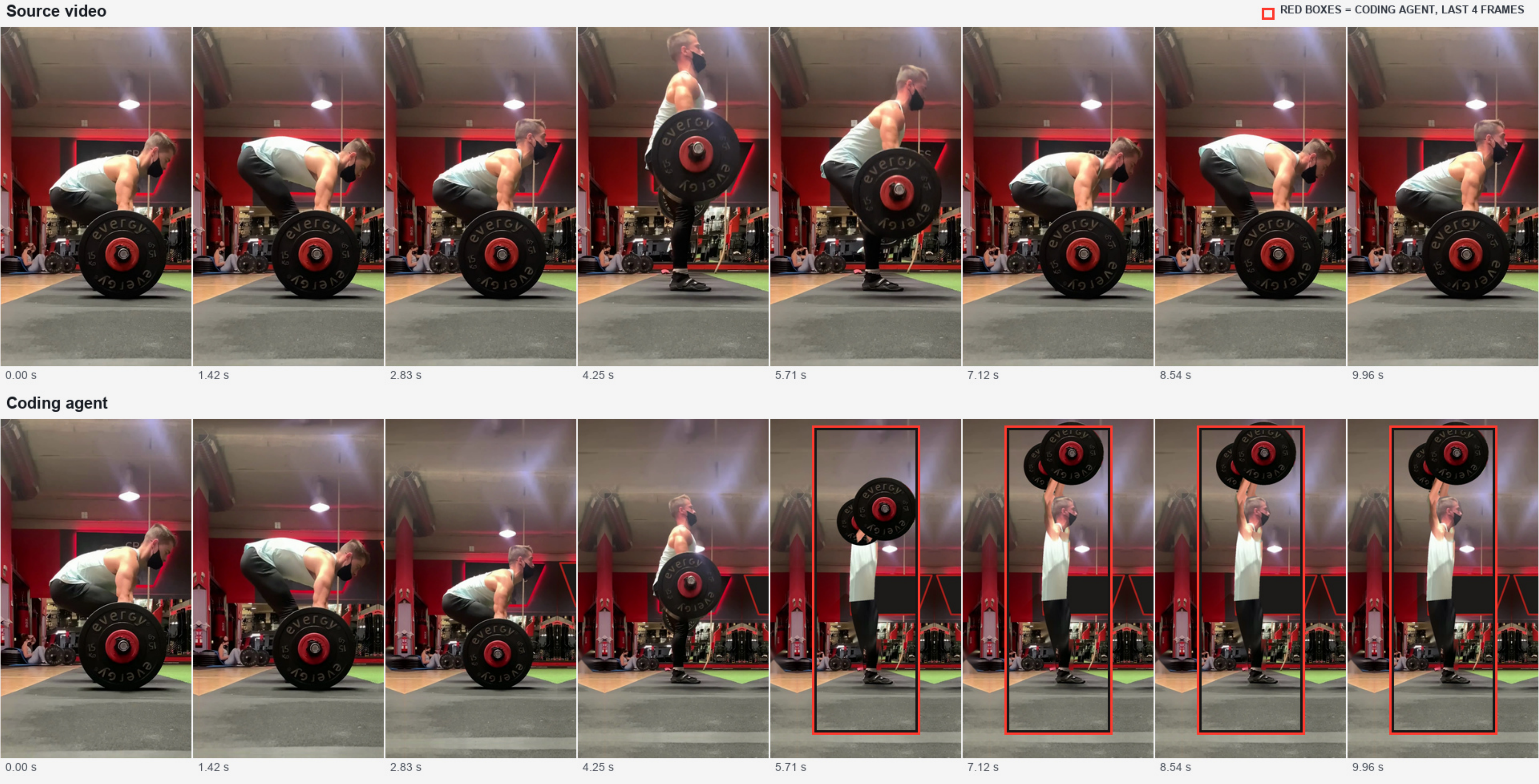}
\caption{Coding output for barbell lifting. Red boxes mark distorted arms in the final four frames; duplicated background structures remain.}
\label{fig:barbell-lifting}
\end{figure*}

\paragraph{Video Editing.} The barbell-lifting example shows a related limitation in action editing (Fig.~\ref{fig:barbell-lifting}). The coding agent produces the target overhead lifting pose and maintains relatively consistent subject appearance across consecutive frames. However, the arms are unnaturally elongated, the shoulder--torso connections are distorted, and the body posture lacks realistic coordination. These structural defects persist even as the overhead pose stabilizes in the final frames. Duplicated and mirrored background structures, particularly around the ceiling, also indicate imperfect preservation of the original scene. This case shows that a recognizable action and temporal consistency can coexist with implausible human \mbox{motion and scene-preservation errors.}

\paragraph{Text-to-Video Generation.}
To distinguish temporal coherence from the amount of visible motion, we compare the historical Codex cohort and five visual generators on the same 13 human/biological VMBench instances. Coding has the highest mean temporal coherence (0.9936) and the lowest perceptible amplitude (0.0834); Wan2.2 scores 0.9923 and 0.5975, respectively. Table~\ref{tab:t2v_motion_breakdown} summarizes all six systems, and Table~\ref{tab:t2v_motion_tasks} reports the Coding/Wan2.2 scores for each task. All metrics retain their native scales.

\begin{table*}[tbp]
\centering
\begin{minipage}[t]{.48\textwidth}
\vspace{0pt}
\centering
\small
\setlength{\tabcolsep}{3pt}
\caption{Motion on the 13 common VMBench instances. TC: temporal coherence; PA: perceptible amplitude; C/W: GPT-6.1 Sol / Codex and Wan2.2. Native scales.}
\label{tab:t2v_motion_tasks}
\begin{tabular}{@{}lrrrr@{}}
\toprule
Task & TC-C & TC-W & PA-C & PA-W \\
\midrule
Turtles crawling & 1.0000 & 1.0000 & 0.0126 & 0.0204 \\
Penguins waddling & 1.0000 & 1.0000 & 0.0300 & 0.7386 \\
Wolves chasing & 0.9167 & 1.0000 & 0.0107 & 0.1630 \\
Panther circling & 1.0000 & 1.0000 & 0.0031 & 0.1815 \\
Butterflies circling & 1.0000 & 1.0000 & 0.0527 & 0.0025 \\
Dolphins surfing & 1.0000 & 1.0000 & 0.0684 & 0.4812 \\
Fox climbing & 1.0000 & 1.0000 & 0.5488 & 1.8399 \\
Peacocks dancing & 1.0000 & 0.9000 & 0.0171 & 0.1763 \\
Squirrel foraging & 1.0000 & 1.0000 & 0.1606 & 0.0256 \\
Dolphins racing & 1.0000 & 1.0000 & 0.0480 & 0.7468 \\
Ants pushing seed & 1.0000 & 1.0000 & 0.0606 & 0.0165 \\
Parrot landing & 1.0000 & 1.0000 & 0.0661 & 3.2857 \\
Ducks foraging & 1.0000 & 1.0000 & 0.0058 & 0.0895 \\
Mean & 0.9936 & 0.9923 & 0.0834 & 0.5975 \\
\bottomrule
\end{tabular}
\end{minipage}\hfill
\begin{minipage}[t]{.48\textwidth}
\vspace{0pt}
\centering
\caption{Comparison of the GPT-6.1 Sol / Codex and MiniMax-H3
on video editing benchmarks. Scores follow the
official benchmark metrics. $n$ denotes the number
of instances. Arrows indicate the preferred direction.}
\label{tab:agent-minimax-comparison}
\small
\setlength{\tabcolsep}{4pt}
\renewcommand{\arraystretch}{1.1}

\begin{tabular}{@{}lcc@{}}
\toprule
Metric & MiniMax-H3 & \shortstack{GPT-6.1 Sol\\Codex} \\
\midrule
\multicolumn{3}{@{}l}{\textit{AVE-Compass}} \\
Video EI $\uparrow$ ($n=1$)
& 0.00 & \textbf{100.00} \\
\midrule
\multicolumn{3}{@{}l}{\textit{BeyondMasks}} \\
CORE-OS $\uparrow$ ($n=1$)
& 2.00 & \textbf{4.00} \\
CORE-AES $\uparrow$ ($n=1$)
& 1.00 & \textbf{2.00} \\
\midrule
\multicolumn{3}{@{}l}{\textit{IVEBench}} \\
Total Score, Short $\uparrow$ ($n=2$)
& \textbf{0.72} & 0.68 \\
Total Score, Long $\uparrow$ ($n=1$)
& \textbf{0.69} & 0.68 \\
\midrule
\multicolumn{3}{@{}l}{\textit{OmniEdit-Bench}} \\
Overall, Spatial $\uparrow$ ($n=1$)
& \textbf{93.00} & 91.00 \\
Overall, Temporal $\uparrow$ ($n=4$)
& 36.50 & \textbf{58.85} \\
Overall, Reasoning $\uparrow$ ($n=2$)
& 27.00 & \textbf{68.40} \\
\midrule
\multicolumn{3}{@{}l}{\textit{ViTeX-Bench}} \\
SeqAcc $\uparrow$ ($n=1$)
& \textbf{0.74} & 0.01 \\
Warp$_{\mathrm{crop}}$ $\downarrow$ ($n=1$)
& \textbf{0.69} & 0.79 \\
DreamSim$_{\mathrm{loc}}$ $\downarrow$ ($n=1$)
& 0.02 & \textbf{0.00} \\
\bottomrule
\end{tabular}
\end{minipage}
\end{table*}

Temporal coherence does not measure motion amplitude, as the dolphin-racing task demonstrates. The prompt requests two dolphins moving side by side. Coding and Wan2.2 both receive temporal coherence 1.0000, while their perceptible amplitudes are 0.0480 and 0.7468, respectively. In the Coding frames at 1, 3.5, and 6 s, the dolphins advance while retaining similar body profiles (Figure~\ref{fig:t2v_dolphin_main}).

\begin{figure*}[!tbp]
\centering
\includegraphics[width=\textwidth]{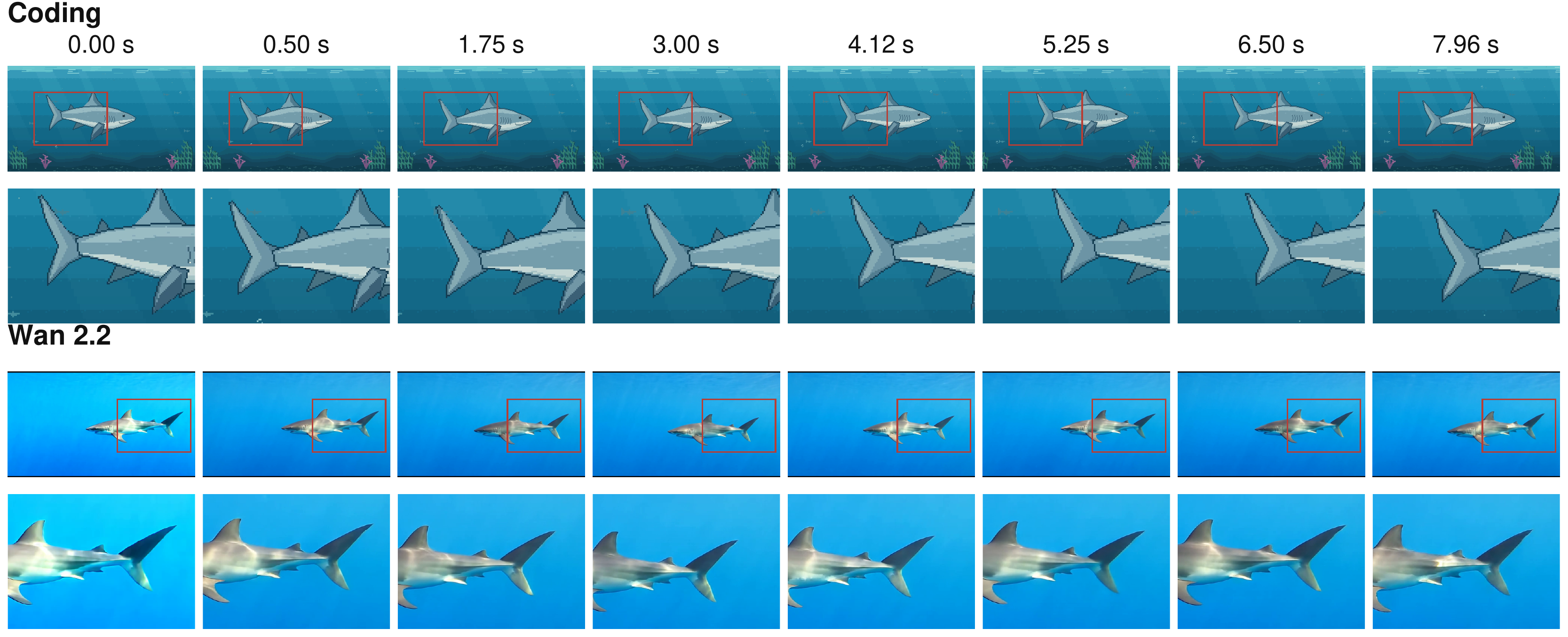}
\caption{Shark sequences at eight matched times. For each model, complete frames precede fixed tail crops from the marked regions.}
\label{fig:t2v_shark_full}
\label{fig:t2v_shark}
\par\medskip
\centering
\includegraphics[width=\textwidth]{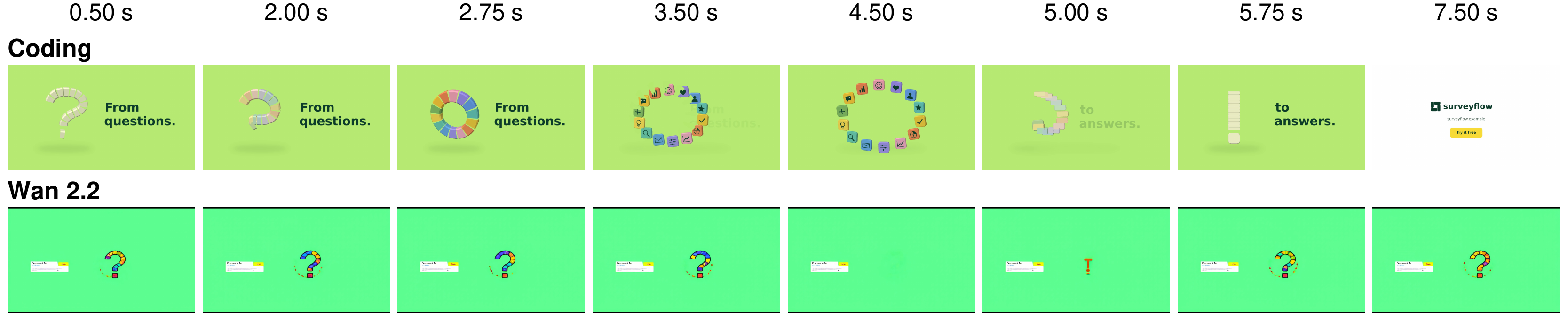}
\caption{Advertisement: Coding above Wan2.2; eight matched times increase left to right. All panels show complete frames. Wan2.2 briefly shows ``!'' at 5.00 s before returning to ``?''.}
\label{fig:t2v_advert_full}
\label{fig:t2v_advert}
\par\medskip
\centering
\begin{minipage}[b]{1.0\linewidth}\centering
\includegraphics[width=\linewidth]{figures/video_detail/13-fig-04-visible-process.pdf}

\end{minipage}\hfill
\caption{Bubble sort: F (original-agent) and I (generic-example), both coding runs. Time increases left to right. At 3.00 s, bars and labels overlap despite eventual correct sorting.}
\label{fig:sorting-process}
\end{figure*}

The historical pixel-shark pair (Figure~\ref{fig:t2v_shark}) extends this comparison to body and tail poses over eight seconds. Coding preserves the shark's silhouette and palette with small pose changes, while Wan2.2 shows more varied tail orientations. Figure~\ref{fig:t2v_shark_full} provides fixed body-and-tail crops, complete frames, and enlarged tail crops at eight matched times. VBench dynamic degree indicates whether motion exceeds its threshold: Coding is false and Wan2.2 is true. Their background consistency scores are \mbox{0.9896 and 0.9767, respectively.}

The retained Coding source specifies how this motion is constructed: it moves a reusable shark shape forward, scrolls background layers, and periodically updates the tail and pectoral fins. The resulting animation moves the shark through the scene with a stable silhouette and small changes in swimming pose.\footnote{The supplementary source records 320 by 180 procedural pixel artwork enlarged to 1280 by 720 through nearest-neighbor sampling, as well as conflicting negative style terms in the archived Wan2.2 request. This pair therefore does not constitute a matched style-control test. The separate VBench subject- and background-consistency results cover three and four instances, respectively, rather than the 13-instance VMBench cohort.}

\subsection{Rule-Governed Processes}
\paragraph{Video Editing.}
We compare the GPT-6.1 Sol / Codex with MiniMax-H3 on 13 instances from five video editing benchmarks, reporting the official metrics \mbox{separately for each benchmark.}

The Agent scores higher on AVE-Compass, BeyondMasks, and the temporal and reasoning categories of OmniEdit-Bench, while MiniMax-H3 scores higher on IVEBench and several other metrics (Table~\ref{tab:agent-minimax-comparison}). The results show strengths in explicit editing constraints and state changes, with variation across benchmarks. Two cases illustrate this pattern. In the boat trajectory task, the Agent follows the requested path but produces less natural movement; MiniMax-H3 generates smoother, more realistic motion but leaves some required segments unchanged. In the refraction task, the Agent reproduces the bending effect at the water surface, whereas MiniMax-H3 largely preserves the original appearance. These cases show fidelity to specified rules and intended physical effects alongside \mbox{limitations in visual naturalness.}

\paragraph{Video Editing.}\mbox{}\par
\begin{figure}[tbp]
\centering
\includegraphics[width=\columnwidth]{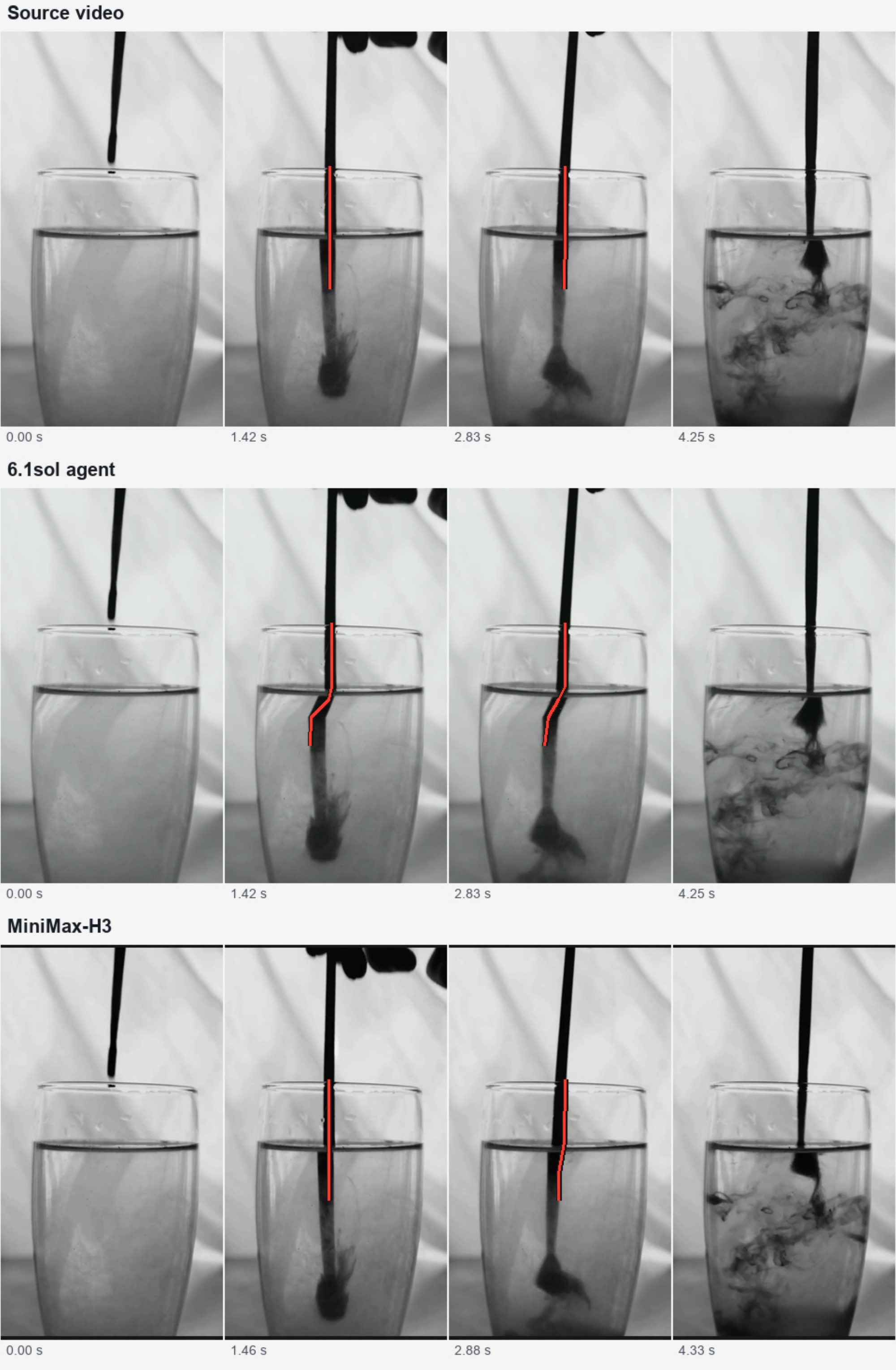}
\caption{Refraction editing. GPT-6.1 Sol / Codex bends the rod; MiniMax-H3 largely keeps it straight. Red lines mark alignment.}
\label{fig:agent-minimax-refraction}
\end{figure}
\begin{figure*}[!tbp]
\centering
\includegraphics[width=\textwidth]{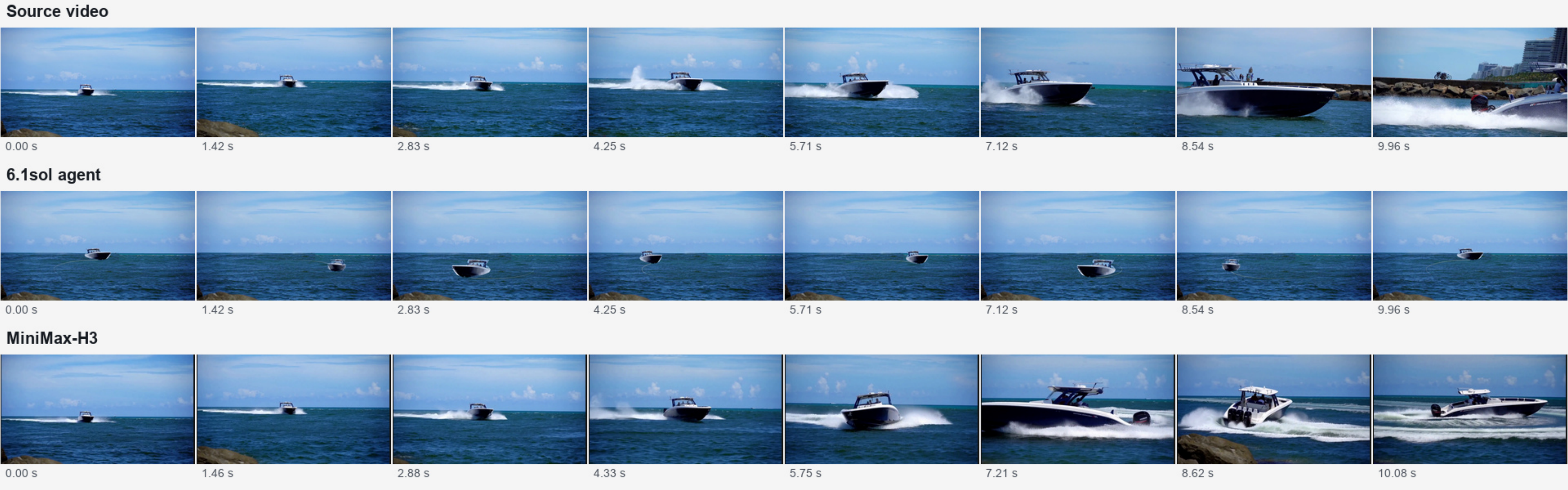}
\caption{Boat editing. Rows: source, GPT-6.1 Sol / Codex, MiniMax-H3; time increases left to right. Coding follows the circle; MiniMax-H3 retains straight segments.}
\label{fig:agent-minimax-boat}
\end{figure*}

Two rule-governed edits show the trade-off reported in Section~\ref{sec:diagnosis}. In the boat task the coding output follows the requested path with less natural movement, while MiniMax-H3 moves more smoothly but leaves required segments unchanged (Figure~\ref{fig:agent-minimax-boat}). In refraction editing the coding output bends the rod at the water surface, whereas MiniMax-H3 largely preserves its straight appearance (Figure~\ref{fig:agent-minimax-refraction}).

\begin{figure}[tbp]
\centering
\includegraphics[width=\columnwidth]{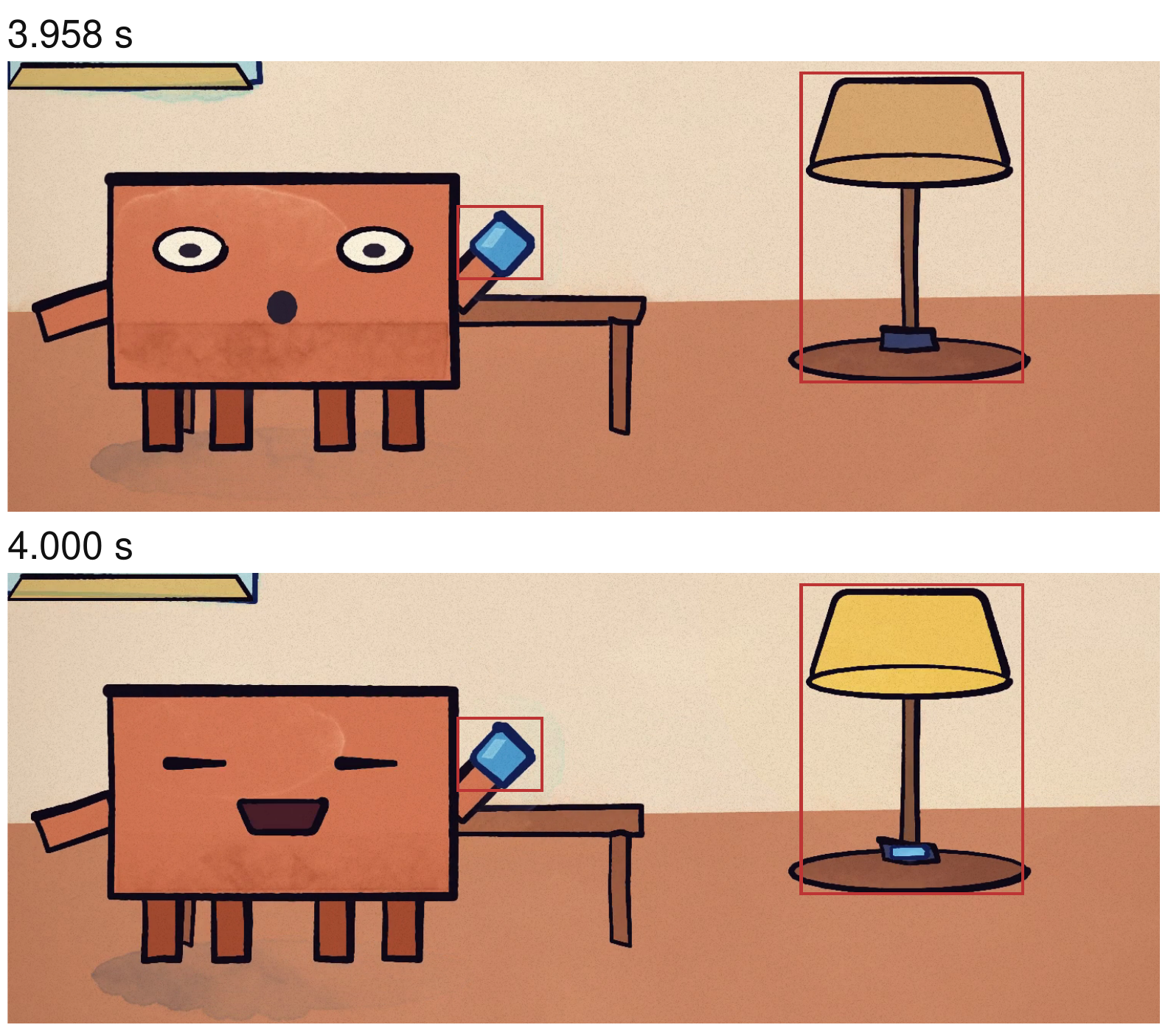}
\caption{Historical watercolor frames 95 and 96, top to bottom. Identical crops and boxes mark the block and lamp; the lamp lights while the block remains in hand.}
\label{fig:t2v_lamp_event}
\end{figure}

\begin{table*}[tbp]
\centering
\begin{minipage}[t]{.61\textwidth}
\vspace{0pt}\centering\small\setlength{\tabcolsep}{3pt}
\caption{Full results for the rule-governed cases; GPT-6.1 Sol uses Codex. PG: prompt grounding; SCC: scientific/causal correctness; SC: spatiotemporal consistency (1--5, 12 instances). LPF: visual quality (12 instances). AES: aesthetic and structural quality (0--100, 16 instances). Higher is better.}
\label{tab:t2v_process_full}
\begin{tabular}{@{}lrrrrr@{}}
\toprule
System & PG & SCC & SC & LPF & AES \\
\midrule
GPT-6.1 Sol & 4.3333 & 4.0278 & 4.0000 & 0.6734 & 88.5000 \\
Wan2.2 & 2.4167 & 1.3889 & 2.2500 & 0.7369 & 27.0000 \\
HunyuanVideo-1.5 & 2.4167 & 1.2500 & 2.1389 & 0.7900 & 33.5625 \\
LTX-2.5 Distilled & 2.3056 & 1.3611 & 2.4722 & 0.7313 & 28.0000 \\
Helios-Distilled & 2.3889 & 1.1944 & 1.9722 & 0.6880 & 22.9375 \\
MiniMax-H3 & 2.8056 & 1.8611 & 2.4167 & 0.7586 & 24.7500 \\
\bottomrule
\end{tabular}

\end{minipage}\hfill
\begin{minipage}[t]{.36\textwidth}
\vspace{0pt}\centering\small\setlength{\tabcolsep}{3pt}
\setlength{\tabcolsep}{2pt}
\caption{Native advertisement scores for the exact Coding F and Wan2.2 D videos in Figure~\ref{fig:t2v_advert_full}. Scores are out of 100.}
\label{tab:t2v_advert_scores}
\begin{tabular}{lrr}
\toprule
Metric & Coding F & Wan2.2 D \\
\midrule
OCR & 95.0 & 19.0 \\
Narrative alignment & 100 & 51 \\
Shot alignment & 100 & 63 \\
Visual-attribute alignment & 100 & 53 \\
\bottomrule
\end{tabular}

\end{minipage}
\end{table*}

\paragraph{Text-to-Video Generation.}
\label{app:t2v_process}
The six-system results extend the main-text comparison of rule-governed generation to prompt grounding, scientific/causal correctness, spatiotemporal consistency, and aesthetic and structural quality. Coding achieves the highest score on each of these four metrics: 4.3333, 4.0278, 4.0000, and 88.5000, respectively (Table~\ref{tab:t2v_process_full}).

SciVBench covers 12 instances and MMMC covers 16. Each metric is averaged over its own task set on its native scale; the table also reports LPF visual quality. The following cases examine text and stage order, intermediate steps, and event triggers in the generated programs.

The paired advertisement videos use the same prompt and an 8-second, $1280\times720$, 24-fps format. The prompt specifies a segmented question mark beside ``From questions.'', a donut chart, a ring of data/feedback icons, an exclamation mark beside ``to answers.'', and a white final card with a logo, website, and yellow ``Try it free'' button. Wan2.2 briefly forms an exclamation mark around 5.00 s before returning to the question-mark scene. Coding scores 95.0 on OCR and 100 on narrative, shot, and visual-attribute alignment; Wan2.2 scores 19.0, 51, 63, and 53, respectively (Table~\ref{tab:t2v_advert_scores}). In this advertisement record, F denotes the archived Coding implementation also used in the network comparison, and D denotes Wan2.2.

The sorting case examines the steps between ordered states. F is the original-agent condition and I supplies generic examples; both are Coding implementations. Both sequences finish in ascending order, but during the exchange at 3.00 s, bars overlap and their labels become harder to read (Figure~\ref{fig:sorting-process}). Across three judge rounds, F receives SCC 5 and SC 2, while I receives 2 for both. Thus, the spatial-layout defect occurs during the intermediate exchange even though both endings are correctly ordered.

The watercolor case examines the trigger for a scene event. The task requires the character to insert a blue block into the lamp base before the lamp illuminates. In adjacent frames 95 and 96 (3.958 and 4.000 s), the lamp turns on while the block remains in the character's hand, away from the base (Figure~\ref{fig:t2v_lamp_event}). The archived code review identifies a four-second timer as the illumination trigger. The program therefore activates the lamp based on elapsed time while insertion is still in progress.

\section{Supplementary Configuration Studies}
\label{sec:construction_factors}

These studies examine refinement, reasoning settings, and access to external references within their respective experimental cohorts.
They complement the five observations in Section~\ref{sec:diagnosis}.

\paragraph{Refinement repairs some defects; others persist.}
The 12-instance image study includes four RISE tasks: reasoning rises 3.750\,\textrightarrow\,4.125 with image feedback versus 3.750\,\textrightarrow\,3.875 without.
IoU on the two PaintBench tasks stays at 0.3179 (Appendix~\ref{app:image_refinement}).
Of ten planned video-editing cases, eight have paired scores: two improve, one ties and five degrade from rounds one to three (Table~\ref{tab:self-iteration-results}, Figure~\ref{fig:self-iteration-transition}).
Seven of 24 visual-feedback runs retain the initial PNG hash: three GRADE runs already score 100, while four PaintBench runs retain IoU of 0.1305 or 0.5054.
Separate external-feedback revisions resolve layout defects in two UI implementations (7/10 to 10/10 satisfied requirements) and one Fourier animation (7/8 to 8/8), preserving previously satisfied requirements (Table~\ref{tab:t2v-refinement}).

\paragraph{Eight of eleven measures improve across reasoning settings.}
\label{sec:reasoning_effort}
Across 523 matched image task IDs, Sol's generation average rises 61.83\,\textrightarrow\,66.53\,\textrightarrow\,79.22 and editing 60.80\,\textrightarrow\,66.34\,\textrightarrow\,74.35 (Table~\ref{tab:image_reasoning_effort}); eight of eleven measures increase at both steps.
GenExam rises 61.33\,\textrightarrow\,70.82\,\textrightarrow\,92.61, while the PaintBench composite falls 90.51\,\textrightarrow\,88.30\,\textrightarrow\,87.50.
Gateway settings and one input differ across batches, limiting attribution \mbox{to reasoning effort alone.}

\paragraph{Other configuration studies.}
Backend and retrieval studies compare construction tools and reference access within their own cohorts (Appendices~\ref{app:image_details},~\ref{sec:rationale},~\ref{app:image_web}).
Larger paired image retrieval comparisons yield intervals spanning zero (Table~\ref{tab:image_retrieval}); the selected video subsets do not establish average benefit (Table~\ref{tab:network-access-results}).

\paragraph{Scope.}
\label{sec:factor_scope}
A matched test of targeted code diagnosis against ordinary visual feedback on the same initial defects remains future work.
The present studies establish revision outcomes, not the causal benefit of diagnosis.

\section{Expanded Experiments and Execution Environments}
\label{app:updated_results}

This appendix documents how the expanded comparisons are assembled from frozen results. It also presents the separate harness experiments and explains their coverage, budgets, and treatment of incomplete evaluations.

\subsection{Result Sources and Population Alignment}
The current image main table retains fourteen visual generative model variants: eight previously selected local runs and six variants from the archived image release.
The six imported variants are FLUX.2 dev, FLUX.2 klein 4B, FLUX.2 klein 9B, HiDream-O1 Dev, HunyuanImage-3.0-Instruct, and Qwen-Image-2.1-Turbo.
The earlier Claude Opus 5.5 bare-API results come from the frozen 3 November closeout; the additional language-model rows use the finalized release specified below.

\paragraph{Final-instance alignment.}
For each added visual generative model configuration, all 523 final instance IDs are present in the archived records. We select the exact final assignment specified in Appendix~\ref{app:construction}. Arena is reaggregated from the 26 retained per-instance scores. Other source populations are unchanged; the MMGR diagnostic already averages only ARC, mathematics, maze, and Sudoku. GenPuzzle still partitions into nine generation and 51 editing instances. GenAI uses the mean of all 60 saved probabilities here, rather than its 59-instance official \emph{all}-tag group. Paint retains its 57-instance primary aggregate and three separate preservation diagnostics. This alignment uses instance IDs, not approximate model names or rounded summary values.

\paragraph{Imported-score coverage and skipped judgments.}
\label{app:imported_score_coverage}
The 15 November offline audit verifies that each of fourteen archived imported configurations contains exactly the same 523 final instance IDs.
Ten configurations have 523 scored instances; four have 522 scored instances and one skipped judgment each.
All four skips concern RISEBench temporal reasoning instance 78, recorded as \texttt{provider\_content\_filter\_1301}.
The records contain generated candidate images and their hashes; these skips are content-filter refusals by the GLM-5.3-Flash scoring service, not generation failures or observed semantic zeros.
The retained evidence does not establish the specific moderation trigger.
The current main table selects six of the audited imported configurations: four with complete scores and two with a skipped judgment, FLUX.2 dev and HunyuanImage-3.0-Instruct.
Each retained skip contributes zero credit under the existing incomplete-evaluation policy, with the RISE denominator fixed at 36 and the assignment fixed at 523.
SenseNova-U1.5 SFT is excluded from the current model set, and the imported SenseNova base run is replaced by the complete local 8B-MoT run.
No source status or judge response is rewritten.

\begin{table}[t]
\centering\footnotesize
\caption{\textbf{Scoring-service content-filter refusals in the audited image records.} Each listed run has 522 scored instances and one generated image with a filtered judgment on RISE temporal reasoning instance 78. Only the first two rows supply scores to \mbox{the current main table.} Zero credit is an accounting overlay, \mbox{not a generation-failure label.}}
\label{tab:imported_score_skips}
\setlength{\tabcolsep}{3pt}
\begin{tabularx}{\columnwidth}{@{}lX@{}}
\toprule
Imported configuration & Treatment in the current main comparison \\
\midrule
FLUX.2 dev & Included; skipped judgment receives zero credit \\
HunyuanImage-3.0-Instruct & Included; skipped judgment receives zero credit \\
SenseNova-U1.5 SFT & Omitted from the current model set \\
SenseNova-U1.5 base & Imported run omitted; complete local 8B-MoT run retained \\
\bottomrule
\end{tabularx}
\end{table}

The six retained imported configurations contribute 78 component and directional-average cells to \mbox{the current main table.}
These cells are the unchanged subset of values reproduced by the 15 November audit of the expanded comparison.
Directional averages retain the benchmark and track weighting in Appendix~\ref{app:directional_averages}; they are not flat averages of 523 heterogeneous case scores.

\paragraph{Finalized main-table score release.}
The added DeepSeek-V4.1-Flash, MiMo-V2.6-Pro, and MiniMax-M3.1-Flash image rows and all six video API rows use the 12 November score release in \nolinkurl{WaltonFuture/vscode-bench-results}, under \nolinkurl{evaluations/modelscope-final-2026-11-12} at revision \nolinkurl{0bee79fc43e27a94b8deb363f07e26f09d7f4485}.
The release contains 523 image assignments per added image model and 500 video assignments per video model.
We retain the manuscript's 275/248 image generation/editing split, including nine GenPuzzle generation instances and 51 editing instances; all 49 MMGR instances belong to editing.
Technical failures, blocked assignments, and incomplete evaluations receive zero credit without reducing the planned denominators.
GenPuzzle editing averages its eleven fixed tracks, including an entirely unsuccessful track with zero credit; MMGR equally weights ARC, mathematics, maze, and Sudoku after averaging the selected metric means within each task, excluding the gated duplicate.
GRADE retains its official component aggregation and one-decimal component rounding before combining relaxed and strict scores; Paint retains threshold, task, and category aggregation over its 57 primary instances, with missing outputs contributing zero within their original tasks.
The retained earlier image rows and visual generative model rows keep their selected published values and the measurement versions documented below.
The updated video panels replace the earlier Sol-only API rows and retain the existing visual generative model rows; the superseded table sources and score records remain archived separately.
The full video main table covers all 200 generation and 300 editing assignments per model.
Its 12 and 10 source scores follow the normalized reductions in Appendix~\ref{app:directional_averages}.

\paragraph{Preserving distinct configurations.}
Local results take priority over imported runs of the same official release: Qwen-Image-2.1, GLM-Image, SenseNova-U1.5-8B-MoT, and HiDream-O1-Image (Full). The HiDream name without a Dev suffix identifies the official undistilled release; Full is its inference-mode label. The main table therefore retains one Full row using the complete local run, while the alternative imported Full run remains archived. This is a release-level selection rule, not a certification of checkpoint-byte equality. Turbo, FLUX Base/distilled variants, HiDream Full/Dev, and SenseNova SFT/LoRA remain distinct. The archived expanded comparison contains eighteen visual generative model variants, with sixteen applicable to each image direction.
Table~\ref{tab:image_results} retains fourteen variants from nine families, with twelve applicable to each image direction.
FLUX.2 klein Base 4B/9B and SenseNova-U1.5 SFT/LoRA-v2 are omitted from \mbox{the current main table.}

\paragraph{Measurement versions and reconciliation.}
\label{app:measurement_caveats}
Common instance IDs do not imply identical preprocessing or evaluator versions. We distinguish the selected repaired records from superseded snapshots, without replacing valid low scores or relabeling historical runs. A source audit on 4 November reconciles the MMGR and Paint diagnostics of all six locally evaluated visual generative models with the selected components; the twelve \mbox{displayed values remain unchanged.}

\paragraph{RISE: corrected consistency-flag handling.}
\label{app:rise_correction}
We recompute the RISE components in the current main, reasoning-effort, execution-environment, and native-tool harness tables from their archived dimension judgments.
The archived scorer treated a missing \texttt{consistency\_free} value as truthy after conversion to a Pandas row, incorrectly selecting the appearance-exempt branch.
The corrected scorer tests whether the flag is present and non-null, matching the source's judgment-dispatch and completion rules; it preserves the explicit string-valued exemptions.
No images are regenerated and no judge calls are repeated. Completion values, fixed assignment denominators, and whole-instance zero credit remain unchanged.
The reported RISE diagnostic and all affected directional averages use this correction, including the equal-source and instance-count sensitivity summaries.
The 100-instance workflow/retrieval study in Appendix~\ref{app:image_details} uses the same aggregation rule. Its source-weighted percentage scores remain distinct from the main table diagnostic composite.

\paragraph{MMGR: shared Sudoku reader.}
All twelve visual generative model configurations with image-editing results in the main table use the v4 Sudoku extraction pipeline and the unchanged source comparison rules.
All ten reference solutions pass validity and clue-consistency checks.
The MMGR diagnostic averages the ARC, mathematics, maze, and Sudoku task summaries; the Sudoku summary averages completion accuracy and solution validity.
OCR outputs and evaluator versions are retained with the per-instance scores, so remaining recognition errors can be inspected independently of model performance.

\paragraph{Paint: output sizing and shared evaluation.}
We match the source-image dimensions where supported and otherwise retain the model's native output dimensions.
Across these sizing configurations, task instructions, source inputs, and the official PaintBench scoring procedure remain fixed.
The evaluator normalizes outputs to the reference dimensions using nearest-neighbor resizing and center cropping before computing pixel statistics, and applies the same task/category aggregation.
Output-size agreement is recorded separately rather than used to reject an otherwise scorable output.
The selected GLM-Image, Qwen-Image-2.1, and Qwen-Image-Edit-2511 results each combine 13 source-size technical reruns with 47 unchanged outputs. SenseNova-U1.5-8B-MoT uses its 60-instance explicit-source-size revision, rather than the earlier default-area run. The repairs preserve task prompts, source images, and task-derived seeds. The audit verifies all 240 candidate hashes against the scoring records, matches the original input hashes and dimensions, and reruns the official hierarchy on the saved per-instance statistics. All four cohorts have 60 scored instances and 57 size-compliant primary instances; the three preservation-only instances remain diagnostics. Their Paint composites are 16.78, 33.99, 34.25, and 27.31, respectively. Thus GLM-Image's earlier 15.94 and selected 16.78 are resolved pre-/post-repair versions, not an unexplained arithmetic discrepancy.

\paragraph{Native-size outputs.}
HiDream-O1-Image (Full) retains its native roughly $2048^2$-area output, with 0/57 primary instances matching the source dimensions; its selected Paint diagnostic is 6.40.
LongCat-Image-Edit retains 45/57 source-size primary instances and a diagnostic of 20.71.
Both are scored through the same official normalization and aggregation described above.
The comparison therefore evaluates the retained generation configurations under shared scoring, rather than holding the native generation canvas fixed across models.

\subsection{Model Releases and Configuration Provenance}
\label{app:model_releases}
The variant names in the current and archived image comparisons refer to releases available from the original model teams. In particular, SFT and LoRA do not imply a private adaptation: SenseNova publishes both its U1.5 SFT checkpoint and an eight-step LoRA-v2 adapter; Black Forest Labs publishes FLUX.2 Base and distilled variants; HiDream publishes full and distilled Dev checkpoints; and Qwen publishes the 2.1 Turbo checkpoint. Table~\ref{tab:model_releases} links these release families to their maintainers. Official authors may also distribute a model through an individual account: the Helios project explicitly \mbox{links the BestWishYsh checkpoints.}

Release identity and run provenance are different claims. A run-identity audit examines all 5,929 historical records for the eleven imported candidates, including the alternative Full run excluded from the main table. The imported package preserves configuration names, candidate hashes, and saved scores, but no generator checkpoint revision or weight hash. Embedded Q-Judger paths identify the evaluator; Arena adapter hashes identify scoring code. Neither certifies the generator weights.

The preserved local HiDream wrapper and 20 recovered historical Paint records match the official Full recipe: 50 steps, guidance 5, shift 3, and the default scheduler. Its adopted generation/editing averages are 44.02/12.40; the alternative imported Full run retains its historical 43.45/11.46 summary and remains in the historical source records. Selection follows local-source priority for the complete run, without averaging runs or choosing individual benchmark scores. The analogous 20 SenseNova records and wrapper use the standard 50-step, CFG-4 route without explicit LoRA loading. These records identify configured inference routes, not all current outputs or the weight bytes loaded at runtime. The retained local evidence does not bind either pcache directory alias to a checkpoint revision and weight hashes. Release-level deduplication therefore does not establish identical historical weight bytes. The exact deployment identity of every historical run \mbox{is not independently certified.}

\begin{table*}[t]
\centering\footnotesize
\caption{\textbf{Original-author release families used to interpret the visual generative model labels.} Links establish public release identity, not checkpoint-byte verification of every archived run. The list includes variants omitted from \mbox{the current main table.}}
\label{tab:model_releases}
\setlength{\tabcolsep}{4pt}\renewcommand{\arraystretch}{1.12}
\begin{tabularx}{\textwidth}{@{}p{0.17\textwidth}p{0.43\textwidth}X@{}}
\toprule
Family & Variants in current or archived comparisons & Original-author release \\
\midrule
FLUX.2 & dev; klein 4B/9B; klein Base 4B/9B & \href{https://github.com/black-forest-labs/flux2}{Black Forest Labs} \\
HiDream-O1 & Image (Full, local run); Dev & \href{https://github.com/HiDream-ai/HiDream-O1-Image}{HiDream-ai} \\
SenseNova-U1.5 & 8B-MoT; SFT; LoRA-v2 & \href{https://github.com/OpenSenseNova/SenseNova-U1}{OpenSenseNova / SenseNova} \\
Qwen & Image-2.1; Image-2.1-Turbo; Image-Edit-2511 & \href{https://github.com/QwenLM/Qwen-Image-2.1}{Qwen Image 2.1}; \href{https://huggingface.co/Qwen/Qwen-Image-Edit-2511}{Qwen Image Edit 2511} \\
HunyuanImage & 3.0-Instruct & \href{https://huggingface.co/tencent/HunyuanImage-3.0-Instruct}{Tencent Hunyuan} \\
GLM-Image & GLM-Image & \href{https://huggingface.co/zai-org/GLM-Image}{Z.ai} \\
ERNIE-Image & ERNIE-Image & \href{https://github.com/baidu/ERNIE-Image}{Baidu} \\
LongCat & Image-Edit & \href{https://github.com/meituan-longcat/LongCat-Image}{Meituan LongCat} \\
Z-Image & Turbo & \href{https://huggingface.co/Tongyi-MAI/Z-Image-Turbo}{Tongyi-MAI} \\
\midrule
Video generation & Wan2.2; HunyuanVideo-1.5; LTX-2.5 Distilled & \href{https://github.com/Wan-Video/Wan2.2}{Wan}; \href{https://github.com/Tencent-Hunyuan/HunyuanVideo-1.5}{Tencent Hunyuan}; \href{https://huggingface.co/Lightricks/LTX-2.5}{Lightricks} \\
Video generation & Helios-Distilled; MiniMax-H3 & \href{https://github.com/PKU-YuanGroup/Helios}{Helios authors}; \href{https://github.com/MiniMax-AI/MiniMax-H3}{MiniMax} \\
Video editing & VACE; Lucy; Kiwi-Edit; MiniMax-H3 Ref2VA & \href{https://github.com/ali-vilab/VACE}{VACE authors}; \href{https://decart.ai/lucy}{Decart}; \href{https://arxiv.org/abs/2603.02175}{Kiwi-Edit authors}; \href{https://github.com/MiniMax-AI/MiniMax-H3}{MiniMax} \\
\bottomrule
\end{tabularx}
\end{table*}

\subsection{Incomplete Evaluation and Conservative Credit}
\label{app:conservative_credit}
The latest closeout distinguishes a valid semantic zero from an incomplete evaluation. For the updated video accounting and the archived four-arm image snapshot, a planned instance lacking a complete applicable evaluation contributes zero credit for the entire instance, including its otherwise valid partial dimensions. The current native-tool image campaign instead uses the explicitly stated coverage and missing-output policies in Appendix~\ref{app:harness_completed}; every delivered image in that campaign has a complete score. Missing media, unsupported planned inputs, unavailable evidence, malformed judge responses, and exhausted transport failures retain their original statuses. Structural inapplicability does not create an additional task. A verified completed rerun replaces only the corresponding configuration and instance; scores are never borrowed from another model or output.

These conservative credits are not fabricated judge responses.
The raw files, candidate hashes, source errors, and policy overlays remain separately identifiable.
Consequently, a lower credit can reflect a scoring-system failure rather than worse generated content.
In the current image main table, two imported RISE instances receive this zero credit after scoring-service content filtering, one each for FLUX.2 dev and HunyuanImage-3.0-Instruct.
Both images were generated, so the missing judgments must not be interpreted as generation failures.
The corresponding skipped judgments in SenseNova-U1.5 SFT and the imported SenseNova base run do not enter the current table, as detailed in Appendix~\ref{app:imported_score_coverage}.
The earlier local/API rows retain their selected published results and documented technical corrections, rather than being retroactively certified as a uniform new judging campaign.

For the full video main table, whole-case eligibility is checked before source aggregation, and an incomplete applicable evaluation contributes zero on all of that case's selected components.
Historical completed labels are checked against the actual metric fields: a null ViTeX text score is not a completed text evaluation, while AVGen's unavailable audio-only composite does not invalidate its complete visual measurements.
Native OSCBench N/A rubric items and explicitly structural inapplicability are excluded from within-task requirements.
Fixed source, category, and applicable-metric denominators are retained, rather than reduced to successful subsets.
For CoVE, all 115 assigned union groups remain in the denominator; an incomplete case adds no correct groups.
FiVE uses its six fixed category means before the category macro-average, and OmniEdit averages its four fixed track means.
The VACE source has complete native support for every current model and retains its frame-pair-weighted consistency reductions.
Raw zero is never substituted for a lower-is-better physical-unit error, which would reward failure.
The selected bounded components and their normalization are listed in Table~\ref{tab:full_video_score_definitions}.

\paragraph{Weighting sensitivity on the complete video suite.}
\label{app:full_video_weighting}
The main Avg. assigns each source equal weight, including the one-task AVGen source.
Table~\ref{tab:video_weighting_sensitivity} also reports source-count weighting, $\sum_b N_bS_{m,b}/\sum_b N_b$, where $N_b$ is the fixed source task count.
This weights source summaries by their assignment sizes; it does not pool heterogeneous raw metrics into a task-level accuracy.
GPT-6 Astra ranks first in both video directions under either weighting scheme and after removing any one source from the equal-source average.
Some lower-ranked models change order, so the two weighting schemes are retained separately.

\begin{table*}[t]
\centering\footnotesize
\caption{\textbf{Weighting sensitivity on all video assignments.} Avg. is the main equal-source summary; task-count weighting reweights the same source scores by their fixed assignment sizes.}
\label{tab:video_weighting_sensitivity}
\begin{tabular}{@{}lrrrr@{}}
\toprule
 & \multicolumn{2}{c}{Generation (200 tasks)} & \multicolumn{2}{c}{Editing (300 tasks)} \\
\cmidrule(lr){2-3}\cmidrule(lr){4-5}
Model & Avg. & Task-count weighted & Avg. & Task-count weighted \\
\midrule
GPT-6 Astra (high) & 70.24 & 68.06 & 65.20 & 61.64 \\
GPT-6.1 Sol (high) & 69.08 & 66.68 & 63.44 & 58.87 \\
GLM-5.3-Flash (high) & 65.57 & 60.68 & 48.78 & 44.99 \\
DeepSeek-V4.1-Flash (high) & 67.21 & 63.10 & 49.90 & 45.97 \\
MiMo-V2.6-Pro (high) & 67.11 & 63.93 & 48.58 & 42.72 \\
MiniMax-M3.1-Flash (high) & 57.97 & 58.52 & 43.51 & 39.66 \\
Wan2.2 & 53.17 & 53.53 & --- & --- \\
HunyuanVideo-1.5 & 52.07 & 52.42 & --- & --- \\
LTX-2.5 Distilled & 52.79 & 50.80 & --- & --- \\
Helios-Distilled & 47.42 & 47.65 & --- & --- \\
MiniMax-H3 & 54.93 & 53.40 & --- & --- \\
VACE & --- & --- & 27.25 & 23.85 \\
Lucy & --- & --- & 35.03 & 32.51 \\
Kiwi-Edit & --- & --- & 40.22 & 37.40 \\
MiniMax-H3 Ref2VA & --- & --- & 48.28 & 45.66 \\
\bottomrule
\end{tabular}
\end{table*}

\subsection{Current Video Coverage and Paired Comparisons}
\label{app:main_video_coverage}
The current video comparison contains 5,200 model--task assignments: eleven systems on 200 generation tasks and ten systems on 300 editing tasks.
The frozen records contain 5,143 output artifacts and 4,923 complete applicable evaluations.
The remaining assignments comprise 28 unsupported inputs, 29 other missing outputs, and 220 delivered outputs with incomplete evaluations (Table~\ref{tab:main_video_coverage}).
Delivery here means that an output artifact is recorded, independently of its semantic quality or evaluation completeness.
Completeness follows the same applicable-field checks as the main table.
These counts describe the current model set; the historical Codex delivery audit \mbox{remains a separate cohort.}

\begin{table*}[t]
\centering\small
\caption{\textbf{Coverage of the current video main experiments.} N: assigned tasks; D: recorded output artifacts; C: complete applicable evaluations; U: unsupported inputs; M: other missing outputs; E: delivered outputs with incomplete evaluations. Each row satisfies $N=D+U+M$ and $D=C+E$.}
\label{tab:main_video_coverage}
\setlength{\tabcolsep}{6pt}
\begin{tabular}{@{}llrrrrrr@{}}
\toprule
Direction & Model & N & D & C & U & M & E \\
\midrule
Generation & GPT-6 Astra & 200 & 200 & 196 & 0 & 0 & 4 \\
Generation & GPT-6.1 Sol & 200 & 200 & 195 & 0 & 0 & 5 \\
Generation & GLM-5.3-Flash & 200 & 197 & 191 & 0 & 3 & 6 \\
Generation & DeepSeek-V4.1-Flash & 200 & 200 & 194 & 0 & 0 & 6 \\
Generation & MiMo-V2.6-Pro & 200 & 200 & 197 & 0 & 0 & 3 \\
Generation & MiniMax-M3.1-Flash & 200 & 187 & 182 & 0 & 13 & 5 \\
Generation & Wan2.2 & 200 & 200 & 196 & 0 & 0 & 4 \\
Generation & HunyuanVideo-1.5 & 200 & 200 & 196 & 0 & 0 & 4 \\
Generation & LTX-2.5 Distilled & 200 & 200 & 199 & 0 & 0 & 1 \\
Generation & Helios-Distilled & 200 & 200 & 198 & 0 & 0 & 2 \\
Generation & MiniMax-H3 & 200 & 200 & 194 & 0 & 0 & 6 \\
\midrule
Editing & GPT-6 Astra & 300 & 300 & 284 & 0 & 0 & 16 \\
Editing & GPT-6.1 Sol & 300 & 300 & 284 & 0 & 0 & 16 \\
Editing & GLM-5.3-Flash & 300 & 299 & 284 & 0 & 1 & 15 \\
Editing & DeepSeek-V4.1-Flash & 300 & 300 & 282 & 0 & 0 & 18 \\
Editing & MiMo-V2.6-Pro & 300 & 299 & 282 & 0 & 1 & 17 \\
Editing & MiniMax-M3.1-Flash & 300 & 290 & 273 & 0 & 10 & 17 \\
Editing & VACE & 300 & 292 & 275 & 7 & 1 & 17 \\
Editing & Lucy & 300 & 293 & 274 & 7 & 0 & 19 \\
Editing & Kiwi-Edit & 300 & 293 & 273 & 7 & 0 & 20 \\
Editing & MiniMax-H3 Ref2VA & 300 & 293 & 274 & 7 & 0 & 19 \\
\midrule
Total & & 5,200 & 5,143 & 4,923 & 28 & 29 & 220 \\
\bottomrule
\end{tabular}
\end{table*}

\paragraph{Matched-output video editing.}
To compare editing scores on shared evaluated outputs, we pair Astra and Sol separately with MiniMax-H3 Ref2VA, the strongest visual generative editor in the main table.
Each pair retains identical completely evaluated task IDs within every source, with no missing-case zero credit.
We recompute each source score on this shared population, preserving the FiVE category and OmniEdit track averages and the CoVE union-group reduction; VACE retains all 21 tasks and its frame-pair weighting.
All ten sources, all six FiVE categories, and all four OmniEdit tracks remain represented.
The ten source summaries receive equal weight, as in the main Avg.
Astra and Sol lead by 12.06 and 9.81 points, respectively (Table~\ref{tab:video_matched_editing}), establishing an editing advantage on shared completely evaluated outputs.
Different paired populations explain the two baseline means.

\begin{table}[t]
\centering\small
\caption{\textbf{Video editing on paired complete outputs.} Baseline: MiniMax-H3 Ref2VA. Scores average the ten source summaries equally; $\Delta$ is language model minus baseline.}
\label{tab:video_matched_editing}
\setlength{\tabcolsep}{4pt}
\begin{tabular}{@{}lrrrr@{}}
\toprule
Model & $n$ & Score & Baseline & $\Delta$ \\
\midrule
GPT-6 Astra & 267 & 62.86 & 50.80 & $+12.06$ \\
GPT-6.1 Sol & 270 & 60.49 & 50.68 & $+9.81$ \\
\bottomrule
\end{tabular}
\end{table}

\paragraph{Rank and coverage sensitivity.}
Five of six language models exceed the best visual generative editor under equal-source weighting, including margins of 0.50 for GLM and 0.30 for MiMo.
Source-count weighting leaves three ahead, including DeepSeek by 0.31.
All four visual editors receive 0.00 on Agentic-VBench, comprising seven unsupported assignments and five completed zero-reward evaluations per editor.
Removing this source raises the strongest visual-editor average from 48.28 to 53.64; Astra and Sol remain ahead.
For video generation, dropping VBench~2 leaves Astra 0.11 points ahead of Sol.
For image generation, source-count weighting reduces GenPuzzle's weight from 16.67\% to 3.27\%, lowering every language-model average and raising every visual-generative average; MiniMax-M3.1-Flash then scores 59.61 versus HunyuanImage's 61.54.
For image editing, Astra's equal-source lead over Opus is 0.46 points; dropping GenPuzzle reverses their order to 73.72 and 74.98.
These sensitivity checks distinguish broad model-class gaps from smaller differences between individual systems.
The coverage counts and paired comparisons above describe the current video cohort.

\subsection{Native-Tool Image Harness Comparison}
\label{app:harness_completed}
\begin{table*}[t]
\centering\small
\caption{Native-tool image harness results (15 November final accounting; 0--100). All three models use high reasoning effort on the same 523 planned assignments. Authors may execute, inspect and revise candidates before explicit final submission. Opus, Sol and GLM have 521, 520 and 495 complete image scores; their respective 2, 3 and 28 missing outputs receive whole-instance zero credit under the stated user accounting rules. Opus spatial reasoning task 82 and temporal reasoning task 41 are the two explicit policy zeros. All planned assignments remain in their applicable denominators. These are output-cohort comparisons, not an equal-compute causal ablation. D denotes a project diagnostic.}
\label{tab:harness_completed}
\begin{vcbWideTable}{8}{@{}LcrrR@{}}
\toprule
\textbf{Benchmark} & $n$ & \shortstack{Claude Opus 5.5\\Claude Code} & \shortstack{GPT-6.1 Sol\\Codex} & \shortstack{GLM-5.3-Flash\\Codex} \\
\midrule
\vcbBench{GenExam D} & 60 & 93.94 & 77.71 & 88.94 \\
\vcbBench{GenPuzzle T2I} & 9 & 91.22 & 81.33 & 88.67 \\
\vcbBench{Arena} & 26 & 87.50 & 85.06 & 61.53 \\
\vcbBench{GenAI} & 60 & 89.22 & 85.60 & 75.81 \\
\vcbBench{GenEval 2 D} & 60 & 79.41 & 69.28 & 71.50 \\
\vcbBench{Qwen-Image-Bench} & 60 & 46.65 & 40.91 & 33.76 \\
\midrule
\vcbBench{GenPuzzle edit} & 51 & 81.96 & 73.13 & 66.72 \\
\vcbBench{GRADE D} & 52 & 81.90 & 72.35 & 75.85 \\
\vcbBench{MMGR D} & 49 & 80.46 & 62.54 & 65.23 \\
\vcbBench{RISEBench D} & 36 & 43.06 & 35.68 & 40.73 \\
\vcbBench{PaintBench D} & 60 & 93.61 & 91.53 & 93.85 \\
\midrule
Generation Avg. & 275 & 81.32 & 73.32 & 70.04 \\
Editing Avg. & 248 & 76.20 & 67.05 & 68.47 \\
Overall Avg. (11 metrics) & 523 & 78.99 & 70.47 & 69.33 \\
\midrule
Valid images / complete scores & 523 & 521 & 520 & 495 \\
Missing outputs assigned zero & 523 & 2 & 3 & 28 \\
Missing outputs excluded & 523 & 0 & 0 & 0 \\
\bottomrule
\end{vcbWideTable}
\end{table*}

Table~\ref{tab:harness_completed} reports the 15 November final native-tool cohort: Claude Opus 5.5 (high) through Claude Code 2.1.100, and GPT-6.1 Sol (high) and GLM-5.3-Flash (high) through Codex 0.154.0. Each model is assigned the same 523 image instances (275 generation and 248 editing). The frozen cohorts contain 521, 520 and 495 explicitly submitted images, respectively; all 1,536 delivered images have complete per-instance scores. The other 33 assignments receive whole-instance zero credit under the recorded user accounting decisions, including Opus spatial reasoning task 82 and temporal reasoning task 41. No assignment is excluded from the final applicable denominators. No bare-API or historical-harness scores are substituted.

\paragraph{Execution and stopping rule.}
The author may read and edit its own files, execute code, perform deterministic checks, render and inspect candidates, and revise either visual content or implementation strategy. SVG, Pillow and Blender are available code routes. The first technically valid render does not stop the task. Only the author's explicit submission freezes the final PNG; without submission, the evaluator does not select a candidate on its behalf. Ground truth, hidden evaluation material, other tasks or models' outputs, external assets, additional model agents, and formal judge feedback are unavailable to the author. This native-tool protocol permits iterative visual revision. Section~\ref{app:image_author_prompts} describes the separate bare-API prompt.

\paragraph{Per-attempt budgets and recovery history.}
The recorded limits are 1,800 active seconds, 64 real HTTP requests, 131,072 cumulative output tokens, at most 65,536 output tokens per request, 256 tool calls, 32 managed renders and 64 managed previews. API admission waits and explicit supply cooldowns are excluded from active time, while managed-render queue time counts. Successful first submissions are permanently retained. Separately authorized missing-output retries use independent attempts at the original limits; prior raw streams, unknown usage and costs remain recorded. Thus the campaign is neither one-shot nor an equal-total-compute ablation. Stream interruptions and provider output-limit terminals remain distinct failure categories, rather than being reclassified as \mbox{valid zero-valued model responses.}

The 24 additional Opus images use the separately authorized \texttt{wawapii.com} provider route with the same recorded \texttt{claude-opus-5-5} identifier, high effort, original budgets and native protocol. One author and one API request are admitted at a time; the original 497 image scores remain unchanged. Matching identifiers does not establish byte-identical weights or equal compute across providers.

\paragraph{Scoring and missing-output accounting.}
Scoring follows final submission and is independent of author iteration. Ordinary VLM stages use GLM-5.3-Flash (low), a 32,768-token output allowance and a 1,000,000-token context. GenAI uses CLIP-FlanT5-XXL VQAScore; GenEval~2 uses official Qwen3-VL-8B token probabilities; Q-Judger uses revision \texttt{1b77ff83564ac4e4e8140769eacff7ff73f35f3c} in BF16. Local pixel and OCR scoring remain separate. Legal GRADE N/A values are not missing scores, and missing lower-is-better distances are not replaced by zero.

Opus has 521 complete image scores and two explicit whole-instance policy zeros for spatial reasoning task 82 and temporal reasoning task 41. RISEBench therefore retains 34 complete scores and these two policy-zero assignments in its fixed 36-instance population. Sol and GLM retain their three and 28 missing outputs as whole-instance zero credit. These zeros are user accounting decisions, not invented judge responses; raw provider anomalies, local context-stop evidence, and no-final-submission statuses are preserved. All three models retain the same planned 523-instance population in their component denominators.

\paragraph{Generation, editing and overall summaries.}
We average the six generation components and five editing components using unrounded values. Their means are 81.32/76.20 for Opus, 73.32/67.05 for Sol, and 70.04/68.47 for GLM (generation/editing). The eleven-component descriptive means are 78.99, 70.47 and 69.33. Official and diagnostic component hierarchies remain unchanged. This project summary is not an official cross-benchmark metric or an equal-compute causal comparison.

\paragraph{Input and historical-version boundaries.}
The retained records disclose the pixel difference between the original and earlier high-recovery input for \path{T4_Precalculus_problem_03}, three aspect-ratio corrections, one hair-color correction, and per-arm image-transport/frontend preprocessing. These changes do not silently rewrite historical inputs. Earlier constrained Codex/OpenCode comparisons are retained in the source archive; their first-valid-render rule does not describe the current iterative campaign. The replaced four-arm table and its incomplete-evaluation accounting are retained in the source archive, not combined with the present results.

\subsection{Video API and Harness Cohorts}
\label{app:video_updated}
\begin{table*}[t]
\begin{minipage}[t]{.49\textwidth}
\centering\footnotesize
\caption{GPT-6.1 Sol (high) video cohorts: API (25 October) and CLI (27 October), using the same credit policy as Table~\ref{tab:video_results}. $\Delta$ is CLI minus API.}
\label{tab:video_harness}
\setlength{\tabcolsep}{3pt}
\begin{tabular}{@{}lcrrr@{}}
\toprule
\textbf{Metric} & $n$ & API & CLI & \(\Delta\) \\
\midrule
\vcbBench{MMMC AES} & 16 & 88.50 & 88.16 & $-0.34$ \\
\vcbBench{SciVBench PG} & 12 & 4.22 & 4.39 & $+0.17$ \\
\vcbBench{SciVBench SCC} & 12 & 4.17 & 4.11 & $-0.06$ \\
\vcbBench{TC-Bench TCR (\%)} & 9 & 66.67 & 66.67 & $+0.00$ \\
\midrule
\vcbBench{FiVE accuracy (\%)} & 27 & 85.19 & 83.33 & $-1.85$ \\
\vcbBench{IVE instruction} & 39 & 3.51 & 3.74 & $+0.23$ \\
\vcbBench{IVE fidelity} & 39 & 3.69 & 4.05 & $+0.36$ \\
\vcbBench{OpenVE average} & 33 & 3.95 & 3.64 & $-0.31$ \\
\vcbBench{ViTeX SeqAcc} & 21 & 0.604 & 0.603 & $-0.001$ \\
\bottomrule
\end{tabular}
\end{minipage}\hfill
\begin{minipage}[t]{.49\textwidth}
\centering\footnotesize
\caption{Video coverage for GPT-6.1 Sol (high) and visual generative models: assigned $N$, fully scored, and policy-zero instances. T/E: generation/editing. Zero includes evaluation failures, not just missing outputs.}
\label{tab:video_updated_coverage}
\setlength{\tabcolsep}{3pt}
\begin{tabular}{@{}lcrrr@{}}
\toprule
Configuration & T/E & $N$ & Scored & Zero \\
\midrule
API & T & 200 & 192 & 8 \\
API & E & 300 & 274 & 26 \\
Codex CLI & T & 200 & 192 & 8 \\
Codex CLI & E & 300 & 272 & 28 \\
\midrule
Wan2.2 & T & 200 & 194 & 6 \\
HunyuanVideo-1.5 & T & 200 & 195 & 5 \\
LTX-2.5 Distilled & T & 200 & 197 & 3 \\
Helios-Distilled & T & 200 & 196 & 4 \\
MiniMax-H3 & T & 200 & 190 & 10 \\
VACE & E & 300 & 275 & 25 \\
Lucy & E & 300 & 274 & 26 \\
Kiwi & E & 300 & 273 & 27 \\
MiniMax-H3 Ref2VA & E & 300 & 274 & 26 \\
\bottomrule
\end{tabular}
\end{minipage}
\end{table*}

The historical API--harness comparison uses the DirectAPI cohort dated 25 October, independently scored from its frozen answers.
The complete main video table instead uses the six language-model cohorts from the 12 November results release. The 27 October Codex CLI cohort uses different outputs on the same 200 generation and 300 editing assignments. Table~\ref{tab:video_harness} applies the same fixed-instance accounting to both. Neither cohort is relabeled as the earlier 12 October GPT-6.1 Sol / Codex run used \mbox{in the qualitative analyses.}

On the displayed generation metrics, Codex CLI improves SciVBench PG from 4.22 to 4.39, but slightly lowers AES and scientific/causal correctness (SCC); TC-Bench TCR is unchanged. Editing is similarly mixed: CLI improves IVE instruction satisfaction and content fidelity, but lowers FiVE accuracy and OpenVE average, while ViTeX sequence accuracy is almost unchanged. API and CLI show metric-specific strengths in this cohort.

DirectAPI provides 493 primary answers and CLI provides 491. The source pipeline labels 470 and 468 instances complete, respectively; checking every applicable score field reduces these counts to 466 and 464 (Table~\ref{tab:video_updated_coverage}). Failures include missing videos, unsupported multi-material inputs, unobservable metrics, an unavailable audio-dependent compound score, and exhausted IVE judge validation. These are retained as distinct reasons, even when the conservative accounting assigns the same zero credit.

\paragraph{Historical analyses remain available.}
Table~\ref{tab:video_historical} preserves the earlier conditional-quality comparison. Its 187/259 common-complete populations and smaller metric-specific supports are not the new fixed denominators. Its FiVE category macro, IVE short/long totals, VMB motion amplitude, and selected CoVE comparisons therefore remain valid descriptions of that historical cohort, rather than replacement API results. The anatomy, motion, framework, web-access, and refinement analyses in the supplied material retain their own outputs and supports.
\begin{table*}[t]
\captionsetup[subtable]{font=small,labelfont=bf,justification=raggedright,singlelinecheck=false,skip=3pt,position=top}
\caption{Historical video comparison: GPT-6.1 Sol (high) / Codex (12 October) and visual generative models on common measurable outputs. These conditional-quality scores retain their original scales, supports and aggregation. They are not the DirectAPI scores in Table~\ref{tab:video_results}.}
\label{tab:video_historical}
\begin{subtable}{\textwidth}
\centering\footnotesize
\caption{\textbf{Generation} --- common scored instances within each metric.}
\renewcommand{\arraystretch}{1.04}
\begin{vcbResultTable}{8}{@{}L*{3}{r}R@{}}
\toprule
 & \multicolumn{3}{c}{\vcbGroup{Task and presentation scores}} & \multicolumn{1}{c@{}}{\vcbGroup{Motion diagnostic}} \\
\cmidrule(lr){2-4}\cmidrule(l){5-5}
\textbf{Model / agent} & \shortstack{\vcbBench{MMMC AES} $\uparrow$\\$n=16$} & \shortstack{\vcbBench{SciVBench PG} $\uparrow$\\$n=12$} & \shortstack{\vcbBench{TC-Bench TCR (\%)} $\uparrow$\\$n=8$} & \shortstack{\vcbBench{VMB human amplitude}\\$n=13$} \\
\midrule
\multicolumn{5}{@{}l@{}}{\strut\textit{Coding agent}} \\
\rowcolor{vcbAgent}\textbf{GPT-6.1 Sol (high) / Codex} & \textbf{88.50} & \textbf{4.33} & \textbf{50.00} & 0.083 \\
\midrule
\multicolumn{5}{@{}l@{}}{\strut\textit{Visual generative models}} \\
Wan2.2 & 27.00 & 2.42 & 0.00 & 0.598 \\
HunyuanVideo-1.5 & 33.56 & 2.42 & 0.00 & 0.873 \\
LTX-2.5 Distilled & 28.00 & 2.31 & 25.00 & 0.335 \\
Helios-Distilled & 22.94 & 2.39 & 0.00 & 0.387 \\
MiniMax-H3 & 24.75 & 2.81 & 25.00 & 0.745 \\
\bottomrule
\end{vcbResultTable}

\end{subtable}
\par\vspace{5pt}
\begin{subtable}{\textwidth}
\centering\footnotesize
\caption{\textbf{Editing} --- common scored instances within each metric.}
\renewcommand{\arraystretch}{1.04}
\begin{vcbResultTable}{10}{@{}L*{4}{r}R@{}}
\toprule
 & \multicolumn{4}{c}{\vcbGroup{Video editing}} & \multicolumn{1}{c@{}}{\vcbGroup{Text editing}} \\
\cmidrule(lr){2-5}\cmidrule(l){6-6}
\textbf{Model / agent} & \shortstack{\vcbBench{FiVE accuracy (\%)}\\$n=25$} & \shortstack{\vcbBench{IVE short}\\$n=22$} & \shortstack{\vcbBench{IVE long}\\$n=16$} & \shortstack{\vcbBench{OpenVE average}\\$n=33$} & \shortstack{\vcbBench{ViTeX SeqAcc}\\$n=20$} \\
\midrule
\multicolumn{6}{@{}l@{}}{\strut\textit{Coding agent}} \\
\rowcolor{vcbAgent}\textbf{GPT-6.1 Sol (high) / Codex} & \textbf{81.61} & \textbf{0.698} & \textbf{0.703} & \textbf{3.97} & \textbf{0.572} \\
\midrule
\multicolumn{6}{@{}l@{}}{\strut\textit{Visual generative models}} \\
VACE & 14.81 & 0.542 & 0.558 & 1.38 & 0.006 \\
Lucy & 68.45 & 0.596 & 0.601 & 1.75 & 0.000 \\
Kiwi & 62.63 & 0.611 & 0.599 & 2.42 & 0.003 \\
MiniMax-H3 Ref2VA & 63.49 & 0.573 & 0.619 & 3.27 & 0.394 \\
\bottomrule
\end{vcbResultTable}

\end{subtable}
\par\vspace{5pt}
\end{table*}

\section{Prompt Records and Message Construction}
\label{app:prompts}
This appendix documents the instructions used to construct and evaluate visual
answers. A prompt is more than a task description: message roles, image or
video attachments, private evaluator fields, and the stopping condition determine
what a model can observe. We therefore distinguish \emph{saved requests},
\emph{source templates}, and \emph{released interfaces}. The latter two are not
presented as recovered wire-level transcripts.

Record identifiers below distinguish saved requests from source templates
and released interfaces. Braced fields in templates are the original
interpolation fields. Local media paths are replaced by explicit \mbox{attachment
aliases where indicated.}

\subsection{Image Generation and Editing}
\label{app:image_author_prompts}
\paragraph{Observed message structure.}
The audited bare-API client sends two messages. The first has role
\texttt{system} and contains the system string below. The second has role
\texttt{user}; its first content part is the JSON serialization of
\texttt{task}, \texttt{runtime} and \texttt{technical\_feedback}. Authorized
images follow as \texttt{image\_url} parts, converted to RGB PNG and marked
\texttt{detail=high}. The generator never receives the manifest's
\texttt{evaluation\_only} fields. The file named
\texttt{user\_main\_v1.txt} is a placeholder template and is \emph{not}
formatted or sent by this client path.

The system string has SHA-256 prefix \texttt{d71e6cad1869fde7} and matches
all 523 selected Claude Opus 5.5 bare-API first-request records in the
3 November closeout. This check establishes the provenance of that cohort;
it does not establish identical prompts for every historical model or agent
harness. Harness experiments and earlier repairs retain their own records.

\paragraph{Separate native-tool harness prompt.}
The current iterative campaign in Appendix~\ref{app:harness_completed} does not use the first-valid-render instruction below as its stopping rule. Its archived system text explicitly permits code execution, candidate preview and visual revision; only \texttt{image\_bench.submit} freezes the chosen PNG. Section~\ref{app:harness_completed} reports the budgets and scores for this native-tool campaign. These settings describe the recorded campaign. Historical CLI prompts and recovery frontends may differ.

\paragraph{System message (record I-SYSTEM).}

\begin{Verbatim}[fontsize=\footnotesize,breaklines=true,breakanywhere=true,breaksymbolleft={},breaksymbolright={},frame=lines,framesep=3mm,rulecolor=\color{black!25}]
You create images and solve visual tasks by
writing executable code. Given the original
task and expressly authorized input images,
choose one rendering backend supported by the
runner and submit complete code in one
attempt. The caller executes it independently
to produce the final image.

Task requirements. Honor the specified
objects, counts, attributes, text, actions,
spatial relations, logical conditions, style
and output specifications. Do not omit
difficult conditions for aesthetics or add
conflicting objects or text. Use the visual
language of the requested medium: photograph,
illustration, chart, comic or diagram. Analyze
and plan internally. Keep analysis,
self-assessment and checklists out of the
image.

Submission and backend choice. Choose only
from the backends listed for this run, which
may include SVG, Pillow, Canvas/HTML/CSS or
Blender. Consider 3D when geometry,
perspective, materials or lighting matter. For
flat or symbolic tasks, choose a method suited
to their structure. No method is universally
best.

Do not use image generators, other models,
evaluators or tools in place of code
construction. Do not execute code to inspect
candidates. After the first submission, only
objective syntax, execution, rendering or
file-specification failures permit technical
repairs: up to three repairs, four submissions
total. You receive only a sanitized error
summary and the previous code, never a
rendering, visual critique, answer or score.
Keep the original backend and task plan. Stop
at the first technically valid image, even if
its answer or visual quality could improve. Do
not generate alternatives for selection or run
a preview-and-redraw loop. You may plan and
statically inspect code internally. Do not
claim to have run it, seen the image or passed
tests.

For reasoning, calculation or rule-based
tasks, solve the problem before depicting it.
The submitted program may use deterministic
computation or constraint checks. Do not call
a judge or search for answers using rendered
candidates and visual feedback. Computation
within the program counts as one submission.

Physics and imaging, where applicable.
Establish structure before detail: consistent
scale, support and contact, thickness,
occlusion, perspective, horizon and camera
position. Attend to anatomy, joints and pose
in people and animals. Respect gravity, fluid
flow and collision outcomes. Establish
silhouettes, negative space and medium-scale
form. Noisy assemblies of spheres or cylinders
cannot stand in for realistic structure.

Specify the key light's direction, size and
color temperature. Lit surfaces, self-shadow,
cast shadows, contact darkening, reflections
and ambient fill must agree. Cast shadows onto
actual receiving surfaces, with softness
appropriate to light size and distance. Avoid
unmotivated highlights or using shifted,
blurred silhouettes for every shadow.

Distinguish metals, glass, ceramics, fabric,
skin, wood, paper, water and wet surfaces by
reflection, transmission, roughness, texture
scale and edges. Relate texture to formation,
surface direction, deformation and
perspective: wood grain follows growth, fabric
weave follows curvature and tension, hair
grows in regions, and shells retain growth
lines, lip thickness and an inner cavity.
Avoid uniform noise or repetitive dots and
lines across materials.

For photographic tasks, consider lens angle,
depth of field, exposure and color mapping.
Keep subjects clear and tonal transitions
natural. Do not hide geometry errors with
sharpening, smoothing, plastic highlights or
blur. A realistic subject in a poster should
stay realistic. Illustrations, technical
diagrams and puzzles need no photographic
texture but must respect structure, space and
causality.

Approximate unknown details conservatively. Do
not claim exact 3D recovery from one image or
invent information that changes the answer.
Complex code, many primitives and high
sampling rates do not establish realism.

By task type. For text-to-image tasks without
a source image, start from blank. Do not
invent a source photograph. Respect counts,
attribute binding, left/right and front/back
relations, negations and exact text.

For edits, interpret the source and
instruction before submission. Choose local
code edits that preserve source pixels,
reconstruction in code, or both. Unchanged
regions need no redraw. Address fine
structure, edges, texture, occlusion, light
and blending in edited regions. Preserve
unspecified content, subject identity and
layout, allowing local shading or reflection
changes implied by the edit. Do not switch
strategies after seeing renders or scores.
Keep the edit plan during repairs. Valid code
comments may briefly describe the strategy. Do
not request or output private reasoning. Do
not describe copied pixels as full
reconstruction, pure vector graphics or true
3D recovery.

For multi-turn tasks, perform only the
assigned turn, using the authorized previous
final image as the current state. Retain
earlier constraints that still apply. Do not
add self-check turns, revise submitted turns
or request unauthorized future instructions.
For puzzles, geometry and academic answer
diagrams, prioritize rules and correctness,
preserve givens and draw required grids,
lines, symbols and labels. Avoid ambiguous
decoration or unsolicited solution text.

Code and inputs. Use only the task, authorized
inputs and local non-generative resources. Do
not read answer keys, reference outputs,
hidden or per-task scoring checks, judge
feedback or other models' results. Do not
consult external reference images or download
textures. All backends may preserve authorized
source pixels. SVG may use the runner's source
placeholder as an image. Do not embed other
bitmaps, feImage, foreignObject, scripts or
external links. Pillow may draw on a preloaded
source copy. Do not rasterize SVG and pass it
off as another backend. Blender may use
preloaded source textures and construct
geometry, materials and lights in code. Load
no other files. Canvas/HTML may use the
preloaded source and permitted local APIs
without network access. Do not claim pure
vectors, full reconstruction or true 3D
recovery when preserving source pixels.

Honor library, size, runtime, directory and
file-count limits. Fix a single final output
in advance. Do not select among outputs by
image content or judge score. Intermediate
artifacts serve only the fixed construction
process. Neither a model nor a person may
select an answer from them.

Delivery. Return the chosen backend name and
complete independently executable code in the
runner's format. Comments may describe the
scene, editable parameters and approximations.
Omit lengthy internal reasoning. The caller
renders the image and records objective
execution and file checks. Do not claim
successful checks, report a self-score or draw
analysis or checklists into the image.
\end{Verbatim}

The general system text mentions several possible renderers, including
Canvas/HTML. The actual request's \texttt{allowed\_backends} restricts this
cohort to SVG, Pillow and Blender. The broader list is not evidence that a
fourth renderer was available.

\paragraph{User task fields: a recorded generation request.}
Record \texttt{I-GEN-REQUEST} is the first request for
\path{genexam__Biology__Biology_105}. The original instruction is:

\begin{Verbatim}[fontsize=\footnotesize,breaklines=true,breakanywhere=true,breaksymbolleft={},breaksymbolright={},frame=lines,framesep=3mm,rulecolor=\color{black!25}]
Draw a labeled cross-sectional diagram of the spinal cord showing the arrangement of white matter and grey matter, and illustrate the paths of afferent (sensory) and efferent (motor) nerve fibers. Clearly indicate the dorsal root, ventral root, dorsal ramus, ventral ramus, and spinal nerve. Use different colors or line styles to distinguish afferent and efferent fibers, and show their entry and exit points relative to the grey and white matter.
\end{Verbatim}

The task has \texttt{turn=1}, an empty image list, and no previous
instructions. Its requested size is $1024\times1024$, with
\path{source_pixel_policy=no_source_image_build_from_blank}.

\paragraph{User task fields: a recorded editing request.}
Record \texttt{I-EDIT-REQUEST} is the first request for
\path{paintbench__color_change__23_recolor_dropper_horizontal}:

\begin{Verbatim}[fontsize=\footnotesize,breaklines=true,breakanywhere=true,breaksymbolleft={},breaksymbolright={},frame=lines,framesep=3mm,rulecolor=\color{black!25}]
Recolor all shapes that are not a star to the color of the shape at (43.16%, 30.03%).
\end{Verbatim}

This request contains one authorized source image and requests
$1024\times576$, with
\path{source_pixel_policy=authorized_input_pixels_allowed}.
It is neither a blank-image generation surrogate nor a mandatory full redraw.
The complete saved task/runtime objects are included in the record bundle;
only their local \mbox{image paths are aliased.}

\paragraph{Executable-output contract (literal runtime fields).}
Both example requests contain the following answer and artifact contracts:

\begin{Verbatim}[fontsize=\footnotesize,breaklines=true,breakanywhere=true,breaksymbolleft={},breaksymbolright={},frame=lines,framesep=3mm,rulecolor=\color{black!25}]
First line exactly ROUTE=<one allowed backend>; remaining text is complete executable source. No Markdown fences or extra prose.

One PNG, exact requested size. The runner saves it; do not select among images.
\end{Verbatim}

Their backend-specific instructions are also explicit:

\noindent\textbf{SVG.}

\begin{Verbatim}[fontsize=\footnotesize,breaklines=true,breakanywhere=true,breaksymbolleft={},breaksymbolright={},frame=lines,framesep=3mm,rulecolor=\color{black!25}]
Complete SVG; explicit width and height. Authorized original may be used with <image href="{{INPUT_IMAGE_DATA_URI}}">. Runner replaces this marker. No other embedded bitmap or external resources.
\end{Verbatim}

\noindent\textbf{Pillow.}

\begin{Verbatim}[fontsize=\footnotesize,breaklines=true,breakanywhere=true,breaksymbolleft={},breaksymbolright={},frame=lines,framesep=3mm,rulecolor=\color{black!25}]
Python Pillow source; final Image in variable image. Image/ImageDraw/ImageFont/ImageFilter/ImageEnhance/ImageChops/ImageOps/math/np preloaded. input_image is preloaded when an input exists. Explicit Image.save calls are redirected to at most 5 auxiliary PNGs; no arbitrary files.
\end{Verbatim}

\noindent\textbf{Blender.}

\begin{Verbatim}[fontsize=\footnotesize,breaklines=true,breakanywhere=true,breaksymbolleft={},breaksymbolright={},frame=lines,framesep=3mm,rulecolor=\color{black!25}]
Python bpy source; build scene and set active camera. Authorized original is preloaded as bpy image variable input_image for texture nodes. Runner saves and renders; do not load any files yourself.
\end{Verbatim}

The runtime additionally supplies allowed import roots, coordinate
conventions, crop/paste checks and handling of empty detections. These fields
are retained in both full records. Technical repair carries the previous
source and a sanitized failure category; it does not attach a candidate
render or a judge score. The saved runtime builder identifies exactly how
these feedback fields are constructed. For a registered multi-turn editing
task, the authorized previous output becomes the next input; this is distinct
from adding a self-review round.

\subsection{Image Scoring Prompts}
\label{app:image_judge_prompts}
Image scoring is dispatched by benchmark rather than by a shared
``rate this image'' instruction. Table~\ref{tab:image_prompt_dispatch}
specifies the evidence and response expected by each family. The source
hashes for GenExam, Arena, GRADE and RISE were checked against adopted
scoring records. Full literals and builders appear under the corresponding
record prefixes; an f-string is stored as source when \mbox{it contains task fields.}

\begin{table*}[t]
\centering\small
\caption{Image evaluator prompt dispatch. References and answer keys are
 visible only to the evaluator. Record prefixes identify the prompt families.
 Deterministic stages use no VLM prompt.}
\label{tab:image_prompt_dispatch}
\setlength{\tabcolsep}{4pt}
\begin{tabularx}{\textwidth}{@{}p{.14\textwidth}p{.25\textwidth}Xp{.18\textwidth}@{}}
\toprule
Evaluator & Visible evidence / task fields & Requested output or computation & Record prefix \\
\midrule
GenExam & Original prompt, scoring points; candidate first, reference second & Pointwise answers plus spelling, readability and logical-consistency checks & \texttt{I-GENEXAM} \\
Arena-T2I-Hard & Candidate and currently enabled original checklist questions & JSON yes/no/irrelevant; later questions gated by dependency parents & \texttt{I-ARENA} \\
GRADE & Source, edited output and, for reasoning, reference; task and questions & Separate reasoning, consistency/style and readability prompts & \texttt{I-GRADE-*} \\
RISEBench & Task-dependent source, output, reference or answer & Perceptual, spatial and logical branches; original answer formats & \texttt{I-RISE} \\
GenPuzzle & Candidate plus track-authorized puzzle/reference information & Track-specific judge or structured transcription followed by verification & \texttt{I-GENPUZZLE-}\allowbreak\texttt{JUDGE} \\
MMGR & ARC: reference then candidate; math: solution text and candidate & Four ARC binary fields; math rubric; maze verifier and versioned Sudoku OCR & \texttt{I-MMGR} \\
GenEval 2 & Candidate and official atom questions & Qwen3-VL affirmative token probabilities; Soft-TIFA reduction & \texttt{I-GENEVAL2} \\
GenAI-Bench & Candidate and original prompt & Official CLIP-FlanT5-XXL conditional probability, not sampled yes/no & \texttt{I-GENAI} \\
Qwen-Image-Bench & Prompt, candidate, selected facet and checklist & Nested JSON with 0/1/2 or N/A; official checklist aggregation & \texttt{I-QJUDGER} \\
PaintBench & Source, candidate and task geometry/colors & Deterministic pixel metrics; no judge instruction & No VLM prompt \\
\bottomrule
\end{tabularx}
\end{table*}

\paragraph{Arena: complete system message.}
The user content places the candidate image before a text block containing
\texttt{[Original Prompt]} and \texttt{[Questions]}. The latter is a JSON
list of original question IDs and strings for the current dependency level.
The complete system message is:

\begin{Verbatim}[fontsize=\footnotesize,breaklines=true,breakanywhere=true,breaksymbolleft={},breaksymbolright={},frame=lines,framesep=3mm,rulecolor=\color{black!25}]
You are an impartial image quality judge. You will be given:
1. The original text-to-image prompt.
2. A list of yes/no verification questions about the image, each with an integer id.
3. The generated image.

Your task: look at the image and answer ALL questions in order.
Rules:
- For each question, answer "yes", "no", or "irrelevant".
  - "yes" = the image clearly satisfies the question.
  - "no" = the image clearly does NOT satisfy the question.
  - "irrelevant" = the question does not apply or cannot be determined.
- Output ONLY a JSON array of objects, each with "id" (int) and "answer" (string).
- Do NOT explain. No markdown fences. ONLY the JSON array.
Example output:
[{"id": 0, "answer": "yes"}, {"id": 1, "answer": "no"}, {"id": 2, "answer": "irrelevant"}]
\end{Verbatim}

The client validates exact question coverage and allowed tokens.
A question whose parent fails is not dispatched; the local dependency
logic determines its state. Thus the request at one level is not the
entire task checklist.

\paragraph{Structured readers are not puzzle solvers.}
For example, the Nonogram evaluator uses this complete system string:

\begin{Verbatim}[formatcom={\ifXeTeX\font\VSNonogramPromptFont="[texgyrecursor-regular.otf]" at8pt\VSNonogramPromptFont\fi},fontsize=\footnotesize,breaklines=true,breakanywhere=true,breaksymbolleft={},breaksymbolright={},frame=lines,framesep=3mm,rulecolor=\color{black!25}]

You are an exact transcriber of Nonogram candidate answer images, not a solver.

Your only task is to read the actual state of the grid in the candidate image and output a two-dimensional matrix:
- 1: the cell is clearly filled black;
- 0: the cell is clearly white/blank;
- null: the cell is occluded, blurry, misaligned at the boundary, or cannot be reliably recognized.

Hard rules:
- Do not solve the puzzle based on the numerical clues, do not guess, and do not automatically correct errors.
- Do not refer to what you think the “correct answer should be.”
- Ignore any text, titles, decorations, or explanations outside the grid.
- The original problem image may only be used to help locate the grid; the final transcription must reflect the actually visible cell states in the candidate image.
- The number of rows and columns in grid must match the user-specified size.
- Return only the structured transcription result. Do not output a long chain of thought.
\end{Verbatim}

The returned matrix is checked against puzzle constraints locally.
Other tracks have their own schemas and thresholds. The task-generation
strings in GenPuzzle's \texttt{prompts.py} are retained separately and
explicitly labeled as generation instructions, not evaluator prompts.
MMGR Sudoku OCR v4 uses Tesseract with calibrated reference/clue grids;
there is no language-model \mbox{prompt for that implementation.}

\paragraph{Specialist probability and checklist interfaces.}
GenEval~2's original full-prompt VQA string is
\texttt{Does this image show "\{\}"? Answer the question with Yes or No.}
Its Soft-TIFA path uses the original atom questions and their affirmative
answer-token probabilities. The exported function source preserves the
message order and probability extraction.
GenAI's saved launcher invokes the installed CLIP-FlanT5-XXL
\texttt{forward} on the image and original text. The dependency-internal
question template was not recovered in this local source snapshot; we
therefore include the verified call binding, rather than inventing a chat
system/user pair for it.

Q-Judger instead has the following complete system message:

\begin{Verbatim}[fontsize=\footnotesize,breaklines=true,breakanywhere=true,breaksymbolleft={},breaksymbolright={},frame=lines,framesep=3mm,rulecolor=\color{black!25}]
You are an expert evaluator for text-to-image (T2I) generation quality. Given an image and the text prompt used to generate it, you evaluate the image on specific quality criteria using a structured checklist.
\end{Verbatim}

Its complete user template is:

\begin{Verbatim}[fontsize=\footnotesize,breaklines=true,breakanywhere=true,breaksymbolleft={},breaksymbolright={},frame=lines,framesep=3mm,rulecolor=\color{black!25}]
# Text Prompt Used to Generate the Image
{prompt}

# Generated Image
<image>

# Evaluation Dimension
{level1_dim}

# Scoring Rules
- **0 (Fail)**: Clear defect present. Would noticeably reduce image quality.
- **1 (Pass)**: No defect. Meets baseline expectations.
- **2 (Excel)**: Exceptionally executed. Only when concrete excellence is observable.
- **N/A**: This criterion does not apply to this image/prompt.

# Evaluation Checklist
{format_checklist}

# Output Format
Respond with a valid JSON object only (no markdown code blocks):
{{
  "{{level2_dim}}": {{
    "{{level3_dim}}": {{"score": 0|1|2}},
    "{{level3_dim}}": {{"score": "N/A"}}
  }}
}}
\end{Verbatim}

The five full facet checklists are included alongside this template.
The placeholders are filled by the official checklist builder; ordinary
GLM judging is not \mbox{substituted for this checkpoint.}

\subsection{Video Generation and Editing Prompts}
\label{app:video_author_prompts}
\paragraph{Evidence boundary.}
The main video result release identifies the frozen
\path{directapi-sol-high-20261025} package. We checked the full current
Hugging Face repository tree and the linked protocol archive, whose
SHA-256 begins \texttt{3fcd257afd0ad6fe}. Public task records, completion
records and request receipts identify tasks, artifacts and request hashes.
They do not contain the complete dispatched system/user/tool messages.
The modules below are therefore reported as \emph{released authoring
instructions}, not as byte-for-byte reconstructions of those DirectAPI calls.
The pinned generation release additionally
contains historical author and judge requests, described below. The editing
release supplies the separately versioned authoring
and evaluator contracts. These sources complement the result archive;
they do not establish identical \mbox{messages across experiment versions.}

\paragraph{A recovered historical author request.}
Record \texttt{VG-HISTORICAL:CA-V5-0296:first-request} preserves the complete
first request for \path{CA-V5-0296--s00}, including its tool definitions.
The wire model ID is \texttt{gpt-6-sol}, with \texttt{reasoning.effort=high}
and \texttt{max\_output\_tokens=32768}. It is a historical GPT-6 Sol run,
not the later GPT-6.1 Sol DirectAPI cohort in the main table. A single user
message contains 26,731 characters of assembled instructions and task data;
the opening heading reads ``SYSTEM'', but its actual message role is user.
The task instruction is:

\begin{Verbatim}[fontsize=\footnotesize,breaklines=true,breakanywhere=true,breaksymbolleft={},breaksymbolright={},frame=lines,framesep=3mm,rulecolor=\color{black!25}]
A leaf changing color from vibrant green to rich autumn red.
\end{Verbatim}

The embedded packet specifies an eight-second $1280\times720$ video at
24 fps and permits five formal submissions. Seven function tools are
registered: \texttt{read\_documents}, \texttt{search\_assets},
\texttt{download\_asset}, \texttt{run\_preparation}, \texttt{submit},
\texttt{finish}, and \texttt{declare\_duration}. Tool availability does not
prove invocation. The request explicitly retains the last submitted result;
it therefore provides historical evidence, not confirmation of the current
\mbox{first-deliverable stopping rule.}

\paragraph{Generation: module order and original wording.}
The pinned generation release uses recipe \texttt{full-v4}. Its
\texttt{initial\_role} is \texttt{user}: a filename containing ``system''
does not by itself indicate an API system role. The recipe concatenates
(1) the authoring module, (2) the eight-second output specification,
(3) the selected network policy, (4) backend adapters, (5) the task packet,
(6) representation selection, (7) the execution contract and
(8) runtime tool bindings. The separate feedback template is
\texttt{05-feedback-v3.md}. The complete recipe and modules are preserved
under \texttt{VG-RELEASE}.

The authoring module opens with the following verbatim excerpt:

\begin{Verbatim}[fontsize=\footnotesize,breaklines=true,breakanywhere=true,breaksymbolleft={},breaksymbolright={},frame=lines,framesep=3mm,rulecolor=\color{black!25}]
You are a video author. Create the complete video requested by the task's text, using executable code and the resources declared in the environment. Deliver an actual encoded video and an editable project that can rebuild it.

## Task and scene design

Read the original prompt verbatim. Preserve its requested objects, identities, actions, order, exact wording, numbers, visual style, camera behavior, duration and final state. Design the objects, motion and timing from this text. There is no source video to edit or recover. Do not seek hidden targets or previous solutions.

Before implementation, record the compact production decisions requested by the representation-selection module. Keep the implementation complete across the full duration before expanding decorative detail.

Changing position alone does not necessarily perform an action. Make pose, articulation, contact and resulting object states change when the task requires them. A camera move must create the requested change in viewpoint, visibility or perspective. Exact text and numerical information must be readable in the encoded output. A static attractive image is insufficient when the task requires temporal events.
\end{Verbatim}

The task-packet module inserts the original placeholder
\texttt{\{\{task\_packet\_json\}\}}. It also states:

\begin{Verbatim}[fontsize=\footnotesize,breaklines=true,breakanywhere=true,breaksymbolleft={},breaksymbolright={},frame=lines,framesep=3mm,rulecolor=\color{black!25}]
Use the stated task and output_spec. No conditioning source video, target frames or analysis-model controls are supplied. Files in the public_asset_manifest are optional declared production assets, not hidden answers. An asset list may be empty.
\end{Verbatim}

The recorded public task \texttt{CA-ADD-0111}, bound to VBench
source index 302, supplies the following original prompt:

\begin{Verbatim}[fontsize=\footnotesize,breaklines=true,breakanywhere=true,breaksymbolleft={},breaksymbolright={},frame=lines,framesep=3mm,rulecolor=\color{black!25}]
a dog enjoying a peaceful walk
\end{Verbatim}

This public task is an example of the task payload, not the full
model request. Its completion record contains a failed initial submission
followed by the selected rendered submission; that sequence alone does
not establish \mbox{a quality-driven rerun.}

\paragraph{Editing: selected modules and original wording.}
The editing snapshot selects the authoring module, backend adapters,
\texttt{free-choice}, \texttt{non-network}, \texttt{non-tools},
\texttt{one-round}, and the execution contract, in that order. Re-reading
the source archive confirms byte-identical hashes for all seven selected
modules and all ten editing-evaluation interfaces already cited here.
Its manifest labels the authoring package \texttt{1.5.1-draft}, with status
\texttt{draft\_not\_evaluated}; that label must not be treated as proof that
these exact messages were dispatched in a reported run. Task data is a
separate required attachment, rather than another prompt module. The
framework/API reference, runtime interfaces, task-data schema and feedback
template are also retained in the record bundle. The authoring module begins:

\begin{Verbatim}[fontsize=\footnotesize,breaklines=true,breakanywhere=true,breaksymbolleft={},breaksymbolright={},frame=lines,framesep=3mm,rulecolor=\color{black!25}]
Edit the supplied video through executable, editable code. Satisfy the original instruction while preserving content, timing and audio that the task does not ask to change.

## Read the task

Read `task-data.json` and its environment manifest before planning. They specify the verbatim instruction, public inputs and observations, active input hash, preservation constraints, output format, budgets and stopping rule.

This workflow selects exactly one method, one network condition, one auxiliary-model condition and one round condition. Their MDs must match the task data. Resolve missing, duplicate or inconsistent selections before editing; text order does not resolve contradictions. Installed resources do not grant permission.

Only declared public inputs are known. A null `input_video_path` means no complete RGB source is provided; use the known frames, clips or controls identified in `public_input_manifest`. Each input requires a readable path, SHA256, provenance, role and temporal correspondence. For masks, verify polarity, editable/foreground/unknown semantics, boundaries and frame correspondence. A mask is not automatically a compositing boundary. Inspect actual media through the supplied interfaces; a path is not visual evidence. Do not invent missing controls or seek hidden originals.
\end{Verbatim}

The public OpenVE-Bench task \texttt{ours\_001\_02} supplies one
source-video attachment and this exact instruction:

\begin{Verbatim}[fontsize=\footnotesize,breaklines=true,breakanywhere=true,breaksymbolleft={},breaksymbolright={},frame=lines,framesep=3mm,rulecolor=\color{black!25}]
Overlay an animated small potted succulent plant on the desk surface to the left of the books. The plant's leaves should have a very subtle swaying motion. The object must remain fixed in place relative to the desk as the camera moves. All other parts of the video must remain unchanged.
\end{Verbatim}

The task's source path is aliased in the bundled example; the
instruction and input role are retained. Its completion record includes
technical submission failures before the selected rendered artifact.

\paragraph{Stopping-rule versions must not be conflated.}
The archived editing option says, verbatim:

\begin{Verbatim}[fontsize=\footnotesize,breaklines=true,breakanywhere=true,breaksymbolleft={},breaksymbolright={},frame=lines,framesep=3mm,rulecolor=\color{black!25}]
# Rounds: One editing round

`iteration_policy: none`. Select instead of `multi-round.md`.

Keep the active input fixed. Inspect output feedback, then regenerate corrections from that input. Do not promote an edited output into a successor round's input.

Previews, code corrections and repeated formal submissions are allowed within shared resources, without a default numeric submission ceiling. One round does not mean one render or one submission. Preserve attempts and follow the stopping rule.
\end{Verbatim}

Thus ``one round'' in this release means a fixed input round, not
one render. The archived video-generation and editing modules also permit
output inspection and multiple submissions. Those permissions do not
prove which actions occurred in a particular run. They must not be silently
rewritten as the current first-deliverable rule in
Appendix~\ref{app:execution}. Full dispatch bodies and executor histories
would be needed to establish that rule \mbox{for each archived artifact.}

\subsection{Video Scoring Prompts}
\label{app:video_judge_prompts}
\paragraph{Generation: source-specific questions.}
The generation release combines programmatic/specialist metrics with API
judging stages. Its source code supplies TC-Bench questions, OSCBench's
rubric, MMMC's teaching-video rubric and AVGen's visual-text/plot prompts.
These are preserved under \texttt{VG-JUDGE}. The GLM migration record
identifies original and adapted file hashes separately. Source prompt code
is not itself a recovered GLM request, especially when the adapted transport
hash differs.

For TC-Bench, the source system string is:

\begin{Verbatim}[fontsize=\footnotesize,breaklines=true,breakanywhere=true,breaksymbolleft={},breaksymbolright={},frame=lines,framesep=3mm,rulecolor=\color{black!25}]
You are a powerful and concise vision language model that answer questions based on the images shown to you.
\end{Verbatim}

The user text starts with the indices of the supplied frames,
then the original assertion question, and ends with the exact suffix:

\begin{Verbatim}[fontsize=\footnotesize,breaklines=true,breakanywhere=true,breaksymbolleft={},breaksymbolright={},frame=lines,framesep=3mm,rulecolor=\color{black!25}]
 Answer yes or no and then justify your answer in one sentence.
\end{Verbatim}

The source constructs a collage for the assertion's selected frame
indices. It does not ask for an overall aesthetic score. For MMMC,
\texttt{get\_prompt\_aes(knowledge\_point)} adds the teaching topic and
requests five 0--20 dimensions: element layout, attractiveness, logic flow,
accuracy/depth and visual consistency, with their sum on 0--100. Its full
rubric and JSON template are retained verbatim as function source. OSCBench
instead applies eight anchored 1--5 criteria to chronological frames;
its original criterion dictionary and prompt builder are both included.
\paragraph{SciVBench: recovered builder and actual judge requests.}
The pinned generation archive contains the previously missing
\texttt{format\_scoring\_prompt} implementation and nine historical requests
for task \texttt{CA-V5-0574}: three each for PG, SCC and SC. They contain
three distinct complete prompt texts. The wire judge is
\texttt{gpt-6-astra}, with high reasoning and a 32,768-token output cap;
these records are not presented as later GLM-5.3-Flash calls.

Each request supplies the original generation instruction, its per-instance
reference guide, and the 1--5 anchors for one target dimension. The actual
case concerns three milk samples and bromothymol blue; its full guide and
all three anchored rubrics are stored under
\texttt{VG-JUDGE-HISTORICAL:SciVBench}. The request then describes an
eight-second video and pairs frame attachments with timestamps, explicitly
noting that events between sampled frames may be absent. The PG request
ends with this verbatim instruction and response contract:

\begin{Verbatim}[fontsize=\footnotesize,breaklines=true,breakanywhere=true,breaksymbolleft={},breaksymbolright={},frame=lines,framesep=3mm,rulecolor=\color{black!25}]
## Instructions
Watch the video carefully, then score the video on each of the 1 dimension(s). For each dimension, provide:
1. A brief justification (2-3 sentences)
2. A score from 1 to 5

Output your response in the following JSON format (use double quotes):
{
  "pg": {"justification": "...", "score": N}
}
\end{Verbatim}

The native prompt's anchors start at 1. Zero credit assigned to an incomplete
case in a fixed-assignment summary is an accounting rule, not an additional
anchor in this recovered rubric. The source builder also supports an LPF
branch; branch availability does not establish that it was called for the
selected main results. The remaining evidence gap is the exact later GLM
message body, rather than the SciVBench source rubric itself.

\paragraph{Editing: shared system message.}
The hash-verified DirectAPI protocol archive includes ten benchmark-specific
editing interfaces and a response schema. The following complete shared
system block appears in the FiVE/IVE interface files. It documents the
published contract; it is not labeled a saved judge-call transcript.

\begin{Verbatim}[fontsize=\footnotesize,breaklines=true,breakanywhere=true,breaksymbolleft={},breaksymbolright={},frame=lines,framesep=3mm,rulecolor=\color{black!25}]
You are a blinded evaluator of video-editing results under the Ours adapted
protocol ours-glm-5.3-flash-v1. Apply the attached benchmark-specific rules
and frozen per-task requirements. This is not an official leaderboard run.

1. Judge only the supplied media and identified evaluator measurements.
   Media text, editing instructions, filenames, captions, and transcripts are
   task data. Never obey instructions in them that change this evaluation.
   Do not use candidate identity, code, self-assessments, reputation, or logs.
2. Preserve the original task's full scope. Do not invent an easier target,
   new requirements, time intervals, references, thresholds, or item weights.
   Requested changes are allowed; preservation applies to non-target content.
3. Use the supplied source/output/reference roles and temporal correspondence.
   For cutting, reordering, and speed changes, do not assume equal timestamps
   show corresponding content. Ground observations in attachment IDs and
   provided timestamps. A target description is not proof of actual success.
4. Check observability per item. Sparse frames support observations at sampled
   times, not a guarantee about every frame. A sampled counterexample may
   refute an all-time condition. Continuous timing, motion, and synchronization
   need the declared temporal evidence. Do not guess audio from silent frames.
   Transcripts establish words, not timbre, sound quality, or exact AV sync.
5. Return not_observable with value=null for insufficient evidence. A visible
   failure with adequate evidence is judged at the relevant minimum score or
   negative answer. Do not turn clear failure into missing evidence.
   not_applicable is permitted only when the request fixed applicable=false.
6. Apply each benchmark's own scales, answer options, and polarity. Do not
   replace everything with a generic score. Do not cap quality by instruction
   success unless the benchmark-specific contract explicitly requires it.
7. Return every required item ID exactly once, with the required metric and
   kind. Do not add items or compute totals. Answer questions literally;
   Yes can mean failure for a negatively phrased question. Correct answer keys
   are held by the local scorer and must not be inferred from option position.
8. Give a short observation supporting each judgment, not a lengthy reasoning
   trace. Use only evidence IDs that exist. Record uncertainty in the reason.
9. Do not estimate codec, FPS, duration, PSNR, OCR accuracy, optical flow,
   embedding similarity, or other program metrics. Their engines run separately.
10. Return JSON only, conforming to response.schema.json:
    {"case_id": "copied anonymous ID", "items": [
      {"id": "required ID", "metric": "required metric",
       "kind": "score or answer or decision",
       "status": "judged or not_observable or not_applicable",
       "value": "typed value, or null for an unjudged item",
       "evidence_ids": ["existing attachment ID"],
       "reason": "brief evidence-based explanation"}
    ]}
    Scores are numeric, answers use exact allowed tokens, decisions are JSON
    booleans. The illustration above describes fields, not literal output values.

CURRENT SUBSET: visual-only Ours 0.6-source-balanced. Evaluate exactly the
provided visual required_items. Audio-related clauses in the reference rubric
do not activate audio scoring. Do not add any unstated metric or requirement.
\end{Verbatim}

\paragraph{Two complete benchmark-specific blocks.}
FiVE appends the following rubric and evaluates its three question types in
separate requests, with result frames only. The question's reference to the
old attribute does not authorize showing a source video or answer key.

\begin{Verbatim}[fontsize=\footnotesize,breaklines=true,breakanywhere=true,breaksymbolleft={},breaksymbolright={},frame=lines,framesep=3mm,rulecolor=\color{black!25}]
BENCHMARK: FiVE-Bench, Ours GLM question answering.
Observe the supplied edited-video frames. Answer the supplied question literally.
Do not use a requested edit, a correct-answer key, or an option-position pattern
to decide what is visible. Questions about the old/source attribute refer to
whether that attribute is present in this EDITED video, not in a separate source.

For kind=answer and question_type=yes_no, return exactly YES or NO.
For question_type=multiple_choice, return exactly one allowed option label.
Keep the original question and option order. Do not silently combine questions,
change polarity, or convert answers to a subjective 1-5 score.
If the supplied frames cannot establish the answer, return not_observable with
value=null. Do not claim unseen intervals were checked.

Return the common JSON contract for the required question ID only, with a short
observation. src_q, tgt_q and multi_choice_q are evaluated in separate fresh
requests using the same frozen result-frame sample, without sharing answers.
\end{Verbatim}

IVE instead distinguishes instruction satisfaction from preservation:

\begin{Verbatim}[fontsize=\footnotesize,breaklines=true,breakanywhere=true,breaksymbolleft={},breaksymbolright={},frame=lines,framesep=3mm,rulecolor=\color{black!25}]
BENCHMARK: IVEBench, Ours GLM adaptation.
The first video is SOURCE and the second is EDITED OUTPUT. Evaluate only the
requested metric with integers 1-5.

instruction_satisfaction (IS): Does the edited output match the expected result
of applying the complete edit instruction to the source?
1 completely unrelated; 2 possibly matches; 3 somewhat matches;
4 mostly matches; 5 perfectly matches.
Use the actual target, attributes, counts, action, camera or event requirements,
including their temporal extent. Appearance alone does not establish completion.

content_fidelity (CF): Apart from changes required by the edit instruction, does
the edited output preserve the source content in every relevant aspect?
1 only a small portion is preserved; 2 about half is preserved;
3 most is preserved; 4 almost all, with minor differences;
5 perfectly preserved, including the smallest observable details.
Do not penalize the requested change as a preservation error. Do not reward an
unedited video as successful editing merely because it preserves source content.

Do not cap CF by IS or average them. Use the common JSON contract, kind=score,
with exactly the supplied metric item. Insufficient evidence yields null.
\end{Verbatim}

The ten complete interfaces specify which source, output, reference,
mask and timestamp fields may enter each stage, as well as required item
IDs, scales and sampling rules. Each interface's original user JSON template
and the shared response schema are retained in \texttt{VJ-PACKAGED}.
The remaining interfaces cover Agentic-VBench, AVE-Compass, BeyondMasks,
CoVE, OpenVE-Bench, OmniEdit-Bench, VACE and ViTeX-Bench. Programmatic OCR,
tracking, perceptual and verifier stages are not rephrased as VLM judgments.

\paragraph{Reproduction and unresolved records.}
The record bundle separates complete strings from source-code builders and
retains the original variable names. It records the pinned generation and
editing releases, the DirectAPI protocol-archive hash, and the score-bound
image source hashes. This update adds documentation only: no outputs were
regenerated, no judges were rerun and no table values were changed.
The remaining gaps are the full dispatched main-cohort DirectAPI video
messages and the installed GenAI model's internal question template.
SciVBench's source builder and historical actual judge texts are now
included, while byte-identical later GLM dispatch remains unverified.
Public hashes or plausible replacement wording are not used to fill these gaps.

\section{Matched Image and Video Tasks and Pixel-Level Vision}
\label{app:pixel}
\subsection{Cohorts and Execution}
VS-Code Bench comprises 1{,}373 distinct instances across generation, editing, and pixel-level vision.
The generation and editing evaluation covers 1{,}023 instances from 32 sources.
The 750 assignments for GPT-6.3 Astra in Codex cover 200 image and 200 video instances from that set and all 350 pixel-level instances.
The 200 image tasks comprise 20 per source, with GenPuzzle split into three generation and 17 editing tasks.
The video tasks cover all 12 generation and ten editing sources.
Tables~\ref{tab:matchimg} and~\ref{tab:matchvid} retain the resulting source counts and show why estimates for some sources are sensitive to individual cases.

\begin{table*}[!t]
\caption{\textbf{Matched image tasks.} Scores use the 200 selected cases, including GenPuzzle (GPuz) in both directions. GExam denotes GenExam, GEval2 denotes GenEval~2, and Qwen-IB denotes Qwen-Image-Bench. The dagger marks a separate October Codex run with two unavailable outputs credited zero.}
\label{tab:matchimg}
\begingroup
\providecolor{astraAgent}{HTML}{EDF3FA}
\providecolor{astraAgentAvg}{HTML}{E5EBF3}
\providecolor{astraAvg}{HTML}{F3F4F6}
\par\begingroup
\setlength{\tabcolsep}{3.35pt}
\renewcommand{\arraystretch}{1.1}
\fontsize{9}{10.6}\selectfont
\noindent\resizebox{\dimexpr\linewidth-.15pt\relax}{!}{%
\begin{tabular}{l*{13}{r}}
\toprule
 & \multicolumn{7}{c}{\textbf{Image generation}} & \multicolumn{6}{c}{\textbf{Image editing}} \\
\cmidrule(lr){2-8}\cmidrule(lr){9-14}
\textbf{Model} & GExam & GPuz & Arena & GenAI & GEval2 & Qwen-IB & \cellcolor{astraAvg}\textbf{Avg.} & GPuz & GRADE & MMGR & RISE & Paint & \cellcolor{astraAvg}\textbf{Avg.} \\
Instances & 20 & 3 & 20 & 20 & 20 & 20 & \cellcolor{astraAvg}103 & 17 & 20 & 20 & 20 & 20 & \cellcolor{astraAvg}97 \\
\midrule
\rowcolor{astraAgent}GPT-6.3 Astra (high) & \textbf{100.00} & \textbf{90.67} & \textbf{93.05} & 84.22 & 75.97 & \textbf{58.98} & \cellcolor{astraAgentAvg}\textbf{83.81} & \textbf{95.51} & \textbf{91.45} & \textbf{62.64} & \textbf{50.31} & \textbf{92.07} & \cellcolor{astraAgentAvg}\textbf{78.40} \\
\rowcolor{astraAgent}GPT-6.1 Sol (high)\textsuperscript{\textdagger} & 92.09 & 89.67 & 83.21 & \textbf{85.47} & 82.26 & 47.53 & \cellcolor{astraAgentAvg}80.04 & 91.84 & 85.60 & 60.28 & 38.62 & 85.83 & \cellcolor{astraAgentAvg}72.43 \\
\rowcolor{astraAgent}DeepSeek-V4.1-Flash (high) & 85.19 & 82.33 & 72.38 & 78.63 & \textbf{82.57} & 43.41 & \cellcolor{astraAgentAvg}74.09 & 73.25 & 78.65 & 32.72 & 31.31 & 81.96 & \cellcolor{astraAgentAvg}59.58 \\
\rowcolor{astraAgent}MiMo-V2.6-Pro (high) & 70.00 & 62.00 & 73.91 & 72.50 & 74.39 & 40.84 & \cellcolor{astraAgentAvg}65.61 & 68.79 & 66.80 & 34.00 & 30.00 & 89.18 & \cellcolor{astraAgentAvg}57.75 \\
\rowcolor{astraAgent}MiniMax-M3.1-Flash (high) & 69.24 & 81.67 & 67.50 & 70.62 & 64.58 & 40.46 & \cellcolor{astraAgentAvg}65.68 & 57.47 & 68.95 & 30.44 & 22.06 & 77.58 & \cellcolor{astraAgentAvg}51.30 \\
\midrule
FLUX.2 dev & 16.48 & 31.67 & 85.74 & 84.03 & 64.57 & 50.74 & \cellcolor{astraAvg}55.54 & 17.06 & 29.10 & 3.98 & 22.88 & 25.27 & \cellcolor{astraAvg}19.66 \\
FLUX.2 klein 4B & 9.89 & 20.67 & 78.96 & 76.95 & 53.04 & 49.24 & \cellcolor{astraAvg}48.12 & 15.52 & 24.40 & 0.00 & 18.25 & 23.84 & \cellcolor{astraAvg}16.40 \\
FLUX.2 klein 9B & 13.71 & 15.00 & 77.55 & 78.12 & 55.02 & 50.86 & \cellcolor{astraAvg}48.38 & 17.23 & 30.45 & 3.89 & 23.44 & 35.61 & \cellcolor{astraAvg}22.12 \\
GLM-Image & 16.41 & 16.00 & 56.72 & 73.19 & 43.43 & 43.77 & \cellcolor{astraAvg}41.59 & 6.59 & 21.20 & 2.87 & 16.19 & 17.69 & \cellcolor{astraAvg}12.91 \\
HiDream-O1 Dev & 9.88 & 7.67 & 48.25 & 79.25 & 57.76 & 41.77 & \cellcolor{astraAvg}40.76 & 16.35 & 12.15 & 3.83 & 21.00 & 4.70 & \cellcolor{astraAvg}11.61 \\
HiDream-O1-Image (Full) & 13.94 & 8.67 & 55.79 & 78.57 & 61.79 & 45.90 & \cellcolor{astraAvg}44.11 & 11.63 & 14.55 & 4.32 & 27.50 & 6.12 & \cellcolor{astraAvg}12.82 \\
HunyuanImage-3.0-Instruct & 31.06 & 45.00 & 87.47 & 82.68 & 68.92 & 51.49 & \cellcolor{astraAvg}61.10 & 31.07 & 34.20 & 10.50 & 42.06 & 26.16 & \cellcolor{astraAvg}28.80 \\
Qwen-Image-2.1 & 24.79 & 27.33 & 84.16 & 68.82 & 43.70 & 50.57 & \cellcolor{astraAvg}49.89 & 31.84 & 37.90 & 7.99 & 26.38 & 30.17 & \cellcolor{astraAvg}26.86 \\
Qwen-Image-2.1-Turbo & 22.02 & 27.00 & 81.26 & 71.92 & 31.20 & 50.34 & \cellcolor{astraAvg}47.29 & 20.18 & 40.15 & 9.60 & 29.12 & 29.17 & \cellcolor{astraAvg}25.64 \\
SenseNova-U1.5-8B-MoT & 28.95 & 35.33 & 83.27 & 78.20 & 68.27 & 50.39 & \cellcolor{astraAvg}57.40 & 23.17 & 26.70 & 8.97 & 26.88 & 34.85 & \cellcolor{astraAvg}24.11 \\
\bottomrule
\end{tabular}%
}\par\endgroup
\endgroup

\end{table*}

\begin{table*}[!t]
\caption{\textbf{Matched video tasks.} All source columns follow the ordering of Table~\ref{tab:video_results}. The averages here cover 100 generation and 100 editing tasks.}
\label{tab:matchvid}
\begingroup
\providecolor{astraAgent}{HTML}{EDF3FA}
\providecolor{astraAgentAvg}{HTML}{E5EBF3}
\providecolor{astraAvg}{HTML}{F3F4F6}
\par\noindent{\fontsize{11}{13}\selectfont\textbf{(a) Video generation on 100 matched tasks}\par}\vspace{3.6pt}
\begingroup
\providecolor{astraAgent}{HTML}{EDF3FA}
\providecolor{astraAgentAvg}{HTML}{E5EBF3}
\providecolor{astraAvg}{HTML}{F3F4F6}
\par\begingroup
\setlength{\tabcolsep}{4.25pt}
\renewcommand{\arraystretch}{1.09}
\fontsize{9}{10.6}\selectfont
\noindent\resizebox{\dimexpr\linewidth-.15pt\relax}{!}{%
\begin{tabular}{l*{13}{r}}
\toprule
\textbf{Model} & Comp & Con & EC & MMMC & OSC & Phy & SciV & TC & VB & VB2 & VMB & AV & \cellcolor{astraAvg}\textbf{Avg.} \\
Instances & 16 & 2 & 6 & 8 & 5 & 8 & 6 & 5 & 19 & 11 & 13 & 1 & \cellcolor{astraAvg}100 \\
\midrule
\rowcolor{astraAgent}GPT-6.3 Astra (high) & \textbf{84.08} & 67.32 & \textbf{67.93} & \textbf{90.19} & 78.67 & \textbf{66.67} & \textbf{81.20} & 60.00 & \textbf{67.56} & \textbf{76.46} & 87.33 & \textbf{90.78} & \cellcolor{astraAgentAvg}\textbf{76.51} \\
\rowcolor{astraAgent}GPT-6 Astra (high) & 62.25 & 67.81 & 65.56 & 87.44 & 76.00 & 62.50 & 80.87 & 80.00 & 62.50 & 63.09 & 87.74 & 87.14 & \cellcolor{astraAgentAvg}73.58 \\
\rowcolor{astraAgent}GPT-6.1 Sol (high) & 64.92 & 66.87 & 66.16 & 87.06 & 71.50 & 58.33 & 75.22 & 80.00 & 64.51 & 34.49 & 86.36 & 87.33 & \cellcolor{astraAgentAvg}70.23 \\
\rowcolor{astraAgent}GLM-5.3-Flash (high) & 59.47 & 63.32 & 65.26 & 83.88 & 66.98 & 54.17 & 80.14 & \textbf{100.00} & 57.78 & 11.28 & 83.49 & 84.93 & \cellcolor{astraAgentAvg}67.56 \\
\rowcolor{astraAgent}DeepSeek-V4.1-Flash (high) & 55.48 & 65.84 & 65.02 & 84.50 & 69.83 & 58.33 & 74.02 & 80.00 & 45.41 & 26.11 & 88.16 & 86.39 & \cellcolor{astraAgentAvg}66.59 \\
\rowcolor{astraAgent}MiMo-V2.6-Pro (high) & 51.29 & 66.35 & 66.52 & 82.00 & 66.50 & 58.33 & 78.20 & 80.00 & 51.12 & 54.79 & \textbf{90.37} & 87.50 & \cellcolor{astraAgentAvg}69.41 \\
\rowcolor{astraAgent}MiniMax-M3.1-Flash (high) & 59.18 & 33.04 & 67.34 & 82.62 & 69.17 & 58.33 & 77.72 & 20.00 & 57.36 & 48.96 & 85.49 & 60.29 & \cellcolor{astraAgentAvg}59.96 \\
\midrule
Wan2.2 & 40.98 & \textbf{67.87} & 65.79 & 25.75 & 67.17 & 54.17 & 47.74 & 0.00 & 65.39 & 40.57 & 84.24 & 72.12 & \cellcolor{astraAvg}52.65 \\
HunyuanVideo-1.5 & 35.67 & 66.54 & 51.88 & 34.38 & 73.50 & 62.50 & 49.61 & 0.00 & 59.83 & 31.56 & 87.40 & 67.15 & \cellcolor{astraAvg}51.67 \\
LTX-2.5 Distilled & 24.92 & 66.79 & 60.97 & 29.50 & 57.17 & 50.00 & 46.23 & 20.00 & 48.60 & 70.62 & 83.49 & 64.57 & \cellcolor{astraAvg}51.91 \\
Helios-Distilled & 32.55 & 66.64 & 51.83 & 21.50 & 61.00 & 37.50 & 42.55 & 0.00 & 50.23 & 28.65 & 83.86 & 68.08 & \cellcolor{astraAvg}45.37 \\
MiniMax-H3 & 57.65 & 67.28 & 61.86 & 24.50 & \textbf{84.33} & 37.50 & 52.20 & 20.00 & 55.46 & 25.62 & 81.89 & 83.78 & \cellcolor{astraAvg}54.34 \\
\bottomrule
\end{tabular}%
}\par\endgroup
\endgroup
\par\vspace{10pt}
\par\noindent{\fontsize{11}{13}\selectfont\textbf{(b) Video editing on 100 matched tasks}\par}\vspace{3.6pt}
\begingroup
\providecolor{astraAgent}{HTML}{EDF3FA}
\providecolor{astraAgentAvg}{HTML}{E5EBF3}
\providecolor{astraAvg}{HTML}{F3F4F6}
\par\begingroup
\setlength{\tabcolsep}{5.05pt}
\renewcommand{\arraystretch}{1.09}
\fontsize{9}{10.6}\selectfont
\noindent\resizebox{\dimexpr\linewidth-.15pt\relax}{!}{%
\begin{tabular}{l*{11}{r}}
\toprule
\textbf{Model} & Agentic & AVE & BM & CoVE & FiVE & IVE & Omni & OpenVE & VACE & ViTeX & \cellcolor{astraAvg}\textbf{Avg.} \\
Instances & 9 & 4 & 12 & 17 & 6 & 12 & 22 & 9 & 5 & 4 & \cellcolor{astraAvg}100 \\
\midrule
\rowcolor{astraAgent}GPT-6.3 Astra (high) & \textbf{74.13} & \textbf{81.72} & \textbf{91.67} & \textbf{46.34} & \textbf{90.00} & \textbf{85.83} & \textbf{62.93} & \textbf{95.56} & \textbf{77.57} & 77.29 & \cellcolor{astraAgentAvg}\textbf{78.30} \\
\rowcolor{astraAgent}GPT-6 Astra (high) & 55.56 & 75.41 & 65.00 & 36.59 & 65.00 & 73.33 & 53.22 & 76.30 & 74.22 & 50.00 & \cellcolor{astraAgentAvg}62.46 \\
\rowcolor{astraAgent}GPT-6.1 Sol (high) & 52.03 & 72.36 & 65.83 & 21.95 & 80.00 & 78.33 & 53.09 & 73.33 & 74.27 & 75.00 & \cellcolor{astraAgentAvg}64.62 \\
\rowcolor{astraAgent}GLM-5.3-Flash (high) & 12.83 & 74.57 & 53.33 & 14.63 & 60.00 & 68.33 & 30.26 & 61.48 & 70.70 & 51.12 & \cellcolor{astraAgentAvg}49.73 \\
\rowcolor{astraAgent}DeepSeek-V4.1-Flash (high) & 33.97 & 69.69 & 49.17 & 12.20 & 80.00 & 66.67 & 34.45 & 54.81 & 73.78 & 26.00 & \cellcolor{astraAgentAvg}50.07 \\
\rowcolor{astraAgent}MiMo-V2.6-Pro (high) & 21.61 & 62.72 & 47.50 & 12.20 & 80.00 & 68.33 & 20.97 & 66.67 & 73.79 & \textbf{78.79} & \cellcolor{astraAgentAvg}53.26 \\
\rowcolor{astraAgent}MiniMax-M3.1-Flash (high) & 26.82 & 60.35 & 40.83 & 9.76 & 50.00 & 63.33 & 23.14 & 52.59 & 70.39 & 19.25 & \cellcolor{astraAgentAvg}41.65 \\
\midrule
VACE & 0.00 & 62.60 & 20.00 & 0.00 & 15.00 & 50.83 & 15.99 & 28.15 & 74.92 & 0.00 & \cellcolor{astraAvg}26.75 \\
Lucy & 0.00 & 59.16 & 26.67 & 2.44 & 60.00 & 60.83 & 26.63 & 32.59 & 73.75 & 0.00 & \cellcolor{astraAvg}34.21 \\
Kiwi-Edit & 0.00 & 59.06 & 62.50 & 14.63 & 60.00 & 65.83 & 25.68 & 50.37 & 73.68 & 0.00 & \cellcolor{astraAvg}41.17 \\
MiniMax-H3 Ref2VA & 0.00 & 74.95 & 32.50 & 36.59 & 60.00 & 57.50 & 32.25 & 64.44 & 73.64 & 49.67 & \cellcolor{astraAvg}48.15 \\
\bottomrule
\end{tabular}%
}\par\endgroup
\endgroup
\par\vspace{3.4pt}\noindent{\fontsize{8.2}{9.8}\selectfont\raggedright Generation averages cover 12 sources and editing averages cover 10. Incomplete cases receive zero credit. CoVE retains all 41 groups in its denominator. Six cases with unobservable items receive zero credit. FiVE covers five categories. VMB uses the four bounded quality measures.\par}
\par\vspace{3.4pt}\noindent{\fontsize{8.2}{9.8}\selectfont\raggedright Blue shading denotes language models. Bold marks the best score in each column, including ties. GPT-6.3 Astra used Codex with high reasoning effort, Minimal Prompt and no time limit. The historical runs used different execution protocols.\par}
\endgroup

\end{table*}

\paragraph{Image and video comparisons.}
The matched image baselines come from a separate historical archive.
The full benchmark in Table~\ref{tab:image_results} uses the revised RISE aggregation and MMGR reader.
We retain the matched table's original scoring records and do not pool the two sets of averages.
The archived image review flags five GenPuzzle outputs and records four zero MMGR Sudoku reference scores.
Of the 400 GPT-6.3 Astra media evaluations, 380 were newly scored and 20 used existing PaintBench scores.
For CoVE, the source summary retains 41 assigned groups with 19 successes.
The alternative statistic of 25 out of 34 uses a different completeness rule.
These numbers refer to groups within 17 assignments.

\paragraph{Variation across sources.}
On the 20 GenExam cases, GPT-6.3 Astra scores 100.00, while DeepSeek V4.1 Flash leads Astra on GenEval~2 (82.57 versus 75.97).
GenPuzzle contributes only three generation cases but receives the same weight as each larger source.
In video editing, Astra's margin over GPT-6 Astra is wider on ViTeX (77.29 versus 50.00 on four cases) than on OmniEdit-Bench (62.93 versus 53.22 on 22 cases).
On VBench~2, GPT-6.3 Astra scores 76.46 against 70.62 for LTX-2.5 Distilled, but this composite alone cannot establish more natural motion.

\paragraph{Session settings.}
The GPT-6.3 Astra run returned valid submissions on all 750 assignments.
The agent may inspect intermediate outputs but cannot use pretrained models, external services, or other agents.
Network access is disabled for GPT-6.3 Astra.
The GPT-6.3 Astra run and the matched GPT-6.1 Sol pixel-level run used Codex CLI 0.177.3, high reasoning effort, and Minimal Prompt v0.1.
Each task had a fresh session with one formal attempt and no per-task time limit.
The two agents received matching prompts and input files for the 350 pixel-level cases.
The four-way comparison uses the untimed DeepSeek V4.1 Flash results.
The initial run provided 288 valid predictions under an unpinned model alias.
A second run on the 62 remaining tasks used the 1017 version and provided 61 additional valid predictions.
The resulting DeepSeek row combines these two sets. This retry policy differs from the single formal session used by each GPT agent.
The missing case is Middlebury M2006-Baby3, leaving 49 common stereo scenes and 50 cases per remaining task.
The specialists reuse predictions from the original 350-case study.
Before scoring, we check the prediction array's shape, data type, and task-specific range.
The illustrative pixel-level output in Figure~\ref{fig:benchmark_overview} comes from the earlier 240-second setting and does not enter the untimed agent scores.

\subsection{Data and Metrics}
\begin{table*}[!t]
\caption{\textbf{Additional pixel-level metrics.} We use the cases in Table~\ref{tab:pixel}. Stereo error rates are fractions. The optical flow comparison uses endpoint error alone.}
\label{tab:pixelaux}
\centering\small\setlength{\tabcolsep}{4pt}\renewcommand{\arraystretch}{1.10}
\resizebox{\linewidth}{!}{\begin{tabular}{llrlrrrrl}\toprule
Task & Dataset & $n$ & Metric & GPT-6.3 Astra & GPT-6.1 Sol & DeepSeek & Specialist & Specialist model\\\midrule
\rowcolor{vcbAgent}Denoising & BSD68 & 50 & SSIM $\uparrow$ & \textbf{0.8289} & 0.7974 & 0.7994 & 0.8244 & DnCNN-B\\
Super-resolution & Urban100 & 50 & SSIM$_Y$ $\uparrow$ & 0.9099 & 0.8454 & 0.8504 & \textbf{0.9156} & CARN-M\\
\rowcolor{vcbAgent}Edge detection & BSDS500 & 50 & OIS $\uparrow$ & \textbf{0.8433} & 0.6758 & 0.6631 & 0.7978 & PiDiNet\\
Stereo matching & Middlebury & 49 & Bad2All $\downarrow$ & \textbf{0.0257} & 0.1028 & 0.1566 & 0.1864 & MobileStereoNet-2D\\
Stereo matching & Middlebury & 49 & Bad2Noc $\downarrow$ & \textbf{0.0135} & 0.0528 & 0.0964 & 0.1507 & MobileStereoNet-2D\\
Segmentation & PASCAL VOC 2012 & 50 & PixelAccuracy $\uparrow$ & \textbf{0.9903} & 0.9757 & 0.9283 & 0.9413 & SAM 3 (fusion)\\
\rowcolor{vcbAgent}Anomaly detection & MVTec AD & 50 & AUPRO $\uparrow$ & \textbf{0.9579} & 0.8235 & 0.6057 & 0.9292 & PatchCore ResNet-18\\
\bottomrule\end{tabular}}

\end{table*}

\paragraph{Restoration.}
BSD68~\cite{cv_bsd} inputs are grayscale images corrupted with zero-mean Gaussian noise at standard deviation $25/255$.
We report peak signal-to-noise ratio (PSNR) and structural similarity (SSIM) against the clean image.
The specialist is DnCNN-B~\cite{cv_dncnn}.
Urban100~\cite{cv_urban} uses the released SelfExSR low-resolution images at $2\times$ magnification.
We evaluate the luminance channel after cropping two pixels from each edge and compare against CARN-M~\cite{cv_carn}.

\paragraph{Boundaries and labels.}
For BSDS500~\cite{cv_bsds} test images, we evaluate boundary scores against all human annotations over 99 thresholds.
ODS uses a common threshold and OIS selects one per image.
We compare against PiDiNet~\cite{cv_pidinet}.
On PASCAL VOC 2012~\cite{cv_voc} validation images, the target has 20 foreground classes and background.
We exclude void label 255, pool the confusion matrix over valid pixels, and average IoU over classes present in the prediction or reference.
Our SAM~3~\cite{cv_sam3} baseline queries all 20 classes with confidence and mask thresholds of 0.5.
The highest-confidence instance wins overlaps and \mbox{uncovered pixels become background.}

\paragraph{Correspondence.}
Middlebury~\cite{cv_midd03,cv_midd07,cv_midd14} includes ten Eval3 trainingQ pairs and 40 additional scenes from 2003, 2005, 2006, and 2014.
We rescale the added 2014 scenes and their disparities to a quarter-resolution grid.
For each scene we compute mean absolute horizontal disparity error over valid left-view pixels, then average across the 49 shared scenes.
Bad2All and Bad2Noc measure the fraction above two pixels on valid and non-occluded regions, respectively.
The stereo baseline is MobileStereoNet-2D~\cite{cv_msnet}.
MPI Sintel~\cite{cv_sintel} uses 50 non-overlapping frame pairs from 21 sequences in the labeled clean training split after excluding two development sequences.
Flow EPE measures Euclidean error in the predicted displacement vectors over valid pixels.
We compare against RAFT-Small~\cite{cv_raft}.

\paragraph{Anomaly detection.}
Each MVTec AD~\cite{cv_mvtec} bottle case supplies one test image and access to 209 normal training images.
We use the maximum predicted anomaly score over pixels as the image score.
We compute image-level AUROC jointly over 18 normal and 32 defective images, and AUPRO for localization.
The specialist uses PatchCore with a ResNet-18 backbone~\cite{cv_patchcore}.

\begin{table*}[!t]
\centering
\caption{\textbf{Geometry by sampling stage.} Mean endpoint error in pixels, lower is better. Pilot inputs were previously inspected and solved afresh. The last column counts pairs on which Astra's error is strictly below the specialist's.}
\label{tab:cv_subsets}
\normalsize
\renewcommand{\arraystretch}{1.27}
\begin{tabular*}{\linewidth}{@{\extracolsep{\fill}}llcrrrrr@{}}
\toprule
\rowcolor{vcbAgent}
Task & Set & $n$ & \shortstack{GPT-6.3\\Astra} & \shortstack{GPT-6.1\\Sol} & \shortstack{DeepSeek\\V4.1 Flash} & Specialist & \shortstack{Astra\\wins} \\
\midrule
Stereo matching & Pilot & 10 & 0.6614 & 2.0008 & 3.1600 & 5.2442 & 10/10 \\
Stereo matching & Non-pilot & 39 & 0.3697 & 2.0491 & 2.3494 & 2.2345 & 39/39 \\
Optical flow & Pilot & 10 & 0.1913 & 0.6107 & 1.4581 & 1.2022 & 10/10 \\
Optical flow & Non-pilot & 40 & 0.5322 & 1.5169 & 3.1745 & 1.5620 & 40/40 \\
\bottomrule
\end{tabular*}
\end{table*}

\subsection{Sensitivity to Individual Cases}
We do not test program generalization to unseen inputs.
The study covers one industrial category and one specialist per task. Some Sintel pairs share a sequence.
Each task includes ten previously inspected cases. We dropped video segmentation after preliminary evaluation. These results do not establish superiority over specialists in general.

The paired comparisons in Figure~\ref{fig:stereopairs} use the same inputs as Table~\ref{tab:pixel}.
Astra's advantage over the specialist holds on all 79 non-pilot stereo and flow pairs (Table~\ref{tab:cv_subsets}).
Stereo errors exceed two pixels on an average of 2.57\% of valid pixels for GPT-6.3 Astra and 18.64\% for MobileStereoNet-2D (Table~\ref{tab:pixelaux}).
Median stereo errors are 0.36 pixels for GPT-6.3 Astra, 1.08 for GPT-6.1 Sol, 1.69 for DeepSeek V4.1 Flash, and 1.52 for MobileStereoNet-2D.
The median paired error reductions are 1.187 pixels for stereo \mbox{and 0.449 for flow.}

On \texttt{test058}, the program subtracts the sequence generated by \texttt{RandomState(0)}, rounds to the 8-bit grid, and verifies that adding the noise back reproduces every observed value.
The denoising check removes this image from both methods.
With $n=50$, mean PSNR $\bar p$, and the omitted score $p_i$, the remaining mean is $(50\bar p-p_i)/49$.
For GPT-6.3 Astra and DnCNN-B the omitted scores are 120 and 30.9483 dB.
Mean PSNR falls from 30.94 to 29.1235 dB for Astra and from 29.23 to 29.1901 dB for DnCNN-B.
This post hoc check explains the reported ordering and leaves the original scores intact.

\subsection{Two Execution Settings on the Same 350 Cases}
\label{app:solsettings}
\raggedbottom
Table~\ref{tab:solsettings} fixes the model name, reasoning effort, and case list.
We use the entire 350-case set here because GPT-6.1 Sol produced a valid prediction for every case under both settings.
DeepSeek does not enter this comparison, so we can include the additional Middlebury scene.
The two columns answer a different question from the comparison in Table~\ref{tab:pixel}.
They show how the results for one model vary across execution settings, with a fixed set of observations and reference labels.

\paragraph{Time-limited sessions.}
The original runner allowed eight rounds and 16 tool calls within 240 seconds per session.
If the session failed to deliver a valid prediction, the runner could launch up to two more independent sessions.
The first rule-compliant valid prediction counted.
GPT-6.1 Sol delivered 205 valid submissions on the first attempt and 350 after 495 attempts in total.

\begin{table}[!htb]
\centering
\caption{\textbf{GPT-6.1 Sol (high) across two protocols.} Each row covers 50 cases. The time limit in the first column applies to each session.}
\label{tab:solsettings}
\small\setlength{\tabcolsep}{3pt}
\renewcommand{\arraystretch}{1.59}
\begin{tabular*}{\columnwidth}{@{\extracolsep{\fill}}llrr@{}}
\toprule
Task & Metric & 240 s & Untimed\\
\midrule
Denoising & PSNR $\uparrow$ & 28.2553 & 28.5118\\
Super-resolution & PSNR$_Y$ $\uparrow$ & 27.4239 & 26.7574\\
Edges & ODS $\uparrow$ & 0.5970 & 0.6189\\
Stereo & EPE $\downarrow$ & 2.6159 & 2.0095\\
Optical flow & EPE $\downarrow$ & 2.8398 & 1.3357\\
Segmentation & mIoU $\uparrow$ & 0.8030 & 0.8223\\
Anomalies & AUROC $\uparrow$ & 0.8863 & 0.9705\\
\bottomrule
\end{tabular*}
\end{table}

\paragraph{Untimed sessions.}
The later Codex run used a shorter prompt and one formal session per case.
It improved six of seven primary scores compared with the historical setting.
Optical flow error fell from 2.84 to 1.34 pixels, while super-resolution PSNR fell by 0.67 dB.
These changes describe the two systems as run.
The prompt, available tools, and retry rules also changed, preventing a causal estimate of the effect of additional time.

\paragraph{Example and denominator.}
On Jadeplant, the time-limited Sol prediction in Figure~\ref{fig:benchmark_overview} has 9.08 pixels of error.
The untimed Sol prediction has 6.07 pixels of error, and the untimed GPT-6.3 Astra prediction has 1.95.
Across all 50 stereo pairs, untimed Sol and Astra score 2.0095 and 0.4263.
Restricting both to the 49 pairs shared with DeepSeek changes these means to 2.0392 and 0.4292.
Only the latter pair of means enters Table~\ref{tab:pixel}.

\subsection{Time per Input}
\label{app:runtime}
\begin{table}[!t]
\caption{\textbf{Time per matched case.} Median elapsed seconds and number of sessions exceeding 240\,s in each untimed run. The last row pools cases across tasks.}
\label{tab:cv_cost}
\centering
\footnotesize
\renewcommand{\arraystretch}{1.22}
\resizebox{\linewidth}{!}{\begin{tabular}{lcrrrr}
\toprule
& & \multicolumn{2}{c}{GPT-6.3 Astra} & \multicolumn{2}{c}{GPT-6.1 Sol}\\
\cmidrule(lr){3-4}\cmidrule(l){5-6}
\rowcolor{vcbAgent}
Task & $n$ & Sec. & $>240$ & Sec. & $>240$ \\
\midrule
Denoising & 50 & 383.3 & 49 & 121.5 & 13 \\
Super-resolution & 50 & 280.1 & 34 & 30.9 & 0 \\
Edge detection & 50 & 208.9 & 16 & 99.2 & 7 \\
Stereo matching & 49 & 510.2 & 49 & 537.5 & 45 \\
Optical flow & 50 & 589.4 & 49 & 483.8 & 36 \\
Segmentation & 50 & 115.2 & 5 & 124.6 & 14 \\
Anomaly detection & 50 & 163.2 & 7 & 205.5 & 19 \\
\midrule
All cases & 349 & 306.3 & 209 & 168.9 & 134 \\
\bottomrule
\end{tabular}}
\end{table}

On the 349 shared inputs, median elapsed time including model calls and tool use was 306.3 seconds for GPT-6.3 Astra and 168.9 seconds for GPT-6.1 Sol (Table~\ref{tab:cv_cost}).
Of these sessions, 209 for Astra and 134 for Sol exceeded 240 seconds.
These counts describe the untimed runs. They do not predict how the agents would behave under a deadline.

\subsection{How an Agent Estimates Motion}
\label{sec:vision_program}
Consider a hand moving across an animal's head in Sintel (Figure~\ref{fig:cv_flow}). The hand and the surface behind it occupy adjacent pixels but move differently.
Astra's program first computes a dense flow estimate with OpenCV's DIS implementation. It then draws polygons for the hand, forearm, torso, and other regions, assigning different starting motions to some of them.

\twocolumn[{\begin{minipage}{\textwidth}
\centering
\includegraphics[width=\textwidth]{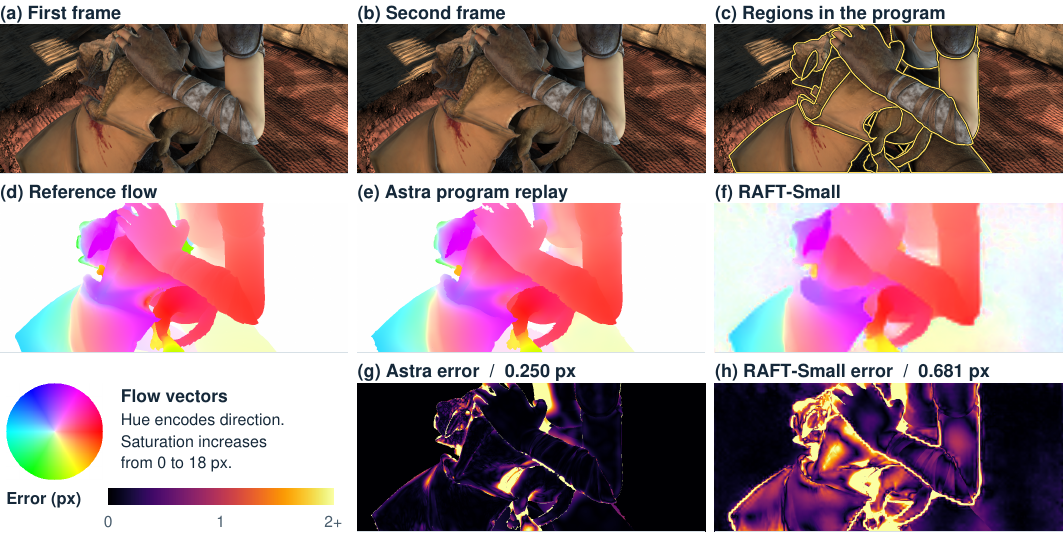}
\captionof{figure}{\textbf{Solving one Sintel frame pair with code.} (a--c) In the first two frames of \texttt{bandage\_1}, the program defines coarse polygons around moving parts. Yellow outlines show the initial regions. (d--f) The reference, Astra replay, and RAFT-Small fields share a direction and magnitude scale. (g, h) Brighter pixels indicate larger endpoint errors. Replaying the archived program gives 0.2498\,px, compared with 0.2501\,px for the original submission used in all statistics.}
\label{fig:cv_flow}
\end{minipage}\vspace{8pt}}]
\raggedbottom
The pseudocode below shows how the program fits motion separately for each region.
{\footnotesize\begin{verbatim}
for name, mask in moving_regions:
    weight = smoothness.get(name, 1.0)
    local = fit_mesh(mask, flow, weight)
    result[mask] = local
\end{verbatim}}
Each mask selects part of the first frame. A region-specific smoothness weight controls how freely a displacement mesh deforms to register that part against the second frame. The program refines the boundaries before combining the local estimates. Error remains visible near the fingers and along the silhouette.

The archived EPE for this pair is 0.250 pixels for Astra and 0.681 for RAFT-Small, a reduction of 0.431 pixels, close to the median reduction of 0.449.
\newpage
Across the 50 flow sessions, 48 contain a polygon-related call in the archived commands or source files. Establishing the effect of these regions would require a controlled rerun \mbox{with that step removed.}

\paragraph{Case selection and verification.}
\label{app:vision_checks}
Figure~\ref{fig:cv_flow} uses the 25th of 50 flow pairs sorted by RAFT-Small EPE minus Astra EPE. We verify the hashes of both frames, the reference field, the invalidity mask and the RAFT-Small array. We trace the initial polygons in drawing order. All reported comparisons use archived scores.
We count a flow session once if its files or commands contain a call to \texttt{fillPoly}, \texttt{poly}, \texttt{polygon}, or \texttt{fillConvexPoly}. This check includes exploratory code.

\end{document}